%% file: main.tex
\documentclass[10pt, a4paper]{article}

\input{structure.tex}

\usepackage{amssymb}
\usepackage{setspace}
\usepackage{nicefrac}
\usepackage{bm}
\usepackage{relsize}
\usepackage{multirow}
\usepackage{array}
\usepackage{tabularx}
\usepackage{float,placeins}
\usepackage{mathpazo}
\usepackage{mathtools}

\usepackage{xurl}
\PassOptionsToPackage{hyphens}{url}
\usepackage[numbers,sort&compress,super]{natbib}
\usepackage[colorlinks=true, citecolor=DrnAccent, linkcolor=DrnBlue, urlcolor=DrnAccent, anchorcolor=DrnBlue]{hyperref}
\newcommand{\doi}[1]{doi: \href{https://doi.org/#1}{\nolinkurl{#1}}}

\addto\captionsenglish{\renewcommand{\figurename}{Fig.}}
\addto\captionsenglish{\renewcommand{\tablename}{Table}}

\newtheorem{theorem}{Theorem}
\newtheorem{proposition}{Proposition}
\newtheorem{corollary}{Corollary}

\newcommand{\one}{\mathbf{1}}
\newcommand{\diag}{\operatorname{diag}}
\newcommand{\rank}{\operatorname{rank}}

\newcommand{\KL}{\operatorname{KL}}
\newcommand{\E}{\mathbb{E}}
\newcommand{\Var}{\operatorname{Var}}
\newcommand{\Cov}{\operatorname{Cov}}
\newcommand{\R}{\mathbb{R}}
\newcommand{\dd}{\mathrm{d}}
\newcommand{\ph}{\textsc{PH}}
\newcommand{\nomass}{\textsc{NoMaSS}}

\newsavebox{\drntabbox}
\newcommand{\drntable}[1]{%
  \begingroup
  \sbox{\drntabbox}{%
    \small
    \setlength{\tabcolsep}{4.5pt}%
    \renewcommand{\arraystretch}{1.10}%
    #1%
  }%
  \ifdim\wd\drntabbox>\textwidth
    \resizebox{\textwidth}{!}{\usebox{\drntabbox}}%
  \else
    \usebox{\drntabbox}%
  \fi
  \endgroup
}

\title{Differentiable renewal networks for learning interpretable non-Markovian dynamics}

\author{\authorstyle{Aur\'elien P\'elissier}\newline
\institution{\texttt{aurelien.pelissier.38@gmail.com}}\newline \institution{\url{https://github.com/AI-MathPhys/diff-renewal-network}}}

\date{\vspace{-5ex}}

\begin{document}

\maketitle
\thispagestyle{firstpage}

\vspace{-1.0cm}
\begin{center}
\begin{minipage}{15.2cm}
\begin{center}
{\large \textbf{\color{DrnBlue}Abstract}}
\end{center}
\vspace{-0.2cm}
Accurately predicting how a dynamical system evolves does not necessarily reveal its underlying mechanisms. In non-Markovian systems, where histories are often partially observed, neural ODEs and state-space models can reproduce trajectories without explicitly recovering the timing laws governing transitions. Here we show that even exact predictive compression at a fixed parameter setting can destroy parameter sensitivities, revealing a fundamental \textbf{sensitivity--compression gap}: latent dynamics invisible to prediction can remain indispensable for learning. To bridge this gap, we introduce \textbf{differentiable renewal networks} (DRNs), a continuous-time neural framework that learns waiting-time laws and their nonlinear dependence on context through flexible probabilistic clocks. Exact compilation and sensitivity-aware reduction enable scalable inference while preserving probabilistic structure. From population snapshots, DRNs recover hidden timing laws and contextual interactions, generalize to withheld contexts and support conditioning, model-based interventions and information-guided experimental design. Across diverse systems, we distinguish forms of temporal memory and validate inferred bacterial division-time distributions against held-out longitudinal measurements. Our findings establish a principle for \textbf{scientific inference}: dynamical representations must preserve not only predictions but also their sensitivity to underlying parameters.
\end{minipage}
\end{center}
\vspace{0.35cm}

\normalsize

\label{sec:intro}

Predicting the evolution of a dynamical system is not equivalent to understanding the mechanisms governing it. Two cells in the same phenotypic state can have different probabilities of differentiating depending on how long they have occupied that state and how they reached it. When future transition probabilities depend on history beyond the current observable state, the dynamics at that level are non-Markovian. Such temporal dependencies arise in cell differentiation, microbial cell cycles and sleep\cite{stumpf2017,bast2021,tanouchi2017,si2019,kemp2000,ying2025}, as well as in epidemics, service processes and human activity networks\cite{anonymous1978,polato2017,kumar2019jodie}. Yet individual histories are often unavailable, particularly when measurements are destructive. In such settings, the challenge is to reconstruct individual timing laws from changes in population composition.

Mechanistic stochastic models describe transition timing explicitly. Time-homogeneous continuous-time Markov chains impose exponential residence times on their non-absorbing states, whereas semi-Markov and renewal models accommodate more general waiting-time laws\cite{yu2010}. Stochastic simulation frameworks also accommodate individual heterogeneity and state-dependent interactions\cite{masuda2018,pelissier2026mosaic,pelissier2026,steele2026}. However, simulation requires specifying transition laws, and simulation-based inference can be computationally demanding\cite{arya2022}. Phase-type representations and the generalized linear chain trick offer an alternative by embedding non-Markovian dynamics into systems of differential equations\cite{lange2013,cossette2017,hurtado2019,hurtado2021,jackson2025}, although the latent dimension of a direct embedding can grow exponentially with the number of competing transitions.

Neural dynamical models offer a complementary approach. Neural ordinary differential equations (ODEs), latent ODEs, liquid time-constant networks and structured or selective state-space models (SSMs) provide flexible differentiable predictors\cite{chen2018,rubanova2019,hasani2021,gu2020hippo,gu2022s4,gu2022s4d,gu2024mamba}, while neural integral and fractional models explicitly represent temporal memory\cite{zappala2023,jeong2024,kang2025}. Neural ODEs achieve their flexibility by learning a vector field rather than prescribing its functional form. An analogous opportunity arises for stochastic non-Markovian systems: learning how individual characteristics and environmental context govern transition-time distributions without specifying these relationships in advance. Explicit-duration recurrent networks, neural survival models and temporal point processes combine neural learning with explicit timing distributions\cite{yu2022edrn,lee2018deephit,omi2019,shchur2020intensity}. Learning from population snapshots, however, requires marginalizing over unobserved histories. This calls for representations that combine flexible neural learning with explicit timing laws and tractable population-level inference.

The recovery of timing mechanisms depends on what is measured. Distinct mechanisms can generate identical observations, and finite data can make even structurally identifiable parameters difficult to estimate\cite{raue2009}. Initial conditions, sampling times and measured quantities thus shape what can be learned. A separate requirement concerns the representation itself: gradient-based inference depends on how accurately the model captures both observations and their sensitivity to the underlying parameters.

This distinction becomes particularly important when latent dynamics are compressed. Classical realization theory distinguishes internal modes that contribute to observable trajectories from those that do not\cite{kalman1963,zhou2015,pulungan2009,marzen2016}, and model reduction exploits this structure to construct compact predictors\cite{glover1984}. Sensitivity preservation is an established objective in parametric model reduction\cite{baur2011,benner2015,qian2017}. In renewal networks, population trajectories reflect the net balance of incoming and outgoing probability fluxes rather than each flux individually. This raises a fundamental question: are the internal timing dynamics that can be eliminated for prediction also dispensable for learning the underlying waiting-time laws?

Here we introduce differentiable renewal networks (DRNs), a continuous-time neural framework that learns waiting-time laws and their contextual dependence through probabilistic clocks embedded in probability-conserving dynamics. We establish a fundamental \emph{sensitivity--compression gap}: internal modes that cancel exactly from population trajectories at a given parameter setting can reappear in their parameter sensitivities. Near cancellation, prediction errors can tend to zero while sensitivity errors remain bounded away from zero. We derive the distinct minimal dimensions required for prediction and sensitivity preservation in renewal networks under explicit conditions, and develop exact compilation and sensitivity-aware positive reduction for scalable inference. We show that predictive pruning can similarly impair adaptation in neural state-space models. We further derive conditions for identifying timing laws from population observations and show that neural clocks can recover nonlinear contextual interactions from snapshots, including at withheld combinations of covariates. The learned clocks support conditioning on elapsed residence time, predictions under modelled interventions and information-guided experimental design. Across biological, physiological and human-activity systems, we recover hidden timing laws and distinguish identifiable quantities from weakly constrained mechanisms, including through held-out longitudinal validation of bacterial division-time distributions inferred from birth-anchored population snapshots. These findings establish a principle for scientific inference: dynamical representations must preserve not only predictions, but also their sensitivity to the underlying parameters.

\section*{Results}
\label{sec:results}

\subsection*{Mathematical framework: learning interpretable non-Markovian dynamics}

Learning the mechanisms governing non-Markovian dynamics from indirect observations requires addressing three complementary challenges: representing unknown stochastic timing laws in a learnable and interpretable form, preserving the information required to infer them, and making inference computationally tractable while establishing what the observations can identify. We address these challenges within a common differentiable probabilistic framework.

\begin{figure}[t]
    \centering
    \includegraphics[width=\linewidth]{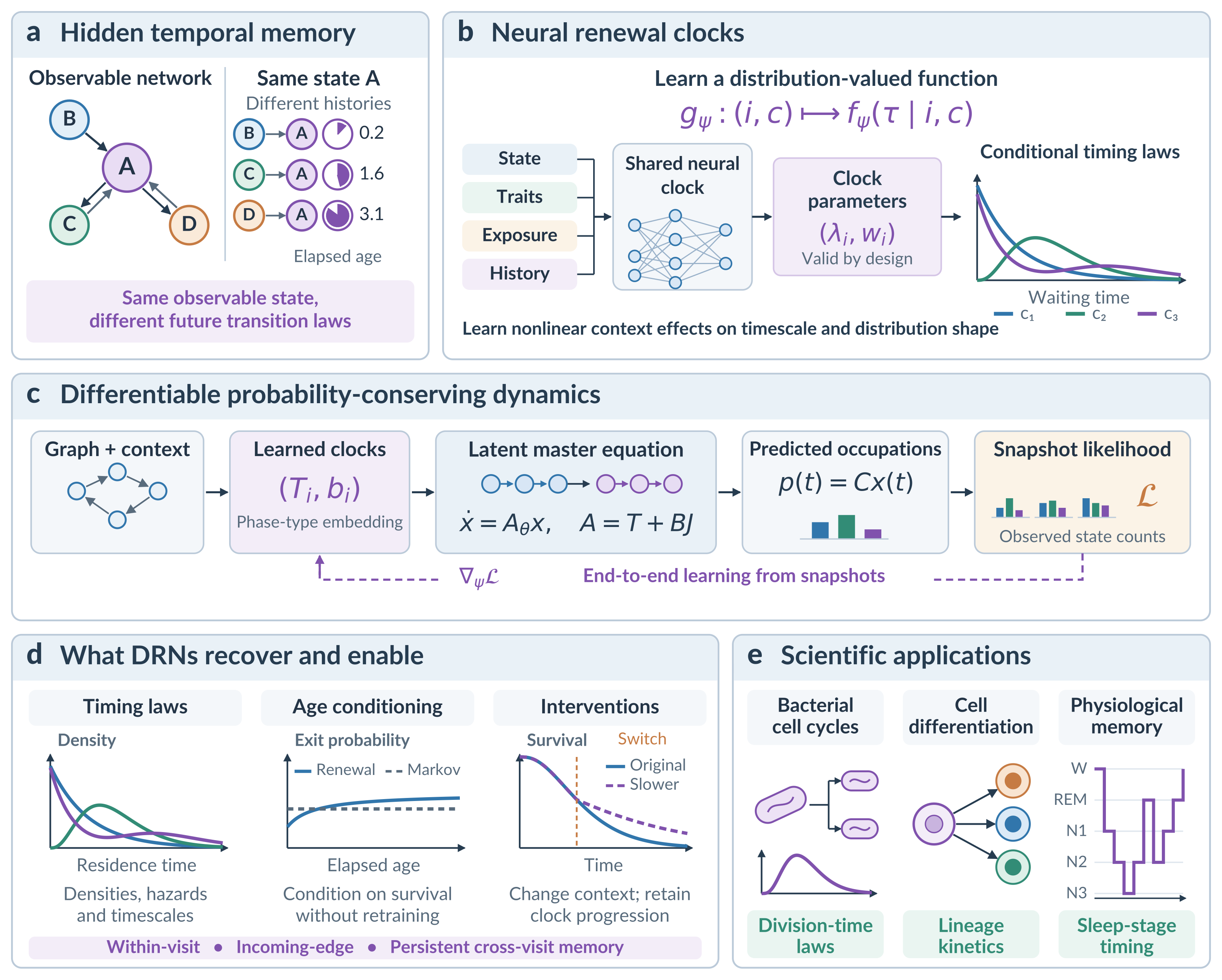}
    \caption{\textbf{Differentiable renewal networks learn interpretable non-Markovian dynamics.}
    \textbf{a}, Observable states and admissible transitions define a stochastic network with learnable residence-time laws and, where appropriate, competing transition clocks. Individuals in the same state can have different dynamical histories.
    \textbf{b}, A shared neural clock maps state identity and contextual inputs to positive rates and mixture weights, learning how context regulates the timescale and shape of the entire waiting-time distribution. Different contexts can induce different timing laws without requiring separate prescribed kinetic functions.
    \textbf{c}, A phase-type representation embeds the learned clocks in probability-conserving continuous-time dynamics. Differentiation through the latent master equation and observation likelihood enables end-to-end learning from population snapshots.
    \textbf{d}, Explicit timing laws expose densities, hazards and characteristic timescales, enable conditioning on elapsed residence time and model-based interventions, and distinguish within-visit, incoming-edge and persistent cross-visit memory.
    \textbf{e}, Representative applications include bacterial cell-cycle kinetics, lineage differentiation and physiological memory. Schematics and illustrative curves describe the framework; empirical validation is presented in Fig.~\ref{fig:applications}.}
    \label{fig:architecture}
\end{figure}

\paragraph{Neural renewal clocks make timing laws learnable and interpretable.}
\label{sec:res_architecture}
\label{sec:res_persistence}
DRNs describe a dynamical system as a network of observable states connected by stochastic transitions (Fig.~\ref{fig:architecture}a). Two cells in the same phenotypic state can have different probabilities of differentiating depending on how long they have occupied it. A renewal clock specifies the distribution of the time spent in a state before leaving it; several clocks can compete to determine the next transition and its timing.

The central idea is to learn these timing laws rather than prescribe them. Much as neural ODEs learn the vector field governing continuous evolution, DRNs learn a distribution-valued function that maps state identity $i$ and context $c$ to a waiting-time density (Fig.~\ref{fig:architecture}b):
\begin{equation}
 g_\psi:(i,c)\longmapsto f_\psi(\tau\mid i,c).
\end{equation}
Context can include individual characteristics, environmental conditions or previous transitions. The neural network learns nonlinear relationships that govern both the timescale and shape of the waiting-time law. For example, a drug may increase early-exit probabilities without changing the mean residence time.

To represent these laws efficiently, we construct clocks from elementary exponential waiting stages. Completing several independent exponential stages at a common rate produces an Erlang waiting time; mixing different numbers of stages and rates gives flexible \emph{phase-type distributions}. With sufficient clock capacity, such mixtures can approximate any probability law on non-negative times in the sense of weak convergence (Methods). The exponential stages serve as computational building blocks rather than prescribed physical substates, with rates and mixture weights learned from observations.

This construction allows population dynamics to be computed without simulating individual histories. Let $x(t)$ contain the probabilities of occupying the internal clock stages. Transitions redistribute probability mass between clocks, yielding a probability-conserving master equation (Fig.~\ref{fig:architecture}c):
\begin{equation}
\label{eq:results_drn}
 \dot{x}(t)=A_\theta x(t),\qquad p(t)=Cx(t).
\end{equation}
Here, at fixed context, $A_\theta=T_\theta+B_\theta J_\theta$ is the generator assembled from the clocks and routing (Methods), and $C$ aggregates stages into observable occupations $p(t)$. Differentiation through these dynamics enables end-to-end learning from population snapshot counts. Although the internal dynamics are Markovian, the observable process can be non-Markovian.

Unlike a representation used only for forecasting, the learned clocks can be interrogated directly (Fig.~\ref{fig:architecture}d). They expose survival probabilities, waiting-time densities and hazards (instantaneous exit rates conditional on remaining in the state). Their mean $m_i=\E[\tau_i]$ describes the characteristic timescale, and their shape $k_i=m_i^2/\Var(\tau_i)$ quantifies timing concentration; an exponential clock has constant hazard and $k_i=1$. Under a fixed clock, the probability of remaining in a state for another $t$ after already spending time $a$ there is the survival ratio $S_i(a+t)/S_i(a)$, where $S_i(t)=\Pr(\tau_i>t)$. Retaining the distribution of internal progression also permits model-based changes in context during a visit without resetting its clock.

Clocks conditioned on incoming transitions or persistent latent speed classes also represent memory across visits, complementing stochastic models of heterogeneous agents\cite{pelissier2026mosaic}. We show that models with identical single-visit timing laws can exhibit different covariances across successive visits, making repeated-visit measurements informative about persistence (Supplementary Proposition~\ref{prop:memory}). Population-dependent rates extend DRNs to interacting populations (Supplementary Proposition~\ref{prop:mean_field}). These capabilities support inference across diverse scientific systems (Fig.~\ref{fig:architecture}e).

\begin{figure}[!t]
\centering
\includegraphics[width=0.9\linewidth]{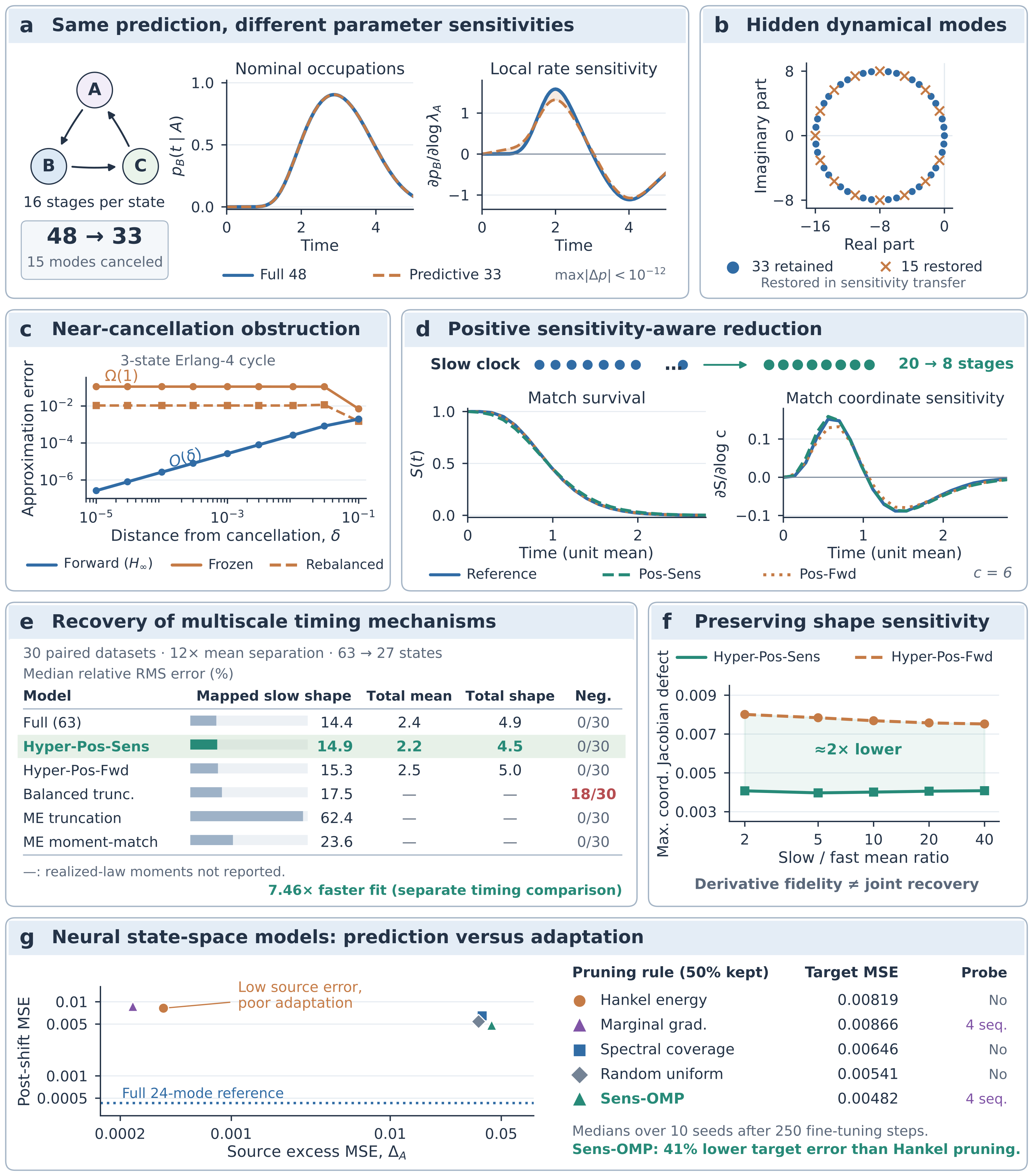}
\caption{\textbf{Controlled experiments reveal the sensitivity--compression gap in dynamical learning.}
\textbf{a}, A three-state renewal network with Erlang-16 clocks 
admits a 33-dimensional representation of its 48-stage 
dynamics, preserving nominal occupations but not their 
parameter sensitivities.
\textbf{b}, Fifteen poles absent from the nominal occupation 
transfer reappear in the sensitivity transfer.
\textbf{c}, Near cancellation, forward approximation errors
in $H_\infty$ vanish while transient sensitivity errors in $L^2$
remain non-zero, for frozen and rebalanced projections.
\textbf{d}, Sensitivity-aware positive reduction approximates
both the slow-clock survival function and its derivative with
respect to the logarithm of the stage-count shape coordinate $c$,
while reducing the slow clock from 20 to eight stages.
\textbf{e}, Median relative RMS recovery errors in the mapped
reference slow-clock moment shape, and in the total waiting-time
mean and moment shape for the full and two calibrated positive
Coxian models, together with negative-probability counts across
30 paired datasets at 12-fold separation of mean waiting times.
The mapped reference shape and actual reduced-clock shape are
distinguished in Supplementary Table~\ref{tab:supp_multiscale_moments}.
\textbf{f}, Network Jacobian discrepancies in the transformed
slow-clock shape coordinates across timescale separations for
sensitivity-aware and forward-only reductions.
\textbf{g}, Predictive accuracy and post-shift adaptation 
of pretrained diagonal S4D layers after pruning half 
their modes, evaluated across ten seeds. Sens-OMP uses 
shifted-regime probes, whereas spectral-coverage pruning 
requires no target observations.
Extended comparisons are provided in Supplementary 
Figs.~\ref{fig:supp_compression}, \ref{fig:supp_bt} 
and~\ref{fig:supp_multiscale_ssm}.}
\label{fig:compression}
\end{figure}

\paragraph{Predictively invisible dynamics can remain essential for learning.}
\label{sec:res_compression}
\label{sec:res_positive}
Can internal dynamics that are invisible to prediction be discarded when learning the clocks? Consider a cycle of three observable states with identical 16-stage Erlang clocks. Its 48-stage representation admits an exact 33-dimensional nominal predictor (Fig.~\ref{fig:compression}a,b). Certain patterns of internal progression change incoming and outgoing probability fluxes by the same amount, leaving observable occupations unchanged. Changing one clock disrupts this balance and reveals the previously invisible dynamics in the response of the population. Eliminating them for prediction can therefore destroy the parameter sensitivities used for learning.

We establish a general mathematical characterization of this \emph{sensitivity--compression gap}. For an irreducible network with duration-independent routing, let $D=\sum_{i=1}^{V}n_i$ be the sum of the minimal linear dimensions of its phase-type clocks, and let $q$ denote the number of internal modes that cancel from observable occupations. We prove that the minimal linear dimension for reproducing occupations at a fixed parameter setting, $d_{\mathrm{occ}}$, and that for also preserving independent clock-shape sensitivities, $d_{\mathrm{sens}}$, satisfy
\begin{equation}
\label{eq:results_dimensions}
 d_{\mathrm{occ}}=D-q,\qquad d_{\mathrm{sens}}=D,
\end{equation}
where the second equality holds under the non-resonance and feasible perturbation conditions at two distinct nodes of Supplementary Theorem~\ref{thm:poles}. We determine $q$ exactly from the waiting-time laws: it is the number of common zeros of their Laplace-transformed survival functions, counted with shared multiplicities (Supplementary Theorems~\ref{thm:balance} and~\ref{thm:gcd}). In the example above, $D=48$ and $q=15$. This characterization is not specific to Erlang mixtures.

The distinction remains important when the cancellation is only approximate. For balanced truncation\cite{glover1984}, let $\delta$ measure the displacement from a cancellation point. Under the conditions of Supplementary Theorem~\ref{thm:bt_distortion},
\begin{equation}
\label{eq:results_distortion}
 \text{forward error}=O(\delta),\qquad
 \text{sensitivity error}=\Omega(1),
\end{equation}
with transient errors measured in $H_\infty$ and $L^2$, respectively (Fig.~\ref{fig:compression}c). In other words, prediction can become arbitrarily accurate while errors in the sensitivities remain bounded away from zero. Their ratio grows at least as $\delta^{-1}$ wherever the forward error is non-zero. A related obstruction applies to diagonal state-space models (SSMs) when discarded modes contribute a non-vanishing aggregate parameter sensitivity at a pole absent from the retained representation (Supplementary Corollary~\ref{cor:ssm_pruning}). Automatic differentiation can compute the derivatives of a compressed model but cannot recover information that its representation has lost.

Our positive sensitivity-aware reduction (Pos-Sens) uses a smaller probabilistic clock that preserves its mean and is calibrated against forward laws and their parameter derivatives, either locally or at the network level (Fig.~\ref{fig:compression}d; Methods). A local likelihood-bias bound relates the accuracy of inference to both forward and sensitivity discrepancies (Supplementary Theorem~\ref{thm:pos_sens}). Moreover, positive Markov clocks have an intrinsic resolution limit: representing a waiting time with mean $m$ and variance $\sigma^2$ exactly at the level of these two moments requires at least $\lceil m^2/\sigma^2\rceil$ stages\cite{aldous1987} (Supplementary Theorem~\ref{thm:converse}). Compression must therefore respect both the timing features of scientific interest and the information required to learn them.

\paragraph{Mechanistic inference requires tractable dynamics and informative observations.}
\label{sec:res_fisher}
The sensitivity--compression gap does not imply that mechanistic inference requires prohibitively large representations. Rather, it motivates distinguishing compression that preserves predictions at a fixed parameter setting from transformations that preserve the underlying parameter-dependent dynamical laws. When independent clocks compete to determine the next transition, directly tracking their joint progression requires exponentially many stages. By representing the joint law of exit time and destination instead, we establish an exact compilation for $d$ competing mixed-Erlang clocks with common stage cap $K$:
\begin{equation}
\label{eq:results_race}
 K^d\;\longrightarrow\;1+d(K-1).
\end{equation}
The number of stages thus grows linearly rather than exponentially in the number of competing clocks. Unlike predictive compression at a fixed parameter setting, this construction preserves the transition law as a function of its parameters, and hence its sensitivities (Supplementary Proposition~\ref{prop:race}). The construction extends to Hyper-Erlang mixtures, although their number of branch combinations can still grow combinatorially (Supplementary Proposition~\ref{prop:hyper_race}). Sparse and Laplace-domain solvers provide complementary strategies for large or stiff networks (Supplementary Proposition~\ref{prop:talbot}).

Even an exact model with exact derivatives cannot identify mechanisms that produce identical observations. Under known irreducible routing independent of residence time, we prove that two distinct fresh initial preparations, observed at a common exponential sampling rate, identify all local waiting-time transforms at that rate, whereas one preparation leaves a one-dimensional ambiguity. For Gamma waiting-time laws, observing both preparations at two distinct rates suffices to identify all local means and shapes in the exact population limit (Supplementary Theorem~\ref{thm:inverse}). Thus, changing how an experiment is initialized can reveal information that is absent from a single preparation.

In finite datasets, some observations constrain the unknown parameters much more strongly than others. We use Fisher information computed by differentiating the population dynamics to quantify the information supplied by each candidate preparation and sampling time. A pilot fit guides allocation of the remaining observation budget towards measurements that are expected to reduce uncertainty in the timing parameters (Methods). The model can thus guide the choice of observations, rather than only interpret them retrospectively.

Together, these results identify three complementary requirements for mechanistic learning: a flexible probabilistic representation of timing laws, preservation of the sensitivities through which these laws influence observations, and a measurement protocol that sufficiently constrains the mechanisms of interest. DRNs bring these requirements into a common differentiable framework, allowing computational efficiency, statistical inference and experimental design to be considered jointly.

\begin{figure}[!tbp]
\centering
\includegraphics[width=\linewidth,height=0.85\textheight,keepaspectratio]{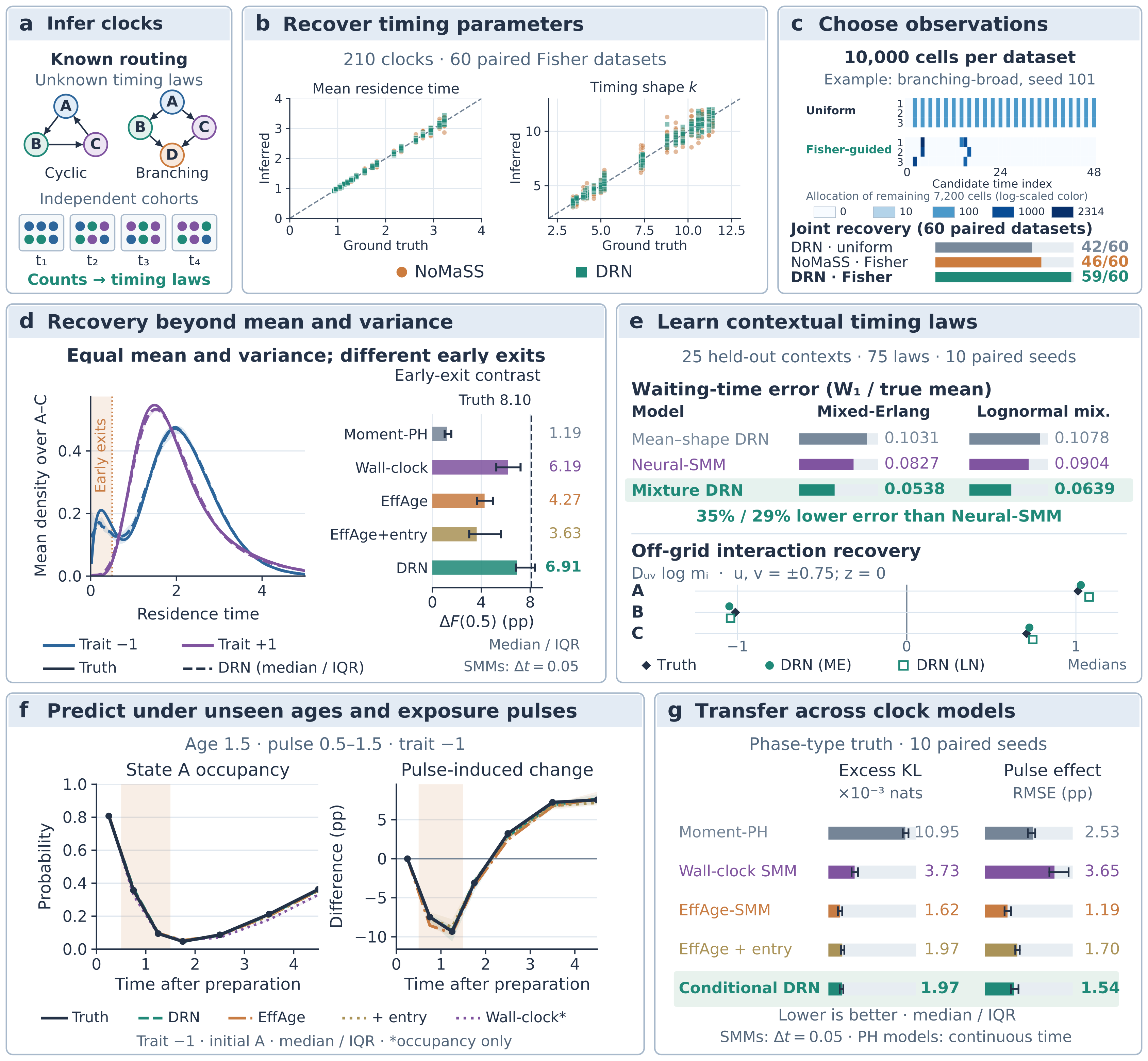}
\caption{\textbf{Controlled simulations reveal the conditions for timing-law recovery and temporal generalization.}
\textbf{a}, Inferring local waiting-time laws from population snapshots with known routing.
\textbf{b}, True versus inferred means (left) and shapes (right) for 210 clocks across 60 Fisher-designed datasets, comparing DRN and \nomass{}; the diagonal denotes equality.
\textbf{c}, Information-guided allocation of a fixed cell budget and joint parameter recovery.
\textbf{d}, Ground-truth and inferred conditional DRN densities for moment-matched phase-type laws, and early-exit contrasts across structured models (truth: 8.10 pp).
\textbf{e}, Recovery of nonlinear contextual timing laws from population snapshots: normalized Wasserstein-1 errors on 25 withheld contexts (75 state-specific waiting-time laws), and off-grid log-mean interaction contrasts at $u_\pm=v_\pm=\pm0.75$, $z=0$, for all three states under mixed-Erlang and lognormal-mixture truth. Comparisons show medians across ten paired seeds; reference contrasts are computed from the ground-truth laws. The complete comparison, early-exit contrasts and response surfaces are in Supplementary Fig.~\ref{fig:supp_nonlinear_context} and Supplementary Table~\ref{tab:app_nonlinear_context}.
\textbf{f}, State-A occupancy and pulse-induced changes for initial state A, trait $-1$, age 1.5 and exposure during $[0.5,1.5]$. Pulse effects are computed within each seed; the wall-clock Neural-SMM is shown for occupancy only because paired no-pulse trajectories are unavailable.
\textbf{g}, Balanced excess KL and intervention-effect RMSE under phase-type truth. Panels \textbf{d,f,g} summarize ten paired seeds (medians and IQRs) with discrete-age step $\Delta t=0.05$; wall-clock results use the original matched-baseline experiment, not the separate refinement run. Additional recovery and transfer results are in Supplementary Fig.~\ref{fig:neural} and Supplementary Tables~\ref{tab:app_fisher} and~\ref{tab:app_neural_smm}.}
\label{fig:inference}
\end{figure}

\subsection*{Controlled simulations: learning and generalizing hidden timing laws}

We investigate the learning properties of DRNs in controlled
systems with known generating mechanisms. By learning from
population snapshots rather than individual trajectories or
generating parameters, we can assess the recovery of underlying
timing laws separately from predictive accuracy. We first examine
the representational and computational requirements for mechanistic
inference, before investigating whether learned timing laws can
capture unknown contextual relationships and be reused under new
dynamical conditions.

\paragraph{Preserving mechanistic information enables scalable inference.}

We first investigate whether internal dynamics that are invisible
to prediction remain important for learning. In the three-state
Erlang cycle, reducing the representation from 48 to 33 dimensions
preserves observable occupations to numerical precision. Yet all
15 canceled poles reappear in the parameter sensitivities
(Fig.~\ref{fig:compression}a,b). Numerical experiments near
cancellation reveal the same separation between predictive and
derivative accuracy, with analogous consequences for optimization
in neural state-space models (Fig.~\ref{fig:compression}c;
Supplementary Fig.~\ref{fig:supp_bt}a--d).

This distinction becomes consequential when inferring heterogeneous
timing laws from population observations. Although symmetry-based
compression improves estimation precision at symmetry, it introduces
increasing bias as the clocks become more heterogeneous. Positive
sensitivity-aware reduction instead achieves parameter recovery
comparable to the full model while retaining a smaller, probabilistically
valid representation. Direct stage truncation is also competitive
within the restricted clock family considered here
(Supplementary Table~\ref{tab:compression}).

The benefits of positive reduction become particularly apparent
when waiting-time distributions contain widely separated timescales.
In a network with fast and slow timing components, conventional
reductions struggle to recover the underlying timing parameters,
and signed reductions can produce negative probabilities.
Hyper-Pos-Sens retains valid probabilities, recovers the moments
of the overall waiting-time distribution with accuracy comparable
to the full model and accelerates fitting approximately 7.5-fold
in the timing benchmark (Fig.~\ref{fig:compression}d--f).
However, better preservation of parameter sensitivities does not
necessarily yield more accurate recovery of every distributional
property: forward-only calibration recovers the actual slow-clock
shape slightly more accurately, whereas sensitivity-aware calibration
better recovers the overall moments. Compression should therefore
be evaluated according to the mechanistic quantities of interest,
alongside forward accuracy and computational efficiency
(Supplementary Tables~\ref{tab:app_multiscale_ssm}
and~\ref{tab:supp_multiscale_moments}).

The implications extend beyond renewal networks. In a pretrained
diagonal S4D layer, removing half the modes according to their
predictive contribution produces a small absolute source-prediction
discrepancy, but increases adaptation error 19-fold following a regime shift.
Sensitivity-informed mode selection reduces this error by 41\%
at the same compression budget, while a data-free spectral-coverage
strategy also improves adaptation (Fig.~\ref{fig:compression}g;
Supplementary Fig.~\ref{fig:supp_multiscale_ssm}). Thus, internal
dynamics with limited current predictive contribution can become
important under new learning conditions.

Preserving parameter sensitivities also allows us to identify
which observations are most informative about the underlying
mechanisms. Across cyclic and branching networks, Fisher-guided
allocation of a fixed observation budget increases successful
joint recovery from 42 to 59 of 60 simulated datasets
(Fig.~\ref{fig:inference}a--c). Compared with the stochastic
inference framework \nomass{}\cite{pelissier2026}, DRNs achieve
more frequent successful recovery and approximately 19-fold
faster fitting on shared successes. Exact compilation and sparse
propagation further enable gradient evaluation in less than half
a second for a network with 1,024 observable states and 4,096
parameters on a CPU. Additional high-dimensional recovery
experiments demonstrate the computational benefits of differentiable
inference over the tested Monte Carlo search protocol
(Supplementary Fig.~\ref{fig:supp_scaling}; Supplementary
Tables~\ref{tab:app_scaling} and~\ref{tab:app_fisher}).

Together, these experiments demonstrate that scalable mechanistic
inference requires more than an efficient forward model.
The representation must preserve the parameter information
required for learning, while the observation protocol must
sufficiently constrain the mechanisms of interest.

\paragraph{Learning explicit timing laws enables contextual and temporal generalization.}
\label{sec:res_neural}

An important question is whether neural clocks can recover
distributional information beyond characteristic timescales
and variability. We construct two waiting-time laws with
identical means and variances but different probabilities of
early transitions. Although a mean-and-shape model recovers
little of this difference, the flexible neural clock recovers
most of the true early-exit contrast from population snapshots
alone (6.91 of 8.10 percentage points; Fig.~\ref{fig:inference}d).
Explicit distributional learning can therefore reveal dynamical
properties that are invisible to moment-based descriptions.

We next investigate whether neural clocks can discover unknown
relationships governing entire waiting-time distributions.
In a recurrent three-state network, three continuous covariates
interact nonlinearly to regulate transition timing. Learning
algorithms receive the contextual variables, known routing and
population snapshots, but not the functional relationships
generating the timing laws. Across both mixed-Erlang and
lognormal-mixture generating mechanisms, the neural mixture
DRN reduces waiting-time distribution errors by approximately
one-third relative to a parameter-matched neural semi-Markov
model, while nearly halving occupation prediction errors on
withheld contextual combinations (Fig.~\ref{fig:inference}e).

The recovered distributions also reveal how contextual variables
interact to regulate the dynamics. All three nonlinear architectures
recover the signs of the underlying log-mean interactions,
but the neural mixture DRN estimates their magnitudes more
accurately than the matched semi-Markov model. The learned
response surfaces reveal opposite contextual effects across
states, recover timing laws in a state never directly initialized,
and capture changes in distributional shape and early-exit
probabilities at unseen combinations of covariates
(Supplementary Fig.~\ref{fig:supp_nonlinear_context}a--e).
These findings demonstrate that neural clocks can learn not
only individual waiting-time distributions, but also the
nonlinear relationships governing them within the tested
contextual domain
(Supplementary Section~\ref{sec:supp_nonlinear_context};
Supplementary Table~\ref{tab:app_nonlinear_context}).

Learning explicit timing laws additionally provides a means
of predicting dynamics under previously unseen temporal
conditions. We investigate this capability by introducing
a temporary environmental exposure that accelerates internal
progression without resetting the clock. Even after the
exposure ends, individuals retain the progression accumulated
during it. A neural semi-Markov model based on elapsed
wall-clock time cannot fully capture this effect, even when
provided with the true fixed-context hazard: refining its
numerical age grid does not remove the intervention error
(Fig.~\ref{fig:inference}f,g; Supplementary Fig.~\ref{fig:neural}d,e).

This discrepancy reveals a more general principle. Under
proportional changes in clock speed, accumulated progression
can also be represented through an effective-age coordinate.
Indeed, an intervention-aware effective-age semi-Markov model
achieves slightly more accurate trajectory predictions than
the DRN, and retaining the entry context additionally removes
the structural oracle discrepancy under grid refinement.
Preserving accumulated progression, rather than adopting
a particular phase representation, is therefore the relevant
requirement for predicting these responses.

Nevertheless, the most accurate trajectory predictor need
not provide the most accurate reconstruction of the underlying
timing laws. Under phase-type truth, DRNs recover more of the
early-exit contrast than the effective-age models, whereas
under lognormal-mixture truth these models achieve comparable
distributional recovery alongside improved trajectory transfer.
DRNs retain the complementary advantages of grid-free
propagation and the ability to represent non-proportional
changes in phase generators, although the present intervention
experiments concern proportional rate rescaling rather than
general contextual changes or causal identification
(Supplementary Fig.~\ref{fig:neural}a--e;
Supplementary Table~\ref{tab:app_neural_smm}).

Additional experiments demonstrate the reuse of learned timing
representations across systems with limited target observations
and efficient propagation across separated timescales
(Supplementary Figs.~\ref{fig:neural}f,g
and~\ref{fig:supp_scaling}c--f). Having established how explicit
timing laws can be recovered and reused in systems with known
generating mechanisms, we next investigate their potential
for scientific discovery in real-world systems.

\subsection*{Real-world applications: uncovering timing mechanisms and temporal memory}
\label{sec:res_biology}
\label{sec:res_largescale}

We next explore the potential of DRNs as tools for scientific discovery across diverse real-world systems. Although the underlying mechanisms are rarely directly observable, we show how learning explicit timing laws can reveal hidden dynamical processes, distinguish competing dynamical explanations and identify which aspects of the dynamics are constrained by the available observations.

\begin{figure}[!tbp]
\centering
\includegraphics[width=\linewidth,height=0.75\textheight,keepaspectratio]{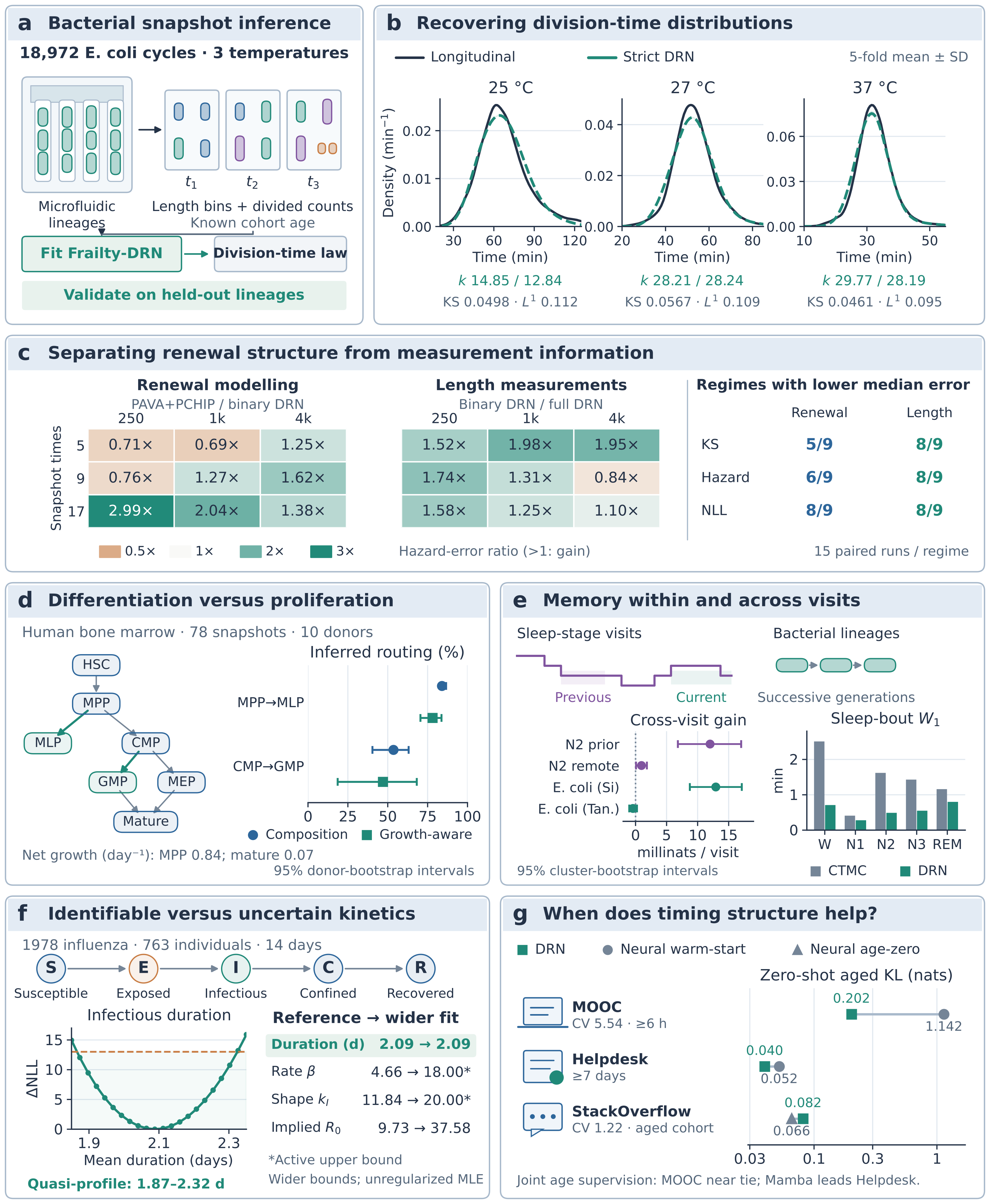}
\caption{\textbf{Learning real-world timing laws reveals mechanisms and limits of inference.}
\textbf{a}, Birth-anchored bacterial snapshot inference using instantaneous length bins and divided counts, validated against longitudinal trajectories.
\textbf{b}, Strict-snapshot division-time densities (mean $\pm$ SD across five field-cluster fits) and the pooled longitudinal reference. Shapes are fold-mean fitted and pooled empirical values; KS and density $L^1$ errors are means of held-out-fold errors. Time windows show the bulk of each distribution.
\textbf{c}, Hazard-error ratios from regime-level medians across nine sparse regimes (15 runs each): PAVA+PCHIP versus binary DRN (matched divided counts), and binary versus full snapshot DRN (additional length bins). Ratios above one favor the denominator. Counts indicate median-error improvements; paired run-level counts are in Supplementary Table~\ref{tab:app_protocol_audit}B.
\textbf{d}, Hematopoietic routing with and without proliferation (95\% donor-cluster bootstrap intervals).
\textbf{e}, Residual cross-visit likelihood gains (95\% cluster-bootstrap intervals) and sleep-bout Wasserstein distances.
\textbf{f}, Influenza progression times, quasi-profile interval and parameter sensitivity to widened bounds and removal of regularization.
\textbf{g}, Zero-shot aged KL: Talbot-DRN versus warm-started two-layer Mamba (MOOC), edge-memory DRN versus warm-started LTC (Helpdesk), and mixed-Erlang DRN versus age-zero Mamba (StackOverflow). Joint supervision is distinct. See Supplementary Sections~\ref{sec:supp_ecoli}--\ref{sec:supp_temporal}.}
\label{fig:applications}
\end{figure}

\paragraph{Temperature regulates both the speed and regularity of cell division.}
Environmental conditions can regulate not only how rapidly cells divide, but also how consistently individual cells progress through their cell cycle. Whereas the mean division time characterizes the former, the relative dispersion of the waiting-time distribution characterizes the latter. Recovering both properties typically requires longitudinal tracking. We investigate whether they can instead be inferred from population snapshots reconstructed from 18,972 microfluidic \emph{E. coli} cell cycles\cite{tanouchi2017}. At known times after birth, the DRN receives only instantaneous cell-length bins and divided-cell counts, without individual growth histories, birth lengths or eventual division lengths (Fig.~\ref{fig:applications}a).

The learned clocks reveal that division speed and regularity respond differently to temperature. Median division times approximately halve between 25 and $37\,^{\circ}\mathrm{C}$, whereas timing concentration, measured by the inverse squared coefficient of variation, nearly doubles between 25 and $27\,^{\circ}\mathrm{C}$ and changes comparatively little thereafter. Thus, across the measured temperatures, further warming primarily accelerates division without substantially increasing its relative regularity. An exponential clock cannot capture this distinction because its relative dispersion is fixed. The inferred distributions agree with held-out longitudinal measurements across five field-cluster folds, recovering the reported division-time quantiles to within 1.8 min (Fig.~\ref{fig:applications}b; Supplementary Fig.~\ref{fig:supp_ecoli_val}a--f; Supplementary Table~\ref{tab:app_protocol_audit}C).

The analysis also reveals which measurements are informative about these kinetics. When divided-cell counts are the only observations, a renewal representation can improve recovery of the division hazard: in one sparse observation regime, the binary DRN reduces median hazard error threefold relative to nonparametric survival estimation (PAVA+PCHIP) using identical counts. On coarser temporal grids, however, these observations can leave the timing law under-constrained. Adding instantaneous length measurements provides complementary information about progression before division, enabling the full DRN to improve median distribution and hazard recovery relative to the nonparametric estimator across all nine sparse regimes (Fig.~\ref{fig:applications}c; Supplementary Table~\ref{tab:app_protocol_audit}B).

Dense divided-fraction measurements already constrain marginal division-time distributions, whereas observations restricted to living cells can constrain characteristic timescales without adequately resolving timing concentration. Additional birth-length measurements inform internal progression, and in a separate retrospective temperature-transfer experiment, interpolation improves on the Markov model, but extrapolation to $37\,^{\circ}\mathrm{C}$ fails. The choice of measurements is therefore central to recovering different properties of the same biological process (Supplementary Fig.~\ref{fig:supp_ecoli_val}g--j; Supplementary Tables~\ref{tab:app_ecoli_val} and~\ref{tab:app_protocol_audit}).

\paragraph{Accounting for proliferation reveals uncertainty in lineage commitment.}
An increase in the relative abundance of a cell population can arise from preferential differentiation into that population, faster proliferation within it, or both. To examine how these mechanisms affect the interpretation of population measurements, we model human hematopoiesis using 78 bone-marrow snapshots from ten donors\cite{bast2021}, comparing DRNs fitted to relative compositions alone with models additionally constrained by bead-calibrated abundance measurements.

Accounting for proliferation reveals that different lineage preferences have different degrees of robustness. The inferred preference of multipotent progenitors for the multilymphoid progenitor branch remains strong, whereas the routing of common myeloid progenitors towards granulocyte--macrophage progenitors becomes substantially less certain. For the latter, the 95\% donor-cluster bootstrap interval widens from approximately 40--63\% to 19--68\% (Fig.~\ref{fig:applications}d). The growth-aware model also infers faster net growth in multipotent progenitors than in mature cells, consistent with differential expansion contributing to the observed population changes.

The separate compiled composition-only DRN predicts pooled day-7 compositions more accurately than the tested Markov and neural baselines, with donor-held-out KL comparable to the strongest latent ODE. Accounting for proliferation does not uniformly improve prediction: when both reduced DRNs are initialized from day-1 observations and fitted exclusively to days 1--5, the growth-aware model improves day-7 composition RMSE but increases KL divergence relative to its composition-only counterpart. It also underestimates subsequent population expansion. These results illustrate that predictive accuracy alone cannot establish whether lineage preferences reflect differentiation or differential proliferation. Although the inferred branching probabilities are effective model parameters rather than direct fate-tracking measurements, the analysis distinguishes relatively robust lineage relationships from those for which independent proliferation or fate measurements would be particularly informative (Supplementary Tables~\ref{tab:app_bio_arch}, \ref{tab:app_bio_uq} and~\ref{tab:supp_hema_forecast}).

\paragraph{Physiological memory can persist across successive visits.}
Physiological dynamics can retain information both about progression within the current state and about previous states or visits. These forms of memory have distinct implications for prediction, and distinguishing them requires different types of observations.

Using Sleep-EDF recordings\cite{kemp2000,sleepedf,pollard2026}, we learn sleep-stage timing laws from survival snapshots. The flexible renewal clocks reconstruct held-out bout-duration distributions more accurately than exponential clocks across all five sleep stages, reducing Wasserstein-1 errors by factors of 1.5--3.5. These distributions reveal temporal structure absent from a constant-rate description: the propensity to leave an observed sleep stage can depend on the time already spent there.

Accurately recovering these marginal timing laws does not, however, establish whether information persists across successive visits (Supplementary Proposition~\ref{prop:memory}). We therefore examine whether earlier visit durations improve prediction after accounting for measured covariates. Complementary repeated-visit analyses reveal residual dependence in N2 sleep and in the bacterial lineages of Si et al.\cite{si2019}, with held-out log-likelihood gains of approximately 12--13 millinats per visit and 95\% cluster-bootstrap intervals excluding zero. In contrast, the bacterial lineages of Tanouchi et al.\cite{tanouchi2017} show no positive gain, and the gain at remote sleep lags is substantially smaller (Fig.~\ref{fig:applications}e).

Although these dependencies do not identify a unique physiological source of persistence, they reveal information that cannot be recovered from marginal residence-time distributions alone. Non-Markovian behaviour can thus be investigated in terms of the specific information retained within and across visits, rather than treated as a single undifferentiated form of memory (Supplementary Tables~\ref{tab:app_ecoli_val} and~\ref{tab:supp_persistence}).

\paragraph{Infectious duration is more robustly inferred than transmissibility.}
Several unobserved processes jointly determine the evolution of an epidemic. Even an accurate reconstruction of its trajectory may therefore provide limited information about the individual disease-progression and transmission mechanisms.

Applying a mean-field DRN to daily counts from the 1978 boarding-school influenza outbreak\cite{anonymous1978}, we jointly infer disease-progression clocks and population-dependent transmission. The inferred effective infectious duration is 2.09 days (nominal 95\% overdispersion-adjusted quasi-profile interval 1.87--2.32 days under the reference model and bounds). This duration remains stable when parameter bounds are widened and regularization is removed, even though the inferred transmission rate increases approximately fourfold and reaches the expanded parameter ceiling. Estimates of the reproduction number and infectious timing variability likewise depend strongly on the imposed constraints (Fig.~\ref{fig:applications}f).

The contrast reflects ambiguity associated with the unobserved exposed population: different combinations of transmission and latent disease progression can explain similar epidemic trajectories. Within the assumed disease model, the available observations therefore constrain infectious duration much more strongly than transmissibility. The learned timing structure also improves prediction. In two temporal holdouts of the epidemic decline, the DRN achieves lower held-out KL than the Markov model and all five neural comparators, with neural regularization selected exclusively from observations preceding each forecast. Relative to the best chronologically validated neural comparator, the DRN reduces KL by factors of 2.6 and 7.7, respectively. Beyond forecasting, explicit timing models can thus reveal which epidemiological quantities are supported by the observations and which require independent measurements (Supplementary Fig.~\ref{fig:supp_epidemic}a--f; Supplementary Tables~\ref{tab:app_bio_uq} and~\ref{tab:supp_influenza_validation}).

\paragraph{Learned timing laws transfer beyond observed temporal conditions.}
Learning an explicit waiting-time law makes it possible to infer the conditional dynamics of individuals who have already spent time in a state, even when only freshly entering cohorts were observed during training. This property is particularly relevant in systems with highly heterogeneous waiting times.

In the strongly bursty MOOC interaction network\cite{kumar2019jodie}, a DRN trained on fresh cohorts generalizes to individuals who have already spent at least six hours in their current state, attaining more than fivefold lower held-out KL than the tested neural comparators even with elapsed-age warm starts. In the Helpdesk network\cite{polato2017}, conditioning renewal clocks on the preceding transition similarly improves forecasts for service requests that have remained in their current state for at least seven days (Fig.~\ref{fig:applications}g). These results illustrate how an inferred timing law can provide access to conditional dynamics that were not directly supervised.

This capability also complements neural sequence architectures. In financial networks, replacing a sigmoid output head with a renewal head improves cross-chain transfer while retaining the same neural encoder architecture. For five-minute event predictions following idle periods exceeding one hour, the renewal head reduces negative log-likelihood by approximately 13\% in BSC-to-Base transfer. Explicit clocks can therefore complement flexible neural representations by encoding temporal structure that remains informative when the prediction regime changes.

These benefits depend on the temporal structure of the system and the available observations. Flexible neural models can outperform DRNs in the less dispersed StackOverflow network\cite{mei2017}, under joint age supervision and at longer financial horizons. Moreover, incorrectly treating visits of unknown age as fresh entries can substantially impair renewal forecasts. The contrasting results identify when explicit timing laws provide a useful inductive bias, rather than establishing universal predictive superiority (Supplementary Fig.~\ref{fig:supp_temporal}; Supplementary Tables~\ref{tab:real_world} and~\ref{tab:supp_finance_heads}).

Together, these findings illustrate how learning explicit timing laws can extend dynamical modelling from forecasting to scientific inference. By uncovering hidden kinetics, distinguishing forms of temporal memory and exposing ambiguities in mechanistic interpretation, DRNs help establish what existing observations reveal about a system and what additional measurements are needed to test new scientific hypotheses.

\FloatBarrier
\section*{Discussion}
\label{sec:discussion}

Dynamical models are often evaluated by their ability to reproduce observed trajectories. Our results show why this criterion alone is insufficient when the objective is to understand the mechanisms generating them. The sensitivity--compression gap establishes a mathematical distinction between the internal dynamics required for prediction and those required for parameter learning. Although sensitivity preservation is an established objective in parametric model reduction\cite{baur2011,benner2015,qian2017}, the cancellation mechanism identified here reveals that even exact predictive representations can discard mechanistically relevant information. This distinction motivates a shift from designing representations for predictive sufficiency to designing them for the scientific quantities they allow us to infer.

DRNs provide a framework for this shift by combining flexible neural learning with explicit probabilistic representations of non-Markovian dynamics. Instead of prescribing the transition laws required by a stochastic simulator\cite{pelissier2026mosaic}, researchers can specify the known network structure and learn its timing laws from observations. Waiting-time distributions, transition hazards and dependencies across visits become quantities to be estimated, compared and experimentally tested. The multivariate contextual benchmark shows that this flexibility extends beyond the shape of a single clock: neural clocks recover how contextual variables jointly regulate timing distributions, even when their relationships are not provided to the learning algorithm. This provides a way to construct mechanistic models when timing laws are unknown, heterogeneous or dependent on biological and environmental context.

The scientific value of these representations depends on the information available in the observations. The reconstruction of bacterial division-time distributions from birth-anchored snapshots, validated against held-out longitudinal measurements, illustrates what can be recovered without providing individual trajectories to the learning algorithm. The analyses of hematopoiesis, epidemics and physiological memory illustrate the complementary value of identifying ambiguities: a model can expose which quantities are robust to alternative assumptions and which require additional measurements. In particular, adding proliferation to the lineage model changes mechanistic interpretation even when composition-forecast metrics disagree about its predictive benefit. The information-matched bacterial comparisons further show how the choice of measured quantities can improve recovery alongside the renewal inductive bias.

These findings also define the scope of the framework. DRNs assume a state graph and a family of admissible clocks; their latent phases do not necessarily correspond to distinct physical substates. Sensitivity preservation cannot resolve structural non-identifiability, and unknown entry ages, unmodelled heterogeneity and finite-population fluctuations remain important challenges. The clinician-calibration experiment illustrates how unmodelled participant heterogeneity can undermine local information-guided design (Supplementary Table~\ref{tab:app_sleep}). The intervention experiments establish predictive transfer under controlled rate rescaling, rather than causal identification from observational data. Addressing these challenges through richer observation models, independent timing measurements and prospective perturbation experiments offers a natural route towards more comprehensive mechanistic inference.

One opportunity is to bring dynamical learning and experimental discovery into a common iterative process. Instead of fitting a model only after measurements have been collected, researchers could use it to identify uncertain mechanisms, select informative sampling times or perturbations, and refine the inferred laws as new evidence becomes available. Such an approach could be particularly valuable in biology, where measurements are often destructive and longitudinal tracking is expensive. It could also make existing population-level datasets a starting point for generating new, experimentally testable hypotheses about temporal regulation.

A second opportunity is to learn reusable representations of temporal mechanisms across systems. The effective-age comparisons highlight the importance of preserving accumulated internal progression under rate-rescaling interventions. Both phase and effective-age models can capture this progression, although accurate prediction does not necessarily imply equally accurate recovery of the timing law. The grid-free phase representation of DRNs offers a route towards studying more general, non-proportional contextual changes, including dependence on the order of exposures. Shared neural clocks could also provide a basis for pretraining dynamical models across populations, conditions or related biological systems, transferring knowledge of timing laws rather than predictions alone. Such representations could complement molecular foundation models by connecting high-dimensional molecular embeddings to the temporal organisation of biological processes. A related direction is to use neural clocks whose generators depend on the evolving population itself, allowing unknown nonlinear collective feedback to be learned within probability-conserving dynamics. This goes beyond the fixed-context benchmark and the prescribed interactions in the present epidemic model.

The implications extend to neural architecture design more broadly. The theoretical obstruction and adaptation experiments in neural state-space models suggest that modes with little immediate predictive relevance can become important under new conditions. This motivates compression and pretraining strategies that account for future learning and adaptation, alongside predictive accuracy. Hybrid architectures combining neural sequence models with explicit probabilistic clocks offer a further avenue for integrating rich contextual representations with interpretable dynamics\cite{willard2023}.

We hope these findings encourage researchers to reconsider what a learned dynamical representation should preserve and what it should enable. Bringing together probabilistic modelling, neural learning and experimental design opens a route towards models that accumulate reusable knowledge of how systems evolve. Beyond predicting future behaviour, such models could help scientists uncover hidden temporal mechanisms, formulate new hypotheses and design the experiments that test them.

\FloatBarrier
\section*{Methods}
\label{sec:methods}

\subsection*{Probabilistic representation of dynamical systems}
\label{sec:meth_master}

\paragraph{Renewal clocks and population dynamics.}
Each non-absorbing state $i$ has a phase-type (\ph{}) clock with transient generator $T_i$ and entry distribution $b_i$, retaining internal progression separately from the observable state. The local survival function and hazard at fixed context are
\begin{equation}
\label{eq:methods_survival}
 S_i(t)=\Pr(\tau_i>t)=\one^\top e^{tT_i}b_i,
 \qquad h_i(t)=-\frac{\dd}{\dd t}\log S_i(t).
\end{equation}
The waiting-time density is $f_i(t)=-S_i'(t)$. In equation~\eqref{eq:results_drn}, $T$ is the block-diagonal matrix of local generators, $B$ collects entry distributions, $J$ routes exit fluxes to destination states, and $C$ aggregates latent-stage probabilities into observable occupations. Non-negative off-diagonal rates and conservation of exit flux ensure that $A_\theta=T_\theta+B_\theta J_\theta$ is a probability-conserving generator. Absorbing states have one stage and no outgoing flux. For time-independent dynamics, the occupation transfer is
\begin{equation}
\label{eq:results_forward}
 P_\theta(t)=C\exp(tA_\theta)B_\theta.
\end{equation}
Column $i$ describes the population distribution at time $t$ following fresh entry into state $i$.

\paragraph{Flexible parameterization of waiting-time laws.}
In a mixed-Erlang clock, the number of exponential stages $r\in\{1,\ldots,K\}$ is drawn from a categorical distribution with weights $w$, and the stages share a common rate $\lambda$. Conditional on $r$, the residence time is a sum of $r$ independent exponential waiting times. A shared sequential chain with only $K$ stages represents the mixture density
\begin{equation}
 f(\tau)=\sum_{r=1}^{K}w_r\,\operatorname{Erlang}(\tau;r,\lambda).
\end{equation}
We distinguish two parameterizations. A mean-and-shape clock specifies the mean $m$ and the timing concentration $k=m^2/\Var(\tau)$, obtaining the corresponding mixture weights within the chosen moment-matched family by numerical inversion, differentiated using a custom Jacobian--vector product. A flexible mixture clock instead learns the weights directly, allowing distributional properties beyond the first two moments to vary. Hyper-Erlang clocks combine branches with different rates to accommodate separated timescales and bursty dynamics. Mixed-Erlang laws are weakly dense in probability laws on non-negative times when the stage cap and rate can increase; this does not ensure exact representation, tail accuracy or identifiability at fixed capacity (Supplementary Section~\ref{sec:supp_construction}).

\paragraph{Context-dependent neural clocks.}
A shared one-hidden-layer multilayer perceptron maps state identity and contextual variables (individual traits and exposure in the conditional experiments) to parameters of a waiting-time law. In the flexible contextual mixture model, it outputs the log mean and mixture logits, with $m_i(c)>0$ and $w_i(c)$ obtained by softmax. For either parameterization, the rate is set by the desired mean, $\lambda_i(c)=\sum_{r=1}^{K}r w_{i,r}(c)/m_i(c)$. These quantities determine the transient generator $T_i(c)$ and entry distribution $b_i(c)$. The neural network thus parameterizes an explicit timing law rather than an unconstrained generator. The mean-and-shape variant instead outputs a mean and an admissible shape, providing a control for distributional expressivity (Supplementary Section~\ref{sec:supp_nonlinear_context}).

\paragraph{Temporal conditioning and memory.}
For a fixed clock and a cohort known to have remained in state $i$ for an elapsed time $a$ with $S_i(a)>0$, conditional survival satisfies
\begin{equation}
\label{eq:results_survivor}
 \Pr(\tau_i>a+t\mid\tau_i>a)=\frac{S_i(a+t)}{S_i(a)}.
\end{equation}
We initialize the cohort using the conditional latent-stage distribution
\begin{equation}
\label{eq:methods_aged}
 b_i(a)=\frac{e^{aT_i}b_i}{\one^\top e^{aT_i}b_i}.
\end{equation}
For mixed-Erlang clocks this distribution is evaluated analytically. Mid-visit interventions change the exposure-dependent generator without resetting the surviving phase mass. In the proportional rate-rescaling experiments, continuing visits retain their entry law, while new visits may select a different mixture. Memory beyond the current visit is represented either by conditioning clocks on the incoming transition or by retaining a latent speed class across visits (Frailty-DRN), with class probabilities updated upon survival. A separate carry model correlates successive residence times to examine cross-visit persistence. These memory mechanisms are detailed in Supplementary Section~\ref{sec:supp_memory_models}.

\paragraph{Interacting and proliferating populations.}
For interacting populations, we evaluate the generator as a function of the current composition, giving a nonlinear mean-field equation $\dot x=A(Cx,t)x$ (Supplementary Proposition~\ref{prop:mean_field}). For proliferating populations, we instead propagate unnormalized latent abundances $n$ through $\dot n=(A_\theta+\diag(g^{\mathrm{ph}}))n$, where $g^{\mathrm{ph}}$ assigns the compartment-specific net proliferation-minus-death rate $g_v$ to each of its latent stages. Predicted total abundance is $\one^\top n$ and composition is $Cn/(\one^\top n)$. See Supplementary Section~\ref{sec:supp_differentiation}.

\subsection*{Computational methods}

\paragraph{Exact compilation of competing clocks.}
\label{sec:meth_race}
At a branching state, independent waiting processes can compete to determine the next exit time and destination. We compile their joint marked exit law into a positive sequential chain by convolving the polynomial coefficients of the local survival functions in log space. This avoids constructing the Cartesian product of the latent stages of mixed-Erlang clocks while retaining their parameter dependence. For Hyper-Erlang clocks, the construction is applied conditionally on mixture branches (Supplementary Propositions~\ref{prop:race} and~\ref{prop:hyper_race}).

\paragraph{Differentiable time-domain and Laplace-domain solvers.}
\label{sec:meth_solvers}
For large sparse networks, we store transition rates and destination indices instead of a dense generator, evaluating $Ax$ by accumulating probability fluxes at destination stages. Compact, matrix-free and population-dependent DRNs use the explicit Tsitouras solver in Diffrax with checkpointed reverse-mode differentiation\cite{kidger2022}.

For stiff time-independent networks with duration-independent routing, we use a Laplace-domain solver. Let $\widehat{S}_i(s)$ denote the Laplace transform of the survival function and $\phi_i(s)$ that of the waiting-time law. With column-stochastic routing matrix $R$, the occupation transfer is
\begin{equation}
\label{eq:methods_laplace}
 \widehat{P}(s)=\diag_i(\widehat{S}_i(s))
 \left[I-R\diag_i(\phi_i(s))\right]^{-1}.
\end{equation}
We recover occupations by numerical inversion along a Weideman--Talbot contour\cite{weideman2006}, differentiating through complex linear solves indexed by observable states rather than latent stages. The transform identity is exact; inversion and differentiation have separate numerical accuracy requirements. Solver tolerances, quadrature orders, gradient checks and conditions for convergence are specified in Supplementary Proposition~\ref{prop:talbot} and Section~\ref{sec:supp_evaluation}.

\paragraph{Sensitivity-aware positive reduction.}
\label{sec:meth_theory}
Pos-Sens approximates reference clocks using smaller positive Coxian chains calibrated jointly against forward laws and their parameter sensitivities, subject to mean preservation. The reusable universal and multiscale clock families are calibrated against local survival functions and their derivatives, independently of network routing. The three-state cyclic benchmark additionally uses a topology-specific calibration against network occupations and occupation Jacobians. All calibrations are performed on synthetic reference laws or networks independently of the downstream observation datasets. Besides calibration at individual parameter anchors, we fit a smooth basis in the logarithm of the clock's shape parameter at unit mean and rescale rates inversely with the target mean to obtain a reusable clock family. In the multiscale benchmark this coordinate is the centre of the stage-count mixture, rather than the exact moment shape. Hyper-Pos-Sens retains a fast exponential branch alongside the reduced slow clock. Non-negative rates and valid entry distributions preserve probability conservation after network assembly.

Comparisons include full phase-type clocks, symmetry-based reduction, signed two-sided Krylov interpolation\cite{baur2011}, direct stage truncation and, in the multiscale benchmark, moment matching, balanced truncation and forward-only positive calibration. Probability validity is checked separately from parameter recovery, including early-time negativity. Calibration domains and the forward--sensitivity trade-off are detailed in Supplementary Sections~\ref{sec:supp_positive} and~\ref{sec:supp_multiscale}.

\subsection*{Mechanistic inference and experimental design}
\label{sec:meth_design}

\paragraph{Learning from population observations.}
Given the graph, preparations and context, we assemble the generator from local clocks and propagate to the observation times. Parameters are learned indirectly through their effects on population measurements rather than by fitting individual waiting-time trajectories. When measured categories correspond to network states, the predicted probabilities are $Cx(t)$. An experiment-specific observation model may further transform these occupations: in the bacterial analysis, a column-stochastic matrix maps live progression-state probabilities to length bins while retaining the divided-cell category.

For preparation--time strata indexed by $a$, let $z_{av}$ denote the observed count in category $v$, $p_{av}(\theta)$ the corresponding model probability and $N_{\mathrm{cell}}=\sum_{a,v}z_{av}$. We minimize the count-weighted multinomial negative log-likelihood, with $L_2$ regularization where used. The growth-aware hematopoiesis fit additionally minimizes squared log-abundance discrepancies against bead-calibrated measurements.

\paragraph{Parameter sensitivities and Fisher information.}
Differentiation through the clock parameterization, dynamical solver and observation model gives $J_a=\partial p_a/\partial\theta$. The multinomial likelihood term and Fisher information for independent observation strata are
\begin{equation}
\label{eq:methods_likelihood}
 \mathcal{L}(\theta)=-\frac{1}{N_{\mathrm{cell}}}
 \sum_{a,v}z_{av}\log p_{av}(\theta),
 \qquad
 I(\theta)=\sum_a n_a J_a^\top\diag(p_a)^{-1}J_a,
\end{equation}
where $n_a=\sum_v z_{av}$ and the information formula assumes positive category probabilities. These derivatives characterize how measurements respond to the parameters, and therefore also quantify the local information provided by candidate observations.

\paragraph{Information-guided allocation of observations.}
We first estimate parameters from a pilot dataset, then allocate the remaining cell budget across candidate preparations and sampling times using A-optimal design. The allocation minimizes the weighted trace of the inverse information matrix, averaged over parameter scenarios spanning the pilot estimate and its uncertainty\cite{pukelsheim2006,arampatzis2015}. This targets precision within the assumed model and likelihood, rather than guaranteeing structural identifiability. The inverse problem and allocation objective are developed in Supplementary Section~\ref{sec:supp_inference_design}.

\subsection*{Experimental systems and observation protocols}
\label{sec:meth_data}

\paragraph{Controlled simulations.}
Synthetic networks isolate clock heterogeneity, compression, graph size, waiting-time misspecification and observation allocation. Moment-matched waiting-time laws test recovery beyond the first two moments and transfer to unseen ages and exposure interventions; persistent-clock systems test cross-visit dependence. The multivariate contextual benchmark uses a recurrent three-state network with known routing and unknown nonlinear relationships between three covariates and waiting-time laws. Under mixed-Erlang and out-of-family lognormal-mixture truth, 125 contextual combinations are split into 75 training, 25 validation and 25 test contexts. Each context has two fresh preparations (states A and B), 12 sampling times and 128 cells per preparation and time, giving 230,400 training cell states per seed and truth regime. State C is observed but never directly initialized. Models receive contextual inputs and snapshot counts, not the generating timing laws (Supplementary Section~\ref{sec:supp_controlled}).

\paragraph{Bacterial cell-cycle kinetics.}
The lineage datasets of Tanouchi et al. and Si et al.\cite{tanouchi2017,si2019} comprise 28,421 cell cycles (18,972 at 25, 27 and $37\,^{\circ}\mathrm{C}$ and 9,449, respectively). For Tanouchi et al., birth-anchored snapshots are reconstructed from longitudinal recordings and evaluated using five disjoint field-cluster folds. We model three live progression states and an absorbing divided state with a three-class Frailty-DRN. We distinguish four groups of observation protocols:
(i) retrospective cumulative-progress trisection, using eventual pre-division length $L_{\mathrm{div}}$;
(ii) birth-doubling progress $\log(L(t)/L_{\mathrm{birth}})/\log 2$, using birth length but not eventual division length (the running-maximum variant additionally uses preceding observations);
(iii) strict snapshot-only instantaneous length tertiles, with thresholds fitted within each training fold, with or without a four-parameter column-stochastic live-state observation matrix;
and (iv) binary divided-fraction ($p_3$-only) and live-cell-only (no $p_3$) controls. The main strict-snapshot reconstruction uses instantaneous length bins and divided counts at known cohort ages, without individual growth histories, birth lengths or eventual division lengths. For sparse observations, cold-initialized binary DRNs and the nonparametric isotonic and monotone-cubic estimator (\texttt{PAVA+PCHIP}) receive identical divided-cell counts; the full DRN additionally receives length bins. Longitudinal measurements in held-out fields provide the reference distributions (Supplementary Section~\ref{sec:supp_ecoli}).

\paragraph{Cell differentiation and proliferation.}
The R1 mouse embryonic stem-cell dataset\cite{stumpf2017,pelissier2026} is represented by a sequential transition from embryonic stem cells through epiblast-like cells to neural progenitors. Human bone-marrow differentiation\cite{bast2021} comprises 78 flow-cytometry snapshots from ten donors across seven cell populations connected on a branching lineage graph. We compare composition-only models with growth-aware DRNs fitted jointly to relative compositions and bead-calibrated compartment abundances (mean total abundance relative to input increases from 0.51 on day~1 to 8.27 on day~7, a 16.2-fold increase). Branch-specific growth contrasts are varied over $\Delta g\in[-0.4,+0.4]\,\mathrm{day}^{-1}$ in separate sensitivity sweeps. In addition to compiled composition-only forecasts, we compare 49-stage reduced composition-only and growth-aware DRNs initialized from day-1 observations, using matched five-start optimization on days 1--5 and withholding days 6--7 from initialization, optimization and model selection. We evaluate day-7 forecasts on pooled data and in five donor-held-out folds; cold-start and HSC-initialized controls assess the influence of initialization (Supplementary Section~\ref{sec:supp_differentiation}).

\paragraph{Physiological memory.}
Sleep-EDF Expanded\cite{kemp2000,sleepedf,pollard2026} provides 19,295 interior trimmed bouts from 75 adults with paired nights, grouped into five sleep stages. We reconstruct binary survival snapshots from bout durations and validate learned timing laws in held-out participants. A separate analysis of 19,125 sleep visits and the bacterial lineage data tests the additional predictive information supplied by earlier visit durations. A further dataset of 58 triple-scored nights\cite{ying2025} is used for unseen-clinician calibration (Supplementary Section~\ref{sec:supp_physiology}).

\paragraph{Population-dependent epidemic dynamics.}
The 1978 boarding-school influenza outbreak\cite{anonymous1978} contains 14 daily observations of a population of 763 individuals. We fit a susceptible--exposed--infectious--convalescent--recovered mean-field model, with bilinear transmission depending on susceptible and infectious fractions. Full-wave inference assesses progression parameters and their uncertainty; separate decline forecasts withhold days 9--14 or 10--14 (Supplementary Section~\ref{sec:supp_epidemic}).

\paragraph{Temporal interaction and service networks.}
MOOC\cite{kumar2019jodie} comprises 411,749 interactions from 7,047 students across 97 activities and an added absorbing dropout state. We use a user-level 80/20 split, aged forecasts after at least six hours and entry-anchored coarsening at 1--24-hour intervals. StackOverflow\cite{mei2017} comprises 142,777 badge awards across 22 states, evaluated using the official train, development and test splits. The Italian IT Helpdesk log\cite{polato2017} comprises 4,576 trajectories after preprocessing, represented by five core states. Evaluation uses five-fold cross-validation, a chronological 70/30 split, forecasts after at least seven days of residence and observation intervals from half a day to 14 days (Supplementary Section~\ref{sec:supp_temporal}).

\paragraph{Financial dynamics.}
We predict event probabilities following idle periods using 16 quiet-pool panels across BSC and Base. January--February 2025 observations are used for development and March--July observations for testing, with cross-chain and multi-horizon transfer. A matched-encoder comparison replaces the sigmoid output head with a four-component renewal head while retaining the same neural backbone (Supplementary Section~\ref{sec:supp_finance}).

\subsection*{Benchmarking and statistical analysis}
\label{sec:meth_protocols}

\paragraph{Dynamical model comparators.}
We compare continuous-time Markov chains, latent ODEs, liquid time-constant networks, diagonal and selective state-space models, neural master equations and point-process models\cite{rubanova2019,hasani2021,gu2022s4d,gu2024mamba,lee2018deephit,omi2019}. Neural dynamical baselines use positive graph fluxes and fixed-step Runge--Kutta or simplex-preserving exponential-Euler integration. For S4D adaptation, predictive Hankel-energy selection, random pruning, marginal residue-gradient ranking, data-free spectral coverage and greedy orthogonal modal-residue sensitivity (\texttt{Sens-OMP}) are compared at matched mode budgets. Sens-OMP selects modes to approximate the full sensitivity response using four shifted-regime probe sequences (Supplementary Section~\ref{sec:supp_ssm}).

Attention-based and intensity-free neural temporal point processes\cite{zuo2020,shchur2020intensity} offer complementary event-time predictors, but their individual event-sequence likelihoods cannot be evaluated directly from population counts. Our primary tasks concern population occupations and age-conditioned forecasts, potentially marginalizing over multiple unobserved transitions. The compact THP-inspired Helpdesk coarsening control permits one subsequent jump and is evaluated on fresh cohorts; it is not an exhaustive comparison with full-history event-sequence predictors (Supplementary Section~\ref{sec:supp_protocol}).

\paragraph{Structured semi-Markov comparators.}
To distinguish explicit timing structure from its phase-type implementation, we compare parameter-matched discrete-age semi-Markov Volterra models. \texttt{Neural-SMM} propagates state--age density bins using a learned hazard $h_\phi(a;i,x,u(t))$ on a uniform age grid. Grid refinement and exact-hazard oracle checks separate discretization and representation errors; Weibull and lognormal Volterra models (24 parameters) provide parametric controls. \texttt{EffAge-SMM} instead advances accumulated effective age, $a_{\mathrm{eff}}(t)=a_{\mathrm{eff}}(0)+\int_0^t r_\phi(i,x,u(s))\,\dd s$, by mass-conserving semi-Lagrangian shifts. \texttt{EffAge-EntryCtx} additionally tracks visit entry exposure. These models test whether retaining accumulated progression suffices under proportional interventions (Supplementary Section~\ref{sec:supp_intervention}; Supplementary Table~\ref{tab:app_neural_smm}).

\paragraph{Optimization and model selection.}
The main snapshot-fitting experiments use L-BFGS-B with up to 250 iterations and matched multistart protocols where specified. The larger two-layer Mamba uses AdamW. The Monte Carlo search comparator uses differential evolution followed by Powell refinement; Fisher-design comparisons with \nomass{}\cite{pelissier2026} use the same cell budget. For the contextual benchmark, affine and additive-spline maps, neural mean-and-shape clocks, a parameter-matched contextual neural semi-Markov model and a contextual latent ODE receive identical observations and known routing. Regularization and initialization selection use validation contexts only. Architecture sizes and optimizer configurations are in the Supplementary Information. Training, validation and test partitions respect user, donor, field-cluster and temporal groupings where specified. For the influenza decline forecasts, we select neural comparator regularization using a chronological internal split: train on days 1--6 and validate on days 7--8, or train on days 1--7 and validate on days 8--9, then refit on the complete training prefix and evaluate on the subsequent held-out days. Fixed-regularization fits provide a second test without access to the forecast window. The earlier test-selected regularization sweep is not used for the reported forecast comparisons (Supplementary Table~\ref{tab:supp_influenza_validation}).

\paragraph{Temporal generalization protocols.}
We distinguish fresh-only training, zero-shot aged evaluation and joint supervision on fresh and aged cohorts. Fresh-trained neural baselines initially retain their training-age input (zero); separate warm-start controls propagate their hidden state over the observed residence interval while clamping occupancy to the current state, or shift the time input of the neural master equation. Entry-anchored coarsening retains known entry times, whereas calendar subsampling tests the consequences of incorrectly treating observations with unknown residence ages as fresh entries.

\paragraph{Evaluation metrics and uncertainty quantification.}
We assess predictive accuracy using held-out KL divergence, negative log-likelihood and RMSE, and mechanistic recovery using Kolmogorov--Smirnov and Wasserstein-1 distances, relative hazard RMSE (for empirical duration validation, over $0.05\le S_{\mathrm{emp}}(t)\le0.95$), and relative parameter errors. For contextual learning we additionally evaluate normalized Wasserstein-1 error and interaction contrasts for explicit-clock models; the latent ODE is scored on forecasting only. Synthetic comparisons use paired datasets and seeds. Cross-visit persistence is assessed by held-out log-likelihood gains over fold-fitted models of elapsed time, birth size where applicable and subject effects. We use cluster bootstraps (60 field-cluster replicates for \emph{E.\ coli}, 100 donor-cluster replicates for hematopoiesis, 200 participant-cluster replicates for Sleep-EDF, and day- or user-cluster resampling for financial and temporal networks).

For the single correlated influenza wave, we supplement percentile bootstraps with numerical profile and overdispersion-adjusted quasi-profile likelihood intervals (nominal 95\% thresholds), an unregularized fit with widened parameter ceilings ($\beta\le18$, $K=20$), and a 100-wave Gillespie bootstrap that preserves temporal dependence under the fitted phase-type epidemic model. The profile intervals condition on the model and reference bounds and do not guarantee exact finite-sample coverage (Supplementary Section~\ref{sec:supp_epidemic}).

\paragraph{Computational environment and reproducibility.}
All benchmarks run in double precision on an AMD EPYC 7B13 CPU with 118 GB RAM and single-threaded BLAS. Raw datasets and benchmark results are documented in the versioned reproducibility archive, with checksum records. Solver tolerances, contour verification, timing conventions, software versions and reproducible protocols are reported in Supplementary Sections~\ref{sec:supp_evaluation}--\ref{sec:supp_empirical}, including the bacterial observation controls in Supplementary Tables~\ref{tab:app_ecoli_val} and~\ref{tab:app_protocol_audit}.

\section*{Data availability}

All empirical analyses use publicly available datasets, summarized below.
The data and reproducibility archive, including benchmark results,
figure source data, empirical datasets and preprocessing resources,
is available at \url{https://doi.org/10.5281/zenodo.24872995}.
Third-party datasets remain subject to their respective licenses.
The original datasets of Si et al.\cite{si2019} and Ying et al.\cite{ying2025}
are not redistributed for licensing reasons; access links and retrieval
instructions are provided in the archive manifest.

\begingroup
\centering\small
\renewcommand{\arraystretch}{1.0}
\begin{tabularx}{\textwidth}{@{}llX@{}}
\hline
\textbf{Dataset} & \textbf{Application} & \textbf{Source} \\
\hline
MOOC & Temporal interactions &
Stanford SNAP / JODIE\cite{kumar2019jodie} \\

StackOverflow & Temporal interactions &
Badge event streams\cite{mei2017} \\

IT Helpdesk & Service processes &
\href{https://doi.org/10.4121/uuid:0c60edf1-6f83-4e75-9367-4c63b3e9d5bb}
{4TU.ResearchData}\cite{polato2017} \\

BSC and Base & Financial dynamics &
Public on-chain decentralized-exchange records \\

Influenza outbreak & Epidemic dynamics &
Boarding-school outbreak data\cite{anonymous1978} \\

Mouse stem cells & Cell differentiation &
Stumpf et al.\cite{stumpf2017,pelissier2026} \\

Human bone marrow & Hematopoiesis &
Bast et al.\cite{bast2021} \\

\emph{E. coli} lineages & Cell-cycle dynamics &
Tanouchi et al.\cite{tanouchi2017};
Si et al.\cite{si2019} \\

Sleep-EDF Expanded & Sleep-stage dynamics &
\href{https://physionet.org/content/sleep-edfx/1.0.0/}
{PhysioNet}\cite{kemp2000,sleepedf,pollard2026} \\

Multi-clinician sleep & Sleep-stage calibration &
Ying et al.\cite{ying2025} \\
\hline
\end{tabularx}\par
\endgroup

\section*{Code availability}

Differentiable renewal networks (DRNs) are implemented as an open-source,
MIT-licensed Python library available at
\url{https://github.com/AI-MathPhys/diff-renewal-network}.
The versioned source code, experimental configurations, numerical results
and figure-generation code supporting this study are archived at
\url{https://doi.org/10.5281/zenodo.24872995}.

\section*{Author contributions}
A.P. conceived the study, developed the theoretical framework, algorithms, and software, performed all experiments and analyses, and wrote the manuscript.

\section*{Competing interests}
The author declares no competing interests.

\section*{Ethics declarations}
All empirical evaluations analyze publicly released, de-identified datasets; no new human or animal subjects were recruited, and sleep analyses evaluate stage transitions rather than clinical diagnoses.

\par
{\small
\bibliographystyle{unsrtnat}
\bibliography{references}
}

\clearpage
\appendix
\setcounter{secnumdepth}{3}
\renewcommand{\thesection}{\Alph{section}}
\renewcommand{\thesubsection}{\thesection.\arabic{subsection}}
\renewcommand{\thesubsubsection}{\thesubsection.\arabic{subsubsection}}
\setcounter{figure}{0}
\setcounter{table}{0}
\setcounter{equation}{0}
\renewcommand{\figurename}{Supplementary Fig.}
\renewcommand{\thefigure}{S\arabic{figure}}
\renewcommand{\tablename}{Supplementary Table}
\numberwithin{equation}{section}
\renewcommand{\theHfigure}{S\arabic{figure}}
\renewcommand{\theHtable}{S\arabic{table}}
\renewcommand{\theHequation}{supp.\thesection.\arabic{equation}}

{\color{DrnAccent}\rule{\linewidth}{1pt}}\vspace{6pt}
\noindent{\fontsize{15}{18}\usefont{OT1}{phv}{b}{n}\selectfont\color{DrnBlue} Supplementary Information}\\[3pt]
{\normalsize\itshape Differentiable renewal networks for learning interpretable non-Markovian dynamics}\\[6pt]
{\color{DrnAccent}\rule{\linewidth}{1pt}}
\vspace{8pt}

\setcounter{tocdepth}{2}
\begingroup

\vspace{-0.5cm}

Sections~\ref{sec:supp_foundations} and~\ref{sec:supp_sensitivity} develop the theory; Section~\ref{sec:supp_evaluation} specifies the common evaluation protocols, and Sections~\ref{sec:supp_controlled} and~\ref{sec:supp_empirical} detail the experiments.

\vspace{-1.2cm}

\renewcommand{\contentsname}{}
\tableofcontents
\endgroup
\vspace{0.6em}

\paragraph{Mathematical roadmap.}
The following results characterize law-preserving representations and the information required for mechanistic learning.

\begingroup
\small
\setlength{\tabcolsep}{4pt}
\renewcommand{\arraystretch}{1.12}
\begin{tabularx}{\linewidth}{@{}p{0.32\linewidth}X@{}}
\hline
\textbf{Result} & \textbf{Role in the framework} \\
\hline
Propositions~\ref{prop:race}, \ref{prop:hyper_race} & Exact positive marked-race compilation; mixed-Erlang stage complexity and the additional cost of multiple branches. \\
Proposition~\ref{prop:talbot} & Exact observable-space Laplace reduction and conditional convergence of numerical inversion and derivatives. \\
Proposition~\ref{prop:memory} & Identical marginal residence laws can conceal distinct cross-visit dependencies. \\
Proposition~\ref{prop:mean_field} & Probability conservation and finite-horizon large-population convergence under collective feedback. \\
Theorems~\ref{thm:balance}, \ref{thm:gcd} & Characterization of predictively invisible modes through balanced fluxes and common survival zeros. \\
Theorem~\ref{thm:poles} & Full dimension required to preserve nominal predictions and specified independent sensitivities. \\
Theorem~\ref{thm:bt_distortion}, Corollary~\ref{cor:ssm_pruning} & Sensitivity-error floors near cancellation and their analogue in diagonal state-space models. \\
Theorem~\ref{thm:pos_sens} & Simplex invariance and a local estimation-bias bound accounting for forward and derivative errors. \\
Theorem~\ref{thm:converse} & Resolution limits for positive finite-state clocks. \\
Theorem~\ref{thm:inverse} & Identifiability from distinct fresh preparations under exponential-time sampling. \\
\hline
\end{tabularx}
\endgroup

\paragraph{Guide to DRN variants.}
Clock families, history models, solvers and reductions can be combined within a DRN.

\begingroup
\small
\setlength{\tabcolsep}{4pt}
\renewcommand{\arraystretch}{1.1}
\begin{tabularx}{\linewidth}{@{}p{0.30\linewidth}p{0.18\linewidth}X@{}}
\hline
\textbf{Variant} & \textbf{Role} & \textbf{Use} \\
\hline
Mean--shape DRN & Clock family & Selected interpretable kinetic quantities. \\
Neural Mixture DRN & Clock family & Flexible contextual distributions beyond two moments. \\
Hyper-Erlang DRN & Clock family & Multiple within-visit timescales. \\
Frailty-DRN & History model & Persistent latent speed classes. \\
EdgeMemoryHyperDRN & History model & Dependence on the incoming edge. \\
MeanFieldDRN & Interaction model & Rates depending on population composition. \\
Growth-aware DRN & Abundance model & Net proliferation and transition timing. \\
SparseDRN & Solver & Matrix-free propagation of sparse networks. \\
Talbot-DRN & Solver & Laplace-domain propagation of suitable time-independent networks. \\
Pos-Sens / Hyper-Pos-Sens & Approximation & Positive reduced local chains, including a fast branch for multiscale laws. \\
\hline
\end{tabularx}
\endgroup

\paragraph{Guide to the experiments.}
Compression and state-space experiments (Fig.~\ref{fig:compression}) are in Sections~\ref{sec:supp_cyclic}--\ref{sec:supp_ssm}; inference and neural-clock experiments (Fig.~\ref{fig:inference}) in Sections~\ref{sec:supp_fisher_design}--\ref{sec:supp_adaptation}; empirical applications (Fig.~\ref{fig:applications}) in Section~\ref{sec:supp_empirical}.

\FloatBarrier
\section{Mathematical foundations of differentiable renewal networks}
\label{sec:supp_foundations}

Throughout, generators act on column vectors. $D_{\mathrm{st}}$ counts physical latent stages, whereas the minimal linear dimensions in Section~\ref{sec:supp_sensitivity} refer to minimal clock realizations. We write $S_i(t)$ for survival in the time domain and $\widehat S_i(s)$ for its Laplace transform; $S_i(s)$ in the transfer-function proofs denotes the latter.

\subsection{Renewal clocks and network dynamics}
\label{sec:supp_construction}

\paragraph{Phase-type representation.}
For observable node $i\in\{1,\ldots,V\}$, let $n_i$ denote the number of latent stages, $T_i$ their transient Metzler generator and $b_i\in\Delta^{n_i-1}$ the entry distribution. With $c_i=\one_{n_i}$, $c_i^\top b_i=1$, local survival is $c_i^\top e^{tT_i}b_i$ and occupation is $c_i^\top x_i(t)$. An absorbing sink has $n_i=1$ and $T_i=0$. The stages need not correspond to identifiable physical substates.

Assign a non-negative exit-flux row $d_{ij}^\top$ to each transition from $i$ to $j$. Probability conservation requires
\[
 \sum_{j=1}^{V}d_{ij}^\top=-c_i^\top T_i=:d_i^\top.
\]
With $T=\diag_i T_i$, $B=\diag_i b_i$, $C=\diag_i c_i^\top$ and $(Jx)_i=\sum_{j=1}^V d_{ji}^\top x_j$, the network over $D_{\mathrm{st}}=\sum_i n_i$ stages satisfies
\begin{equation}
\label{eq:renewal_master}
\dot{x}(t) = A\,x(t), \qquad A = T + B J, \qquad P(t) = C e^{tA} B,
\end{equation}
Column $v$ of $P(t)$ is the occupation law following fresh entry at node $v$. The flux identity makes $A$ Metzler with zero column sums.

\paragraph{Differentiable waiting-time parameterization.}
A mixed-Erlang clock draws $S_{\mathrm{st}}\in\{1,\ldots,K\}$ with weights $w=\operatorname{softmax}(\ell)$ and uses a common exponential rate $\lambda$. Its mean $m$ and timing concentration $k$ satisfy
\[
 \lambda=\frac{\E[S_{\mathrm{st}}]}{m},\qquad
 k=\frac{(\E S_{\mathrm{st}})^2}{\E S_{\mathrm{st}}+\Var S_{\mathrm{st}}}.
\]
A shared suffix chain has $K$ stages, with $b_j=w_{K-j+1}$. Flexible mixtures learn logits directly; mean-and-shape clocks invert a one-dimensional family.

\paragraph{Mean-and-shape inversion and differentiation.}
The latter family has weights
\[
 w_r(\eta)=\frac{\exp[-(r-\eta)^2/(2\omega^2)]}{\sum_{j=1}^K\exp[-(j-\eta)^2/(2\omega^2)]},
 \qquad r=1,\ldots,K,
\]
where $\omega=0.5$ by default. Let $H(\eta)$ be the squared inverse coefficient of variation computed from these weights by the stage-count moment identity above. The moment-matching procedure solves $H(\eta)=k$ by 64 bisection iterations on $[1,K+1.5]$. In its interior inversion regime, implicit differentiation gives
\[
 \frac{\partial\eta}{\partial k}=\frac{1}{H'(\eta)}.
\]
The Jacobian--vector product evaluates $H'$ by automatic differentiation, floors the denominator at $10^{-12}$ and sets the tangent to zero outside the open endpoint-shape interval. The inverse saturates at the admissible shape boundaries, where this safeguarded tangent is not an unconstrained inverse derivative. The cyclic benchmark uses $K=16$; the contextual comparators are specified in Section~\ref{sec:supp_nonlinear_context}. Hyper-Erlang mixtures introduce multiple rates.

\paragraph{Approximation capacity of mixed-Erlang clocks.}
For each atom at $t$ of a finitely supported law on $[0,\infty)$, choose an Erlang component with $r=\max(1,\lceil\lambda t\rceil)$. As $\lambda\to\infty$, its mean $r/\lambda\to t$ and variance $r/\lambda^2\to0$. Retaining the atom weights gives weak convergence to the discrete law. Density of finitely supported laws then establishes weak density of mixed-Erlang clocks as capacity and rate increase, without guaranteeing finite-capacity or tail accuracy.

\subsection{Exact compilation of competing clocks}
\label{sec:supp_race_compilation}
\label{app:race}

For independent clocks $e=1,\ldots,d$ initialized freshly upon node entry, with density $f_e(t)$ and survival $S_e(t)$, the joint first-exit time and destination law is specified by the cause-specific sub-densities
\[
 k_e(t)=f_e(t)\prod_{r\ne e} S_r(t).
\]
The tensor representation requires $\prod_e K_e$ stages. Log-space convolution of the polynomial coefficients yields a smaller positive realization.

\begin{proposition}[Mixed-Erlang marked-race compilation]
\label{prop:race}
Independent, freshly initialized competing mixed-Erlang clocks $e \in \{1, \dots, d\}$ with rates $\lambda_e > 0$ and stage caps $K_e \ge 1$ ($w_{e,K_e} > 0$) admit a minimal, mass-conserving sequential Coxian realization of rate $\Lambda = \sum_{e=1}^d \lambda_e$ and dimension $L = 1 + \sum_{e=1}^d (K_e - 1)$ that is real-analytic in $(\lambda_e, w_e)$, compiling a uniform-cap graph into $V + (K - 1)E$ states.
\end{proposition}

\begin{proof}
For each competing clock $e \in \{1, \dots, d\}$ at a branching node, let $w_{e,n} = \Pr(S_{\mathrm{st},e} = n)$ ($n \in \{1, \dots, K_e\}$) denote its stage-count weights and $q_{e,j} = \Pr(S_{\mathrm{st},e} > j) = \sum_{n=j+1}^{K_e} w_{e,n}$ denote its integer tail probabilities under common stage rate $\lambda_e > 0$. Its marginal survival function and exit density are
\begin{equation}
S_e(t) = e^{-\lambda_e t} \sum_{j=0}^{K_e - 1} q_{e,j} \frac{(\lambda_e t)^j}{j!}, \qquad
f_e(t) = e^{-\lambda_e t} \sum_{j=0}^{K_e - 1} w_{e,j+1}\,\lambda_e \frac{(\lambda_e t)^j}{j!}.
\end{equation}
Because the $d$ clocks start freshly and evolve independently upon node arrival, the sub-density of exiting at time $t$ via winning mark $e$ is $k_e(t) = f_e(t) \prod_{r \ne e} S_r(t)$. Setting $\Lambda = \sum_{e=1}^d \lambda_e > 0$ and $L = 1 + \sum_{e=1}^d (K_e - 1)$, expanding the product of non-negative polynomials yields
\begin{equation}
k_e(t) = e^{-\Lambda t} \sum_{j=0}^{L-1} a_{e,j}\,t^j = \sum_{n=1}^{L} b_{e,n}\,\frac{\Lambda^n t^{n-1} e^{-\Lambda t}}{(n-1)!}, \qquad
b_{e,n} = \frac{a_{e,n-1}\,(n-1)!}{\Lambda^n} \ge 0.
\end{equation}
Since the competing race terminates almost surely, $\sum_{e=1}^d \sum_{n=1}^L b_{e,n} = 1$. Define remaining mass $R_n = \sum_{m=n}^L \sum_{e=1}^d b_{e,m}$, so $R_1 = 1$, $R_{L+1} = 0$, and $R_n \ge R_L > 0$ for all $n \le L$ whenever $w_{e,K_e} > 0$. Initializing a sequential $L$-stage chain in stage $1$ with uniform rate $\Lambda$, continuation probability $R_{n+1} / R_n$, and mark-$e$ exit probability $b_{e,n} / R_n$ reaches stage $n$ with probability $R_n$ and exits via mark $e$ with unconditional weight $b_{e,n}$ after an $\operatorname{Erlang}(n, \Lambda)$ sojourn, reproducing $k_e(t)$ identically. Because all transition rates are rational functions of $(\lambda_e, w_e)$ with strictly positive denominators $\Lambda > 0$ and $R_n > 0$, the realization is real-analytic on $\{\lambda_e > 0, w_{e,K_e} > 0\}$. Under $w_{e,K_e} > 0$, $a_{e,L-1} > 0$ gives $\hat{k}_e(s)$ a pole at $s = -\Lambda$ of exact order $L$, so any time-invariant linear realization requires dimension at least $L$.
\end{proof}

The construction preserves the marked law and its parameter derivatives at fixed context. Mid-visit changes require a specified progression model (Section~\ref{sec:supp_memory_models}); computational gains are quantified in Section~\ref{sec:supp_scalability}.

For Hyper-Erlang clocks, condition on the mixture-branch assignments and apply Proposition~\ref{prop:race} within each assignment.

\begin{proposition}[Hyper-Erlang marked-race decomposition]
\label{prop:hyper_race}
For independent, freshly initialized competing clocks, if each edge follows an $M$-branch Hyper-Erlang mixture $f_e(t) = \sum_{m=1}^M \alpha_{e,m} f_{e,m}(t)$ ($\alpha_e \in \Delta^{M-1}$, $\lambda_{e,m} > 0$, cap $K$, $w_{e,m,K} > 0$), the joint exit-time and mark law admits an exact positive block-Coxian realization of dimension $M^d(1 + d(K - 1))$ versus $(MK)^d$ tensor states, retaining $K^d/(1 + d(K-1))$ compression and arbitrary $\mathrm{CV} > 1$ burstiness for $M \ge 2$.
\end{proposition}

\begin{proof}
Suppose each competing edge $e \in \{1, \dots, d\}$ follows an $M_e$-branch Hyper-Erlang mixture $f_e(t) = \sum_{m=1}^{M_e} \alpha_{e,m} f_{e,m}(t)$ with $\alpha_e \in \Delta^{M_e - 1}$ and branch survivals $S_e(t) = \sum_{m=1}^{M_e} \alpha_{e,m} S_{e,m}(t)$, where branch $(e, m)$ is a common-rate mixed-Erlang clock of stage cap $K_{e,m}$ with $\lambda_{e,m} > 0$ and $w_{e,m,K_{e,m}} > 0$. By multilinearity of the product over $r \in \{1, \dots, d\}$, for every winning edge $e$,
\begin{equation}
k_e(t) = f_e(t)\prod_{r \ne e} S_r(t) = \sum_{\mathbf{m} \in \prod_{r=1}^d [M_r]} \Bigl(\prod_{r=1}^d \alpha_{r,m_r}\Bigr)\, f_{e,m_e}(t)\prod_{r \ne e} S_{r,m_r}(t) = \sum_{\mathbf{m}} \alpha_{\mathbf{m}}\, k_{e,\mathbf{m}}(t),
\end{equation}
where $\alpha_{\mathbf{m}} = \prod_{r=1}^d \alpha_{r,m_r} \ge 0$ satisfies $\sum_{\mathbf{m}} \alpha_{\mathbf{m}} = 1$, and $k_{e,\mathbf{m}}(t)$ is the exact cause-specific sub-density of the pure mixed-Erlang race among branches $(1, m_1), \dots, (d, m_d)$. By Proposition~\ref{prop:race}, each $\mathbf{m}$ compiles into a positive, mass-conserving sequential Coxian block $(T_{\mathbf{m}}, e_1, D_{\mathbf{m}})$ of dimension $L_{\mathbf{m}} = 1 + \sum_{r=1}^d (K_{r,m_r} - 1)$ and stage rate $\Lambda_{\mathbf{m}} = \sum_{r=1}^d \lambda_{r,m_r}$. Forming $T_{\mathrm{hyper}} = \diag_{\mathbf{m}} T_{\mathbf{m}}$, $b_{\mathrm{hyper}} = \bigoplus_{\mathbf{m}} (\alpha_{\mathbf{m}} e_1)$, and $d_{\mathrm{hyper}, e}^\top = \bigoplus_{\mathbf{m}} d_{\mathbf{m}, e}^\top$ yields $d_{\mathrm{hyper}, e}^\top e^{t T_{\mathrm{hyper}}} b_{\mathrm{hyper}} = \sum_{\mathbf{m}} \alpha_{\mathbf{m}} k_{e,\mathbf{m}}(t) = k_e(t)$ for all $t \ge 0$ with state dimension $M^d(1 + d(K-1))$ under uniform $(M, K)$, compressing $(MK)^d$ joint tensor states by $K^d / (1 + d(K - 1))$. Whenever $M \ge 2$, taking any valid cap-$K$ slow branch (with second-moment ratio $c_2 := \E[T_2^2]/m_2^2 = 1 + \mathrm{CV}_2^2 \ge 1 + 1/K > 1$ and $w_{e,m,K} > 0$) with weight $\alpha \in (0, 1)$ and mean $m_2 = \alpha^{-1}m$ paired with a fast branch ($m_1 \to 0^+$) yields $\E[T] \to m$, $\E[T^2] \to c_2 m^2 / \alpha$, and $\mathrm{CV}^2 \to c_2 / \alpha - 1 \to \infty$ as $\alpha \to 0^+$, attaining arbitrary $\mathrm{CV} > 1$ for every fixed cap $K \ge 1$.
\end{proof}

Branch combinations can still grow exponentially with outdegree, motivating sparse and Laplace-domain propagation.

\subsection{Laplace-domain propagation}
\label{sec:supp_propagation}
\label{app:talbot}

\paragraph{Observable-space propagation.}
At fast/slow rate ratios of order $10^4$--$10^5$, explicit integration may be costly. For time-independent renewal networks with duration-independent routing, Talbot-DRN eliminates latent stages through $V\times V$ complex solves and Weideman--Talbot inversion\cite{weideman2006}. The dense cost is $O(HN_{\mathrm q}V^3)$ for $H$ horizons and $N_{\mathrm q}$ contour nodes.

\begin{proposition}[Exact Laplace--Schur reduction and sector-dependent Talbot convergence]
\label{prop:talbot}
Let $A(\theta)=T(\theta)+B(\theta)R(\theta)D_{\mathrm{exit}}(\theta)$ be a real-analytic $D_{\mathrm{st}}$-phase renewal generator over $V$ nodes with duration-independent column-stochastic routing, $\phi_i(s)=\E[e^{-s\tau_i}]=1-sS_i(s)$, where $S_i(s)$ here denotes the Laplace-transformed survival function, and $P(h;\theta)=Ce^{hA(\theta)}B(\theta)$ for $h>0$. Take $C$ fixed and use the convention $\phi_i=0$ for absorbing nodes.
\begin{enumerate}[leftmargin=1.4em,itemsep=1pt,topsep=2pt]
\item \emph{(Exact $V\times V$ Schur reduction)} For $\Re s>0$, $|\phi_i(s)|<1$ on active nodes, $\rho(R\diag_i\phi_i(s))<1$, and $M(s)=I_V-R\diag_i\phi_i(s)$ is nonsingular. The occupation resolvent is exactly
\[
\widehat P(s)=\diag_i(S_i(s))M(s)^{-1},\qquad
\widehat P_{\mathrm{age}}(s;a)=\diag_i(S_{i,a}(s))+\widehat P(s)R\diag_i(\phi_{i,a}(s)).
\]
\item \emph{(Exact Erlang-$K$ spectral sector)} Every irreducible renewal generator has $\operatorname{spec}(A)\setminus\{0\}\subset\{\Re z<0\}$. For a unit-mean $V$-node pure Erlang-$K$ cycle, $\max_{\lambda\ne0}|\arg(-\lambda)|=\pi/2-\pi/(VK)$. Hyper-exponential ($K=1$) mixtures have real negative \emph{local} poles; the assembled network spectrum must be checked separately.
\item \emph{(Conditional geometric convergence, with a stiffness-independent exponent)} Suppose the spectrum of $A$ lies in $\Sigma_\alpha=\{0\}\cup\{s\ne0:|\arg(-s)|\le\alpha\}$ for $0\le\alpha<\pi/2$. Let
\[
 q(u)=\sigma+\mu u\cot(\kappa u)+\mathrm{i}\nu u,
 \qquad z_N(u)=\frac{\eta N}{h}q(u),\qquad -\pi\le u\le\pi,
\]
where $\mu,\nu,\eta>0$, $0<\kappa<1$ and the removable value at $u=0$ is used. Assume $q(0)>0$ and that for some $d,b>0$ the closed rectangle $\mathcal R_d=\{u:|\Re u|\le\pi,\ |\Im u|\le d\}$ contains no singularities of $q$, its image is disjoint from $\Sigma_\alpha$, and $\Re q(\pm\pi+\mathrm{i}v)\le-b$ for $|v|\le d$. Write $M_q=\max_{\mathcal R_d}\Re q$ and require $\eta M_q<d$. Let $P_N$ be the raw midpoint quadrature on this truncated contour, with $N$ nodes, evaluated in exact arithmetic. For fixed $h$ and a fixed finite-dimensional model at the parameter of interest, there is a finite constant $C_*$ such that
\begin{equation}
\label{eq:talbot_geometric_bound}
\|P_N-P\|+\|D_\theta P_N-D_\theta P\|
\le C_*\exp(-cN),\qquad
c=\min\{d-\eta M_q,\eta b\}>0.
\end{equation}
The Jacobian bound also controls reverse-mode products against fixed bounded cotangents. Such contour parameters exist for every $\alpha<\pi/2$ and may be selected using only $\alpha$, so the certified exponent does not depend on the stiffness ratio or state dimension. A bound uniform over a family additionally requires a uniform resolvent/derivative bound (specified in the proof); spectral containment alone gives no uniform error prefactor, conditioning or floating-point guarantee. For the fixed coefficients in our implementation, $(\sigma,\mu,\kappa,\nu,\eta)=(-0.6122,0.5017,0.6407,0.2645,1)$, the conditions hold, conservatively, for $\alpha\le0.15$ radians with $d=0.35$ (proof). Wider sectors require verifying the conditions anew or retuning the contour.
\end{enumerate}
\end{proposition}

\begin{proof}
For $\operatorname{Re}(s) > 0$ and any active node $i$ with positive sojourn $T_i > 0$ a.s., $|\phi_i(s)| = |\int_0^\infty e^{-st}\,\dd F_i(t)| \le \int_0^\infty e^{-\operatorname{Re}(s)t}\,\dd F_i(t) < 1$. Column-stochasticity of $R$ yields $\|R\diag_i\phi_i(s)\|_1 = \max_j |\phi_j(s)| < 1$, whence $\rho(R\diag_i\phi_i(s)) < 1$ and $M(s)$ is invertible. Writing $X(s) = (sI - T - B R D_{\mathrm{exit}})^{-1} B$ gives $X(s) = (sI - T)^{-1}B\,(I_V + R D_{\mathrm{exit}} X(s))$; left-multiplying by $D_{\mathrm{exit}}$ and substituting $D_{\mathrm{exit}}(sI - T)^{-1}B = \diag_i\phi_i(s)$ yields $D_{\mathrm{exit}} X(s) = \diag_i(\phi_i(s))\,M(s)^{-1}$, and left-multiplying by $C$ with $C(sI - T)^{-1}B = \diag_i S_i(s)$ gives $\hat{P}(s) = \diag_i(S_i(s))\,M(s)^{-1}$. Conditioning on elapsed age $a > 0$ splits the trajectory at the first exit into unexited survival $S_{i,a}(s)$ plus first-exit density $\phi_{i,a}(s)$ entering fresh renewal dynamics, giving $\hat{P}_{\mathrm{age}}(s; a) = \diag_i(S_{i,a}(s)) + \hat{P}(s)\,R\,\diag_i(\phi_{i,a}(s))$.

For part~(2), Metzler column-sum-zero structure places all Gershgorin discs in $\{\operatorname{Re}(z) \le 0\}$ and irreducibility rules out nonzero imaginary eigenvalues. For a unit-mean $V$-node pure Erlang-$K$ cycle, $A$ is a $VK \times VK$ circulant of rate $K$ with nonzero eigenvalues $\lambda_j = K(e^{2\pi i j/(VK)} - 1) = -2K\sin(\frac{\pi j}{VK})e^{i(\frac{\pi}{2} - \frac{\pi j}{VK})}$ ($j = 1, \dots, VK-1$), attaining maximal half-angle $\theta_{\max}(K) = \frac{\pi}{2} - \frac{\pi}{VK}$ at $j \in \{1, VK-1\}$.

\paragraph{Part (3): resolvent and parameter derivatives.}
Write $F(s)=C(sI-A)^{-1}B$ and $G_p(s)=\partial_{\theta_p}F(s)$. For $L(s)=(sI-A)^{-1}$,
\[
G_p(s)=CL(s)(\partial_{\theta_p}A)L(s)B+CL(s)\partial_{\theta_p}B.
\]
Consequently, both functions are rational, their poles are contained in $\operatorname{spec}(A)$ (a differentiated resolvent can increase pole orders), and $F,G_p=O(1/|s|)$ as $|s|\to\infty$ for each fixed system. In particular, the $B$ derivative need not be $O(|s|^{-2})$ without further cancellations. The exact Schur identity and its derivative agree with these expressions by analytic continuation wherever the reduced solves are defined; removable local poles are understood by continuation. For example, differentiating $\widehat P=\diag_i(S_i)M^{-1}$ gives
\[
\partial_{\theta_p}\widehat P=\diag_i(\partial_{\theta_p}S_i)M^{-1}
 -\widehat P(\partial_{\theta_p}M)M^{-1},
\]
including routing derivatives if routing is learned. Laplace inversion of $G_p$ equals $\partial_{\theta_p}P$ by the matrix-exponential derivative formula (or by differentiating a pole-separated contour at fixed nodes).

\paragraph{Contour geometry and endpoint tails.}
The implemented contour uses the truncated cotangent $u\cot(\kappa u)$ with $\kappa<1$, not the singular endpoint form $u\cot u$. It is analytic on the specified rectangle after removal of the singularity at zero. The real-parameter arc $q(u)$ has imaginary part $\nu u$, crosses the positive real axis, and is outside the closed negative sector. To obtain an exact Bromwich contour, append at each endpoint a ray extending to the left and respectively upward or downward, at angle $\gamma\in(\alpha,\pi/2)$ from the negative real axis. On the upper ray, $q_+(v)=q(\pi)+v(-\cos\gamma+\mathrm{i}\sin\gamma)$, $v\ge0$, with the lower ray its conjugate. The upper ray remains above the negative sector because both its starting point and direction obey the strict sector inequality; the lower ray is analogous. The resulting oriented contour runs from the lower left to the upper left, leaving the entire spectral sector on its left. Cauchy's theorem deforms the Bromwich line to this contour: one can close the deformation at imaginary heights tending to infinity, with the connecting horizontal integrals vanishing since $F,G_p=O(1/|s|)$ and the exponential decays towards the left. No pole is crossed, including the stationary pole at zero.

For either transform $U=F$ or $G_p$, define $\mathcal C$ as the union of $q(\mathcal R_d)$ and the two rays. This set has positive separation from zero and the sector, and its unbounded portions have a fixed angular margin. On all scaled copies $s=(\eta N/h)z$, $z\in\mathcal C$, $N\ge2$, there is a finite bound $\|U(s)\|\le L_*/|s|$ for a fixed finite system: bounded parts follow by continuity away from poles, and large $|s|$ by rational decay. 

For a parameter family, the uniform version of this bound for $F$ and $D_\theta F$ is the additional resolvent/derivative hypothesis. Sufficient, for instance, are uniform bounds on $B,C,D_\theta B$ and on $|s|\|L(s)\|$ and $|s|\|L(s)(D_\theta A)L(s)\|$ over these scaled contours. Spectral location by itself does not provide these bounds for non-normal matrices. Constants below may depend on the model, norms, $h$ and this bound.

On the two appended rays, $\Re z_N\le-(\eta N/h)(b+v\cos\gamma)$, and the ratio of the ray derivative magnitude to $|z_N|$ is bounded independently of $N$. Their omitted integrals in the inverse transform therefore have total norm at most $C_1 e^{-\eta bN}/N$. This controls truncation of the infinite contour, rather than treating finite endpoints as an analytic periodic extension.

\paragraph{Midpoint error on the finite arc.}
Let $g_N(u)=e^{hz_N(u)}U(z_N(u))z_N'(u)/(2\pi\mathrm{i})$. It is analytic on and in $\mathcal R_d$, and $|q'(u)|/|q(u)|$ is bounded there. Thus $\|g_N(u)\|\le C_2 e^{\eta N M_q}$ on the horizontal rectangle edges and $\|g_N(\pm\pi+\mathrm{i}v)\|\le C_2e^{-\eta bN}$ on the vertical edges. For step $\Delta=2\pi/N$, the midpoint nodes $u_j=-\pi+(j+1/2)\Delta$ are precisely the poles inside the rectangle of
\[
K_\Delta(u)=-\pi\tan\bigl(\pi(u+\pi)/\Delta\bigr),
\]
with residue $\Delta$ at each. The residue theorem gives $\Delta\sum_jg_N(u_j)=(2\pi\mathrm{i})^{-1}\oint_{\partial\mathcal R_d}g_N K_\Delta\,\dd u$. On the upper and lower edges $K_\Delta$ differs from $-\mathrm{i}\pi$ and $+\mathrm{i}\pi$, respectively, by $O(e^{-2\pi d/\Delta})=O(e^{-dN})$. On the vertical edges $|K_\Delta|\le\pi$ since $u+\pi$ has real part zero or $N\Delta$. The two constant-kernel horizontal terms equal the average of the integrals on the upper and lower horizontal segments, oriented left to right. By analyticity, moving either back to the real segment introduces only vertical-edge integrals of size $O(e^{-\eta bN})$. It follows that
\[
\left\|\Delta\sum_{j=0}^{N-1}g_N(u_j)-\int_{-\pi}^{\pi}g_N(u)\,\dd u\right\|
\le C_3\bigl(e^{-N(d-\eta M_q)}+e^{-\eta bN}\bigr).
\]
Combining with the omitted ray estimates proves equation~\eqref{eq:talbot_geometric_bound} for $F$ and each parameter derivative. The contour nodes and weights are independent of the differentiated parameters; exact automatic differentiation therefore applies the same quadrature to $G_p$. This establishes the raw Jacobian result and its reverse-mode consequence. Probability normalization is smooth near an interior stochastic vector, and preserves this rate if the numerical floor is inactive; a fixed active floor may introduce bias and non-smooth derivatives. Floating-point cancellation in the exponentially weighted sum and conditioning of individual Schur solves are not controlled by the exact-arithmetic bound.

\paragraph{Existence and a certificate for the implemented coefficients.}
For any fixed $\alpha<\pi/2$, choose $\sigma=0$, $\mu=1$, $1/2<\kappa<1$, and $\nu>\tan\alpha\,[-\cot(\kappa\pi)]$ with $\nu>0$. The real arc has $q(0)=1/\kappa>0$, negative real parts at its endpoints, and is outside $\Sigma_\alpha$: where its real part is negative, the ratio of positive imaginary part to minus real part for $u>0$ is $\nu/[-\cot(\kappa u)]>\tan\alpha$. Compactness and the absence of cotangent singularities on the real arc give $d,b>0$ with all required properties, depending only on this geometry. Choosing $0<\eta<d/M_q$ proves the existence assertion, independently of the spectral radius.

For the actual coefficients, a conservative explicit certificate is possible without assuming the spectrum is real. Set $d=0.35$, write $u=x+\mathrm{i}y$, $w=\kappa u$, and $q_0=\sigma+\mu/\kappa$. The expansion
\[
w\cot w=1-2\sum_{n\ge1}\frac{w^2}{n^2\pi^2-w^2},\qquad |w|<\pi,
\]
converges throughout the rectangle. With $r_*^2=\kappa^2(\pi^2+d^2)$, the absolute bound on the sum yields
\[
\Re q\ge q_0-\nu d-A_* (x^2+d^2),\quad
A_*=\frac{\mu\kappa}{3(1-r_*^2/\pi^2)}<0.184,
\]
so $\Re q>0.055-0.184x^2$. For $x\ge0$, the imaginary part of each fraction gives
\[
\Im q\ge x\left[\nu-4\mu\kappa d\,
\frac{(1-\kappa^2)^{-2}+(\pi^2/6-1)(1-\kappa^2/4)^{-2}}{\pi^2}\right]>0.096x
\]
for $x>0$ (for $y\le0$ the correction has the opposite sign). These bounds follow from $|n^2\pi^2-w^2|\ge\pi^2(n^2-\kappa^2)$ and bounding the $n\ge2$ terms by $n^{-2}(1-\kappa^2/4)^{-2}$. If $\Re q\le0$, then $x\ne0$ and $|\Im q|/(-\Re q)>0.096/(0.184\pi)>\tan(0.15)$, with the negative-$x$ case obtained by conjugation under $u\mapsto-\bar u$. Thus the entire rectangle avoids $\Sigma_{0.15}$. 

To bound $M_q$, put $X=\kappa x$, $Y=\kappa y$, $a=n\pi$. Since $a^2>X^2+3Y^2$ on this rectangle, direct algebra gives $\Re[w^2/(a^2-w^2)]\ge-Y^2/(a^2+Y^2)$. Summing yields $M_q\le q_0+\nu d+\mu\kappa d^2/3<0.278$. At $x=\pi$ the real part of $u\cot(\kappa u)$ has numerator $\pi\sin(2\kappa\pi)+y\sinh(2\kappa y)<0$ and positive denominator $\cosh(2\kappa y)-\cos(2\kappa\pi)$ for $|y|\le d$, so $\Re q\le\sigma+\nu d<-0.5$; the other edge follows by symmetry. Thus $\eta=1$ satisfies the required inequality with $b=0.5$ and a conservative exponent $c\ge0.072$. This certificate is sufficient, not an optimal admissible angle or convergence rate. In particular, the pure Erlang spectral angle in part~(2) may exceed it. The fixed-coefficient numerical experiments should be interpreted as empirical accuracy checks for their particular networks, not a universal convergence theorem for arbitrary stiffness or spectra.
\end{proof}

Section~\ref{sec:supp_stiffness} evaluates numerical accuracy and computational cost in finite precision.

\subsection{Context-dependent clocks and temporal memory}
\label{sec:supp_memory_models}
\label{app:memory}

\paragraph{Context-dependent clocks and conditioning on survival.}
A one-hidden-layer perceptron maps node, trait and exposure to $(\lambda,w)$. For a fixed mixed-Erlang clock, the remaining-stage probabilities conditional on survival to age $a$ are, for $j=0,\ldots,K-1$,
\[
 x_j(a)\propto\sum_{n=j+1}^{K}w_n
 \frac{(\lambda a)^{n-1-j}}{(n-1-j)!},
\]
Normalization gives equation~\eqref{eq:methods_aged}. Exposure pulses change the progression generator without restarting the clock (Section~\ref{sec:supp_intervention}).

\paragraph{Effective age and context-dependent progression.}
A scalar effective-age coordinate is sufficient for a particular class of within-visit interventions. Suppose that during a visit the transient generator is $T(u)=r(u)T_0$, with $r(u)>0$, and that the entry distribution $b$ is fixed at the time of entry (possibly conditional on the entry context). For a fresh visit at time zero, define
\[
 a_{\mathrm{eff}}(t)=\int_0^t r(u(s))\,\dd s.
\]
The generators at different times commute, so the unnormalized surviving phase distribution and survival function are
\[
 z(t)=e^{a_{\mathrm{eff}}(t)T_0}b,\qquad
 S(t)=\one^\top e^{a_{\mathrm{eff}}(t)T_0}b.
\]
Writing $h_0(a)=-\frac{\dd}{\dd a}\log(\one^\top e^{aT_0}b)$ for the baseline hazard, the calendar-time hazard is $r(u(t))h_0(a_{\mathrm{eff}}(t))$. For a cohort already known to have survived to effective age $a_0$, the initial phase distribution is $e^{a_0T_0}b/(\one^\top e^{a_0T_0}b)$, and subsequent propagation adds $\int_0^t r(u(s))\,\dd s$ to $a_0$. Entry-context changes in $b$ require retaining the corresponding entry law for each visit. This identity explains why an effective-age semi-Markov model with entry-context tracking can reproduce the proportional generator-switching protocol (Section~\ref{sec:supp_intervention}).

For general contextual generators, proportionality need not hold. For example, two consecutive exposures of durations $t_1,t_2$ give the operators $e^{t_2T(u_2)}e^{t_1T(u_1)}$ and $e^{t_1T(u_1)}e^{t_2T(u_2)}$ in the two possible orders. If $[T(u_1),T(u_2)]\ne0$, the operators differ for sufficiently small positive durations, with leading difference proportional to $t_1t_2[T(u_2),T(u_1)]$. A scalar accumulated speed that is insensitive to exposure order cannot in general preserve both phase distributions. The discrepancy may affect subsequent survival and exit fluxes when the changed phase components are observable. This argument describes a representational distinction, not an impossibility result for arbitrary history-conditioned semi-Markov models. The controlled intervention experiment concerns the proportional-scaling setting.

\paragraph{Persistent heterogeneity and incoming-edge memory.}
Frailty-DRN retains a latent speed class $g$ across visits, with initial weights $\pi_g$ and scale multipliers $\gamma_g$. Survival updates the weights by $P(g\mid T>a)\propto\pi_g S_g(a)$. EdgeMemoryHyperDRN instead lifts transient blocks onto incoming-edge fibres $V\cup E$ with two-scale generators $T_f$ and conditional entry distributions $e^{aT_f}b_f/(\one^\top e^{aT_f}b_f)$.

In the Helpdesk and Sleep-EDF experiments, the incoming-edge architecture combines a fast exponential branch with a $K$-stage slow race from Proposition~\ref{prop:race}, modulated by rank-3 edge embeddings. We use $K=6$ and $K=4$, respectively.

\paragraph{Identifying cross-visit persistence.}
To isolate the information specific to cross-visit persistence, we compare two models that share the same single-visit law but differ in the dependence of their latent timing factors. Along a state trajectory $(X_r)$, consider $T_r=(1+\delta Z_r)V_r$ with $|\delta|<1$. Assume that the entire latent sign process $(Z_r)_r$ is independent of the joint process $((X_s)_s,(V_s)_s)$, whose law is held fixed as $\rho$ varies. The $(V_r)_r$ are conditionally independent given the full state trajectory $(X_s)_s$, with conditional means depending only on the current state, $\E[V_r\mid (X_s)_s]=m_{X_r}<\infty$. The latent sign process has transition matrix
\[
 P_\rho=\rho I+\frac{1-\rho}{2}\one\one^\top,
 \qquad \rho\in(0,1],
\]
with $Z_1\sim\mathrm{Unif}\{\pm1\}$. Denote the multi-visit laws for $\rho=0$ and $\rho>0$ by $p_0$ and $p_1$.

\begin{proposition}[Single-visit indistinguishability and return covariance]
\label{prop:memory}
Under $Z_1 \sim \mathrm{Unif}\{\pm 1\}$, independence of the entire process $(Z_r)_r$ from $((X_s)_s,(V_s)_s)$ with the latter joint law fixed across $\rho$, conditional independence of $(V_r)_r$ given $(X_s)_s$, and $\E[V_r\mid (X_s)_s]=m_{X_r}<\infty$, every single-visit sojourn law is invariant to $\rho$, whereas visits separated by $\ell \ge 1$ transitions satisfy
\begin{equation}
\label{eq:results_carry}
 \Cov(T_r,T_{r+\ell}\mid X_r=i,X_{r+\ell}=j)=\delta^2\rho^\ell m_i m_j.
\end{equation}
The minimum equal-prior average (and minimax lower bound) excess log loss over $\rho$-agnostic predictors is $\operatorname{JS}(p_0,p_1)$.
\end{proposition}

\begin{proof}
Stationarity of $(\tfrac{1}{2}, \tfrac{1}{2})$ under $P_\rho = \rho I + \frac{1-\rho}{2}\one\one^\top$ ($\rho \in [-1, 1]$) makes every single visit an equiprobable mixture of $(1 \mp \delta)V_r$ independent of $\rho$. For $\ell \ge 1$, independence of $(Z_r)_r$ from $((X_s)_s,(V_s)_s)$ with $\E[Z_r]=0$ and $\E[Z_r Z_{r+\ell}] = \rho^\ell$, together with conditional independence of $(V_r)$ given $(X_s)_s$ and $\E[V_r \mid (X_s)_s] = m_{X_r}$, gives by the tower property $\E[V_r \mid X_r{=}i, X_{r+\ell}{=}j] = m_i$, $\E[V_{r+\ell} \mid X_r{=}i, X_{r+\ell}{=}j] = m_j$, and $\E[V_r V_{r+\ell} \mid X_r{=}i, X_{r+\ell}{=}j] = \E[\E[V_r \mid (X_s)_s]\,\E[V_{r+\ell} \mid (X_s)_s] \mid X_r{=}i, X_{r+\ell}{=}j] = m_i m_j$. Hence $\E[T_r T_{r+\ell} \mid X_r{=}i, X_{r+\ell}{=}j] = (1 + \delta^2\rho^\ell)m_i m_j$, and subtracting $m_i m_j$ yields $\Cov(T_r, T_{r+\ell} \mid X_r{=}i, X_{r+\ell}{=}j) = \delta^2 \rho^\ell m_i m_j$. Expanding the equal-prior average excess log loss $\tfrac{1}{2}\KL(p_0 \| q) + \tfrac{1}{2}\KL(p_1 \| q) = \operatorname{JS}(p_0, p_1) + \KL(\tfrac{p_0+p_1}{2} \| q) \ge \operatorname{JS}(p_0, p_1)$ shows equality at $q = \frac{p_0 + p_1}{2}$, and $\min_q \max\{\KL(p_0 \| q), \KL(p_1 \| q)\} \ge \min_q \frac{1}{2}(\KL(p_0\|q) + \KL(p_1\|q)) = \operatorname{JS}(p_0, p_1)$.
\end{proof}

Section~\ref{sec:supp_physiology} tests the predictive information in repeated-visit durations.

\subsection{Interacting populations}
\label{sec:supp_mean_field}
\label{app:mean_field}

In interacting populations, transition rates depend on the observable composition $\bar p=Cx$\cite{pelissier2026mosaic}. The McKean--Vlasov model MeanFieldDRN uses $A(\bar p,t)=T(\bar p,t)+B(\bar p,t)J(\bar p,t)$ in $\dot x=A(\bar p,t)x$.

\begin{proposition}[Mean-field positivity and hydrodynamic convergence]
\label{prop:mean_field}
If $A(\bar{p}, t)$ is continuous in $t$, uniformly bounded, Metzler, column-sum zero, and locally Lipschitz in $\bar{p} \in \Delta^{V-1}$ uniformly on every compact $[0, H]$, then any $x(0) \in \Delta^{D_{\mathrm{st}}-1}$ yields a unique global solution $x(t) \in \Delta^{D_{\mathrm{st}}-1}$, $\bar{p}(t) \in \Delta^{V-1}$.

For $M_{\mathrm{ag}}$ agents with jump intensities $M_{\mathrm{ag}} A_{kj}(\hat{p}_{M_{\mathrm{ag}}}, t)\hat{x}_{M_{\mathrm{ag}}, j}$ ($k \ne j$) and $\|\hat{x}_{M_{\mathrm{ag}}}(0) - x(0)\|_1 = O_p(M_{\mathrm{ag}}^{-1/2})$, $\sup_{t \in [0, H]} \|\hat{p}_{M_{\mathrm{ag}}}(t) - \bar{p}(t)\|_1 = O_p(M_{\mathrm{ag}}^{-1/2})$\cite{kurtz1970,kurtz1971}.
\end{proposition}

\begin{proof}
Let $D_{\mathrm{st}} = \sum_i n_i$ and extend $F(x, t) := A(\Pi_{\Delta^{V-1}}(Cx), t)\,x$ to $\R^{D_{\mathrm{st}}}$ via Euclidean projection $\Pi_{\Delta^{V-1}}$ onto $\Delta^{V-1}$. Because $A(\bar{p}, t)$ is continuous in $t$, uniformly bounded, and Lipschitz in $\bar{p}$ uniformly on every compact $[0, H]$, and $\Pi_{\Delta^{V-1}}$ is $1$-Lipschitz, $F(x, t)$ is continuous in $t$ and locally Lipschitz in $x$ uniformly on bounded sets $\times [0, H]$, ensuring local existence and uniqueness by Picard--Lindel\"of. Along any boundary face $x_k = 0$ with $x \in \Delta^{D_{\mathrm{st}}-1}$, the Metzler property $A_{kj}(Cx, t) \ge 0$ ($j \ne k$) gives $F_k(x, t) = \sum_{j \ne k} A_{kj}(Cx, t)\,x_j \ge 0$ (Nagumo inward-pointing condition), while $\one^\top A(Cx, t) = 0$ gives $\frac{\dd}{\dd t}(\one^\top x) = 0$. Hence $\Delta^{D_{\mathrm{st}}-1}$ is positively invariant, excluding blow-up and yielding a unique global solution $x(t) \in \Delta^{D_{\mathrm{st}}-1}$ ($\bar{p}(t) = Cx(t) \in \Delta^{V-1}$) for all $t \ge 0$.

For $M_{\mathrm{ag}}$ exchangeable agents moving on $\{1, \dots, D_{\mathrm{st}}\}$ with empirical phase vector $\hat{x}_{M_{\mathrm{ag}}}(t)$, empirical node occupancy $\hat{p}_{M_{\mathrm{ag}}}(t) = C\hat{x}_{M_{\mathrm{ag}}}(t)$, and jump intensities $M_{\mathrm{ag}} A_{kj}(\hat{p}_{M_{\mathrm{ag}}}(t), t)\,\hat{x}_{M_{\mathrm{ag}}, j}(t)$, Dynkin's formula yields
\begin{equation*}
\hat{x}_{M_{\mathrm{ag}}}(t) - x(t) = \bigl(\hat{x}_{M_{\mathrm{ag}}}(0) - x(0)\bigr) + \int_0^t \bigl(F(\hat{x}_{M_{\mathrm{ag}}}(u), u) - F(x(u), u)\bigr)\,\dd u + \mathcal{M}_{M_{\mathrm{ag}}}(t),
\end{equation*}
where $\mathcal{M}_{M_{\mathrm{ag}}}$ is a zero-mean $\R^{D_{\mathrm{st}}}$-valued martingale. Letting $\|A\|_\infty := \sup_{\bar{p}, t} \max_j |A_{jj}(\bar{p}, t)|$ over $\Delta^{V-1} \times [0, H]$, the expected trace of its predictable quadratic variation obeys $\E[\|\mathcal{M}_{M_{\mathrm{ag}}}(H)\|_2^2] \le 2 H \|A\|_\infty / M_{\mathrm{ag}}$. By Doob's $L^2$ maximal inequality and $\|\cdot\|_1 \le \sqrt{D_{\mathrm{st}}}\|\cdot\|_2$, $\sup_{t \in [0, H]} \|\mathcal{M}_{M_{\mathrm{ag}}}(t)\|_1 = O_p(M_{\mathrm{ag}}^{-1/2})$. Applying Gr\"onwall's inequality with the Lipschitz constant $L_H$ of $F$ on $\Delta^{D_{\mathrm{st}}-1} \times [0, H]$ yields $\sup_{t \in [0, H]} \|\hat{x}_{M_{\mathrm{ag}}}(t) - x(t)\|_1 = O_p(M_{\mathrm{ag}}^{-1/2})$, and contracting by $C$ ($\|C\|_1 = 1$) gives $\sup_{t \in [0, H]} \|\hat{p}_{M_{\mathrm{ag}}}(t) - \bar{p}(t)\|_1 = O_p(M_{\mathrm{ag}}^{-1/2})$\cite{kurtz1970,kurtz1971}.
\end{proof}

Section~\ref{sec:supp_epidemic} examines finite-population epidemic dynamics.

\FloatBarrier
\section{Mathematical foundations of mechanistic learning}
\label{sec:supp_sensitivity}
\label{app:proofs_dim}

We characterize the modes removed by nominal predictive compression, their restoration under parameter perturbations and their implications for statistical inference.

\subsection{Predictive minimality and balanced hidden fluxes}
\label{sec:supp_predictive}
\label{app:balance}
\label{app:gcd}

For minimal clocks $(T_i,b_i,c_i^\top)$ with $c_i^\top b_i=1$, write the reduced survival transforms as $S_i(s)=N_i(s)/D_i(s)$ with coprime polynomials and monic $D_i$ of degree $n_i$. Let $P(s)$ denote the occupation transfer. The instantaneous observation kernel is $H=\bigoplus_i\ker c_i^\top$, $h=\dim H$. To characterize persistent invisibility, define
\[
 D_{\mathrm{exit}}=\diag_i d_i^\top,\qquad
 Z=\left.\diag_i(T_i+b_i d_i^\top)\right|_H,
 \qquad M_{\mathrm{fl}}=\left.(J-D_{\mathrm{exit}})\right|_H.
\]
Here $Z$ describes hidden within-node dynamics under local flux balance and $M_{\mathrm{fl}}$ maps a hidden state to its observable flux imbalance.

\begin{theorem}[Occupation minimality via balanced hidden fluxes]
\label{thm:balance}
For local clocks minimal as linear survival realizations, with $H$, $Z$ and $M_{\mathrm{fl}}$ defined above, the minimal linear dimension reproducing $C(sI - A)^{-1}B$ is $d_{\mathrm{occ}} = \sum_{i=1}^V n_i - \dim \bigcap_{q=0}^{h-1} \ker(M_{\mathrm{fl}} Z^q)$ ($\{0\}$ if $h{=}0$), equaling $\sum_{i=1}^V n_i$ whenever for every $\zeta \in \mathbb{C}$ the nodes $\{i : N_i(\zeta) = 0\}$ induce a directed acyclic subgraph (without self-loops) on $\{j \to i : d_{ji}^\top \ne 0\}$.
\end{theorem}

For irreducible duration-independent routing, the stationary routing direction gives an explicit dimension formula.

\begin{theorem}[Common survival-zero formula]
\label{thm:gcd}
Under the hypotheses of Theorem~\ref{thm:balance} and duration-independent irreducible column-stochastic routing $R$ ($R\pi = \pi$), invisible trajectories balance fluxes proportionally to $\pi$ and $d_{\mathrm{occ}} = \sum_{i=1}^V n_i - \deg\gcd(N_1, \dots, N_V)$, giving $Vn - (n - 1)$ for $V$ identical order-$n$ clocks.
\end{theorem}

\begin{proof}[Proof of Theorems~\ref{thm:balance} and~\ref{thm:gcd}]
\emph{Step 1 (Hidden-flux characterization).}
Recall $A = T + BJ$, $d_i^\top = -c_i^\top T_i$, $D_{\mathrm{exit}} = \diag_i d_i^\top$, and $c_i^\top b_i = 1$ (so $CB = I_V$ and $Z_i = T_i + b_i d_i^\top$ preserves $H_i = \ker c_i^\top$). Local controllability of $(T_i, b_i)$ makes $(A, B)$ globally reachable, so by Kalman's minimal realization theorem\cite{kalman1963}, $d_{\mathrm{occ}} = \sum_i n_i - \dim \mathcal{U}_{\mathrm{unobs}}$, where $\mathcal{U}_{\mathrm{unobs}}$ is the largest $A$-invariant subspace in $\ker C = H$. Any trajectory $x(t) = e^{tA}x(0) \in H$ satisfies $0 \equiv C\dot{x} = (J - D_{\mathrm{exit}})x = M_{\mathrm{fl}} x$, hence $Ax = Tx + BD_{\mathrm{exit}}x = Zx$; by Cayley--Hamilton on $H$, $\mathcal{U}_{\mathrm{unobs}} = \bigcap_{q=0}^{h-1} \ker(M_{\mathrm{fl}} Z^q)$.

\emph{Step 2 (Local observability and the graph criterion).}
By the matrix determinant lemma, $\det(sI - T_i - b_i d_i^\top) = \det(sI - T_i)(1 - d_i^\top(sI - T_i)^{-1}b_i) = s N_i(s)$; since $(T_i + b_i d_i^\top)^\top c_i = 0$, $\det(sI - Z_i|_{H_i}) = N_i(s)$. Moreover, $(d_i^\top|_{H_i}, Z_i|_{H_i})$ is observable by the PBH test: if $v_i \in H_i$ satisfies $Z_i v_i = \zeta v_i$ and $d_i^\top v_i = 0$, then $T_i v_i = \zeta v_i$ and $c_i^\top v_i = 0$, contradicting local observability of $(c_i^\top, T_i)$. Complexifying $\mathcal{U}_{\mathrm{unobs}} \otimes \mathbb{C}$, any non-zero eigenvector $v \in \mathcal{U}_{\mathrm{unobs}} \otimes \mathbb{C}$ with eigenvalue $\zeta \in \mathbb{C}$ satisfies $N_i(\zeta) = 0$ on its support $\operatorname{supp}(v) = \{i : v_i \ne 0\}$ and $d_i^\top v_i \ne 0$ for every $i \in \operatorname{supp}(v)$. If $\{i : N_i(\zeta) = 0\}$ induces a DAG (with no self-loops) on $\{j \to i : d_{ji}^\top \ne 0\}$, then $\operatorname{supp}(v)$ has a source node $i^*$ receiving zero incoming flux from $\operatorname{supp}(v)$, forcing $0 = (M_{\mathrm{fl}} v)_{i^*} = -d_{i^*}^\top v_{i^*}$, a contradiction; hence $\mathcal{U}_{\mathrm{unobs}} = \{0\}$.

\emph{Step 3 (Global dimension from common survival zeros).}
Under duration-independent irreducible column-stochastic routing $R$ ($R\pi = \pi$), the exit-flux map $\Phi_i: H_i \to \ker N_i(\partial_t)$, $y_i \mapsto d_i^\top e^{t Z_i} y_i$, is injective by observability of $(d_i^\top|_{H_i}, Z_i|_{H_i})$ and therefore an isomorphism because $\dim H_i = n_i - 1 = \deg N_i = \dim \ker N_i(\partial_t)$. Flux balance $(R - I)f(t) = 0$ holds if and only if $f_i(t) = g(t)\pi_i$ for a scalar solution $g \in \bigcap_{i=1}^V \ker N_i(\partial_t) = \ker \gcd(N_1, \dots, N_V)(\partial_t)$, whose dimension is $\deg\gcd(N_1, \dots, N_V)$.
\end{proof}

Table~\ref{tab:app_proof_audit} gives exact occupation orders for heterogeneous common-zero clocks and counterexamples outside the theorem hypotheses.

\begin{table}[!htbp]
\centering
\caption{\textbf{Occupation dimensions from exact Hankel ranks.} Rational Markov-parameter Hankel matrices give the nominal dimensions in heterogeneous common-zero networks and examples outside the theorem hypotheses.}
\label{tab:app_proof_audit}
\drntable{\input{tables/tab_a1_proof_audit.tex}}
\end{table}

\subsection{Sensitivity-preserving minimality}
\label{sec:supp_sensitivity_dimension}
\label{app:poles}

\begin{theorem}[Multiplicity-sharp sensitivity dimension]
\label{thm:poles}
Under Theorem~\ref{thm:gcd} (fixed $R$, $V \ge 2$, minimal clocks $S_i = N_i/D_i$, $S_i(0) > 0$, $G = \gcd(N_1, \dots, N_V)$), let $Y(s,\theta) = P(s,\theta)\pi$ and $M(s) = I - R(I - s\diag_i S_i(s))$. At every root $\zeta$ of $G$ of multiplicity $m_\zeta \ge 1$, write $S_i(s) = (s - \zeta)^{m_\zeta}\hat{S}_i(s)$ with non-resonance $\alpha(\zeta) := \sum_k \pi_k \hat{S}_k(\zeta) \ne 0$ (automatic at symmetry) and $w_\zeta := \diag_k(\hat{S}_k(\zeta))\pi / \alpha(\zeta)$.

Then $P(s, 0)$ is analytic at $\zeta$, whereas feasible node-$j$ entry-weight shape perturbations (two-sided interior or one-sided boundary rays) $\dot{S}_j = q_j/D_j$ ($q_j(\zeta) \ne 0$) yield $\partial_\theta Y(s,0) = (I - sP(s,0)R)\dot{S}_j(M^{-1}\pi)_j e_j$, restoring an order-$m_\zeta$ pole with principal coefficient $\frac{\pi_j q_j(\zeta)}{\zeta D_j(\zeta)\alpha(\zeta)}(e_j - w_\zeta) \ne 0$ for at least $V - 1$ nodes $j$ (at symmetry, log-rate scaling also restores a simple pole with residue $-m_\zeta \pi_j(e_j - \pi)$).

Any $C^1$ (right-$C^1$ on boundary rays) linear realization matching $P(s, 0)$ and the single-node shape sensitivities across two distinct nodes, with feasible directions chosen so $q_j(\zeta)\ne0$ at every root for each of those nodes, requires full dimension $d_{\mathrm{sens}} = \sum_{i=1}^V n_i$.
\end{theorem}

\begin{proof}
\emph{Step 1 (Local transfer structure at a common survival zero).}
Let $\mathbf{S}(s) = \diag_i S_i(s)$, $\Pi = \pi\one^\top$, $Q = I - \Pi$, and $M(s) = I - R(I - s\mathbf{S}(s))$, so $P(s, 0) = \mathbf{S}(s)M(s)^{-1}$ and $Y(s, 0) = P(s, 0)\pi$. If $\deg G = 0$, Theorem~\ref{thm:gcd} already yields $d_{\mathrm{sens}} \ge d_{\mathrm{occ}} = \sum_{i=1}^V n_i$. Otherwise let $\zeta \in \mathbb{C}$ be any root of $G = \gcd(N_1, \dots, N_V)$ of multiplicity $m_\zeta \ge 1$. Because $S_i(0) > 0$, we have $\zeta \ne 0$, $D_i(\zeta) \ne 0$ (by coprimality), and $n_i = 1 + \deg N_i \ge m_\zeta + 1 \ge 2$ for every $i$. Factor $\mathbf{S}(s) = (s - \zeta)^{m_\zeta}\hat{\mathbf{S}}(s)$ with $\hat{\mathbf{S}}(s) = \diag_i \hat{S}_i(s)$ analytic at $\zeta$, and decompose $\mathbb{C}^V = \operatorname{im}\Pi \oplus \ker\one^\top$ by writing $x = \gamma\pi + v$ ($\gamma = \one^\top x$, $v = Qx \in \ker\one^\top$). Using $\one^\top R = \one^\top$ and $R\pi = \pi$, the block equations for $M(s)x = y$ read
\begin{align*}
\one^\top M(s)x &= s(s - \zeta)^{m_\zeta}\bigl[\alpha(s)\gamma + \one^\top \hat{\mathbf{S}}(s)v\bigr] = \one^\top y, \\
Q M(s)x &= \bigl[Q(I - R) + s(s - \zeta)^{m_\zeta} Q R \hat{\mathbf{S}}(s)\bigr]v + \gamma\,s(s - \zeta)^{m_\zeta} Q R \hat{\mathbf{S}}(s)\pi = Q y,
\end{align*}
where $\alpha(s) = \sum_{k=1}^V \pi_k \hat{S}_k(s)$. By irreducibility of $R$, $1 \notin \operatorname{spec}(R|_{\ker\one^\top})$, so $Q M(\zeta)|_{\ker\one^\top} = (I - R)|_{\ker\one^\top}$ is invertible and $K(s) := (Q M(s)|_{\ker\one^\top})^{-1}Q$ is analytic at $\zeta$. Solving the second block for $v = K(s)Q y - \gamma\,s(s-\zeta)^{m_\zeta} K(s) Q R \hat{\mathbf{S}}(s)\pi$ and eliminating $v$ from the first gives the scalar Schur complement $\tilde{\alpha}(s) := \alpha(s) - s(s-\zeta)^{m_\zeta}\one^\top \hat{\mathbf{S}}(s) K(s) Q R \hat{\mathbf{S}}(s)\pi = \alpha(s) + O((s-\zeta)^{m_\zeta})$. Whenever $\alpha(\zeta) \ne 0$ (automatic at clock symmetry $S_i = S$, where $\hat{S}(\zeta) \ne 0$ and $\sum_k \pi_k = 1$), $\tilde{\alpha}(\zeta) = \alpha(\zeta) \ne 0$, and the $s(s-\zeta)^{m_\zeta}$ factor in $v$ cancels the pole of $\gamma$ identically, yielding
\begin{equation}
\label{eq:app_schur_inv}
M(s)^{-1} = \frac{1}{s(s-\zeta)^{m_\zeta}\tilde{\alpha}(s)}\Pi + W(s), \qquad
P(s, 0) = \frac{\hat{\mathbf{S}}(s)\Pi}{s\tilde{\alpha}(s)} + (s-\zeta)^{m_\zeta}\hat{\mathbf{S}}(s)W(s),
\end{equation}
with $W(s)$ analytic at $\zeta$. Hence $P(s, 0)$ is analytic at $\zeta$ with $P(\zeta, 0) = \zeta^{-1} w_\zeta \one^\top$, where $w_\zeta := \hat{\mathbf{S}}(\zeta)\pi / \alpha(\zeta)$ satisfies $\one^\top w_\zeta = 1$.

\emph{Step 2 (Restoration of canceled poles).}
Now differentiate $Y(s, \theta) = \mathbf{S}(s, \theta) M(s, \theta)^{-1}\pi$ with respect to a local perturbation $\dot{S}_j(s)$ on node $j$ at $\theta = 0$. Since $\dot{M} = s R \dot{\mathbf{S}}$,
\begin{equation}
\label{eq:app_gen_deriv}
\partial_\theta Y(s, 0) = \bigl(I - s P(s, 0) R\bigr)\,\dot{S}_j(s)\,\bigl(M(s)^{-1}\pi\bigr)_j e_j.
\end{equation}
At $s = \zeta$, $\one^\top R = \one^\top$ gives $(I - \zeta P(\zeta, 0)R)e_j = (I - w_\zeta \one^\top)e_j = e_j - w_\zeta$, while~\eqref{eq:app_schur_inv} gives $(M(s)^{-1}\pi)_j = \pi_j / (s(s-\zeta)^{m_\zeta}\tilde{\alpha}(s)) + O(1)$. 

Because $V \ge 2$, the single vector $w_\zeta$ can coincide with at most one standard basis vector, leaving $e_j - w_\zeta \ne 0$ for at least $V - 1 \ge 1$ nodes $j$ (at symmetry $S_i = S$, $w_\zeta = \pi > 0$, so $e_j \ne w_\zeta$ for all $j$, $M(s)^{-1} = (I - (1 - sS)R)^{-1}$ reduces~\eqref{eq:app_gen_deriv} to $\frac{\pi_j \dot{S}_j}{sS}M^{-1}(I - R)e_j$, and log-rate scaling $\dot{S}_j = -S - sS'$ restores a simple pole with residue $-m_\zeta \pi_j(e_j - \pi) \ne 0$). 

\emph{Step 3 (Feasible shape directions).}
For any local entry-weight (shape) perturbation $b_j(\theta) = b_j + \theta\dot{b}_j$ ($\dot{b}_j \in \ker c_j^\top$; interior weights admit two-sided $C^1$ paths while boundary points $b_j \in \partial\Delta^{n_j-1}$ admit one-sided $C^1([0, \epsilon))$ feasible rays in $\ker c_j^\top$ to which the same right-derivative Kalman argument applies), $\dot{S}_j(s) = c_j^\top(sI - T_j)^{-1}\dot{b}_j = q_j(s)/D_j(s)$ for a polynomial $q_j$. 

Because $(c_j^\top, T_j)$ is observable, $n_j \ge 2$, and $\zeta \notin \operatorname{spec}(T_j)$, $c_j^\top(\zeta I - T_j)^{-1} \not\propto c_j^\top$ over $\mathbb{C}$ (proportionality would collapse observability rank to $1 < n_j$); since $c_j$ is real, the functional $\dot{b}_j \mapsto c_j^\top(\zeta I - T_j)^{-1}\dot{b}_j$ cannot vanish identically on $\ker_{\R} c_j^\top$, and because the feasible tangent cone $K(b_j) = \{\dot{b} \in \ker\one^\top : \dot{b}_k \ge 0 \text{ when } b_{j,k} = 0\}$ has non-empty interior in $\ker\one^\top$ even at boundary points $b_j \in \partial\Delta^{n_j-1}$, finite union avoidance yields a feasible real ray $\dot{b}_j \in K(b_j)$ with $q_j(\zeta) \ne 0$ simultaneously at every root $\zeta$ of $G$. 

Substituting into~\eqref{eq:app_gen_deriv} restores a pole of exact order $m_\zeta$ with principal coefficient $\lim_{s \to \zeta} (s - \zeta)^{m_\zeta}\partial_\theta Y(s, 0) = \frac{\pi_j q_j(\zeta)}{\zeta D_j(\zeta)\alpha(\zeta)}(e_j - w_\zeta)$, non-zero whenever $e_j\ne w_\zeta$.

\emph{Step 4 (Realization dimension lower bound).}
Finally, let $(A(\theta), B(\theta), C(\theta))$ be any $C^1$ linear realization matching the full $V \times V$ nominal transfer $P(s, 0) = C_0(sI - A_0)^{-1}B_0$ and single-node shape sensitivities $\partial_{\theta_j} Y(s, 0)$ ($j \in \{1, \dots, V\}$; any two distinct nodes suffice). Place the fixed nominal realization $(A_0, B_0, C_0)$ in Kalman canonical form over subspaces $(1{=}c\bar{o},\, 2{=}co,\, 3{=}\bar{c}\bar{o},\, 4{=}\bar{c}o)$:
\begin{equation*}
A_0 = \begin{pmatrix} A_{11} & A_{12} & A_{13} & A_{14} \\ 0 & A_{22} & 0 & A_{24} \\ 0 & 0 & A_{33} & A_{34} \\ 0 & 0 & 0 & A_{44} \end{pmatrix}, \quad
B_0 = \begin{pmatrix} B_1 \\ B_2 \\ 0 \\ 0 \end{pmatrix}, \quad
C_0 = \begin{pmatrix} 0 & C_2 & 0 & C_4 \end{pmatrix},
\end{equation*}
where $(A_{22}, B_2, C_2)$ is a minimal realization of $P(s, 0)$, so $\dim(A_{22}) = d_{\mathrm{occ}} = \sum_{i=1}^V n_i - \deg G$ by Theorem~\ref{thm:gcd} and $\zeta \notin \operatorname{spec}(A_{22})$ for every root $\zeta$ of $G$ (since $P(s, 0)$ is analytic at $\zeta$). Exploiting the block-zero structure of $A_0$ gives explicitly
\begin{align*}
(sI - A_0)^{-1}B_0 &= \bigl[(sI - A_{11})^{-1}\bigl(B_1 + A_{12}(sI - A_{22})^{-1}B_2\bigr);\; (sI - A_{22})^{-1}B_2;\; 0;\; 0\bigr], \\
C_0(sI - A_0)^{-1} &= \bigl[0,\; C_2(sI - A_{22})^{-1},\; 0,\; \bigl(C_4 + C_2(sI - A_{22})^{-1}A_{24}\bigr)(sI - A_{44})^{-1}\bigr].
\end{align*}
Since $(sI - A_{22})^{-1}$ is analytic at $\zeta$, $(sI - A_0)^{-1}B_0$ has pole order at $\zeta$ at most $\mu_1(\zeta)$ (algebraic multiplicity of $\zeta$ in $A_{11}$) and $C_0(sI - A_0)^{-1}$ has pole order at $\zeta$ at most $\mu_4(\zeta)$ (algebraic multiplicity in $A_{44}$). Even when $\dot{A}_0$ couples arbitrary blocks, every term in $\partial_{\theta_j} Y(s, 0) = \dot{C}_0(sI - A_0)^{-1}B_0\pi + C_0(sI - A_0)^{-1}\dot{B}_0\pi + C_0(sI - A_0)^{-1}\dot{A}_0(sI - A_0)^{-1}B_0\pi$ has pole order at $\zeta$ at most $\mu_1(\zeta) + \mu_4(\zeta)$. 

Choosing $j(\zeta)$ with $e_{j(\zeta)} \ne w_\zeta$ matches a pole of exact order $m_\zeta$ and thus forces $\mu_1(\zeta) + \mu_4(\zeta) \ge m_\zeta$ for every distinct root $\zeta$ of $G$. Summing over all distinct roots yields $\dim(A_0) \ge \dim(A_{22}) + \sum_\zeta (\mu_1(\zeta) + \mu_4(\zeta)) \ge \bigl(\sum_{i=1}^V n_i - \deg G\bigr) + \deg G = \sum_{i=1}^V n_i$, attained identically by the physical $\sum_{i=1}^V n_i$-state network.
\end{proof}

At symmetry, log-rate perturbations restore simple poles; entry-weight perturbations recover the shared multiplicities under the theorem hypotheses.

\subsection{Persistence near cancellation and state-space pruning}
\label{sec:supp_near_cancellation}
\label{app:bt_distortion}

Near cancellation, a small predictive error need not control the derivatives used for inference. We examine balanced truncation\cite{glover1984}, separating stationary and stable transient transfers and comparing rebalanced and frozen projections through analyticity of the retained Riesz projection\cite{kato1995}.

\begin{theorem}[Quantitative $\delta$-near-cancellation and balanced-truncation gradient distortion]
\label{thm:bt_distortion}
Let $(A(\theta), B(\theta), C)$ be a real-analytic irreducible Metzler renewal family ($D_{\mathrm{st}} = \sum_i n_i$, constant $C$) passing through a Theorem~\ref{thm:poles} point $\theta_0$ ($\deg G \ge 1$, root $\zeta$ with $\operatorname{Re}\zeta < 0$, $d_{\mathrm{occ}} = D_{\mathrm{st}} - \deg G$, fixed routing stationary $\pi$).

Let $\pi_{\mathrm{occ}}(\theta) := C\pi_{\mathrm{full}}(\theta)$ denote the node stationary occupancy, $\widetilde{P}(s, \theta) := P(s, \theta) - s^{-1}\pi_{\mathrm{occ}}(\theta)\one_V^\top \in RH_\infty$ (exact degree $r := d_{\mathrm{occ}} - 1$ at $\theta_0$), $\widetilde{Y} = \widetilde{P}\pi$, and $\widetilde{P}_{\mathrm{BT}}(s, \theta)$ its order-$r$ balanced truncation (re-balanced at $\theta$ or frozen at $\theta(\delta)$).

Along any smooth path $\theta(\delta) = \theta_0 + \delta u$ ($\|u\|{=}1$) and any local node-$j$ perturbation $\theta_j$ restoring a non-zero pole at $\zeta$ under Theorem~\ref{thm:poles} (a feasible shape direction with $q_j(\zeta)\ne0$ and $e_j\ne w_\zeta$, or log-rate scaling at symmetry), there exist $\delta_0, L_P > 0$ and Hilbert floor $\kappa_j := \operatorname{dist}_{L^2(0,\infty)}(\partial_{\theta_j}\widetilde{Y}(\cdot, \theta_0), \mathcal{V}_0) > 0$ (for at least $V - 1$ nodes $j$, where $\mathcal{V}_0$ is spanned by the observable poles of $\widetilde{P}(\cdot, \theta_0)$ up to doubled multiplicity) such that for $0 < \delta < \delta_0$:
\begin{equation}
\label{eq:bt_distortion}
\begin{aligned}
\bigl\|\widetilde{P}(\cdot, \theta(\delta)) - \widetilde{P}_{\mathrm{BT}}(\cdot, \theta(\delta))\bigr\|_{H_\infty} &\le 2(D_{\mathrm{st}} - d_{\mathrm{occ}}) L_P\,\delta, \\
\bigl\|\partial_{\theta_j}\widetilde{Y}(\cdot, \theta(\delta)) - \partial_{\theta_j}\widetilde{Y}_{\mathrm{BT}}(\cdot, \theta(\delta))\bigr\|_{L^2(0,\infty)} &\ge \kappa_j - O(\delta),
\end{aligned}
\end{equation}
so whenever $u$ leaves the cancellation locus ($\widetilde{P} \ne \widetilde{P}_{\mathrm{BT}}$), the distortion ratio $\|\partial_{\theta_j}(\widetilde{Y} - \widetilde{Y}_{\mathrm{BT}})\|_{L^2} / \|\widetilde{P} - \widetilde{P}_{\mathrm{BT}}\|_{H_\infty}$ (and the scale-invariant $L^2/L^2$ ratio) diverges as $\Omega(\delta^{-1}) \to \infty$ as $\delta \to 0^+$ (for any $C^1$ order-$r$ family matching $\widetilde{P}(\cdot,\theta_0)$ with converging poles, the floor holds as $\kappa_j - o(1)$, or $\kappa_j - O(\delta)$ if $C^2$).
\end{theorem}

\begin{proof}[Proof of Theorem~\ref{thm:bt_distortion}]
Let $D_{\mathrm{st}} = \sum_{i=1}^V n_i$, $r := d_{\mathrm{occ}} - 1 = D_{\mathrm{st}} - \deg G - 1$, and fix a $\theta$-independent orthonormal basis $Q \in \R^{D_{\mathrm{st}} \times (D_{\mathrm{st}} - 1)}$ of $\ker\one^\top$. Because $A(\theta)$ is irreducible Metzler with $\one^\top A(\theta) = 0$ and unique simple stationary eigenvector $\pi_{\mathrm{full}}(\theta)$ ($\one^\top \pi_{\mathrm{full}}(\theta) = 1$) yielding the continuous-time node stationary occupancy $\pi_{\mathrm{occ}}(\theta) := C\pi_{\mathrm{full}}(\theta)$ (with constant $C$), the transient subsystem
\begin{equation*}
A_{\mathrm{tr}}(\theta) := Q^\top A(\theta) Q, \qquad
B_{\mathrm{tr}}(\theta) := Q^\top\bigl(B(\theta) - \pi_{\mathrm{full}}(\theta)\one_V^\top\bigr), \qquad
C_{\mathrm{tr}} := C Q
\end{equation*}
is real-analytic in $\theta$ and Hurwitz-stable ($\max\operatorname{Re}\operatorname{spec}(A_{\mathrm{tr}}(\theta)) \le -\gamma < 0$) on a ball $\|\theta - \theta_0\| < \delta_1$, realizing $\widetilde{P}(s, \theta) := P(s, \theta) - s^{-1}\pi_{\mathrm{occ}}(\theta)\one_V^\top = C_{\mathrm{tr}}(sI - A_{\mathrm{tr}}(\theta))^{-1}B_{\mathrm{tr}}(\theta) \in RH_\infty$.

\emph{Step 1 (Hankel tail and $O(\delta)$ forward error).}
Since $\widetilde{P}(\cdot, \theta)$ is real-analytic into $RH_\infty$, there exists $L_P > 0$ with $\|\widetilde{P}(\cdot, \theta(\delta)) - \widetilde{P}(\cdot, \theta_0)\|_{H_\infty} \le L_P \delta$ for $0 < \delta < \delta_1$. Because $\widetilde{P}(\cdot, \theta_0)$ has exact McMillan degree $r$ (Theorem~\ref{thm:gcd}), its Hankel operator $\mathcal{H}_{\widetilde{P}(\theta_0)}$ has rank $r$, so $\sigma_k(\mathcal{H}_{\widetilde{P}(\theta_0)}) = 0$ for all $k > r$. By Weyl's singular-value inequality and $\|\mathcal{H}_F\|_{\mathrm{op}} \le \|F\|_{H_\infty}$, every truncated Hankel singular value obeys $\sigma_k(\mathcal{H}_{\widetilde{P}(\theta(\delta))}) \le \|\widetilde{P}(\cdot, \theta(\delta)) - \widetilde{P}(\cdot, \theta_0)\|_{H_\infty} \le L_P \delta$ ($k > r$). Glover's balanced-truncation bound\cite{glover1984} therefore gives
\begin{equation*}
\bigl\|\widetilde{P}(\cdot, \theta(\delta)) - \widetilde{P}_{\mathrm{BT}}(\cdot, \theta(\delta))\bigr\|_{H_\infty} \le 2 \sum_{k=r+1}^{D_{\mathrm{st}}-1} \sigma_k\bigl(\mathcal{H}_{\widetilde{P}(\theta(\delta))}\bigr) \le 2(D_{\mathrm{st}} - d_{\mathrm{occ}}) L_P\,\delta.
\end{equation*}

\emph{Step 2 (Kato Riesz-projection analyticity of balanced truncation).}
On $\|\theta - \theta_0\| < \delta_1$, the Hurwitz Lyapunov equations $A_{\mathrm{tr}} W_c + W_c A_{\mathrm{tr}}^\top = -B_{\mathrm{tr}} B_{\mathrm{tr}}^\top$ and $A_{\mathrm{tr}}^\top W_o + W_o A_{\mathrm{tr}} = -C_{\mathrm{tr}}^\top C_{\mathrm{tr}}$ have unique real-analytic solutions $W_c(\theta), W_o(\theta) \succeq 0$. The eigenvalues of $M(\theta) := W_c(\theta) W_o(\theta)$ are the squared Hankel singular values; the largest $r$ satisfy $\sigma_1(\theta)^2 \ge \dots \ge \sigma_r(\theta)^2 > 0$ near $\theta_0$, while at $\theta_0$ the remaining $D_{\mathrm{st}} - d_{\mathrm{occ}}$ eigenvalues vanish (possibly with Jordan blocks at $0$). Because the top-$r$ spectral block is isolated from $0$ by the strict gap $\Delta_H := \sigma_r(\theta_0)^2 > 0$, choosing a positively oriented contour $\Gamma_+ \subset \mathbb{C}$ enclosing $\{\sigma_1(\theta_0)^2, \dots, \sigma_r(\theta_0)^2\}$ and excluding $0$ defines the rank-$r$ Riesz spectral projection
\begin{equation*}
\Pi_{\mathrm{BT}}(\theta) := \frac{1}{2\pi i}\oint_{\Gamma_+} \bigl(zI - M(\theta)\bigr)^{-1}\,\dd z,
\end{equation*}
which is real-analytic on $\|\theta - \theta_0\| < \delta_0 \le \delta_1$ even if individual singular values cross\cite{kato1995}. For any square-root balanced truncation $L_o^\top L_c = U\Sigma V^\top$ ($W_c = L_c L_c^\top, W_o = L_o L_o^\top$) retaining $\Sigma_1 = \diag(\sigma_1, \dots, \sigma_r)$, the factors $V_1 = L_c V_{\cdot,1:r}\Sigma_1^{-1/2}$ and $W_1^\top = \Sigma_1^{-1/2}U_{\cdot,1:r}^\top L_o^\top$ satisfy $W_1^\top V_1 = I_r$, $\rank(V_1 W_1^\top) = r$, and $M(V_1 W_1^\top) = V_1 \Sigma_1^2 W_1^\top = (V_1 W_1^\top)M$; uniqueness of the Riesz projection implies $V_1(\theta)W_1(\theta)^\top \equiv \Pi_{\mathrm{BT}}(\theta)$. 

Fixing any biorthogonal basis $(V_0, W_0^\top)$ of $\Pi_{\mathrm{BT}}(\theta_0)$ ($W_0^\top V_0 = I_r$), the local frame $\tilde{V}(\theta) := \Pi_{\mathrm{BT}}(\theta)V_0$ and $\tilde{W}(\theta)^\top := (W_0^\top \Pi_{\mathrm{BT}}(\theta) V_0)^{-1} W_0^\top \Pi_{\mathrm{BT}}(\theta)$ is real-analytic on $\|\theta - \theta_0\| < \delta_0$ and differs from $(V_1(\theta), W_1(\theta)^\top)$ solely by a gauge $G(\theta) \in GL(r)$ that cancels identically from
\begin{equation*}
\widetilde{P}_{\mathrm{BT}}(s, \theta) = C_{\mathrm{tr}}\tilde{V}(\theta)\bigl(sI - \tilde{W}(\theta)^\top A_{\mathrm{tr}}(\theta)\tilde{V}(\theta)\bigr)^{-1}\tilde{W}(\theta)^\top B_{\mathrm{tr}}(\theta).
\end{equation*}
Hence $\widetilde{P}_{\mathrm{BT}}(s, \theta)$ is real-analytic in $\theta$ on $\|\theta - \theta_0\| < \delta_0$, and at $\theta_0$ its state matrix $A_r(\theta_0) = W_0^\top A_{\mathrm{tr}}(\theta_0)V_0$ is a minimal order-$r$ realization of $\widetilde{P}(s, \theta_0)$, whose spectrum $\{\mu_\ell\}$ (algebraic multiplicities $\nu_\ell$) excludes every canceled root $\zeta$ of $G$ by Theorem~\ref{thm:poles}.

\emph{Step 3 ($\Omega(1)$ sensitivity floor and $\Omega(\delta^{-1})$ blow-up).}
Let $\pi$ denote the fixed routing-stationary vector ($R\pi = \pi$, $\one_V^\top \pi = 1$) from Theorem~\ref{thm:poles}, and set $\widetilde{Y}(s, \theta) := \widetilde{P}(s, \theta)\pi = Y(s, \theta) - s^{-1}\pi_{\mathrm{occ}}(\theta)$ and $\widetilde{Y}_{\mathrm{BT}}(s, \theta) := \widetilde{P}_{\mathrm{BT}}(s, \theta)\pi$. Differentiating re-balanced $\widetilde{Y}_{\mathrm{BT}}(s, \theta)$ at $\theta_0$ (with $\dot{\tilde{V}}, \dot{\tilde{W}}^\top$) yields a rational function in $H_2(\mathbb{C}_+)^V$ whose poles lie strictly in $\{\mu_\ell\}$ with multiplicities at most $2\nu_\ell$, hence in the finite-dimensional closed subspace $\mathcal{V}_0 := \mathrm{span}\{e_v (s - \mu_\ell)^{-q} : 1 \le v \le V,\; \mu_\ell \in \operatorname{spec}(A_r(\theta_0)),\; 1 \le q \le 2\nu_\ell\} \subset H_2(\mathbb{C}_+)^V$. For frozen balanced truncation, define the two-argument transfer
\begin{equation*}
F_{\mathrm{fz}}(s, \theta, \theta_*) := C_{\mathrm{tr}}\tilde{V}(\theta_*)\bigl(sI - \tilde{W}(\theta_*)^\top A_{\mathrm{tr}}(\theta)\tilde{V}(\theta_*)\bigr)^{-1}\tilde{W}(\theta_*)^\top B_{\mathrm{tr}}(\theta).
\end{equation*}
Because $\tilde{W}(\theta_0)^\top A_{\mathrm{tr}}(\theta_0)\tilde{V}(\theta_0) = A_r(\theta_0)$ is Hurwitz, the map $(\theta, \theta_*) \mapsto \partial_{\theta_j} F_{\mathrm{fz}}(\cdot, \theta, \theta_*)\pi$ is real-analytic into $H_2(\mathbb{C}_+)^V$ on a neighborhood of $(\theta_0, \theta_0)$ with $\partial_{\theta_j} F_{\mathrm{fz}}(\cdot, \theta_0, \theta_0)\pi \in \mathcal{V}_0$; evaluating along $\theta = \theta_* = \theta(\delta)$ therefore satisfies $\|\partial_{\theta_j}\widetilde{Y}_{\mathrm{BT}}^{\mathrm{fz}}(\cdot, \theta(\delta)) - \partial_{\theta_j}F_{\mathrm{fz}}(\cdot, \theta_0, \theta_0)\pi\|_{L^2(0,\infty)} = O(\delta)$. 

Conversely, for a local node-$j$ perturbation restoring a non-zero pole as specified in the theorem, since $\widetilde{Y}(s, \theta) = Y(s, \theta) - s^{-1}\pi_{\mathrm{occ}}(\theta)$ and $\zeta \ne 0$, $\partial_{\theta_j}\widetilde{Y}(s, \theta_0)$ retains a nonzero pole at $\zeta \notin \{\mu_\ell\}$ for at least $V - 1$ nodes $j$: an order-$m_\zeta$ pole for a shape perturbation with $q_j(\zeta) \ne 0$, and a simple pole (order~$1$, with residue $-m_\zeta \pi_j (e_j - \pi) \ne 0$) for log-rate scaling at symmetry even when $m_\zeta > 1$. In either case, $\partial_{\theta_j}\widetilde{Y}(\cdot, \theta_0) \notin \mathcal{V}_0$. By Parseval's identity between $L^2(0, \infty)$ and $H_2(\mathbb{C}_+)$,
\begin{equation*}
\kappa_j := \operatorname{dist}_{L^2(0, \infty)}\!\bigl(\partial_{\theta_j}\widetilde{Y}(\cdot, \theta_0),\, \mathcal{V}_0\bigr) = \frac{1}{\sqrt{2\pi}}\operatorname{dist}_{H_2(\mathbb{C}_+)}\!\bigl(\partial_{\theta_j}\widetilde{Y}(\cdot, \theta_0),\, \mathcal{V}_0\bigr) > 0.
\end{equation*}
By real-analyticity of both $\partial_{\theta_j}\widetilde{Y}$ and $\partial_{\theta_j}\widetilde{Y}_{\mathrm{BT}}$ into $L^2(0, \infty)$ on $\|\theta - \theta_0\| < \delta_0$, we obtain $\|\partial_{\theta_j}\widetilde{Y}(\cdot, \theta(\delta)) - \partial_{\theta_j}\widetilde{Y}_{\mathrm{BT}}(\cdot, \theta(\delta))\|_{L^2(0,\infty)} \ge \kappa_j - O(\delta) \ge \kappa_j / 2$ for sufficiently small $\delta > 0$ (identically for frozen balanced truncation). Whenever the path direction $u$ leaves the exact cancellation locus so that $\widetilde{P}(\cdot, \theta(\delta)) \ne \widetilde{P}_{\mathrm{BT}}(\cdot, \theta(\delta))$, dividing by Step~1's $2(D_{\mathrm{st}} - d_{\mathrm{occ}})L_P\delta$ bound yields the $\Omega(\delta^{-1})$ distortion ratio (and because the uniform Hurwitz stability margin gives $\|\widetilde{P}(\cdot,\theta(\delta)) - \widetilde{P}_{\mathrm{BT}}(\cdot,\theta(\delta))\|_{L^2(0,\infty)} = O(\delta)$ as well, the scale-invariant $L^2/L^2$ ratio likewise diverges as $\Omega(\delta^{-1})$). 

Finally, for any $C^1$ order-$r$ reduced family $\widetilde{P}_r(\cdot, \theta)$ matching $\widetilde{P}(\cdot, \theta_0)$ at $\theta_0$ whose poles converge to $\{\mu_\ell\}$ as $\delta \to 0^+$, its derivative at $\theta_0$ lies in $\mathcal{V}_0$, giving the lower bound $\kappa_j - o(1)$ (and $\kappa_j - O(\delta)$ if $\widetilde{P}_r$ is $C^2$).
\end{proof}

In diagonal state-space models, a mode with zero nominal residue can likewise contribute a non-zero residue derivative. At a shared pole, the aggregate derivative is decisive.

\begin{corollary}[Modal pruning obstruction in differentiable LTI/SSM blocks]
\label{cor:ssm_pruning}
Let $H(s,\theta)=\sum_{k=1}^N r_k(\theta)/(s-\lambda_k(\theta))\in RH_\infty$ be a real-analytic Hurwitz diagonal state-space block, with residues $r_k=c_k b_k$ (for example, a conjugate-paired diagonal S4D block). Assume that at $\theta_0$ the discarded set $\mathcal K_0$ has $m\ge1$ modes with $r_k(\theta_0)=0$ for all $k\in\mathcal K_0$. The retained transfer has McMillan degree $r=N-m$ and is minimal at $\theta_0$. Suppose there is a discarded pole $\zeta$, absent from the retained poles at $\theta_0$, and a parameter coordinate $\theta_p$ for which the \emph{aggregate residue derivative}
\begin{equation}
\label{eq:ssm_aggregate_residue}
D_{\zeta,p}:=\sum_{\substack{k\in\mathcal K_0\\\lambda_k(\theta_0)=\zeta}}
\partial_{\theta_p}r_k(\theta_0)\ne0.
\end{equation}
A distinct discarded pole with non-zero residue derivative is a sufficient special case. For real systems, discard conjugate pairs together. Along a smooth path $\theta(\delta)=\theta_0+\delta u$ with $\|u\|=1$, let $H_{\mathrm{pr}}$ be the transfer retaining the complementary modes (or a locally fixed pruning rule selecting that set). Then
\[
\|H-H_{\mathrm{pr}}\|_{H_\infty}=O(\delta),\qquad
\|\partial_{\theta_p}(H-H_{\mathrm{pr}})\|_{L^2(0,\infty)}\ge\kappa_p-O(\delta),\quad \kappa_p>0,
\]
where the second norm is in the time domain. The same bounds hold for order-$r$ balanced truncation of an analytic stable realization, frozen at the evaluation point or rebalanced, using the positive nominal Hankel singular-value gap. More generally the sensitivity floor at $\theta_0$ holds for any $C^1$ order-$r$ realization reproducing the nominal transfer, and persists as $\kappa_p-o(1)$ along the path when the realization and its derivatives are continuous and stable there. The gradient-to-forward distortion is $\Omega(\delta^{-1})$ wherever the forward error is non-zero. No such conclusion is asserted from an individual residue derivative alone if derivatives at a shared discarded pole cancel, or for a pruning rule that does not retain the nominal minimal transfer.
\end{corollary}

\begin{proof}[Proof of Corollary~\ref{cor:ssm_pruning}]
For the locally fixed discarded set, $E(s,\theta)=H-H_{\mathrm{pr}}=\sum_{k\in\mathcal K_0}r_k(\theta)/(s-\lambda_k(\theta))$. Analyticity and vanishing residues at $\theta_0$ imply $r_k(\theta(\delta))=O(\delta)$; uniform local Hurwitz stability gives $\Re\lambda_k\le-\gamma<0$. Hence $\|E\|_{H_\infty}\le\gamma^{-1}\sum_{k\in\mathcal K_0}|r_k|=O(\delta)$. At the nominal point the pole-motion terms vanish, so
\[
\partial_{\theta_p}E(s,\theta_0)
=\sum_{k\in\mathcal K_0}\frac{\partial_{\theta_p}r_k(\theta_0)}{s-\lambda_k(\theta_0)}
=\sum_{\zeta'}\frac{D_{\zeta',p}}{s-\zeta'},
\]
where the second sum is over distinct discarded poles. Its residue at the specified $\zeta$ is $D_{\zeta,p}\ne0$, so the derivative is not identically zero. The inverse Laplace transform has positive $L^2$ norm, and analyticity into $H_2$ (equivalently the time-domain $L^2$ space up to norm convention) implies that the derivative error differs from its nominal value by $O(\delta)$.

For an order-$r$ realization matching the nominal transfer, nominal minimality implies that all its poles lie among the retained poles, with their McMillan multiplicities. Derivatives of $C_r(sI-A_r)^{-1}B_r$ involve at most two resolvent factors, so all derivative poles at $\theta_0$ lie in this same set, with multiplicities bounded by twice their nominal multiplicities. They therefore belong to a finite-dimensional closed $H_2$ subspace $\mathcal V_r$ of rational functions with just these poles and orders. The full derivative has a pole at $\zeta$ with non-zero residue $D_{\zeta,p}$, since retained modes cannot contribute there and discarded pole-motion terms vanish. Thus it lies outside $\mathcal V_r$ and its distance $\kappa_p=\operatorname{dist}_{L^2}(\partial_{\theta_p}H(\cdot,\theta_0),\mathcal V_r)>0$ is a common lower bound at the nominal point. A smaller positive constant can be used for all the displayed bounds. Continuity of the realization and its derivatives, with local Hurwitz stability, extends the bound to $\kappa_p-o(1)$ along the path, or $\kappa_p-O(\delta)$ for analytic families.

For balanced truncation, the nominal Hankel rank is exactly $r$, giving a strictly positive gap between the retained singular values and zero. The stable analytic realization, Lyapunov equations and isolated spectral projector yield the locally analytic retained subspace and analytic rebalanced transfer as in Steps 1--2 of the proof of Theorem~\ref{thm:bt_distortion}. The Hankel tail is $O(\delta)$ by the Lipschitz perturbation bound, so Glover's inequality gives the claimed forward bound. Frozen truncation uses the same forward approximation at the evaluation point; its partial derivative at fixed projection is an analytic function of the evaluation and projection parameters, with the same nominal pole restriction (Step 3 of that proof). Both derivative errors therefore have the stated floor. Dividing by the $O(\delta)$ forward error wherever non-zero yields the distortion bound. The direct modal statement concerns a retained set (or an explicitly locally constant selection), not arbitrary energy rankings with unresolved ties. For shared discarded poles, the aggregate condition is essential: individual derivatives can cancel, leaving no restored pole and invalidating the proposed sensitivity floor. This completes the proof.
\end{proof}

Sections~\ref{sec:supp_cyclic} and~\ref{sec:supp_ssm} examine these sensitivity errors numerically.

\subsection{Sensitivity-aware positive reduction}
\label{sec:supp_positive}
\label{app:pos_sens}

Pos-Sens replaces a $K$-stage reference clock with a positive mean-matched Coxian chain of order $K_r<K$ (Table~\ref{tab:supp_possens_calibration}).

In addition to calibration at selected anchors, a reusable map is defined by
\[
 \mathcal C_\psi:(m,k)\longmapsto
 \bigl(\tilde r(1,k)/m,\tilde b(k)\bigr).
\]
The unit-mean clock depends smoothly on $\log k$. We reduce $K=16$ to $K_r=8$ on $k\in[1.4,7.8]$ or $K_r=10$ on $k\in[3,9.5]$. The eight-stage clock has maximum grid survival error 0.00385 (Supplementary Fig.~\ref{fig:supp_clock}a--c). Hyper-Pos-Sens adds a fast exponential branch ($K_r+1$ stages) for bursty laws. The Helpdesk and Sleep-EDF universal models have 37 and 45 states and 25 and 36 parameters, respectively.

\paragraph{Topology-independent calibration.}
For a chain with positive preliminary rates $r_j^0$ and simplex entry weights $b_j$, the mean before rescaling is $M_0=\sum_j b_j\sum_{l=j}^{K_r}1/r_l^0$. Setting $r_j=M_0r_j^0/m$ enforces mean $m$ exactly. The reusable clock uses features $(1,z,z^2,z^3,z^4)$, $z=(\log k-\log6)/0.75$. Two coefficient arrays generate entry logits and preliminary log-rates, the latter through $0.75\tanh(\cdot)$. Let $S$ and $\widetilde S_\psi$ denote the unit-mean reference and reduced survival laws and let $D_k=\partial/\partial\log k$. The calibration minimizes
\[
 \mathcal J(\psi)=\big\langle w(S-\widetilde S_\psi)^2\big\rangle
 +0.35\big\langle w(D_k S-D_k\widetilde S_\psi)^2\big\rangle
 +10^{-6}\langle\psi^2\rangle,
 \qquad w=\frac{1}{\max\{S(1-S),0.02\}},
\]
The first two averages use 25 log-spaced shape anchors and 64 unit-mean times $0.05,0.10,\ldots,3.20$; the last averages over coefficients. L-BFGS-B fits the coefficients independently of downstream data. Approximation accuracy is evaluated on finite grids (Section~\ref{sec:supp_cyclic}).

\paragraph{Cycle-specific and multiscale calibrations.}
Pos-Sens 33 uses squared occupation and Jacobian errors on synthetic symmetric and heterogeneous three-node cycles, weighted by $1/\max(p_f,10^{-3})$, with derivative coefficient 0.35 and coefficient regularization. Heterogeneous means are log-uniform on $[1.2,3.2]$ and shape coordinates span $[3.3,11.2]$. Calibration uses three fresh preparations and times $0.5,1.0,\ldots,7.0$. Shapes outside the feasible moment range are approximated. Section~\ref{sec:supp_multiscale} specifies the local multiscale objective.

\begin{table}[!htbp]
\centering
\caption{\textbf{Calibration targets of positive sensitivity-aware clock families.} Each calibration uses reference laws or synthetic network anchors, without access to the downstream observation datasets. Local calibration is independent of the network routing; the cycle-specific objective is not.}
\label{tab:supp_possens_calibration}
\small
\begin{tabularx}{\linewidth}{@{}lXl@{}}
\hline
\textbf{Variant} & \textbf{Calibration target} & \textbf{Calibration graph} \\
\hline
Cyclic Pos-Sens 33 & Occupations and occupation Jacobians & Three-state cycle \\
Universal Pos-Sens & Local $S(t)$ and $\partial S/\partial\log k$ & None \\
Hyper-Pos-Sens & Slow-clock $S(t)$ and $\partial S/\partial\log c$, retaining a fast branch & None \\
\hline
\end{tabularx}
\end{table}

\begin{theorem}[Global simplex invariance and Fisher bias upper bound]
\label{thm:pos_sens}
Under column-stochastic $R$, every column of $P_r(t; \theta, \psi)$ lies in $\Delta^{V-1}$ for all $t \ge 0$.

Across strata $a$ (sample sizes $n_a > 0$) with $C^2$ node laws $p_{r,a}, p_{f,a} \in \Delta^{V-1}$ near $\theta_0$ (uniformly bounded $C^2$ norms, $p_{r,av}(\theta_0) \ge c_p > 0$, $I_r(\theta_0) = J_r^\top D_p J_r \succeq c_I I$, $D_p = \diag(n_a / p_{r,av}(\theta_0))$), for fixed direction $h$ and $\theta_\epsilon := \theta_0 + \epsilon h$, as $(\|\delta p\|_2, |\epsilon|) \to (0, 0)$ the local population reduced MLE $\theta_r^*(\epsilon)$ under truth $p_f(\theta_\epsilon)$ obeys
\begin{equation}
\label{eq:pos_sens_bound}
\bigl\|I_r(\theta_0)^{1/2}\bigl(\theta_r^*(\epsilon) - \theta_\epsilon\bigr)\bigr\|_2 \le \bigl\|D_p^{1/2}\delta p\bigr\|_2 + |\epsilon|\,\bigl\|D_p^{1/2}\delta J\,h\bigr\|_2 + O\bigl(\|\delta p\|_2^2 + \epsilon^2\bigr),
\end{equation}
where $\delta p = p_r(\theta_0) - p_f(\theta_0)$ and $\delta J = J_r(\theta_0) - J_f(\theta_0)$.
\end{theorem}

\begin{proof}[Proof of Theorem~\ref{thm:pos_sens}]
Each reduced block $T_{r,i} = -\diag(r_i) + \diag(r_{i,1:K_r-1}, -1)$ ($r_{i,m} > 0$) has non-negative off-diagonals and $\one^\top T_{r,i} = -d_{r,i}^\top$, while $b_{r,i} \in \Delta^{K_r-1}$ and column-stochastic routing $R$ give non-negative routed off-diagonals $B_r R \diag_i d_{r,i}^\top \ge 0$ and $\one^\top A_r = 0$. Thus $e^{t A_r}$ is column-stochastic and every column of $P_r(t; \theta, \psi) = C_r e^{t A_r} B_r$ lies in $\Delta^{V-1}$ for all $t \ge 0$. For our universal $1$D clock $\tilde{r}(m, k; \psi) = \tilde{r}(1, k; \psi)/m$, time-rescaling $u = t/m$ yields $\tilde{S}(t; m, k) = \tilde{S}(t/m; 1, k)$, transferring $1$D survival accuracy uniformly across all $m > 0$ and any topology $(V, E)$.

For the local MLE bias bound (holding uniformly over any family of $C^2$ models $p_r, p_f$ with uniformly bounded $C^2$ norms on a neighborhood of $\theta_0$, $p_{r,av}(\theta_0) \ge c_p > 0$, $n_a > 0$, and $I_r(\theta_0) \succeq c_I I$), define the population score
\begin{equation*}
G(\vartheta, q) := J_r(\vartheta)^\top \diag\bigl(n_a / p_{r,av}(\vartheta)\bigr)\bigl(p_r(\vartheta) - q\bigr).
\end{equation*}
At $(\theta_0, p_r(\theta_0))$, $G = 0$ and $\partial_\vartheta G = I_r(\theta_0) \succeq c_I I$ (using $J_{r,a}(\vartheta)^\top \one_V = 0$ and $p_{r,av}(\theta_0) \ge c_p$). By the quantitative Implicit Function Theorem (Banach contraction applied to $\Phi_q(\vartheta) := \vartheta - I_r(\theta_0)^{-1}G(\vartheta, q)$), there exists a uniform radius $\rho_0 > 0$ depending solely on $(c_p, c_I)$ and the uniform $C^2$ bound such that whenever $\|q - p_r(\theta_0)\|_2 < \rho_0$, $\Phi_q$ admits a unique $C^1$ fixed point $\vartheta^*(q)$ with $\partial_\vartheta G(\vartheta^*(q), q) \succ 0$, defining a strict local population MLE. 

Because $G$ is affine in $q$ and vanishes at $p_r(\theta_0) = q$, multiplying the $O(\|\Delta\theta\|_2)$ Lipschitz variation of $J_r^\top\diag(n_a/p_r)$ under the uniform $C^2$ bound by $p_r(\vartheta^*) - q = O(\|\Delta q\|_2)$ yields a strictly quadratic remainder $O(\|\Delta q\|_2^2)$. 

Setting $\theta_\epsilon := \theta_0 + \epsilon h$ (fixed direction $h$) and $q(\epsilon) = p_f(\theta_\epsilon) = p_r(\theta_0) - \delta p + \epsilon J_f(\theta_0)h + O(\epsilon^2)$ as $(\|\delta p\|_2, |\epsilon|) \to (0, 0)$ yields
\begin{equation*}
\bigl[I_r(\theta_0) + O(\|\delta p\|_2 + |\epsilon|)\bigr]\bigl(\theta_r^*(\epsilon) - \theta_0\bigr) = -J_r(\theta_0)^\top D_p \bigl(\delta p - \epsilon J_f(\theta_0) h\bigr) + O\bigl(\|\delta p\|_2^2 + \epsilon^2\bigr).
\end{equation*}
Subtracting $\epsilon h = I_r^{-1} J_r^\top D_p J_r (\epsilon h)$ gives $I_r(\theta_0)^{1/2}(\theta_r^*(\epsilon) - \theta_\epsilon) = -U^\top D_p^{1/2}(\delta p + \epsilon\,\delta J\,h) + O(\|\delta p\|_2^2 + \epsilon^2)$, where $U := D_p^{1/2} J_r I_r^{-1/2}$ satisfies $U^\top U = I$, hence $\|U^\top\|_2 = 1$, establishing equation~\eqref{eq:pos_sens_bound}.
\end{proof}

The Aldous--Shepp inequality\cite{aldous1987} also imposes a resolution limit on positive clocks, independently of the nominal sensitivity-dimension obstruction.

\begin{theorem}[Aldous--Shepp Markov-positivity impossibility lower bound]
\label{thm:converse}
For any $T \ge 0$ a.s.\ with $0 < \Var(T) < \infty$, mean $m$, and shape $k = m^2 / \Var(T) > K_r$, every positive $K_r$-stage Markov phase-type clock $\tilde{T} \in \mathrm{PH}_+(K_r)$ obeys
\begin{equation}
\label{eq:aldous_shepp_lb}
\inf_{\tilde{T} \in \mathrm{PH}_+(K_r)} \frac{W_2(\tilde{T}, T)}{m} \ge \frac{1 - \sqrt{K_r / k}}{\sqrt{K_r + 1}} > 0,
\end{equation}
and mean-matched surrogates ($\E\tilde{T} = m$) obey $W_2(\tilde{T}, T)/m \ge K_r^{-1/2} - k^{-1/2}$ and $\int_0^\infty t\,|\tilde{S}(t) - S(t)|\,\dd t \ge \frac{m^2}{2}(K_r^{-1} - k^{-1})$.

Thus exact matching of both moments within positive time-homogeneous Markov realizations requires $K_r\ge\lceil k\rceil$. A smaller signed matrix-exponential realization is not subject to this bound, but no longer enjoys automatic simplex invariance.
\end{theorem}

\begin{proof}[Proof of Theorem~\ref{thm:converse}]
Let $\tilde{T} \in \mathrm{PH}_+(K_r)$ have mean $\tilde{m} > 0$ and standard deviation $\tilde{\sigma} = \sqrt{\Var(\tilde{T})}$. By the Aldous--Shepp theorem\cite{aldous1987}, every positive $K_r$-stage continuous-time Markov phase-type distribution satisfies $\tilde{\sigma} / \tilde{m} \ge K_r^{-1/2}$. For any coupling $(\tilde{T}, T)$, the centered $L^2$ triangle inequality yields
\begin{equation*}
W_2(\tilde{T}, T)^2 = (\tilde{m} - m)^2 + \inf \E\bigl[((\tilde{T} - \tilde{m}) - (T - m))^2\bigr] \ge (\tilde{m} - m)^2 + (\tilde{\sigma} - \sigma)^2,
\end{equation*}
where $\sigma = m k^{-1/2} < m K_r^{-1/2}$. Minimizing $(\tilde{m} - m)^2 + (\tilde{\sigma} - \sigma)^2$ over the closed half-cone $\{(\tilde{m}, \tilde{\sigma}) : \tilde{m} \ge 0,\, \tilde{\sigma} \ge K_r^{-1/2}\tilde{m}\}$ projects $(m, m k^{-1/2})$ orthogonally onto the ray $\tilde{\sigma} = K_r^{-1/2}\tilde{m}$ (landing in the interior $\tilde{m} > 0$ since $m + K_r^{-1/2}\sigma > 0$), giving exact Euclidean distance
\begin{equation*}
\frac{m K_r^{-1/2} - m k^{-1/2}}{\sqrt{1 + K_r^{-1}}} = m\,\frac{1 - \sqrt{K_r / k}}{\sqrt{K_r + 1}} > 0.
\end{equation*}

Under mean matching ($\tilde{m} = m$), $W_2(\tilde{T}, T) \ge \tilde{\sigma} - \sigma \ge m(K_r^{-1/2} - k^{-1/2})$, and integrating by parts $\E[\tilde{T}^2] - \E[T^2] = 2\int_0^\infty t(\tilde{S}(t) - S(t))\,\dd t$ yields $\int_0^\infty t|\tilde{S}(t) - S(t)|\,\dd t \ge \frac{1}{2}(\Var(\tilde{T}) - \Var(T)) \ge \frac{m^2}{2}(K_r^{-1} - k^{-1})$. Note that non-Metzler matrix-exponential clocks (e.g., the order-$3$ density $f(t) = 2(1-\cos t)e^{-t} \ge 0$ with $k = 4 > 3$) can surpass $K_r \ge \lceil k \rceil$ only by leaving $\mathrm{PH}_+(K_r)$.
\end{proof}

\subsection{Statistical consequences of predictive compression}
\label{sec:supp_bias}
\label{app:defect}
\label{app:risk}

\paragraph{Likelihood and the bias--variance trade-off.}
For population observations, the likelihood and Fisher information are given by equation~\eqref{eq:methods_likelihood}. A constrained representation can reduce sampling variance yet introduce bias when the true parameters leave the nominal configuration.

To make the distinction explicit, consider a trajectory-exact closure at the nominal parameters ($\delta p=0$, $J_r\ne J_f$). The first-order population displacement follows from the score expansion in the proof of Theorem~\ref{thm:pos_sens}; combining its squared bias with the local inverse-information variance gives the following asymptotic risk approximation for a $q$-parameter block $b$:
\[
 \mathcal R_b(\epsilon)\approx
 \frac{1}{q}\operatorname{tr}\bigl((I_r^{-1})_{bb}\bigr)
 +\frac{\epsilon^2}{q}
 \bigl\|[(I_r^{-1}J_r^\top D_pJ_f-I)h]_b\bigr\|_2^2.
\]
The variance term can dominate near symmetry; the bias term increases with heterogeneity along $h$. Their balance depends on the observation budget and information matrix.

\paragraph{Duhamel defect for the symmetric cycle.}
For the $48$-state three-node cycle ($n{=}16$), we can expose the derivative error directly in the time domain, without relying on the near-cancellation asymptotics for balanced truncation. Let $H_3\in\R^{3\times2}$ be the orthonormal Helmert contrast matrix, $D_{\perp}=H_3\otimes I_{16}\in\R^{48\times32}$, $W=[D_{\perp}^\top;\one_{48}^\top]$, $V_\theta=[D_{\perp},\one_3\otimes r_\theta/3]$ (with stationary phase profile $r_\theta\in\Delta^{15}$), and $C_r=[H_3\otimes\one_{16}^\top,\frac{1}{3}\one_3]$. The reduced generator is $G_\theta=W A_\theta V_\theta$, giving the exact Duhamel error
\[
 E_\theta(t)=C_r\int_0^t e^{(t-u)G_\theta} W A_\theta(I-V_\theta W)e^{uA_\theta}B_\theta\,\dd u.
\]
At symmetry $\theta_0$, $W A_0(I-V_0W)=0$ and $D_\perp^\top A_0(\one_3\otimes v)=0$ (since $R\one_3=\one_3$), so $W A_0(D_d V_0)W=0$. Differentiating along node contrast $d$ using the matrix-exponential derivative identity\cite{almohy2009} gives
\[
 D_d E_0(t)=C_r\int_0^t e^{(t-u)G_0} W(D_d A_0)(I-V_0W)e^{uA_0}B_0\,\dd u\ne0.
\]
For balanced node contrasts around $m_i=2$, $k_i=6$, the local shape-block log SDs are 0.0242 (33 states) and 0.0707 (48 states); the bias slope $0.9594|\epsilon|$ gives a crossover at $\epsilon\approx0.0692$ for this configuration. Section~\ref{sec:supp_cyclic} evaluates the trade-off across regimes.

\subsection{Identifiability and information-guided experimental design}
\label{sec:supp_inference_design}
\label{app:inverse}

\paragraph{Identifiability through distinct initial preparations.}
Independent exponential observation times evaluate the occupation transfer at specified Laplace arguments.

\begin{theorem}[Constructive two-preparation Laplace inversion]
\label{thm:inverse}
At any exponential observation rate $s > 0$ ($\tau \sim \operatorname{Exp}(s)$) under known irreducible column-stochastic routing $R$ ($V \ge 2$) and non-degenerate finite waiting times ($0 < \phi_i(s) < 1$), let $p_b(s) := s P(s) b$ denote the occupation law at random time $\tau$ from preparation $b \in \Delta^{V-1}$.

Two distinct fresh preparations $b_1 \ne b_2 \in \Delta^{V-1}$ uniquely identify all local waiting transforms $\phi_i(s) = \E[e^{-s T_i}] = w_i / (1 + w_i)$ via the full-rank linear system $(I - R)\diag(p_{b_\ell}(s))w = b_\ell - p_{b_\ell}(s)$ ($\ell \in \{1, 2\}$), whereas a single preparation leaves a one-dimensional family.

Observing $0 < s_1 < s_2$ across $b_1 \ne b_2$ uniquely identifies every $\operatorname{Gamma}(m_i, k_i)$ mean and shape globally.
\end{theorem}

\begin{proof}
Because $0 < \phi_i(s) < 1$, $\rho(R\diag\phi) < 1$, so memorylessness of $\tau \sim \operatorname{Exp}(s)$ gives expected visits $a_b = (I - R\diag\phi)^{-1}b$ and $p_b = \diag(1 - \phi)a_b > 0$ with $b \mapsto p_b$ bijective, yielding $(I - R)\diag(p_b)w = b - p_b$ with nullspace $\operatorname{span}\{\diag(p_b)^{-1}\pi\}$. Collinearity for $b_1, b_2$ forces $p_{b_1} = p_{b_2}$ and $b_1 = b_2$, so $b_1 \ne b_2$ has rank $V$. For $\operatorname{Gamma}(m, k)$ with scale $u = m/k$, $\frac{\dd}{\dd x}\bigl(\frac{(1+x)\log(1+x)}{x}\bigr) = \frac{x - \log(1+x)}{x^2} > 0$ for $x > 0$, so $u \mapsto \frac{\log(1 + s_2 u)}{\log(1 + s_1 u)} = \frac{-\log\phi(s_2)}{-\log\phi(s_1)}$ is strictly decreasing on $(0, \infty)$, uniquely fixing $u$, $k$, and $m$.
\end{proof}

The exact-population result assumes known routing and exponential observation times; two transform values do not determine an arbitrary waiting-time law, nor guarantee finite-sample recovery for deterministic schedules.

\paragraph{Adaptive allocation of observations.}
From a pilot estimate $\hat\theta_{\mathrm{pil}}$, form scenarios $\mathcal S$ spanning $\pm2\,\mathrm{SD}$. Allocate the remaining $B_{\mathrm{cell}}$ cells over $M_{\mathrm{cand}}$ strata with information matrices $I_m$ by scenario-averaged A-optimality, with target weight $W_{\mathrm{int}}$\cite{pukelsheim2006,arampatzis2015}:
\begin{equation}
\label{eq:a_optimal}
\min_{w \in \Delta^{M_{\mathrm{cand}}-1}} \frac{1}{|\mathcal{S}|} \sum_{\vartheta \in \mathcal{S}} \operatorname{tr}\!\Bigl(W_{\mathrm{int}}\,\bigl[I_{\mathrm{pil}}(\vartheta) + B_{\mathrm{cell}} \sum_{m=1}^{M_{\mathrm{cand}}} w_m I_m(\vartheta)\bigr]^{-1}\Bigr).
\end{equation}
The objective targets local precision under the assumed model (Section~\ref{sec:supp_fisher_design}).

\FloatBarrier
\section{Numerical implementation and evaluation methodology}
\label{sec:supp_evaluation}

\subsection{Software and numerical environment}
\label{sec:supp_software}

Computations use double precision, an AMD EPYC 7B13 CPU, 118 GB RAM and single-threaded BLAS (Python 3.12.14, JAX 0.5.3, Diffrax 0.7.2, NumPy 1.26.4 and SciPy 1.17.1). The Tsitouras solver uses relative/absolute tolerances $10^{-8}/10^{-10}$ (compact), $10^{-6}/10^{-8}$ (matrix-free) and $10^{-7}/10^{-9}$ (mean-field).

\paragraph{Reproducibility.}
The versioned archive in Code availability contains experiment configurations and numerical outputs, enabling verification of stored results, regeneration of displays and independent reruns.

\subsection{Exact compilation and large-scale sparse networks}
\label{sec:supp_scalability}

\paragraph{Matrix-free integration.}
SparseDRN stores $O(V+KE)$ rates and destination indices from Proposition~\ref{prop:race}. Flux accumulation evaluates $Ax$ without a dense matrix; Tsitouras integration uses checkpointed reverse-mode differentiation\cite{kidger2022}.

For $K=16$ and outdegrees two to four, compiled gradients agree with Cartesian references within $3.71\times10^{-8}$ and dense compilation at $V=16$ within $2.8\times10^{-14}$ (Table~\ref{tab:app_scaling}). At $V=1{,}024$, the sparse operator occupies 0.97 MB and peak process RSS is 644 MB (dense: 7,688 MB); a warm gradient for 4,096 parameters takes 451.9 ms. Dispatch overhead affects small-network latencies.

For end-to-end fitting at $V=64$ (256 parameters, 32 staggered preparations, 140 L-BFGS-B iterations, 393.6 s), held-out KL is 0.00006 versus 0.2317 for CTMC. Mean and shape RMS errors decrease from 17.15\% and 19.74\% to 1.33\% and 9.77\% (0.88\% and 2.35\% at entry nodes). At $V=256$ (1,024 parameters, 7,936 stages, 60 iterations, 255.8 s), the corresponding KL is 0.00078 versus 0.2020.

\begin{table}[!htbp]
\centering
\caption{\textbf{Exact marked-race compilation and matrix-free scaling ($K=16$).} State counts, gradient runtimes and compression/storage gains. OOM / $>35$k denotes dense tensors exceeding 35,000 stages or available memory. Op. and RSS denote static operator storage and isolated-process peak memory; see text for end-to-end fits.}
\label{tab:app_scaling}
\drntable{\input{tables/tab_a7_graph_scaling.tex}}
\end{table}

\subsection{Stiff dynamics and numerical inversion accuracy}
\label{sec:supp_stiffness}

For MOOC ($k_{\mathrm{slow}}=4$, 486 active phases, 490 padded states, 1,747 parameters), contour accuracy is evaluated against a dense matrix exponential (Table~\ref{tab:suppspec_talbot}). StackOverflow Talbot-DRN and SparseHyperDRN have 110 and 132 states, respectively, with 364 parameters.

\begin{center}
\begin{minipage}{0.94\textwidth}
\captionof{table}{\textbf{Accuracy and cost of Laplace-domain differentiation on MOOC.} The dense reference is a $490\times490$ matrix exponential. Maximum fresh and aged discrepancies are reported for each contour order.}
\label{tab:suppspec_talbot}
\centering
\drntable{\begin{tabular}{r r cc}\hline
$N_{\mathrm q}$ & Time per gradient (ms) & Fresh maximum error & Aged maximum error\\\hline
12 & 38.4 & $1.16\times10^{-5}$ & $3.68\times10^{-6}$\\
16 & 46.1 & $1.54\times10^{-7}$ & $3.98\times10^{-8}$\\
24 & 48.6 & $5.78\times10^{-11}$ & $8.82\times10^{-12}$\\\hline
\end{tabular}}
\end{minipage}
\end{center}

Dense exponential differentiation takes 789.5 ms and 36-step Alexander SDIRK2 takes 226.7 ms. Increasing contour order improves accuracy at modest additional cost.

\begin{figure}[!htbp]
\centering
\includegraphics[width=\textwidth,height=0.75\textheight,keepaspectratio]{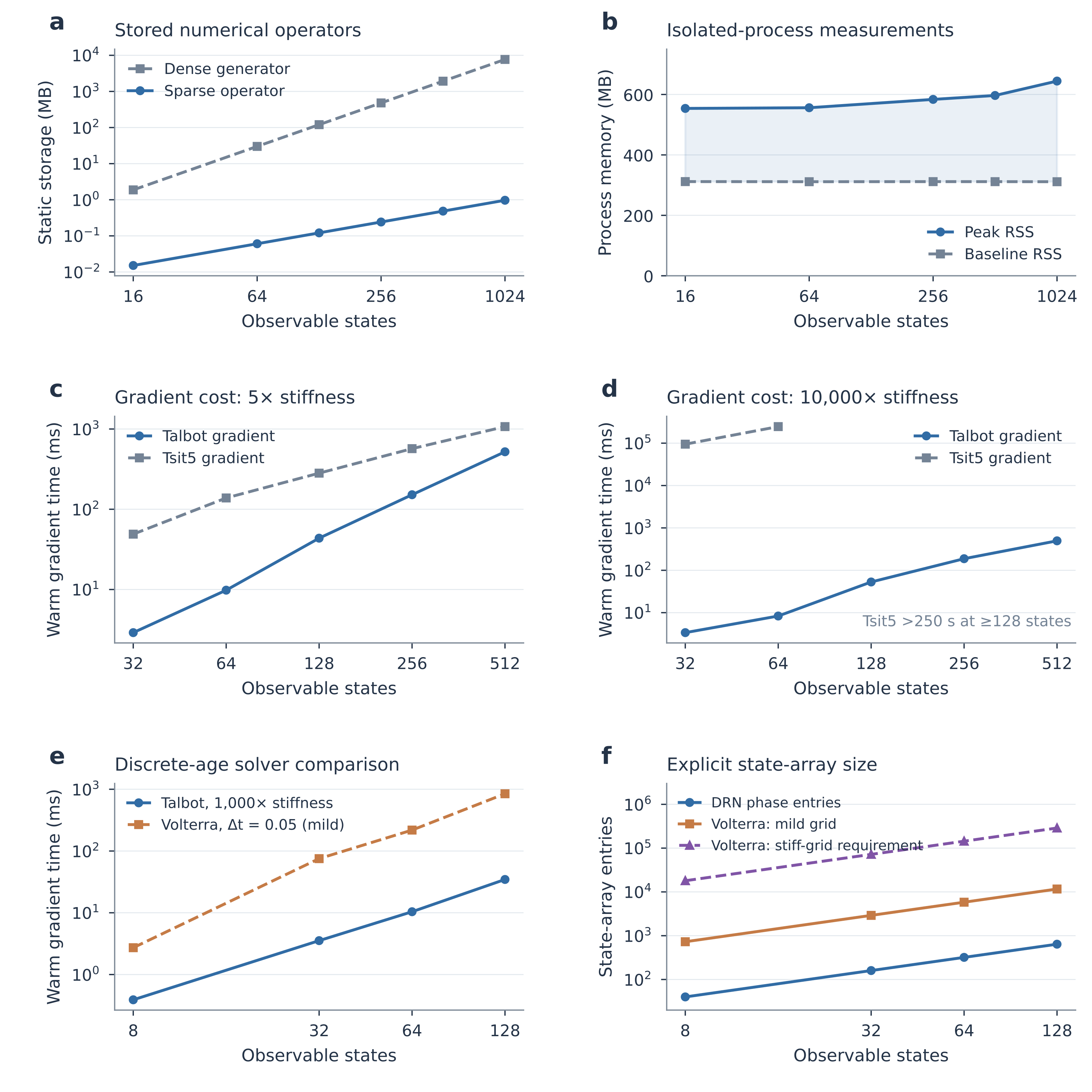}
\caption{\textbf{Computational scaling of renewal-network solvers.} \textbf{a}, Storage occupied by the dense generator and sparse numerical operator. \textbf{b}, Baseline and peak resident-set size (RSS) measured in separate isolated-process runs; the shaded interval is their difference. Static storage and total process memory are distinct quantities. \textbf{c,d}, Warm reverse-mode gradient times for Talbot and Tsitouras integration at $5\times$ and $10{,}000\times$ separation of timescales. Missing stiff Tsitouras timings above 64 states are not interpolated; those runs exceeded 250\,s. \textbf{e}, Discrete-age comparison: Talbot uses $N_{\mathrm q}=12$ at $1{,}000\times$ stiffness, whereas the Volterra timing uses the mild problem at $\Delta t=0.05$. These curves therefore describe the stated solver settings rather than a comparison at matched stiffness and accuracy. \textbf{f}, DRN phase-array entries, Volterra entries on the mild grid, and the grid-size requirement for the $1{,}000\times$ stiff problem. These are array-entry counts, not measured process memory.}
\label{fig:supp_scaling}
\end{figure}

For $V=16$, $K_s=4$ Hyper-Erlang networks, inversion errors against matrix exponentials (up to 32 squarings) remain comparable over $10\times$--$10^5\times$ stiffness. Pure Erlang cycles approach the imaginary axis as predicted by Proposition~\ref{prop:talbot}. Table~\ref{tab:app_r10_theory} compares dense Talbot, sparse SuperLU and matrix-free Tsitouras; stiff Tsitouras runs exceed 250 s at $V\ge128$. Supplementary Fig.~\ref{fig:supp_scaling} distinguishes solver workloads and memory measures.

\begin{table}[!htbp]
\centering
\caption{\textbf{Numerical inversion, scaling and optimization diagnostics.} Top: errors against exact matrix exponentials and Erlang spectral sectors. Middle: warm gradient times for Talbot and Tsitouras, and sparse-LU forward-solve times (32 evaluation nodes, four horizons). Bottom: live optimization near cancellation, discussed in Sections~\ref{sec:supp_cyclic} and~\ref{sec:supp_ssm}.}
\label{tab:app_r10_theory}
\drntable{\input{tables/tab_a12_talbot_prop5_and_ssm_pruning.tex}}
\end{table}

\subsection{Common learning and evaluation protocols}
\label{sec:supp_protocol}

\paragraph{Controlled comparisons and observation regimes.}
Comparisons use paired simulated datasets or held-out empirical cohorts. In fresh-only training, neural models are evaluated at the training-age input (zero); joint training includes aged observations. Age-informed warm starts assess the effect of elapsed age by propagating hidden states on $[0,a]$ with occupation clamped to $e_u$, or shifting the Neural-CME clock to $t+a$.

Snapshot fits use normalized multinomial NLL with $L_2$ regularization and L-BFGS-B (up to 250 iterations), unless specified otherwise. Neural ODE and SSM comparisons use three starts for synthetic, sleep, bacterial and five-fold/chronological Helpdesk experiments; compiled hematopoiesis and Helpdesk coarsening use two to three starts. Matched hematopoiesis forecasts use five starts and a single-start control. The larger Mamba uses AdamW; epidemic selection is detailed in Section~\ref{sec:supp_epidemic}.

\paragraph{Neural and point-process comparators.}
Neural models use positive graph fluxes with RK4 or simplex-preserving exponential-Euler integration (Helpdesk, MOOC and StackOverflow); parameter counts are in Table~\ref{tab:suppspec_baseline_sizes}.

\begin{center}
\begin{minipage}{\textwidth}
\captionof{table}{\textbf{Neural comparator parameter counts by benchmark.} Synthetic denotes the controlled conditional-clock experiment; the separately parameter-matched nonlinear contextual models are specified in Section~\ref{sec:supp_nonlinear_context}. Dashes denote configurations not included in this comparison. The larger two-layer Mamba and matched financial encoders are described in Sections~\ref{sec:supp_temporal} and~\ref{sec:supp_finance}.}
\label{tab:suppspec_baseline_sizes}
\centering
\drntable{\begin{tabular}{lrrrrrrrrr}\hline
Architecture & Synthetic & Helpdesk & Sleep-EDF & \emph{E. coli} & Hematop. & Influenza & MOOC & StackOverflow & DeFi\\\hline
Mamba & 414 & 444 & 556 & -- & -- & 144 & 12,425 & 3,048 & 931\\
Latent ODE & 387 & 489 & 540 & 285 & 273 & 232 & 12,245 & 2,868 & --\\
LTC & 378 & 450 & 534 & 311 & 344 & 166 & 13,421 & 3,132 & 775\\
S4D & 435 & 454 & 545 & 263 & 324 & 148 & 11,957 & 2,580 & 631\\
Neural-CME & 342 & 289 & 394 & 183 & 128 & 168 & 9,693 & 2,140 & --\\\hline
\end{tabular}}
\end{minipage}
\end{center}

Single-jump low-rank Hawkes models account for right-censored stays on StackOverflow (748 parameters) and MOOC (3,332). Neural-CR uses 384 parameters and 32-point Gauss--Legendre quadrature\cite{lee2018deephit,omi2019}.

The Helpdesk one-jump Hawkes control (177 parameters; THP in Supplementary Fig.~\ref{fig:supp_temporal}d) is a local-history adaptation of attention-inspired point-process models\cite{mei2017,zuo2020}. Its positive mark intensities use the current and preceding states, exponentially decaying excitation and a sigmoid-gated eight-dimensional query/key embedding.

At intervals 0.5, 2, 7 and 14 days, we fit the censored event-time likelihood on fold~0 training transitions with 12-point Gauss--Legendre integration, $L_2=10^{-4}$ and three L-BFGS-B starts (17, 41, 89; 120 iterations each). Forecasts integrate the first-jump law (32-point outer and 16-point inner quadrature), averaging over the training distribution of preceding states given the current state. Both this model and Neural-CR provide fresh-cohort coarsening references, distinct from aged-cohort comparisons with arbitrary unobserved transitions (Table~\ref{tab:app_systems_mf}).

Without survival conditioning, the empirical fresh-rollout oracle gives aged KL (nats) $0.2527\pm0.0156$ (five-fold Helpdesk), 0.5654 (chronological Helpdesk), $0.0877\pm0.0133$ (Sleep-EDF) and 1.368 (MOOC).

\subsection{Evaluation metrics and statistical estimands}
\label{sec:supp_metrics}

\paragraph{Occupation and event prediction.}
For reference probabilities $q_a$ and predictions $p_a$ in stratum $a$,
\[
 \mathrm{KL}(q_a\|p_a)=\sum_v q_{av}\log(q_{av}/p_{av}),
 \qquad \mathrm{RMSE}=\sqrt{\langle(p_{av}-q_{av})^2\rangle_{a,v}}.
\]
Zero reference probabilities contribute zero to KL, which is averaged over evaluation strata. References are simulator laws or empirical distributions. Count-weighted multinomial NLL follows equation~\eqref{eq:methods_likelihood}; event predictions use Bernoulli log loss.

\paragraph{Balanced temporal evaluation and intervention contrasts.}
The balanced occupation KL gives equal weight to fresh, aged and pulse cohorts, averaging within each group over protocols, times and preparations:
\[
 K_{\mathrm{bal}}=\tfrac13\sum_{g\in\{\mathrm{fresh},\mathrm{aged},\mathrm{pulse}\}}
 \langle\mathrm{KL}(q_a\|p_a)\rangle_{a\in g}.
\]
Here $q$ denotes simulator probabilities. Intervention-effect RMSE uses paired pulse and no-pulse predictions:
\[
 \mathrm{RMSE}_{\mathrm{pulse}}=\sqrt{\big\langle
 [(p^{\mathrm{pulse}}-p^{0})-(q^{\mathrm{pulse}}-q^{0})]^2\big\rangle}.
\]
The average covers traits, preparations, states and times $t>0.5$ after pulse onset; multiplying by 100 expresses RMSE in percentage points (pp).

\paragraph{Recovery of waiting-time laws.}
For waiting-time distributions with CDFs $F,\widetilde F$ and finite means, KS is $\sup_t|F(t)-\widetilde F(t)|$ and $W_1=\int_0^\infty|F-\widetilde F|\,\dd t$. Density $L^1$ integrates absolute density error. Contextual experiments use $E_{\mathrm{dist}}=W_1/m_{\mathrm{true}}$.

For empirical bacterial and sleep durations, survival is the empirical tail fraction and density is estimated with Gaussian kernels (Scott bandwidth). With $h_{\mathrm{emp}}$ given by density divided by survival, relative hazard error uses finite predictions on $\mathcal T=\{t:0.05\le S_{\mathrm{emp}}(t)\le0.95\}$:
\[
 E_h=\frac{\sqrt{\langle(\widehat h-h_{\mathrm{emp}})^2\rangle_{\mathcal T}}}{\max\{\sqrt{\langle h_{\mathrm{emp}}^2\rangle_{\mathcal T}},10^{-8}\}}.
\]
Require at least five eligible grid times. Density $L^1$ uses trapezoidal integration; per-cell NLL interpolates predicted density at held-out durations (floor $10^{-12}$). Empirical $W_1$ compares duration samples with grid masses proportional to non-negative predicted density, using a survival-integral fallback. Explicit-law metrics require an explicit waiting-time distribution. Contextual interaction contrasts are defined in Section~\ref{sec:supp_nonlinear_context}.

\paragraph{Parameter recovery and probability validity.}
For $q$ positive parameters $\vartheta$, relative RMS error is $[q^{-1}\sum_j(\widehat\vartheta_j/\vartheta_j-1)^2]^{1/2}$. Cyclic and Fisher joint recovery requires rate or mean error $\le5\%$ and shape error $\le10\%$. Multiscale recovery requires each of slow mean, slow shape quantity and fast weight below 15\%, using the coordinate, mapped shape or realized shape (Section~\ref{sec:supp_multiscale}). Total moments are separate outcomes. Probability validity is evaluated before likelihood clipping.

\paragraph{Uncertainty and computation.}
Medians and IQRs summarize paired seeds or folds; bootstrap intervals use the study-specific cluster units. Warm gradients exclude compilation; cold fits include fitting overhead. Fisher runtime ratios condition on shared successful fits. Storage, array size and process RSS are reported separately.

\FloatBarrier
\section{Controlled experiments and mechanistic recovery}
\label{sec:supp_controlled}

\subsection{Parameter recovery under predictive compression}
\label{sec:supp_cyclic}

\paragraph{Generating dynamics and observation schedule.}
The directed cycle $1\to2\to3\to1$ has symmetric log-parameters $\theta_0=(\log2\,\one_3,\log6\,\one_3)$. We generate heterogeneous clocks at $\theta_0+\epsilon d$, with $d=d_m+d_k$, $d_m=(1,0,-1,0,0,0)$, $d_k=(0,0,0,-1,1,0)$ and $\epsilon\in\{0,0.025,0.075,0.15,0.25\}$. Mean-only and shape-only cases use $\epsilon=0.15$. Phase-type and Gamma laws share these moments.

The 400 datasets (280 primary, 120 later-time; 20 paired seeds per regime, 101--120) contain 10,000 cells across independent multinomial strata initialized freshly at each node. Primary observation times are $1.5,2.0,\ldots,7.0$; the later schedule begins at 2.5.

\paragraph{Comparison and calibration.}
The full 48-state clock network is compared with 33-state reductions and signed interpolation at 33 and 18 states. For the narrow mixed-Erlang reference ($K=16$, width 0.5), truncation to 11 stages per node (Plain-ME 33) gives discrepancies below $10^{-5}$ in the tested range $k\le10.5$, where omitted tail weights are negligible. This range is narrower than the fitting bounds.

We fit log means and shapes by SLSQP (150 iterations per start), with bounds $m\in[0.95,3.8]$, $k\in[3,12]$ and starts $(m,k)=(1.8,5.3),(2.3,7.7)$. Eligible converged fits satisfy $p\ge10^{-8}$ at observation times. The cycle-specific calibration is given in Section~\ref{sec:supp_positive}.

Signed Interp.\ 33/18 uses orthonormal Krylov bases from resolvent shifts $(A_0-s_kI)^{-1}$ and derivative snapshots\cite{baur2011}. We test negative probabilities on $t\in(0,1.5]$, separately from constrained fitting. Warm Jacobian times for Full 48, Pos-Sens 33, Plain-ME 33 and Interp.\ 33 are 1.568, 0.830, 0.808 and 0.951 ms.

\begin{figure}[!htbp]
\centering
\includegraphics[width=\textwidth,height=0.75\textheight,keepaspectratio]{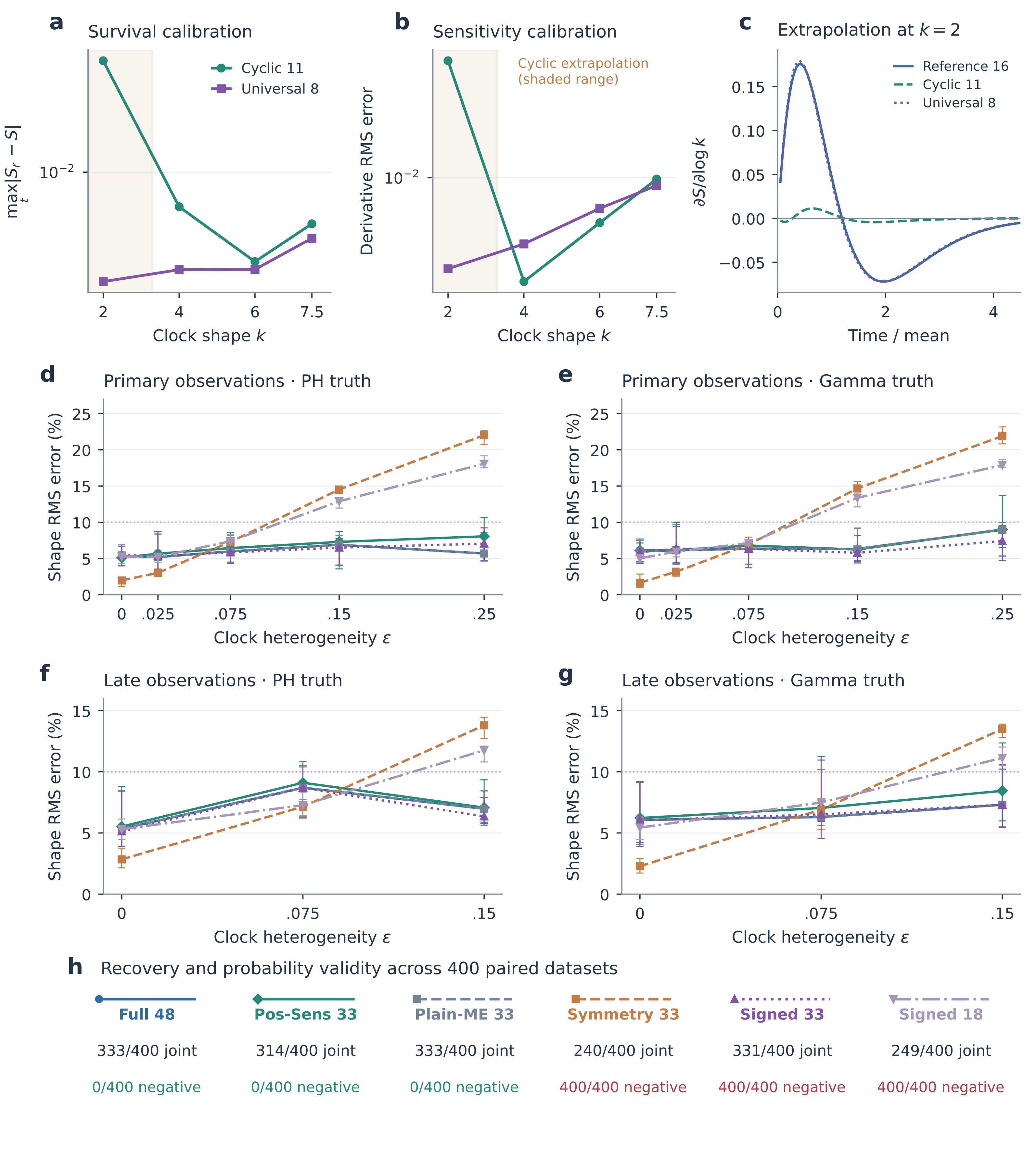}
\caption{\textbf{Positive clock calibration and cyclic parameter recovery.} \textbf{a,b}, Maximum survival discrepancy and RMS discrepancy in $\partial S/\partial\log k$ for the cyclic 11-stage and universal 8-stage positive clocks relative to the 16-stage reference. Each point summarizes the 90 unit-mean evaluation times over $t\in[0.05,4.5]$ at one of four evaluated shape values; connecting lines guide the eye. Shading identifies extrapolation below the cyclic calibration-anchor range, whose random shape anchors were sampled on $[3.3,11.2]$. The universal clock was calibrated on $k\in[1.4,7.8]$. \textbf{c}, The derivative curves at $k=2$ show the cyclic approximation's out-of-range error. \textbf{d--g}, Median relative RMS shape error and interquartile ranges over 20 paired datasets per point, for phase-type (PH) or Gamma truth under the primary ($t\in[1.5,7]$) and later ($t\in[2.5,7]$) observation schedules. The dotted line marks 10\% shape error. \textbf{h}, Joint recoveries and fits producing negative early probabilities over all 400 paired datasets, including the mean-only and shape-only heterogeneity cases. Joint recovery requires mean error at most 5\% and shape error at most 10\%; probability validity is assessed separately. Model numbers denote total network state dimension.}
\label{fig:supp_compression}
\label{fig:supp_clock}
\end{figure}

\paragraph{Cyclic recovery and probability validity.}
At $\epsilon=0.15$, symmetry reduction exceeds 14\% median shape error in both truth families, whereas Pos-Sens approaches full-model accuracy (7.29\% versus 6.89\% for phase-type truth; 6.24\% versus 6.33\% for Gamma truth), at a 1.47-fold fitting speedup. At $\epsilon=0.25$, its shape-Jacobian defect is 6.3-fold lower than signed interpolation and 9.1-fold lower than symmetry reduction. The later-time schedule isolates fitting away from the simplex boundary. Supplementary Fig.~\ref{fig:supp_compression} and Tables~\ref{tab:compression}, \ref{tab:app_primary} and~\ref{tab:app_late} summarize recovery, extrapolation of the calibrated clocks and probability validity.

\begin{table}[!htbp]
\centering
\caption{\textbf{Five-realization compression across $400$ paired $10{,}000$-cell cyclic datasets ($2{,}000$ fits).} Median shape RMS errors at $\epsilon{=}0$ (\ph{}) and $\epsilon{=}0.15$ (\ph{} / $\Gamma$), primary joint hits ($\le 5\%$ mean, $\le 10\%$ shape), negative early fits ($t \in (0, 1.5]$), and speedup versus \textsc{Full 48} (full CIs in Supplementary Tables~\ref{tab:app_primary} and~\ref{tab:app_late}).}
\label{tab:compression}
\drntable{\input{tables/tab1_compression_summary.tex}}
\end{table}

\begin{table}[!htbp]
\centering
\caption{\textbf{Primary cyclic design ($t \in [1.5, 7.0]$, $280$ datasets, $20$ paired seeds per row).} Median relative RMS shape error ($\%$) across all five realizations and paired within-seed difference (\textsc{Pos-Sens 33} minus \textsc{Full 48}) with $95\%$ bootstrap intervals.}
\label{tab:app_primary}
\drntable{\input{tables/tab_a2_primary_regimes.tex}}
\end{table}

\begin{table}[!htbp]
\centering
\caption{\textbf{Strictly interior later-time control ($t \in [2.5, 7.0]$, $120$ datasets, $20$ paired seeds per row).} All ground-truth probabilities exceed $0.035$ and every fitted probability across all models exceeds $0.027$.}
\label{tab:app_late}
\drntable{\input{tables/tab_a3_late_regimes.tex}}
\end{table}

\begin{figure}[!htbp]
\centering
\includegraphics[width=\textwidth,height=0.75\textheight,keepaspectratio]{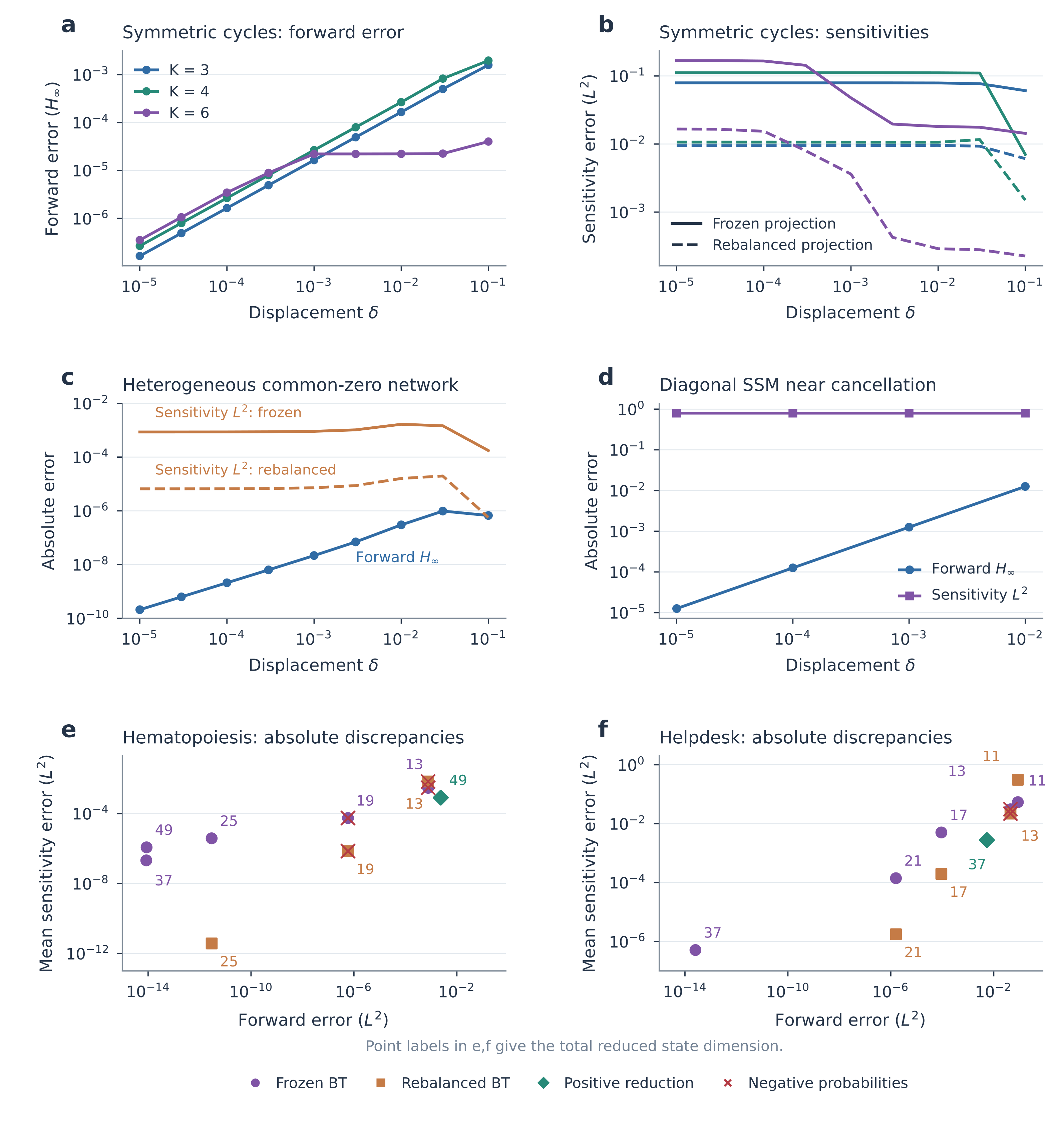}
\caption{\textbf{Absolute forward and sensitivity errors near cancellation and in fitted networks.} \textbf{a,b}, Forward $H_\infty$ errors and sensitivity $L^2$ errors for symmetric Erlang cycles of orders $K=3,4,6$ as the displacement $\delta$ from cancellation decreases. Colors identify the clock order in both panels; solid and dashed curves in \textbf{b} denote frozen and rebalanced projections. \textbf{c}, Corresponding absolute errors in a heterogeneous common-zero network, separating forward fidelity from both sensitivity approximations. \textbf{d}, Forward $H_\infty$ and sensitivity $L^2$ errors after modal pruning of a diagonal state-space model. The different norms are labeled explicitly. \textbf{e,f}, Forward $L^2$ error versus mean parameter-sensitivity $L^2$ error for reduced hematopoiesis and Helpdesk networks. Point labels give total reduced state dimension; red crosses mark reductions that generate negative probabilities. Absolute errors expose cases with tiny forward discrepancies without dividing by values near floating-point precision. Unavailable or ill-conditioned rebalanced derivatives are omitted: dimensions 37 and 49 for hematopoiesis and 37 for Helpdesk. Positive reduced clocks remain probabilistically valid, with the displayed finite forward and sensitivity errors.}
\label{fig:supp_bt}
\end{figure}

\paragraph{Sensitivity loss near cancellation.}
Analytical Sylvester Riesz-projection derivatives have commutator residual $\le10^{-12}$ for symmetric Erlang cycles ($K=4,6$) and the heterogeneous $[4,3,3]$ network sharing $\zeta=-3$. Forward and sensitivity errors exhibit the distinct scalings of Theorem~\ref{thm:bt_distortion} (Supplementary Fig.~\ref{fig:supp_bt}a--c). In noise-free $K=4$ recovery at $\delta=0.005$--$0.05$, the full 12-state error is $\le2.1\times10^{-6}$, versus 3.5--3.6\% frozen-BT and 0.7\% rebalanced-BT bias. Starting optimization at $\delta=10^{-3}$, the initial KL discrepancy is $1.9\times10^{-9}$. Rebalanced derivatives agree with central differences within $1.41\times10^{-9}$, but require $O(D^3)$ solves per step and yield minimum probability $-2.19\times10^{-6}$ at $t=0.25$ (Table~\ref{tab:app_r10_theory}).

\paragraph{Compression of fitted networks.}
Tight balanced truncation of hematopoiesis and Helpdesk networks yields negative probabilities (minima $-2.09\times10^{-4}$ and $-4.79\times10^{-2}$). A 25-state frozen hematopoiesis projection has forward and mean-sensitivity $L^2$ discrepancies of $2.95\times10^{-12}$ and $3.86\times10^{-6}$, illustrating why absolute errors are preferable to ratios near numerical precision. Rebalancing is ill-conditioned near trailing singular values ($\sigma_{49}\approx2.2\times10^{-16}$) and incurs 26.8 ms of Lyapunov cost per step. Universal positive clocks avoid these solves and preserve non-negativity (Supplementary Fig.~\ref{fig:supp_bt}e,f; Table~\ref{tab:app_bt}).

\begin{table}[!htbp]
\centering
\caption{\textbf{Near-cancellation and compression of fitted real networks.} Top: synthetic Erlang cycles and a heterogeneous common-zero network, with frozen and rebalanced projections. Bottom: reduced hematopoiesis and Helpdesk models; negative probabilities and unavailable or ill-conditioned derivatives are reported separately.}
\label{tab:app_bt}
\drntable{\input{tables/tab_a10_bt_near_cancellation.tex}}
\end{table}

\subsection{Multiscale positive reduction}
\label{sec:supp_multiscale}

\paragraph{Generating network and calibration.}
Each node of a three-state cycle has a fast exponential branch of weight $\alpha_i$ and rate $\rho/m_{s,i}$, and a 20-stage mixed-Erlang slow branch of mean $m_{s,i}$. Keeping the fast branch and reducing the slow clock to eight stages reduces the network from 63 to 27 stages. Here $\rho$ is the slow/fast mean ratio.

The slow-clock calibration uses degree-three Chebyshev features of the normalized log coordinate $c\in[1.6,7.6]$, clipped exponentials for rates and softmax for entry weights. At unit mean (Section~\ref{sec:supp_positive}), its loss is mean squared survival error plus six times the mean squared $\partial S/\partial\log c$ error and $10^{-6}\|\psi\|^2$. Hyper-Pos-Fwd sets the derivative weight to zero. Both use 17 linearly spaced anchors, 55 times on $[0,3.6]$ and three L-BFGS-B starts of up to 300 iterations, selected by calibration loss. Evaluation uses 37 coordinate values, forward-error sweeps at $\rho\in\{2,5,10,20,40\}$ and recovery at $\rho=12$.

\paragraph{Clock coordinates and distributional moments.}
The coordinate $c$ determines the 20-stage mixture weights $w_j(c)\propto\exp[-(j-c)^2/(2\sigma^2)]$, $\sigma=0.55$. For $N\sim w(c)$, the reference moment shape is
\begin{equation}
\label{eq:supp_multiscale_keff}
 k_{\mathrm{eff,full}}(c)=\frac{\E[N]^2}{\E[N]+\Var(N)}.
\end{equation}
On $c\in[1.6,7.6]$, the evaluated reference shapes lie in $[1.375,7.301]$, below $c$ by at most 0.310. Eight stages therefore satisfy the necessary moment-order condition of Theorem~\ref{thm:converse} on this interval. The calibration enforces the mean but not the variance.

For the reduced $K_r=8$ sequential Coxian clock, define $\mu_j=\sum_{u=j}^{K_r}r_u^{-1}$ and $v_j=\sum_{u=j}^{K_r}r_u^{-2}$ for each entry stage. With weights $b_j$, its moments and shape are
\[
 M_1=\sum_j b_j\mu_j,\qquad M_2=\sum_j b_j(v_j+\mu_j^2),\qquad
 k_{\mathrm{eff,red}}=\frac{M_1^2}{M_2-M_1^2}.
\]
These expressions agree within $10^{-12}$ with the column-generator identities $M_1=-\one^\top T^{-1}b$ and $M_2=2\one^\top T^{-2}b$. Across the calibration interval, realized slow-clock shapes span $[1.366,5.958]$ (Hyper-Pos-Sens) and $[1.419,6.465]$ (Hyper-Pos-Fwd), despite their shared reference coordinates.

For a two-component waiting-time law with slow moments $M_1,M_2$, fast mean $m_f=m_s/\rho$ and fast-branch weight $\alpha$, the total moments are
\[
 m_{\mathrm{tot}}=(1-\alpha)M_1+\alpha m_f,\qquad
 M_{2,\mathrm{tot}}=(1-\alpha)M_2+2\alpha m_f^2,\qquad
 k_{\mathrm{tot}}=\frac{m_{\mathrm{tot}}^2}{M_{2,\mathrm{tot}}-m_{\mathrm{tot}}^2}.
\]
We evaluate the fitted coordinate, mapped reference shape $k_{\mathrm{eff,full}}(\widehat c)$, realized slow-clock shape and total moments separately. Realized moments are reported for the full and calibrated positive Coxian laws; probability-invalid signed approximations cannot be interpreted as waiting-time laws.

\paragraph{Paired snapshot recovery.}
For 30 paired datasets, node-specific slow means, coordinates and fast weights are uniform on $[1.6,3.2]$, $[3.2,7.2]$ and $[0.22,0.58]$, respectively. Each of three fresh preparations supplies 370 cells at nine times $0.05,0.15,0.35,0.70,1.15,1.75,2.5,3.5,4.8$ (9,990 cells).

All models fit nine transformed parameters from a common perturbed initialization (L-BFGS-B, 180 iterations, squared-parameter penalty $10^{-5}$). The likelihood floors probabilities at $10^{-12}$ and renormalizes. Probability validity is assessed before clipping at 25 times on $[0.005,0.25]$, counting fits with probabilities below $-10^{-9}$. Jacobian errors use the transformed fitting coordinates, including $\log c$ for the local survival derivative, rather than moment-shape derivatives (Fig.~\ref{fig:compression}d,f; Table~\ref{tab:supp_multiscale_forward}).

\paragraph{Sensitivity fidelity and moment recovery.}
Sensitivity calibration reduces local derivative error 2.19-fold and approximately halves the network shape-coordinate Jacobian discrepancy relative to forward-only calibration, with a 7.5-fold fitting speedup over the full model (Table~\ref{tab:app_multiscale_ssm}A). Both positive reductions retain valid probabilities. In the timing comparison, their joint recovery counts are 16/30 (Hyper-Pos-Sens) and 21/30 (Hyper-Pos-Fwd), versus 21/30 for the full model.

The moment-based comparison (Table~\ref{tab:supp_multiscale_moments}) distinguishes the properties of the inferred law from its parameter coordinates. Forward-only calibration slightly improves realized slow-clock shape recovery, whereas sensitivity calibration gives lower median errors in the total mean and shape (2.2\% and 4.5\%), comparable to the full law. Neither plain reduction achieves joint recovery, and balanced truncation gives negative early probabilities in 18/30 fits.

The two numerical evaluations are reported separately: Hyper-Pos-Sens has coordinate errors of 13.9\% and 14.1\% (16 and 17 joint recoveries), and plain moment matching has errors of 21.3\% and 22.5\%. The source of these differences remains unresolved; moment conversion alone cannot account for them.

\begin{table}[!htbp]
\centering
\caption{\textbf{Multiscale recovery of coordinates and waiting-time moments.} Median relative RMS errors over 30 paired datasets. Mapped $k$ is the reference moment shape at the fitted coordinate $c$; realized $k$ is the fitted slow-clock moment shape. Parentheses give joint recoveries (three block errors below 15\%). Total mean and shape concern the overall mixture. Realized-law metrics are available for the full and calibrated positive Coxian clocks. Neg. counts fits with negative early probabilities.}
\label{tab:supp_multiscale_moments}
\drntable{\begin{tabular}{@{}lccccccc@{}}
\hline
Model & Dim. & Coordinate $c$ & Mapped $k$ & Realized $k$ & Total mean & Total shape & Neg. \\
\hline
Full Hyper-Erlang & 63 & 13.5\% (21) & 14.4\% (18) & 14.4\% (18) & 2.4\% & 4.9\% & 0/30 \\
Hyper-Pos-Sens & 27 & 14.1\% (17) & 14.9\% (15) & 15.4\% (13) & 2.2\% & 4.5\% & 0/30 \\
Hyper-Pos-Fwd & 27 & 14.4\% (21) & 15.3\% (14) & 15.0\% (15) & 2.5\% & 5.0\% & 0/30 \\
Balanced truncation & 27 & 16.6\% (12) & 17.5\% (10) & -- & -- & -- & 18/30 \\
Plain-ME moment match & 27 & 22.5\% (0) & 23.6\% (0) & -- & -- & -- & 0/30 \\
Plain-ME truncation & 27 & 58.9\% (0) & 62.4\% (0) & -- & -- & -- & 0/30 \\
\hline
\end{tabular}}
\end{table}

\begin{table}[!htbp]
\centering
\caption{\textbf{Multiscale compression and state-space adaptation.} A: timing and fitted-coordinate recovery for 30 paired datasets at $12\times$ mean separation (9,990 cells); moment recovery is in Table~\ref{tab:supp_multiscale_moments}. B: ten-seed medians after pruning a 24-complex-mode, four-channel S4D layer to $r\in\{6,8,12,16\}$ and adapting for 250 Adam steps in Regime B, with a frozen-pole adapter at $r=10$.}
\label{tab:app_multiscale_ssm}
\textbf{A}\quad Multiscale timing and coordinate recovery\par\smallskip
\drntable{\begin{tabular}{@{}lrrrrccc@{}}\hline
Model & Dim. & Slow mean (\%) & Coord. $c$ (\%) & Weight $\alpha$ (\%) & KL & Hits / Neg. & Time (ms)\\\hline
Full Hyper-Erlang & 63 & 3.1 & 13.5 & 4.7 & 0.00028 & 21/30 / 0/30 & 1494.9\\
Hyper-Pos-Sens & 27 & 3.8 & 13.9 & 5.5 & 0.00030 & 16/30 / 0/30 & 200.3\\
Hyper-Pos-Fwd & 27 & 3.3 & 14.4 & 4.6 & 0.00027 & 21/30 / 0/30 & 202.6\\
Balanced truncation & 27 & 4.1 & 16.6 & 4.7 & 0.00041 & 12/30 / 18/30 & 236.0\\
Plain-ME truncation & 27 & 103.6 & 58.9 & 90.8 & 0.00543 & 0/30 / 0/30 & 305.3\\
Plain-ME moment match & 27 & 25.2 & 21.3 & 37.8 & 0.02240 & 0/30 / 0/30 & 504.4\\\hline
\end{tabular}}\par\medskip
\textbf{B}\quad State-space pruning and adaptation\par\smallskip
\drntable{\begin{tabular}{@{}lrrrrrrl@{}}\hline
Pruning rule & $r=6$ B-MSE & $r=8$ B-MSE & $r=12$ $\Delta A$ & $r=12$ B-MSE & $r=16$ B-MSE & PEFT $r=10$ & B probes\\\hline
Unpruned (24 modes) & 0.00043 & 0.00043 & 0 & 0.00043 & 0.00043 & 0.00490 & No\\
Hankel energy & 0.02854 & 0.01946 & $3.74\times10^{-4}$ & 0.00819 & 0.00175 & 0.02119 & No\\
Spectral coverage & 0.02329 & 0.01618 & $3.79\times10^{-2}$ & 0.00646 & 0.00302 & 0.03308 & No\\
Marginal residue gradient & 0.02449 & 0.01738 & $2.40\times10^{-4}$ & 0.00866 & 0.00331 & 0.02172 & 4\\
Sens-OMP & 0.01941 & 0.01257 & $4.35\times10^{-2}$ & 0.00482 & 0.00230 & 0.01901 & 4\\
Random uniform & 0.01941 & 0.01354 & $3.60\times10^{-2}$ & 0.00541 & 0.00213 & 0.02855 & No\\\hline
\end{tabular}}
\end{table}

\begin{table}[!htbp]
\centering
\caption{\textbf{Network forward errors across timescale separations.} Maximum absolute occupation discrepancies from the full 63-state Hyper-Erlang network for 27-state approximations. Dashes indicate non-finite evaluations. Figure~\ref{fig:compression}f gives the corresponding shape-coordinate Jacobian discrepancies.}
\label{tab:supp_multiscale_forward}
\drntable{\begin{tabular}{rccccc}\hline
Slow/fast mean ratio & Hyper-Pos-Sens & Hyper-Pos-Fwd & Plain trunc. & Moment match & BT\\\hline
2 & 0.0273 & 0.00518 & 0.0746 & 0.0669 & 0.529\\
5 & 0.0212 & 0.0049 & 0.064 & 0.0887 & --\\
10 & 0.0182 & 0.00476 & 0.13 & 0.133 & --\\
20 & 0.0171 & 0.00478 & 0.204 & 0.203 & --\\
40 & 0.0167 & 0.00485 & 0.275 & 0.291 & --\\\hline
\end{tabular}}
\end{table}

\subsection{Implications for neural state-space models}
\label{sec:supp_ssm}

A four-mode diagonal S4D example removes a conjugate pair contributing $6.58\times10^{-10}$ to the initial loss. Pruned Adam optimization stalls at MSE 0.0210 versus $6.10\times10^{-14}$ without pruning (Table~\ref{tab:app_r10_theory}; Supplementary Fig.~\ref{fig:supp_bt}d). We next examine adaptation in a pretrained layer.

\paragraph{Source and target systems.}
The output is a causal four-channel convolution with a ten-mode kernel. Input channels contain three Gaussian pulses and a low-frequency sinusoid. Five damped cosine modes and five slowly decaying resonant sine/cosine modes share coupling matrices across regimes. The resonant amplitude increases from 0.03 (A) to 0.95 (B), with frequencies multiplied by 1.04 in B. Each sequence contains 128 samples at intervals of 0.08; ten paired seeds each use 48 training and 32 test sequences per regime.

A 24-complex-mode (48-real-state), four-channel S4D layer is pretrained for 260 Adam steps (learning rate 0.03, weight decay $2\times10^{-4}$; source median MSE $2.56\times10^{-4}$). After pruning to $r\in\{6,8,12,16\}$, it adapts for 250 steps (learning rate 0.025, weight decay $10^{-5}$); a frozen-pole adapter uses $r=10$. Methods share pretrained weights and target data within each seed.

\paragraph{Mode selection.}
Sens-OMP evaluates mode-residue sensitivity blocks $G_j$ on four Regime-B probes, stacking output-loss gradients with respect to input/output residues. It greedily maximizes the squared Frobenius norm of the projection of the full sensitivity response onto the selected span, equivalently minimizing the Schur-complement residual.

Spectral coverage uses standardized $(\log|\mathrm{Re}\,\lambda_j|,\mathrm{Im}\,\lambda_j)$, starting at the highest-energy mode. Its greedy score weights normalized spectral separation, Hankel energy and inverse square-root decay by 0.70, 0.20 and 0.10. Marginal gradient ranking weights normalized residue sensitivity and predictive energy by 0.65 and 0.35. Hankel and spectral-coverage selection use no target observations.

\paragraph{Adaptation following a regime shift.}
Sens-OMP gives the lowest median post-shift MSE among 12-mode models (0.00482 versus 0.00819 for Hankel pruning); Hankel selection leads among 16-mode models. The unpruned layer remains more accurate. The mode-budget dependence and frozen-pole results are shown in Supplementary Fig.~\ref{fig:supp_multiscale_ssm} and Table~\ref{tab:app_multiscale_ssm}B.

\begin{figure}[!htbp]
\centering
\includegraphics[width=\textwidth,keepaspectratio]{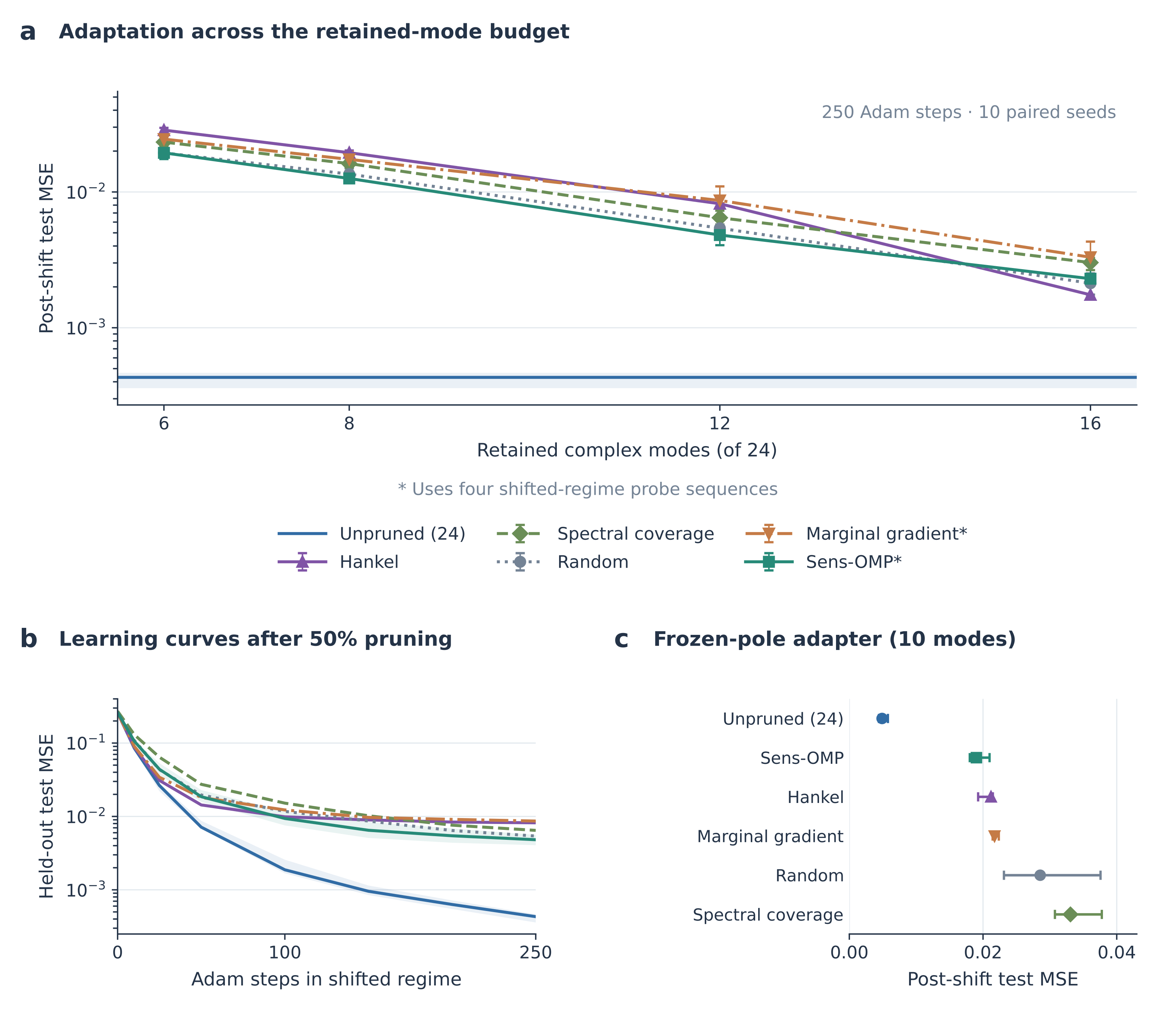}
\caption{\textbf{Sensitivity-informed mode selection and adaptation in a trained state-space layer.} A 24-complex-mode, four-channel diagonal S4D layer is pretrained in Regime~A and adapted to shifted Regime~B across ten paired seeds. \textbf{a}, Held-out mean squared error after 250 Adam steps as a function of the retained-mode budget; markers and whiskers show medians and interquartile ranges (IQRs). The horizontal line and band give the unpruned reference. Marginal-gradient selection and Sens-OMP use four Regime-B probe sequences; Hankel, random and spectral-coverage selection do not. Hankel gives the lowest median among pruned methods at 16 modes, so the relative advantage depends on the budget. \textbf{b}, Adaptation trajectories after retaining 12 modes, with median curves and IQR bands for the unpruned and Sens-OMP models. \textbf{c}, Frozen-pole adapter fine-tuning with ten retained modes, showing medians and IQRs; the unpruned reference retains all 24 modes.}
\label{fig:supp_multiscale_ssm}
\end{figure}

\subsection{Information-guided observation allocation and recovery}
\label{sec:supp_fisher_design}

\paragraph{Observation allocation and paired evaluation.}
Uniform and Fisher-guided allocation (equation~\eqref{eq:a_optimal}) are compared in six cyclic/branching Gamma regimes, each with ten paired 10,000-cell datasets (noise seeds $101,202,\ldots,1010$). In the Gamma and 41-level persistent-trait comparisons, \nomass{}\cite{pelissier2026} uses stages of $400+2{,}400+7{,}200$ cells. High-dimensional Monte Carlo search uses differential evolution followed by Powell refinement. The broad cyclic phase-type design reuses the specified ten datasets.

Attainment requires sustained success through the final incumbent, including unsuccessful fits in the denominator. Cold runtime comparisons use shared successes. Within-regime sign tests and exact intervals use Holm correction within each six-regime family. Figure~\ref{fig:inference}a--c and Table~\ref{tab:app_fisher} give allocation, recovery and timing results.

\begin{table}[!htbp]
\centering
\caption{\textbf{Information-guided parameter recovery.} Median relative RMS errors, joint hits ($\le5\%$ rate/mean, $\le10\%$ shape) and gains. \textbf{a}, Summary across the Gamma, persistent-trait and high-dimensional suites; speedups are paired on 46/60 and 8/10 shared successes, respectively. High-dimensional median errors and state reductions are for $V=12$ (48 parameters), with successes across all sizes. \textbf{b}, Per-regime Gamma results (ten paired datasets per regime, 10,000 cells), with cold speedup ratios on the number of shared successes shown in parentheses.}
\label{tab:app_fisher}
\label{tab:app_nomass_regimes}
\textbf{a}\quad Summary of recovery benchmarks\par\smallskip
\drntable{\input{tables/tab2_fisher_and_traits.tex}}\par\medskip
\textbf{b}\quad Per-regime Fisher-design results\par\smallskip
\drntable{\input{tables/tab_a4_nomass_regimes.tex}}
\end{table}

\subsection{Neural recovery of distributional structure}
\label{sec:supp_neural_clocks}

\paragraph{Moment-matched ground truth.}
The simulator is a three-state directed cycle with $m_i^0=(1.8,2.0,2.2)$, trait $x\in\{-1,1\}$ and exposure $u\in\{0,1\}$. Two stage-count laws place weights $(1/7,6/7)$ on $(2,9)$ and $(6/7,1/7)$ on $(7,14)$. Both have mean 8 and variance 6; with rate $8/m_i^0$, their normalized residence-time variance is $14/64$. The entry-context blend is $\pi(x,u)=[1+x(1-u/2)]/2$. Exposure rescales speed by $e^{0.4u(t)}$ without changing the entry mixture.

For out-of-family truth, two unit-mean lognormal mixtures share variance $14/64$. At weights $p\in\{0.18,0.82\}$, component means are $1-\sqrt{0.12(1-p)/p}$ and $1+\sqrt{0.12p/(1-p)}$. Both log-variances equal $\log[(1+14/64)/(1+0.12)]$; log-locations are log component means minus half this variance. The entry blend and speed rescaling are unchanged. Phase-type truth uses matrix exponentials; lognormal truth uses renewal quadrature (128 bins/unit). Learners receive only snapshots and context.

\paragraph{Snapshot supervision and temporal holdout.}
For every trait and initial state, training uses fresh cohorts at exposures 0 and 1, age-0.75 cohorts and fresh cohorts with a pulse on $[1,2)$. Training times are $0.5,1,1.5,2,3,4$; test times are $0.25,0.75,1.25,1.75,2.5,3.5,4.5$, with age 1.5 for aged/pulse cohorts and exposure on $[0.5,1.5)$. Ten paired seeds (301--310) each use 8,000 training and 1,600 test cells. Unlike fresh-only transfer (Section~\ref{sec:supp_temporal}), this tests unseen ages and pulse schedules after mixed-protocol training.

\paragraph{Distributional recovery.}
Under phase-type truth, the flexible clock recovers 6.91 of the true 8.10 pp early-exit contrast, versus 1.19 pp for the mean-and-shape model (survival RMS 0.0185 versus 0.0321). At $\Delta t=0.05$, Neural-SMM, EffAge-SMM and EffAge-EntryCtx recover 6.19, 4.27 and 3.63 pp. Under lognormal-mixture truth (13.86 pp), DRN and the two effective-age models recover comparable contrasts (8.66, 8.63 and 8.58 pp). See Fig.~\ref{fig:inference}d, Supplementary Fig.~\ref{fig:neural}a--c and Table~\ref{tab:app_neural_smm}. Trajectory transfer is examined in Section~\ref{sec:supp_intervention}.

\subsection{Learning nonlinear contextual timing laws}
\label{sec:supp_nonlinear_context}

\paragraph{Ground-truth recurrent network and contextual timing laws.}
We test learning of interacting contextual effects on timing laws in a recurrent network with states A, B and C ($i=0,1,2$) and fixed routing
\begin{equation}
\label{eq:supp_nlc_routing}
 R=\begin{pmatrix}
 0 & 0.30 & 0.80 \\
 0.75 & 0 & 0.20 \\
 0.25 & 0.70 & 0
 \end{pmatrix}
\end{equation}
and context $c=(u,v,z)\in[-1,1]^3$. The generating log mean is
\begin{equation}
\label{eq:supp_nlc_mean}
 \log\frac{m_i(c)}{m_i^0}
 =0.35\sin\!\left(\frac{\pi u}{2}\right)
 +0.45\,s_i u v
 +0.25(z^2-0.5)
 +0.20\,v z,
\end{equation}
where $m^0=(0.8,1.2,1.6)$ and $s=(1,-1,0.7)$ give opposite $uv$ interactions in A and B. The mixed-Erlang density is
\begin{equation}
\label{eq:supp_nlc_density}
 f_i(\tau\mid c)=\sum_{k\in\{2,6,12\}} w_{i,k}(c)\,\operatorname{Erlang}\!\bigl(\tau;\,k,\lambda_i(c)\bigr),
 \qquad
 w_i(c)=\operatorname{softmax}\!\bigl(\ell_i(c)\bigr),
 \qquad
 \lambda_i(c)=\frac{\sum_{k\in\{2,6,12\}} k\,w_{i,k}(c)}{m_i(c)},
\end{equation}
with nonlinear, interacting mixture logits
\begin{equation}
\label{eq:supp_nlc_logits}
 \begin{aligned}
  \ell_{i,2}(c)&=1.4\sin\!\left(\frac{\pi u z}{2}\right)+0.6\,v+\beta_i,\\
  \ell_{i,6}(c)&=-0.8\cos(\pi v)+0.9\,u v-0.5\,\beta_i,\\
  \ell_{i,12}(c)&=0.9\,v z-0.7\sin\!\left(\frac{\pi u}{2}\right),
 \end{aligned}
\end{equation}
where $\beta=(-0.5,0,0.5)$. Across 125 contexts, means span $[0.306,4.306]$ and shapes $k_i(c)=m_i(c)^2/\Var(\tau_i\mid c)$ span $[0.806,5.785]$.

For out-of-family truth, replace each Erlang component by $\operatorname{LogNormal}(\mu_k(c),\sigma_k^2)$ with $\sigma_k^2=\log(1+1/k)$ and $\mu_k(c)=\log(k/\lambda_i(c))-\sigma_k^2/2$, preserving the mixture weights, conditional means and variances. The mixed-Erlang (ME) and lognormal-mixture (LN) laws have the same conditional first two moments. Learners receive the observations, not the generating relationships.

\paragraph{Observation design.}
We sample contexts on the five-point grid $u,v,z\in\{-1,-0.5,0,0.5,1\}$ with indices $a,b,d\in\{0,\ldots,4\}$. With $q=(a+2b+3d)\bmod5$, training uses $q\in\{2,3,4\}$ (75 contexts), validation $q=1$ (25) and testing $q=0$ (25). Fresh cohorts start only in A and B, with 128 independent cells at each time $t\in\{0.15,\allowbreak 0.3,\allowbreak 0.5,\allowbreak 0.75,\allowbreak 1,\allowbreak 1.4,\allowbreak 2,\allowbreak 2.8,\allowbreak 4,\allowbreak 5.5,\allowbreak 8,\allowbreak 12\}$. Each of ten paired seeds (401--410) therefore uses 230,400 training cells per truth regime.

Mixed-Erlang truth uses $36\times36$ matrix exponentials, agreeing with the $48\times48$ binary-powering solver to $5.50\times10^{-15}$. Lognormal truth uses renewal quadrature (120 bins/unit); doubling resolution changes probabilities by at most $3.80\times10^{-6}$ (mean KL $1.16\times10^{-12}$ nats).

\paragraph{Local identifiability.}
At every training context, the Jacobian of 48 independent snapshot probabilities with respect to nine generating parameters (three log means, six logit contrasts) has rank 9. Minimum singular values span $[3.74\times10^{-3},3.20\times10^{-2}]$; the median condition number is 111.3 (range 49.7--445.0). Noiseless oracle fits at ten contexts from random starts recover the generating family with maximum KL $3.52\times10^{-14}$, relative mean error $2.33\times10^{-7}$ and mixture-weight error $2.26\times10^{-6}$. Identifiability here concerns the local generating family, rather than unrestricted mixtures or neural weights.

\paragraph{Contextual and distributional parameterizations.}
All seven models receive identical observations and known routing. To distinguish contextual from distributional expressivity, the factorial comparison varies the contextual map and clock family. An additive spline and two parameter-matched neural models provide further references. Let $e_i$ denote the one-hot state vector.

\begin{itemize}[leftmargin=1.2em,itemsep=1pt,topsep=2pt]
\item \emph{Affine Mean--Shape DRN} (24 parameters): state-specific affine $[1,u,v,z]\mapsto(\log m_i,\text{raw }k_i)$, with moment-matched $K=16$ and $k\in[1.05,15.55]$.
\item \emph{Affine Mixture DRN} (204): affine $[1,u,v,z]\mapsto(\log m_i,\ell_{i,1:16})$.
\item \emph{Additive Spline Mixture DRN} (663): 13 state-specific additive cubic B-spline basis functions ($C^2$, clamped, interior knot 0, explicit linear terms, no cross-terms, QR-orthogonalized to condition number 1 on the five-point grid) output log mean and 16 logits.
\item \emph{Neural Mean--Shape DRN} (290): shared $6\to32\,\tanh\to2$ MLP, inputs $[u,v,z,e_i]$, moment-matched $K=16$.
\item \emph{Neural Mixture DRN} (785): shared $6\to32\,\tanh\to17$ MLP with the same inputs, outputting log mean and 16 mixture logits ($\lambda_i=\E[S_{\mathrm{st}}]/m_i$).
\item \emph{Context Neural-SMM} (781): hazard MLP $8\to78\,\tanh\to1\,\mathrm{softplus}$, inputs $[e_i,u,v,z,a/3,\log(1+a)]$; Volterra step $0.05$ (241 age bins), constant tail hazard beyond age 12.
\item \emph{Context Latent ODE} (795): latent encoder $6\to8$, vector field $14\to28\,\tanh\to11$, positive rates through $R$ and RK4 step $0.05$; occupation metrics only.
\end{itemize}

The mean--shape models exclude effective shapes below 1.05, affecting 33 of 375 generating laws (six of 75 test laws). Their errors reflect both the two-moment family and this constraint. Affine and additive maps exclude log-mean interactions by construction; the neural semi-Markov model allows interactions and flexible hazards.

\paragraph{Model selection and numerical resolution.}
All models minimize count-weighted NLL with matched three-start L-BFGS-B (17, 41, 89; 250 iterations each). On pilot seed 401, validation selects $L_2$ from $\{10^{-6},10^{-5},10^{-4},10^{-3},10^{-2},3\times10^{-2},10^{-1}\}$ (all selected values interior). Validation NLL also selects the start for each seed; test contexts are withheld throughout.

The exact-hazard Volterra oracle gives test KL (ME/LN) of $1.08\times10^{-3}/1.65\times10^{-3}$ at $\Delta t=0.10$, $2.66\times10^{-5}/2.74\times10^{-5}$ at 0.05 and $6.77\times10^{-6}/6.99\times10^{-6}$ at 0.025. At 0.05, oracle KL is over 60-fold below fitted Neural-SMM KL. Three paired refits (401--403) at 0.025 give median $E_{\mathrm{dist}}=0.0801/0.0855$ (0.0886/0.0884 at 0.05) and KL $0.00175/0.00229$, retaining the difference between learned models (Table~\ref{tab:app_nonlinear_context}C).

\paragraph{Contextual and distributional expressivity.}
The factorial comparison separates two sources of expressivity. Nonlinear contextual maps improve recovery over affine and additive maps. Flexible mixture clocks further reduce the neural mean--shape model's $E_{\mathrm{dist}}$ from 0.1031 to 0.0538 (ME) and 0.1078 to 0.0639 (LN), with paired differences $-0.0496$ [95\% CI $-0.0528,-0.0464$] and $-0.0451$ [$-0.0511,-0.0393$]. All ten seeds improve in both regimes.

Relative to Neural-SMM, the neural mixture DRN improves both occupation prediction and waiting-time recovery in every seed. The paired KL differences are $-0.00087$ (95\% CI $-0.00093,-0.00079$) under ME truth and $-0.00112$ ($-0.00121,-0.00098$) under LN truth.

This advantage extends to state C, which is never directly initialized. Its distributional errors are 0.0661 and 0.0774 under ME and LN truth, respectively, versus 0.1123 and 0.1096 for Neural-SMM; the corresponding DRN mean errors are 3.87\% and 4.59\%. See Supplementary Fig.~\ref{fig:supp_nonlinear_context}a,b and Table~\ref{tab:app_nonlinear_context}A,B.

\paragraph{Recovery of nonlinear contextual interactions.}
At the off-grid corners $u_\pm=v_\pm=\pm0.75$, $z=0$, we define
\[
 D_{uv}L_i=L_i(u_+,v_+,0)-L_i(u_+,v_-,0)-L_i(u_-,v_+,0)+L_i(u_-,v_-,0).
\]
For $L_i=\log m_i$, the true contrast is $1.0125s_i$. Affine and additive models give zero by construction (MAE 0.911). All three nonlinear architectures recover all three signs in every seed; the neural mixture DRN yields the lowest magnitude error (MAE 0.030/0.051 in ME/LN versus 0.071/0.114 for Neural-SMM, improving in 9/10 and 10/10 seeds).

For $D_{uv}F_i(0.5)$, the neural mixture DRN likewise recovers all signs and attains the lowest MAE (0.043/0.057). The affine mixture also recovers all early-exit signs (MAE 0.089/0.084), through the nonlinear map from affine log means and logits to cumulative probabilities, despite zero log-mean contrasts and $E_{\mathrm{dist}}>0.32$. Thus interaction signs alone do not suffice to establish distributional recovery (Supplementary Fig.~\ref{fig:supp_nonlinear_context}c; Table~\ref{tab:app_nonlinear_context}C).

\paragraph{Reconstruction of contextual response surfaces.}
On the $21\times21$ grid at $z=0$, median absolute mean errors span 0.005--0.032 and early-exit errors 0.010--0.019. The response surfaces visualize opposite mean interactions in A and B, the indirectly learned state C, and changes in shape and early-exit probabilities (Supplementary Fig.~\ref{fig:supp_nonlinear_context}d,e).

\begin{table}[!htbp]
\centering
\caption{\textbf{Nonlinear contextual timing-law recovery.} Medians over ten paired seeds on 25 test contexts (75 state-specific laws). A,B: factorial DRN comparison, additive splines and matched neural comparators under mixed-Erlang (ME) and lognormal-mixture (LN) truth. $E_{\mathrm{dist}}=W_1/m_{\mathrm{true}}$; hazard RMSE uses $S_{\mathrm{true}}\ge0.05$. Parentheses count seeds recovering all three interaction signs ($|D_{uv}|>10^{-6}$). C: off-grid contrasts ($u_\pm=v_\pm=\pm0.75,z=0$), exact-hazard oracle KL and three paired Neural-SMM refits at $\Delta t=0.025$ (481 age bins; seeds 401--403). The standard Volterra step is 0.05 (241 bins). Bold indicates the best value per column.}
\label{tab:app_nonlinear_context}
\drntable{\input{tables/tab_a19_nonlinear_context.tex}}
\end{table}

\begin{figure}[!htbp]
\centering
\includegraphics[width=\linewidth,height=0.80\textheight,keepaspectratio]{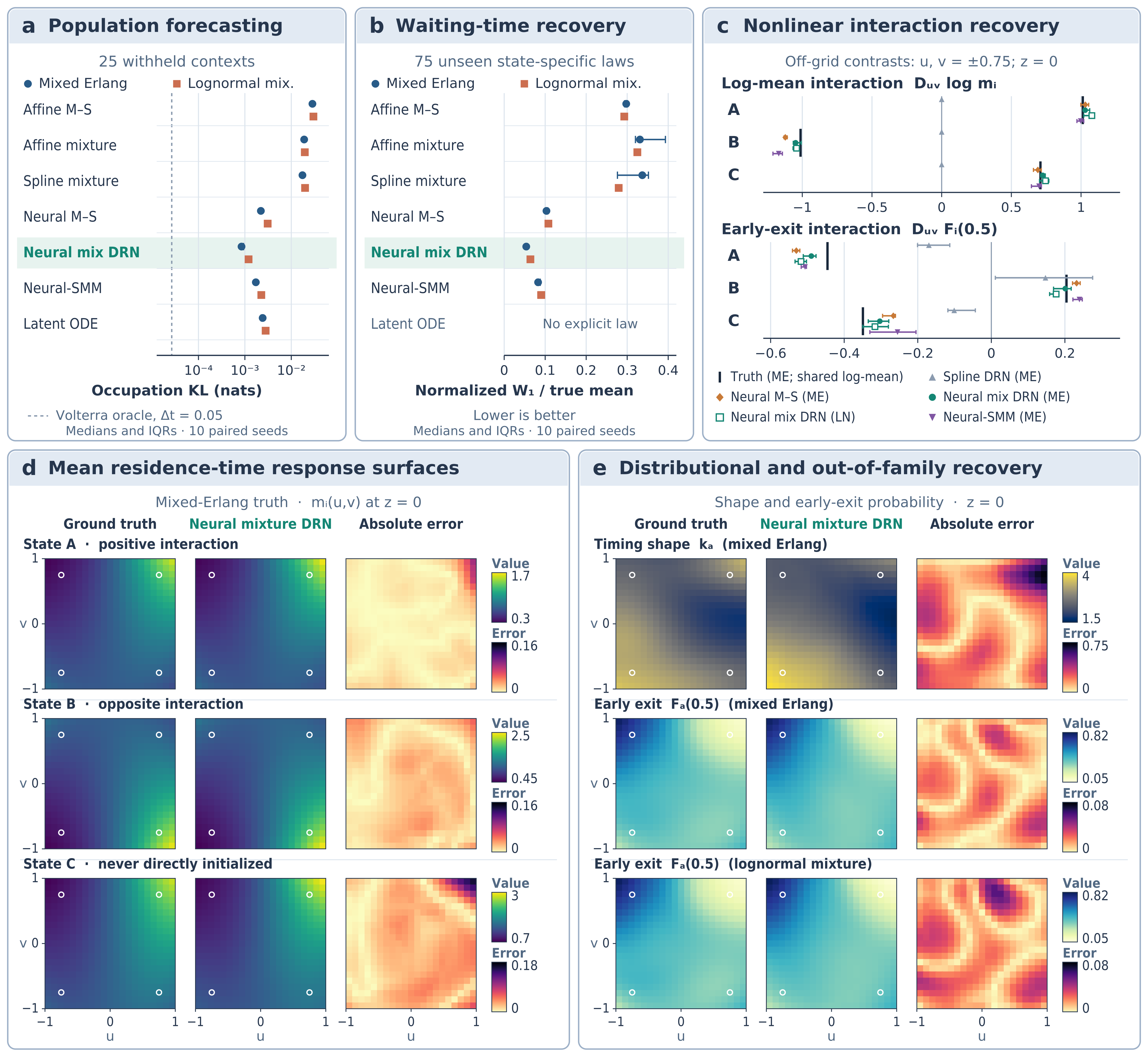}
\caption{\textbf{End-to-end discovery of nonlinear multivariate contextual timing laws from population snapshots.}
\textbf{a}, Held-out occupation forecasting KL across seven models on 25 withheld contexts under in-family mixed-Erlang (blue circles, ME) and out-of-family lognormal-mixture (orange squares, LN) truth. Markers and whiskers denote medians and IQRs across ten paired seeds; the dotted line marks the exact-hazard Volterra oracle at $\Delta t{=}0.05$.
\textbf{b}, Normalized Wasserstein-1 waiting-time error $E_{\mathrm{dist}}=W_1/m_{\mathrm{true}}$ across 75 unseen state-specific timing laws for the six explicit-clock models (medians and IQRs across the same seeds). The latent ODE has no explicit waiting-time law and is not scored on this metric.
\textbf{c}, Recovery of off-grid interactions in log mean residence time $D_{uv}\log m_i$ (top) and early-exit probability $D_{uv}F_i(0.5)$ (bottom) for states A, B and C at $u_\pm{=}v_\pm{=}\pm0.75$, $z{=}0$. Black reference bars show exact mixed-Erlang ground truth; the log-mean contrasts are identical under both truth families, whereas the early-exit contrasts differ. Fitted markers and whiskers summarize medians and IQRs across ten paired seeds for the indicated models and truth regimes.
\textbf{d}, Ground-truth, seed-median neural mixture DRN and absolute-error response surfaces for mean residence time $m_i(u,v)$ at $z{=}0$ under mixed-Erlang truth, showing the opposite interactions in states A ($s{=}+1$) and B ($s{=}-1$), and recovery in state C ($s{=}+0.7$), which was never directly initialized.
\textbf{e}, Corresponding distributional response surfaces for state A: timing shape $k_A(u,v)$ and early-exit probability $F_A(0.5\mid u,v)$ under mixed-Erlang truth, and early-exit probability under lognormal-mixture truth. In \textbf{d,e}, each truth--fit pair shares a value scale, absolute errors have separate scales, and white circles mark the four off-grid contrast points. See Supplementary Table~\ref{tab:app_nonlinear_context}.}
\label{fig:supp_nonlinear_context}
\end{figure}

\FloatBarrier

\subsection{Generalization under temporal interventions}
\label{sec:supp_intervention}

\paragraph{Wall-clock age representation.}
Neural-SMM represents mass on age bins $a_m=m\Delta t$, $m=0,\ldots,N_a-1$. The learned hazard $h_\phi(a_m;i,x,u(t_n))$ gives the exit probability $1-\exp(-h_\phi\Delta t)$. Survivors advance one bin (with overflow in the tail bin), and routed exits enter age zero. Its 181 parameters are matched to the 185-parameter conditional DRN; both use three-start L-BFGS-B over ten paired seeds (301--310).

\paragraph{Discretization and intervention error.}
Replacing the learned hazard with the exact fixed-context phase-type hazard isolates representational error. The grids $\Delta t\in\{0.125,0.05,0.025,0.0125\}$ use $N_a\in\{49,121,241,481\}$ (36--360 time steps). Fresh and aged oracle KL decreases at $O(\Delta t^2)$, to $8.09\times10^{-6}$ and $8.51\times10^{-6}$, whereas pulse KL approaches $4.62\times10^{-3}$ (3.19 pp). Switching hazards at elapsed wall-clock age loses the progression induced by exposure (Section~\ref{sec:supp_memory_models}).

Learned Neural-SMM improves substantially over generic neural baselines. Refining its grid to 0.0125 gives KL 0.00345 and pulse RMSE 3.55 pp, compared with DRN's 0.00197 and 1.54 pp. Fit cost increases from 1.39 to 110.18 s per seed over the sweep. Under lognormal-mixture truth at 0.025, DRN and Neural-SMM give KL 0.00514 and 0.00634, and pulse errors 2.34 and 4.58 pp. Supplementary Fig.~\ref{fig:neural}d,e and Table~\ref{tab:app_neural_smm} summarize the grid and parametric-clock comparisons.

\paragraph{Preserving internal progression through effective age.}
For the proportional interventions of Section~\ref{sec:supp_neural_clocks}, EffAge-SMM (180 parameters) learns $h_\phi(a_{\mathrm{eff}};i,x)$ and speed $r_\phi(i,x,u)=\exp(s_\phi(i,x)u)$. Mass-conserving semi-Lagrangian shifts advance effective age on $[0,9]$ (181 bins at step 0.05, 361 at 0.025). EffAge-EntryCtx (185 parameters) also tracks $u_{\mathrm{entry}}\in\{0,1\}$ to retain the entry law of each visit.

Exact-hazard effective age reduces pulse RMSE from 3.19 to 0.55 pp for phase-type truth (0.86 pp for lognormal truth). Without entry-context tracking, fresh-cohort KL remains $2.06\times10^{-3}$ and $4.93\times10^{-3}$, respectively. Retaining entry context restores grid convergence: at $\Delta t=0.125,0.05,0.025$, balanced KL is $(1.05\times10^{-3},1.64\times10^{-4},4.09\times10^{-5})$ for phase-type truth and $(1.31\times10^{-3},2.06\times10^{-4},5.13\times10^{-5})$ for lognormal truth. Finest-grid pulse errors are 0.13 and 0.16 pp (Supplementary Fig.~\ref{fig:neural}d).

\paragraph{Prediction, distribution recovery and numerical cost.}
At $\Delta t=0.05$, EffAge-SMM gives median KL 0.00162 and pulse error 1.19 pp under phase-type truth, compared with DRN's 0.00197 and 1.54 pp. Refinement to a step of 0.025 gives KL 0.00160 and leaves the pulse error unchanged. Under lognormal-mixture truth, EffAge-SMM reaches 0.00368 and 1.70 pp, versus DRN's 0.00514 and 2.34 pp. Retaining entry context removes the oracle discrepancy under grid refinement, but the fitted entry-context model has greater finite-sample variability and twice the state-array footprint of EffAge-SMM. Table~\ref{tab:app_neural_smm} reports the paired-seed summaries; Section~\ref{sec:supp_neural_clocks} gives the distinct distributional recovery comparison.

Effective-age gradient latencies span 76.8--364.3 ms and median three-start fit times 66.0--216.9 s per seed. DRNs avoid explicit age grids. The proportional interventions isolate the role of accumulated progression; non-proportional exposure-order effects and causal identification remain outside this benchmark.

\begin{table}[!htbp]
\centering
\caption{\textbf{Semi-Markov comparators and intervention transfer.} Top: ten-seed medians for phase-type (PH) and lognormal-mixture (LN) truth at $\Delta t=0.05$. Second: gradient latency and array size for Talbot-DRN ($1{,}000\times$ stiffness, $N_{\mathrm q}=12$) and mild Volterra ($\Delta t=0.05$; different stiffness). Third: four-grid wall-clock Neural-SMM convergence. Bottom: effective-age (180 parameters) and entry-context (185) models, ten paired seeds with three starts, and exact-hazard PH oracle KL. True early-exit contrasts are 8.10 pp (PH) and 13.86 pp (LN).}
\label{tab:app_neural_smm}
\drntable{\input{tables/tab_a15_neural_smm.tex}}
\end{table}

\subsection{Few-shot adaptation across systems}
\label{sec:supp_adaptation}

\begin{figure}[!htbp]
\centering
\includegraphics[width=\linewidth,height=0.75\textheight,keepaspectratio]{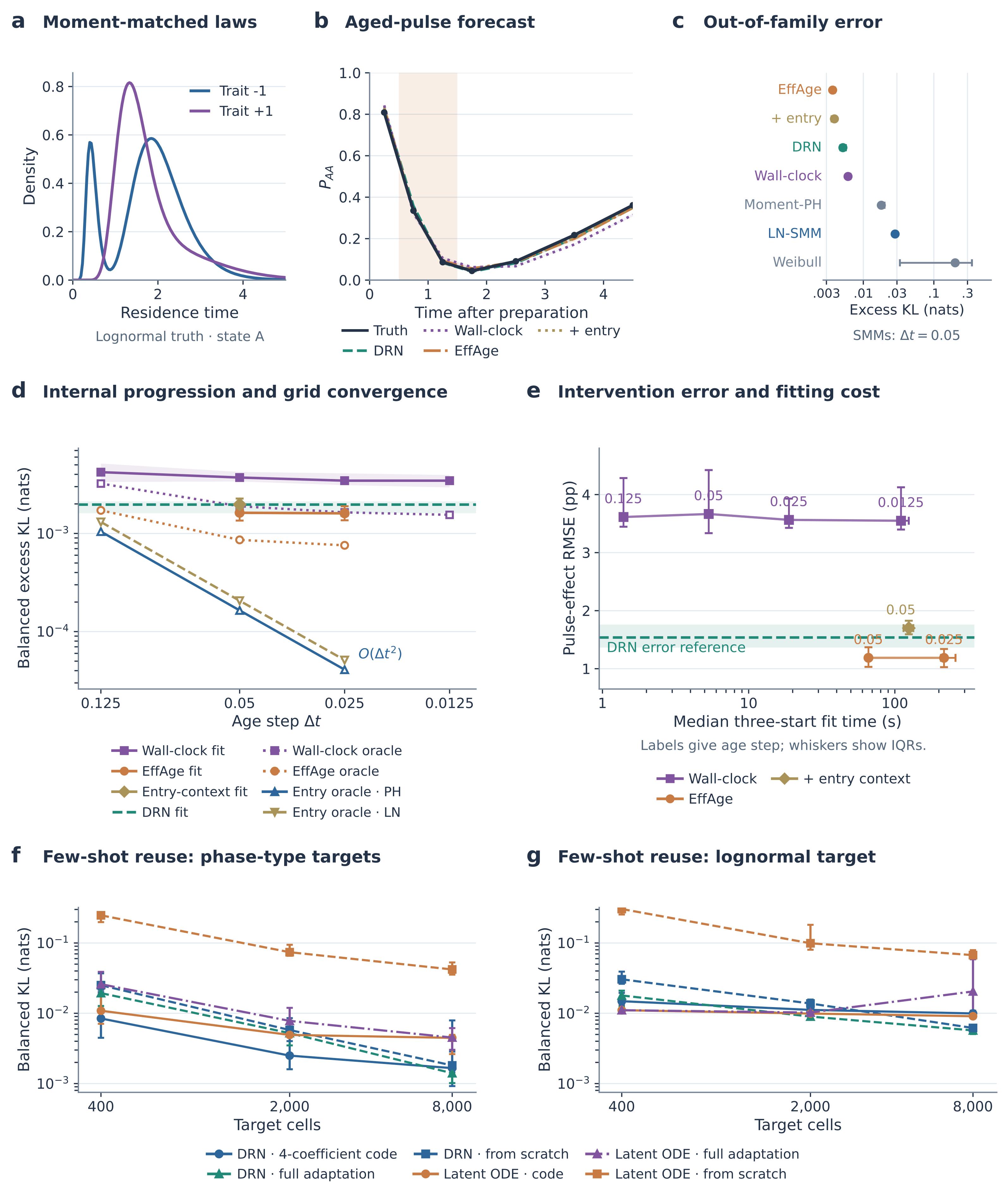}
\caption{\textbf{Neural-clock robustness, numerical convergence and reuse across systems.}
\textbf{a}, Moment-matched lognormal-mixture densities for state A.
\textbf{b}, State-A aged-pulse forecasts under lognormal-mixture truth (trait $-1$, initial state A, age 1.5), at seven common evaluation times; shading marks exposure during $[0.5,1.5]$.
\textbf{c}, Balanced excess KL under lognormal-mixture truth (Volterra step $\Delta t=0.05$).
\textbf{d}, Phase-type fitted and exact-hazard oracle grid-convergence results, including the lognormal entry-context oracle. The wall-clock sweep extends to $\Delta t=0.0125$; the entry-context oracle uses $0.125,0.05,0.025$.
\textbf{e}, Phase-type intervention RMSE versus three-start fitting time, with the continuous-time DRN median and IQR as reference. These are three-node intervention workloads, not matched-stiffness timings. Learned results in \textbf{b--e} summarize ten paired seeds (medians and IQRs where shown); oracle curves are deterministic.
\textbf{f,g}, Few-shot adaptation under phase-type (three target systems, 30 paired target--seed runs) and lognormal-mixture truth (one system, ten paired seeds), respectively. Markers and whiskers give medians and IQRs. See Supplementary Tables~\ref{tab:app_neural_smm} and~\ref{tab:neural}.}
\label{fig:neural}
\end{figure}

The transfer experiment uses 12 source networks, three phase-type targets and one lognormal-mixture target. At each target budget, four-coefficient adaptation of a shared timing basis is compared with full adaptation and training from scratch. Across 30 paired phase-type target--seed runs, four-coefficient adaptation gives KL 0.00844 at 400 cells and 0.00166 at 8,000 cells. The corresponding lognormal results use ten paired runs (Supplementary Fig.~\ref{fig:neural}f,g; Table~\ref{tab:neural}).

\begin{table}[!htbp]
\centering
\caption{\textbf{Conditional neural renewal clocks under temporal shifts and interventions.} Median held-out balanced excess KL across fresh, aged and intervention cohorts ($10$ paired seeds under phase-type and lognormal-mixture truth), mid-visit intervention RMSE (percentage points, pp), and phase-type-target few-shot adaptation KL at $400$ and $8{,}000$ target cells ($30$ paired target--seed runs). Bold values denote the best result among the architectures listed in this table; the stronger wall-clock and effective-age semi-Markov controls are reported separately in Supplementary Table~\ref{tab:app_neural_smm}. Dashes indicate architectures without shared-basis low-rank adaptation. See Fig.~\ref{fig:inference}d,f,g and Supplementary Fig.~\ref{fig:neural}.}
\label{tab:neural}
\drntable{\input{tables/tab3_neural_and_transfer.tex}}
\end{table}

\FloatBarrier
\section{Empirical applications and limits of mechanistic inference}
\label{sec:supp_empirical}
\label{sec:supp_biology}

\subsection{Bacterial cell-cycle kinetics}
\label{sec:supp_ecoli}

\paragraph{Data, model and birth-anchored observation protocols.}
The Tanouchi et al.\cite{tanouchi2017} data contain 18,972 cycles in 279 traces, partitioned into five disjoint microscopy-field folds. Three live states $\{0,1,2\}$ lead to absorbing division state 3, with three persistent speed classes. Laplace-domain propagation agrees with dense $72\times72$ exponentials within $6.47\times10^{-12}$.

\paragraph{Observation models.}
Retrospective progression trisects the running maximum of $(\log L(t)-\log L_{\mathrm{birth}})/(\log L_{\mathrm{div}}-\log L_{\mathrm{birth}})$ at $1/3,2/3$. Birth-assisted labels instead use instantaneous or running-maximum $\log(L(t)/L_{\mathrm{birth}})/\log2$.

Strict snapshots use training-fold live-length tertiles (fold~0 cutoffs in $\mu\mathrm m$: $[2.367,3.228]$, $[2.033,2.699]$, $[2.500,3.318]$ at 25, 27 and $37\,^{\circ}\mathrm C$). A four-parameter column-stochastic matrix $E\in[0,1]^{3\times3}$ optionally maps latent progression to length bins. Division remains an exact category. Binary fits use $(1-p_3,p_3)$; live-only fits use $(p_0,p_1,p_2)/(1-p_3)$ with symmetric clocks. PAVA+PCHIP estimates survival by isotonic regression of divided fractions and monotone cubic interpolation, from which density and hazard are obtained.

\begingroup
\small
\setlength{\tabcolsep}{3.5pt}
\renewcommand{\arraystretch}{1.12}
\begin{tabularx}{\linewidth}{@{}Xccccc@{}}
\hline
\textbf{Observation protocol} & \textbf{Age} & \textbf{Birth $L$} & \textbf{Final $L$} & \textbf{History} & \textbf{Divided} \\
\hline
Strict instantaneous length bins & Yes & No & No & No & Yes \\
Binary divided fraction & Yes & No & No & No & Yes \\
Live-only birth-assisted running maximum & Yes & Yes & No & Yes & No \\
Live-only retrospective progress & Yes & Yes & Yes & Yes & No \\
Birth-assisted instantaneous & Yes & Yes & No & No & Yes \\
Birth-assisted running maximum & Yes & Yes & No & Yes & Yes \\
Retrospective cumulative progress & Yes & Yes & Yes & Yes & Yes \\
\hline
\end{tabularx}
\par\smallskip
\emph{Information supplied by the observation protocol.} Age is time since birth; birth and final $L$ are individual lengths; history denotes prior individual growth observations; divided denotes access to divided counts. Live-only controls use the birth-assisted running-maximum or retrospective labels.
\endgroup

Birth-anchored snapshots are reconstructed from longitudinal recordings. The inferred progression states represent a model of the cell cycle rather than uniquely identified biological substates.

\paragraph{Information-matched sparse-snapshot recovery.}
We cross $T\in\{5,9,17\}$ observation times with $N\in\{250,1{,}000,4{,}000\}$ cells (five replicates at each temperature, 15 runs per regime). PAVA+PCHIP and the cold-start binary Frailty-DRN use identical divided counts; the full model also uses instantaneous length bins.

The binary DRN improves median KS, hazard RMSE and NLL in 5/9, 6/9 and 8/9 regimes, respectively. At 17 times and 250 cells, hazard error decreases from 1.44 to 0.48 (14/15 paired runs); with 1,000 cells, it decreases from 0.60 to 0.29 (14/15). However, the binary model gives larger KS errors than PAVA+PCHIP at five times with 250 or 1,000 cells.

Length bins improve each median metric in 8/9 regimes relative to binary DRN. At five times and 250 cells, KS decreases from 0.1588 to 0.0812; at 17 times and 250 cells, hazard error decreases to 0.30. These comparisons separate renewal smoothing from the additional timing information in live-cell measurements (Fig.~\ref{fig:applications}c; Table~\ref{tab:app_protocol_audit}B).

\paragraph{Strict-snapshot reconstruction of division-time laws.}
Independent strict-snapshot fits using the learned observation matrix recover the division-time distributions across temperatures (Table~\ref{tab:app_protocol_audit}C). At 25, 27 and $37\,^{\circ}\mathrm C$, fitted shapes are 14.85, 28.21 and 29.77 (pooled empirical: 12.84, 28.24, 28.19). Median division times are 66.1, 52.6 and 31.8 min (empirical: 64.9, 52.5, 31.8). Quantile discrepancies are at most 1.8 min and held-out KS ranges from 0.0461 to 0.0567.

\begin{figure}[!htbp]
\centering
\includegraphics[width=\linewidth,height=0.75\textheight,keepaspectratio]{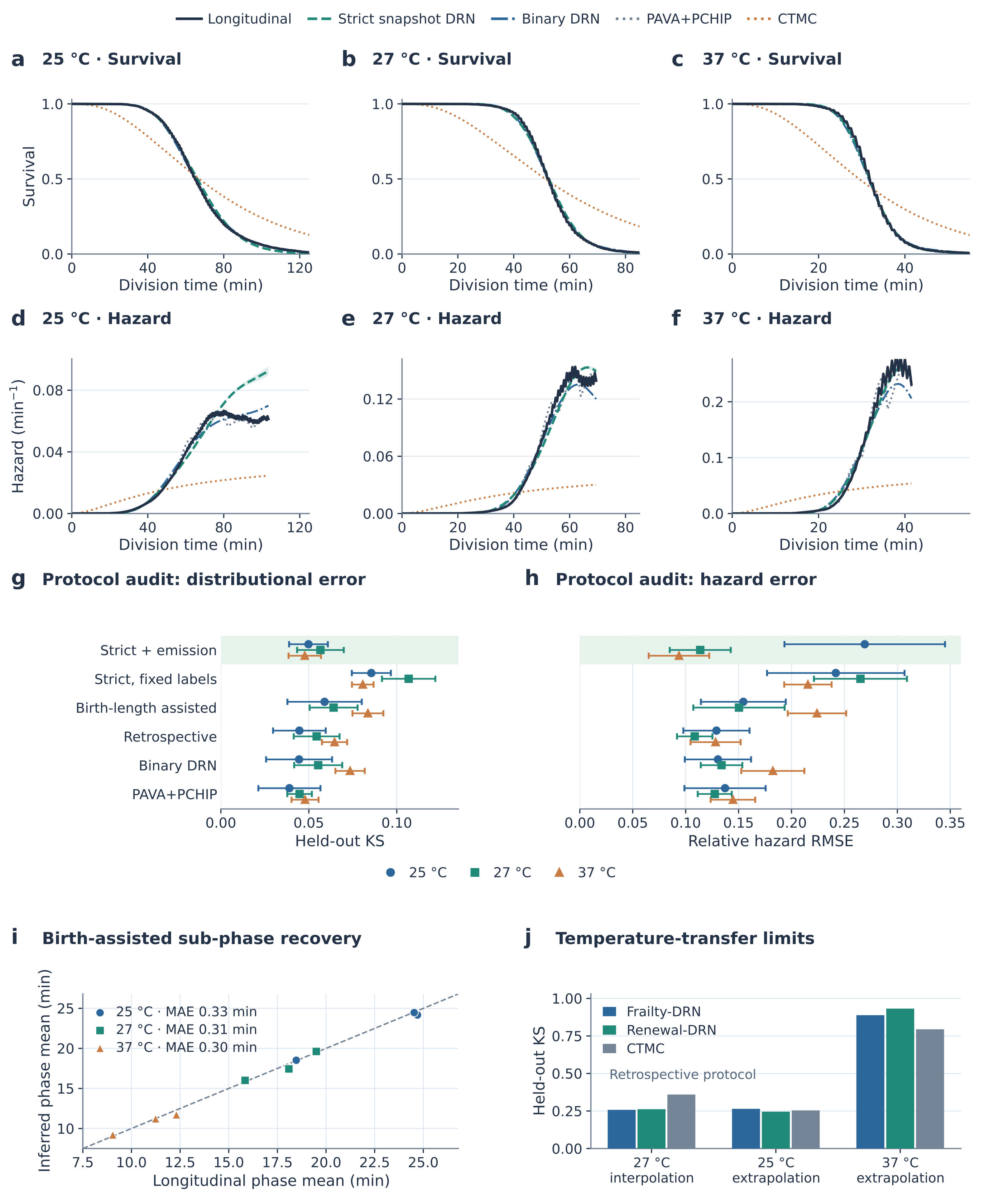}
\caption{\textbf{Observation protocols determine the bacterial timing information that can be recovered.}
\textbf{a--c}, Division-time survival functions at 25, 27 and $37\,^{\circ}\mathrm C$; \textbf{d--f}, hazard curves displayed over empirical $S(t)\geq0.05$ (error metric as defined in Section~\ref{sec:supp_metrics}). Fitted curves summarize five field-cluster folds (strict DRN bands: between-fold SD); the longitudinal reference pools the held-out cohorts. Strict DRN uses instantaneous length bins, a learned observation matrix and divided counts; binary DRN and PAVA+PCHIP use divided counts alone; a strict CTMC is also shown.
\textbf{g,h}, Five-fold protocol comparison (distinct from the independent distribution fits in \textbf{a--f}): held-out KS and relative hazard RMSE, mean $\pm$ SD. Fixed labels omit the observation matrix, birth-assisted labels use birth length, and retrospective progress uses eventual division length.
\textbf{i}, Birth-length-assisted monotone causal sub-phase recovery, additionally using the preceding trajectory; points are fold-averaged means, whereas MAEs summarize foldwise errors.
\textbf{j}, Retrospective leave-one-temperature-out KS, distinguishing interpolation from extrapolation. See Fig.~\ref{fig:applications}b,c and Supplementary Table~\ref{tab:app_protocol_audit}.}
\label{fig:supp_ecoli_val}
\end{figure}

Density errors are substantially smaller than CTMC errors (Fig.~\ref{fig:applications}b; Supplementary Fig.~\ref{fig:supp_ecoli_val}a--f). The independent distribution fits complement the phase-label and sparse-observation comparisons in panels A and B of Table~\ref{tab:app_protocol_audit}.

\paragraph{Phase-labeling sensitivity.}
The separate three-phase cyclic benchmark uses log-elongation trajectories; the Si et al.\cite{si2019} data contain 9,449 cycles. In a separate one-fold raw-length trisection, backward crossings at 25, 27 and $37\,^{\circ}\mathrm C$ number 4,300, 4,232 and 4,069, shortening apparent dwell sums to 41.8, 30.9 and 26.2 min. Uncorrected crossings underestimate fitted mean duration at the two lower temperatures (58.0 and 46.9 versus 67.7 and 53.4 min) and shape at $27\,^{\circ}\mathrm C$ (14.4 versus 28.2; at 25 degrees, 12.1 versus 12.8). The five-fold labeling comparison is shown separately in Supplementary Fig.~\ref{fig:supp_ecoli_val}g,h.

\paragraph{Observation dependence and temperature transfer.}
With dense divided fractions, PAVA+PCHIP already recovers marginal durations (KS 0.0390--0.0478). Retrospective Frailty-DRN gives KS 0.0448--0.0649 and relative hazard RMS error 0.11--0.13, with overlapping field-bootstrap shape intervals. Birth-assisted monotone labels recover sub-phase means within 0.30--0.33 min, whereas live-only observations constrain means more strongly than shapes.

Under retrospective labeling, leave-one-temperature-out interpolation at $27\,^{\circ}\mathrm C$ improves on CTMC (KS 0.258 versus 0.360; $W_1$ 6.41 versus 20.46 min), but extrapolation to $37\,^{\circ}\mathrm C$ fails (KS 0.889). This transfer experiment uses retrospective labels, rather than strict snapshots (Supplementary Fig.~\ref{fig:supp_ecoli_val}g--j; Table~\ref{tab:app_ecoli_val}B).

\begin{table}[!htbp]
\centering
\caption{\textbf{Longitudinal validation of bacterial and sleep timing laws.} A: five-fold field-cluster validation on 18,972 bacterial cycles using retrospective progress ($L_{\mathrm{div}}$), with 60-replicate field-bootstrap 95\% intervals for Frailty-DRN; strict-snapshot results are in Table~\ref{tab:app_protocol_audit}. B: leave-one-temperature-out Arrhenius transfer. C: five-fold participant-grouped Sleep-EDF validation (75 adults), with survival snapshots at 12 horizons from 0.5 to 45 min. Bold denotes the best metric within each comparison.}
\label{tab:app_ecoli_val}
\drntable{\input{tables/tab_a14_ecoli_mechanism.tex}}
\end{table}

\begin{table}[!htbp]
\centering
\caption{\textbf{Bacterial observation protocols and waiting-time recovery.} A: five-fold labeling, binary and live-only comparisons ($T=17$). B: sparse comparisons (15 runs per regime), with matched divided counts for PAVA+PCHIP (NP) and cold-start binary Frailty-DRN (Bin); full DRN also uses length bins. Bold denotes the best median; the right columns count paired improvements. C: independent five-fold strict-snapshot fits against held-out longitudinal distributions, including the 10th, 50th and 90th percentiles.}
\label{tab:app_protocol_audit}
\drntable{\input{tables/tab_a18_protocol_audit_and_convergence.tex}}
\end{table}

\FloatBarrier

\subsection{Cell differentiation and proliferation}
\label{sec:supp_differentiation}

\begin{figure}[!htbp]
\centering
\includegraphics[width=\textwidth,height=0.75\textheight,keepaspectratio]{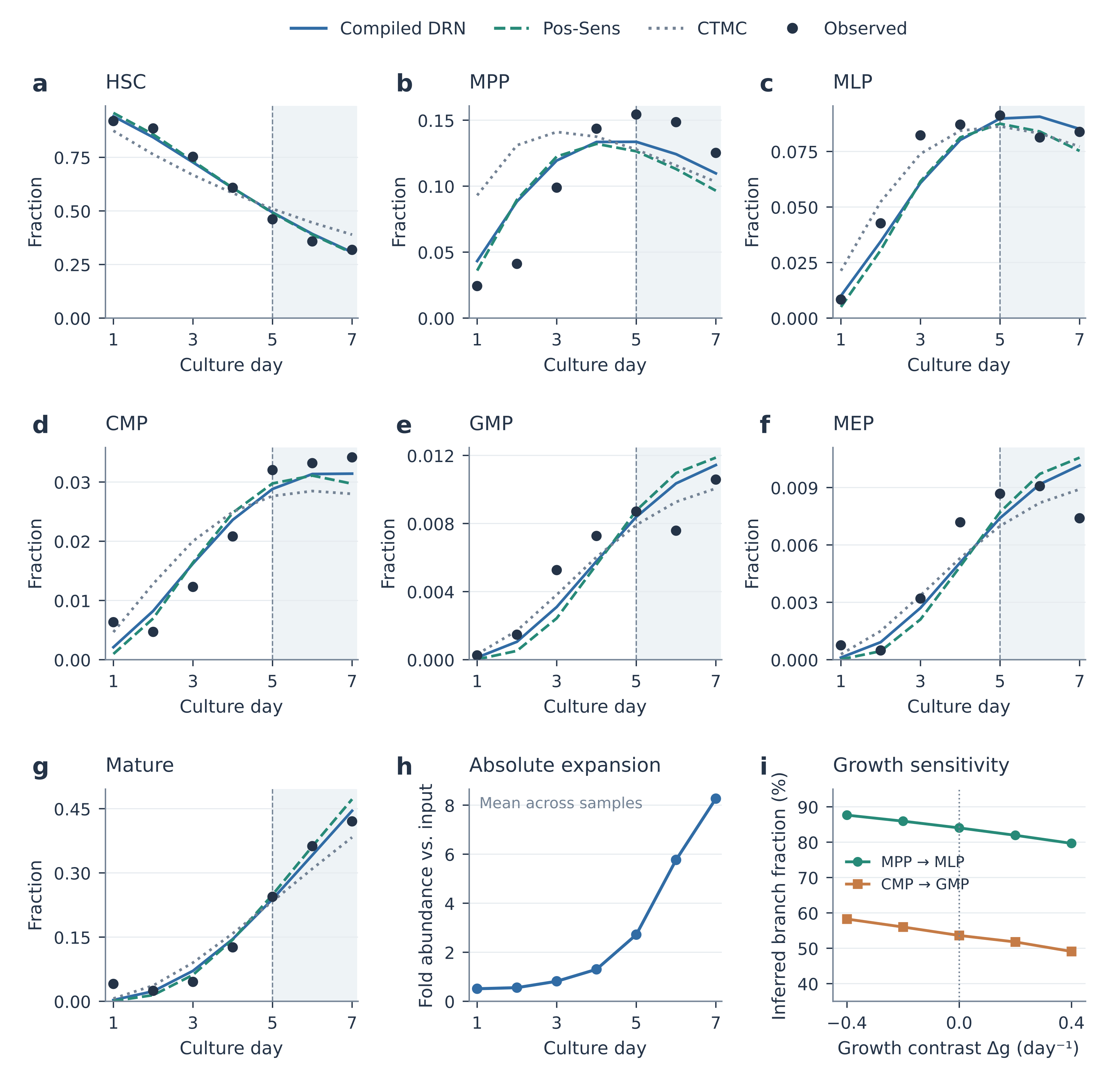}
\caption{\textbf{Hematopoietic composition forecasts and sensitivity to proliferation.}
\textbf{a--g}, Pooled trajectories for all seven lineages for the compiled DRN, positive sensitivity-aware reduction and CTMC, fitted on days 1--5. Points denote pooled observations; shaded regions denote days beyond the training window. These are pooled composition forecasts, not donor-held-out trajectories or the separate matched composition-only and abundance-aware forecast comparison in Supplementary Table~\ref{tab:supp_hema_forecast}.
\textbf{h}, Mean bead-calibrated total abundance relative to the input population, using 78 FACS samples across ten donors; the number of samples per day varies from 9 to 13. The curve reports sample means without an uncertainty band. The per-day sample sizes and standard deviations, together with compartment-specific CFSE division measurements, are retained in Supplementary Table~\ref{tab:supp_cfse}.
\textbf{i}, Inferred branch fractions when an imposed differential net-growth rate is varied and the remaining model parameters are refitted. The MPP-to-MLP curve varies $\Delta g=g_{\mathrm{MLP}}-g_{\mathrm{CMP}}$; the CMP-to-GMP curve varies $\Delta g=g_{\mathrm{GMP}}-g_{\mathrm{MEP}}$. The zero-contrast line identifies the composition-model reference. This sensitivity analysis is distinct from the joint abundance-aware fit and its donor-bootstrap intervals, reported in Fig.~\ref{fig:applications}d and Supplementary Table~\ref{tab:app_bio_uq}.}
\label{fig:supp_biology}
\end{figure}

\paragraph{Data and lineage graph.}
Mouse R1 embryonic stem cells\cite{stumpf2017,pelissier2026} follow the sequence $\mathrm{ESC}\to\mathrm{EPI}\to\mathrm{NPC}$ (Table~\ref{tab:app_stem_cells}). The human bone-marrow FACS data\cite{bast2021} provide 78 snapshots from ten donors over days 1--7, with seven populations connected by
\[
\begin{gathered}
 \mathrm{HSC}\to\mathrm{MPP}\to\{\mathrm{MLP},\mathrm{CMP}\},
 \qquad \mathrm{CMP}\to\{\mathrm{GMP},\mathrm{MEP}\},\\
 \{\mathrm{MLP},\mathrm{GMP},\mathrm{MEP}\}\to\mathrm{Mature}.
\end{gathered}
\]
Bead-calibrated abundance increases from 0.51 to 8.27 times input cells between days 1 and 7 (Supplementary Fig.~\ref{fig:supp_biology}h; Table~\ref{tab:supp_cfse}). Relative compositions alone discard absolute expansion while retaining the effects of differential growth.

\paragraph{Growth-aware inference.}
We propagate abundances by $\dot n=(A_\theta+\diag(g^{\mathrm{ph}}))n$, repeating net growth $g_v$ across each compartment. Six eight-stage positive clocks and one terminal stage yield 49 states, with six means, six shapes, two routing logits and seven growth coordinates. The growth map is $g_v=-0.3+1.8\operatorname{sigmoid}(\xi_v)$ day$^{-1}$. Fresh phase mixtures initialize day-1 abundances.

Let $Y_{dv}$ be mean abundance relative to input and $Z_{dv}$ the sum of sample proportions for day $d$ and compartment $v$. With $\widehat Y_{dv}=(Cn(d-1))_v$ (floor $10^{-6}$) and $\widehat p_{dv}=\widehat Y_{dv}/\sum_v\widehat Y_{dv}$, the full-cohort objective is
\[
\begin{aligned}
 \mathcal L_{\mathrm{growth}}={}&-\frac{\sum_{d,v}Z_{dv}\log\max(\widehat p_{dv},10^{-12})}{\sum_{d,v}Z_{dv}}\\
 &+0.35\left\langle\left[\log(\widehat Y_{dv}+0.005)-\log(Y_{dv}+0.005)\right]^2\right\rangle_{d,v}+\mathcal R.
\end{aligned}
\]
The full-cohort penalty $\mathcal R$ combines squared raw shape coordinates ($5\times10^{-4}$), $5\times10^{-3}\sum_v(g_v-\bar g)^2$ and squared log means ($10^{-4}$). Uncertainty is estimated by reaggregating and refitting 100 valid donor-bootstrap samples. Differential-growth sweeps fix a branch growth contrast and refit other parameters (Table~\ref{tab:app_bio_uq}).

\paragraph{Temporal forecast protocol and initialization controls.}
The matched forecast experiment uses the 49-stage Universal Pos-Sens clock. Composition fits start from fresh HSC at $t=0$ or observed day-1 composition. Growth fits start from observed day-1 abundance, with kinetic parameters initialized from the days 1--5 composition fit and unconstrained growth coordinates set to zero. Cold initialization and a single warm start provide additional comparisons.

All parameters and start selection use only days 1--5; days 6--7 are held out. Five L-BFGS-B starts are selected by training loss, omitting the full-cohort log-mean penalty for growth forecasts. We also evaluate five donor-held-out folds. The separate compiled $K=16$ HSC-initialized composition model gives pooled day-7 KL 0.0082 (Table~\ref{tab:app_bio_arch}).

\begin{table}[!htbp]
\centering
\caption{\textbf{Matched hematopoietic temporal forecasts.} The 49-stage models use days 1--5 for initialization, fitting and selection (five starts unless indicated). Day-7 abundance is relative to input cells (observed: 8.27). Branch fractions are estimated from the training window; Table~\ref{tab:app_bio_uq} gives full-cohort estimates. Donor-fold KL is mean $\pm$ reported fold dispersion; dashes indicate unavailable quantities.}
\label{tab:supp_hema_forecast}
\drntable{\begin{tabular}{@{}lcccccc@{}}
\hline
\textbf{Model and initialization} & \textbf{Day-7 KL} & \textbf{Day-7 RMSE} & \textbf{Days 6--7 KL} & \textbf{Day-7 fold} & \textbf{MPP$\to$MLP / CMP$\to$GMP} & \textbf{Donor-fold KL} \\
\hline
Composition, HSC $t=0$ & 0.0168 & 0.0253 & 0.0172 & -- & 85.0\% / 54.7\% & $0.1572\pm0.1289$ \\
Composition, day 1 & 0.0355 & 0.0474 & 0.0270 & -- & 84.0\% / 58.1\% & $0.1606\pm0.1898$ \\
Growth, warm (1 start) & 0.0514 & 0.0399 & 0.0450 & $3.91\times$ & 87.7\% / 61.3\% & -- \\
Growth, warm (5 starts) & 0.0515 & 0.0399 & 0.0451 & $3.91\times$ & 87.7\% / 61.4\% & $0.1674\pm0.0632$ \\
Growth, cold (5 starts) & 0.0514 & 0.0399 & 0.0450 & $3.91\times$ & 87.7\% / 61.3\% & -- \\
\hline
\end{tabular}}
\end{table}

\paragraph{Robustness of lineage routing and prediction.}
Full-cohort estimates retain a strong MPP--MLP preference with growth (78.1\%, 95\% donor-bootstrap interval 70.5--83.7\%, versus composition-only 84.0\%, 82.7--86.6\%). The CMP--GMP interval widens, and estimated net growth is faster for MPP than mature cells (0.84 versus 0.07 day$^{-1}$). Figure~\ref{fig:applications}d, Supplementary Fig.~\ref{fig:supp_biology}i and Table~\ref{tab:app_bio_uq} show lineage sensitivity to growth. Branch fractions are effective model parameters rather than directly measured fates.

In matched day-1 forecasts, adding growth improves composition RMSE but increases KL. Results are insensitive to the tested initializations, and all growth-aware forecasts underestimate abundance (3.91 versus 8.27 times input). Donor-held-out KL differences are small relative to fold variability (Table~\ref{tab:supp_hema_forecast}).

\begin{table}[!htbp]
\centering
\caption{\textbf{Absolute abundance and division measurements in human hematopoiesis.} Mean bead-calibrated fold abundance relative to input, sample SD and sample count by culture day, followed by the mean number of CFSE divisions for each population. SD describes variation across samples, not uncertainty in the mean. Dashes denote unavailable day--population entries; no values are imputed.}
\label{tab:supp_cfse}
\drntable{\input{tables/tab_supp_cfse_divisions.tex}}
\end{table}

\begin{table}[!htbp]
\centering
\caption{\textbf{Mouse embryonic stem-cell differentiation (ESC $\to$ EPI $\to$ NPC) four-parameter benchmark.} Seven-time species RMSE, fitted transition rates, and runtimes on exact right-continuous observation timestamps.}
\label{tab:app_stem_cells}
\drntable{\input{tables/tab_a5_stem_cells.tex}}
\end{table}

\begin{table}[!htbp]
\centering
\caption{\textbf{Complete biological benchmarks: human hematopoiesis (7 nodes, 10 donors, 78 FACS samples), human Sleep-EDF (5 nodes, 75 adults), and \emph{E.\ coli} three-phase ring (18,972 cycles).} Primary KL denotes donor-CV KL (hematopoiesis) or supervised joint aged KL (Sleep-EDF, \emph{E.\ coli}); Extrap.\ / $0$-Shot shows pooled unseen Day-7 extrapolation with strict five-fold donor-held-out Day-7 values in parentheses (mean $\pm$ SD; donor-held-out RMSE $0.101$ DRN vs.\ $0.081$ Latent ODE) for hematopoiesis, or fresh-only zero-shot aged KL for Sleep-EDF and \emph{E.\ coli}; final column gives donor-CV RMSE or joint fresh KL.}
\label{tab:app_bio_arch}
\drntable{\input{tables/tab_a8_hematopoiesis_and_sleep.tex}}
\end{table}

\begin{table}[!htbp]
\centering
\caption{\textbf{Biological parameter uncertainty and growth-aware inference.} Hematopoiesis: composition-only and bead-calibrated growth-aware fits with 100 donor-cluster bootstrap replicates. Influenza: reference fit, 100-wave Gillespie bootstrap, nominal 95\% quasi-profile intervals and unregularized widened-ceiling estimates (asterisks, upper bounds; daggers, lower exponential bound). Sleep-EDF: 200 participant-cluster bootstrap replicates. The distinct uncertainty protocols are described in Sections~\ref{sec:supp_differentiation}--\ref{sec:supp_epidemic}.}
\label{tab:app_bio_uq}
\drntable{\input{tables/tab_a17_bio_uq_proliferation.tex}}
\end{table}

\subsection{Physiological memory and cross-visit dependence}
\label{sec:supp_physiology}

\paragraph{Data and visit construction.}
After merging stages 3 and 4 into slow-wave sleep and trimming exterior wake, Sleep-EDF\cite{kemp2000,sleepedf,pollard2026} yields 19,295 interior bouts from 75 adults with paired nights (W/N1/N2/N3/REM: 3,335/5,751/6,165/2,600/1,444), forming a five-node, 16-edge graph. Predictions use fresh entry or residence of at least five minutes.

The persistence analysis uses 19,125 non-boundary visits (3,332/5,605/6,147/2,600/1,441 in the same order). The incoming-edge architecture is specified in Section~\ref{sec:supp_memory_models}.

\paragraph{Additional predictive information from previous visits.}
We compare the fold-fitted conditional duration law $q_0(T_r\mid C_r)$, with adjustment covariates $C_r$ (elapsed-time or birth-size splines, as applicable, and subject intercepts), with $q_1(T_r\mid C_r,T_{r-1})$. The held-out gain in millinats per visit is
\[
10^3\big\langle\log q_1(T_r\mid C_r,T_{r-1})-\log q_0(T_r\mid C_r)\big\rangle.
\]
Remote-lag comparisons substitute an earlier duration. Cluster-bootstrap intervals quantify residual predictive dependence (Proposition~\ref{prop:memory}).

\begin{table}[!htbp]
\centering
\caption{\textbf{Cross-visit persistence.} Adjusted held-out log-likelihood gain from a prior duration (millinats/visit), with 95\% cluster-bootstrap intervals. Adjustment uses elapsed-time or birth-size effects and subject intercepts as applicable. Pooled and stage-specific sleep results share the same evaluation; remote-lag results are separate.}
\label{tab:supp_persistence}
\drntable{\input{tables/tab_supp_persistence.tex}}
\end{table}

\paragraph{Evidence beyond marginal residence times.}
Prior durations improve prediction in N2 sleep and the Si et al.\ lineages. The remote N2 lag contributes a much smaller positive gain, while the Tanouchi et al.\ interval includes zero (Table~\ref{tab:supp_persistence}). Participant-held-out survival and age-supervision results are in Tables~\ref{tab:app_ecoli_val}C, \ref{tab:app_bio_uq} and~\ref{tab:app_bio_arch}. Shifting the fresh-trained Neural-CME clock gives aged KL $0.11154\pm0.01800$ versus $0.08440\pm0.01274$ at age zero (fold mean $\pm$ SD).

\paragraph{Clinician calibration.}
Unseen-clinician calibration uses 58 triple-scored nights\cite{ying2025}. The target is sustained 90\% of direct-calibration improvement (loss $\le1.3244$ nats/bout). Local Fisher selection is less effective than random or longest-first selection in the presence of participant heterogeneity (Table~\ref{tab:app_sleep}).

\begin{table}[!htbp]
\centering
\caption{\textbf{Unseen-physician sleep-boundary calibration ($20$ participants, $3$ clinicians, $58$ nights).} Paired nights required for sustained $90\%$ direct-calibration improvement ($\le 1.3244\,\mathrm{nats/bout}$); optimizing local Fisher offset curvature ($11$ nights) underperforms random ($4$) and longest-first ($3$) panels owing to unmodeled inter-participant heterogeneity.}
\label{tab:app_sleep}
\drntable{\input{tables/tab_a6_sleep_calibration.tex}}
\end{table}

\subsection{Population-dependent epidemic dynamics}
\label{sec:supp_epidemic}

The 1978 influenza data\cite{anonymous1978} give 14 daily observations of 763 individuals. MeanFieldDRN uses susceptible, exposed, infectious, convalescent and recovered states, with transmission $\beta\bar p_S\bar p_I$ (Section~\ref{sec:supp_mean_field}). The measured categories are $I$ (in bed), $C$ (convalescent) and $S+E+R$. Three $K_E=K_I=K_C=12$ clocks yield 38 states and nine parameters. Gillespie comparisons use populations from 250 to 16,000.

\paragraph{Chronological forecast design.}
Full-wave fitting and decline forecasting use separate protocols. For forecasting, mechanistic models use $L_2=10^{-5}$. Neural models use either fixed $L_2=5\times10^{-4}$ or chronological validation followed by refitting:

\begin{center}
\drntable{\begin{tabular}{lcc}\hline
 & First forecast & Second forecast\\\hline
Initial training & Days 1--6 & Days 1--7\\
Validation & Days 7--8 & Days 8--9\\
Refitting & Days 1--8 & Days 1--9\\
Held-out test & Days 9--14 & Days 10--14\\\hline
\end{tabular}}
\end{center}
Selected coefficients are in Table~\ref{tab:supp_influenza_validation}. Both forecasts concern the same epidemic and are not independent replicates.

\begin{figure}[!htbp]
\centering
\includegraphics[width=\textwidth,height=0.75\textheight,keepaspectratio]{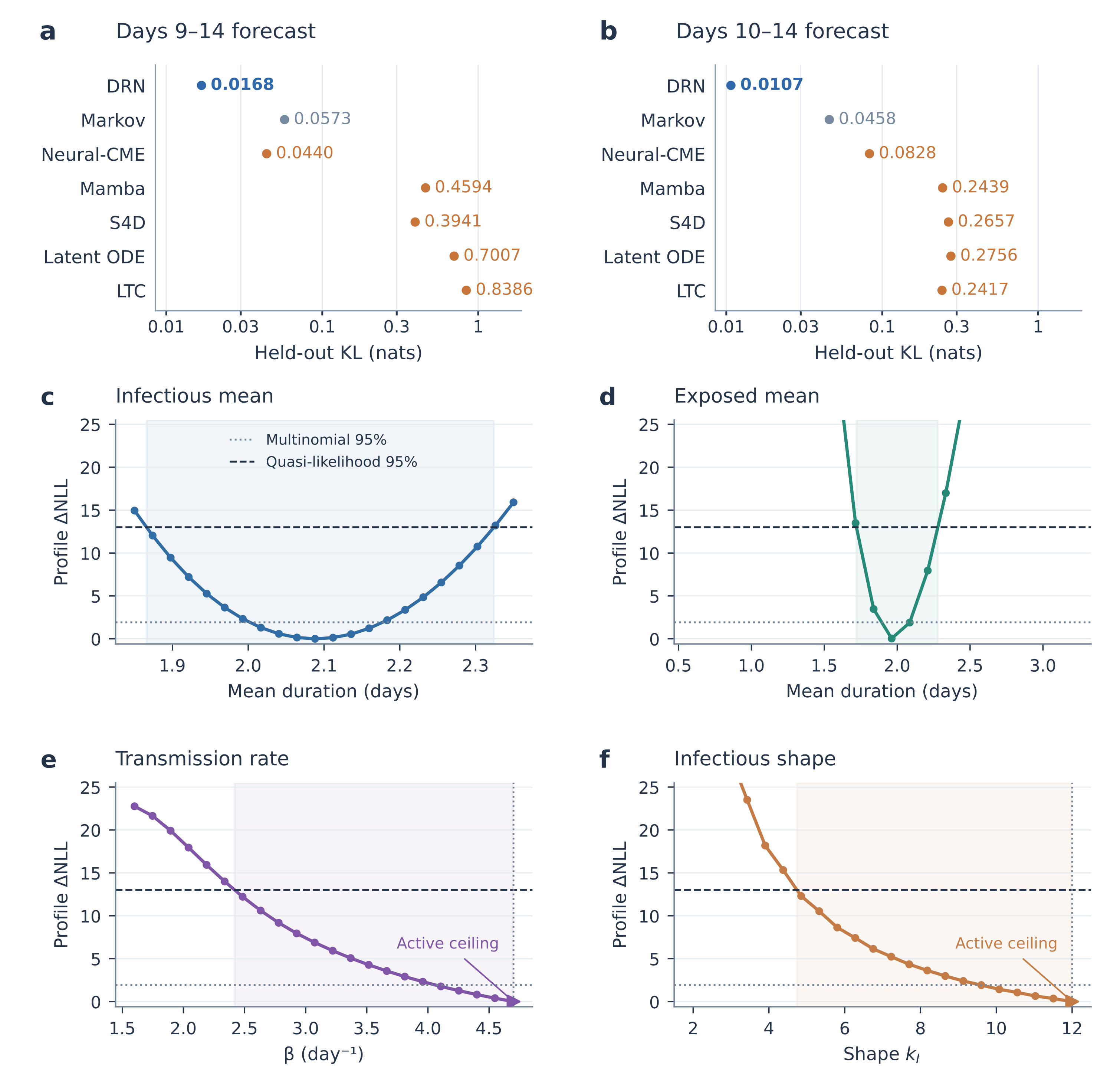}
\caption{\textbf{Epidemic decline forecasts and conditional identifiability of progression parameters.}
\textbf{a,b}, Held-out mean KL (nats; logarithmic horizontal axes) on days 9--14 and 10--14, respectively, with chronological neural validation and fixed mechanistic regularization. Points are single forecast scores from the same outbreak ($N=763$); lower is better. Fixed-regularization comparisons are in Table~\ref{tab:supp_influenza_validation}.
\textbf{c--f}, One-dimensional profile likelihoods for infectious mean $m_I$, exposed mean $m_E$, transmission $\beta$ and infectious shape $k_I$, reoptimizing all other parameters. Dotted and dashed lines denote nominal 95\% multinomial and quasi-likelihood thresholds ($\Delta\mathrm{NLL}=1.9207,13.01$, $\hat\phi=6.772$); shading gives quasi-profile intervals. Values outside the common vertical viewing window are not capped. Profiles condition on $K=12$, $\beta\le4.7\,\mathrm{day}^{-1}$; arrowheads and dotted vertical lines identify active ceilings. See Table~\ref{tab:app_bio_uq} for widened-bound and Gillespie analyses.}
\label{fig:supp_epidemic}
\end{figure}

\paragraph{Forecast accuracy under chronological validation.}
Across both decline forecasts, DRNs attain the lowest held-out KL under either neural regularization protocol (Supplementary Fig.~\ref{fig:supp_epidemic}a,b; Table~\ref{tab:supp_influenza_validation}). These comparisons evaluate within-outbreak forecasts.

\begin{table}[!htbp]
\centering
\caption{\textbf{Epidemic-decline forecasts ($N=763$).} Held-out mean KL in nats for two chronological splits. Parentheses give count RMSE for days 9--14 and selected $L_2^\star$ for validation-tuned neural models. Fixed coefficients are $5\times10^{-4}$ (neural) and $10^{-5}$ (mechanistic); the latter are repeated for comparison.}
\label{tab:supp_influenza_validation}
\drntable{\begin{tabular}{@{}lccccc@{}}
\hline
& & \multicolumn{2}{c}{\textbf{Train days 1--8; test days 9--14}} & \multicolumn{2}{c}{\textbf{Train days 1--9; test days 10--14}} \\
\cline{3-4}\cline{5-6}
Model & Params & Fixed & Chronological & Fixed & Chronological \\
\hline
MeanFieldDRN & 9 & 0.0168 (29.8) & 0.0168 (29.8; --) & 0.0107 & 0.0107 \\
Markov SEICR & 6 & 0.0573 (59.9) & 0.0573 (59.9; --) & 0.0458 & 0.0458 \\
\hline
Neural-CME & 168 & 0.1130 (42.5) & 0.0440 (42.7; $0.1$) & 0.1129 & 0.0828 ($0.02$) \\
Mamba SSM & 144 & 0.2857 (134.8) & 0.4594 (246.0; $0.02$) & 0.2787 & 0.2439 ($0.02$) \\
S4D ODE & 148 & 0.4944 (240.5) & 0.3941 (194.9; $0.02$) & 0.0932 & 0.2657 ($0.02$) \\
Latent ODE & 232 & 0.7348 (229.5) & 0.7007 (220.9; $0.02$) & 0.3104 & 0.2756 ($0.005$) \\
LTC ODE & 166 & 2.4863 (307.0) & 0.8386 (283.0; $0.02$) & 0.0972 & 0.2417 ($0.1$) \\
\hline
\end{tabular}}
\end{table}

\paragraph{Profile likelihood and overdispersion.}
For the single correlated wave, residual multinomial deviance is $D=2(\ell_{\mathrm{sat}}-\ell_{\mathrm{MLE}})=128.7$ on $14\times2-9=19$ degrees of freedom ($\hat\phi=6.77$). Unregularized one-dimensional profiles use 22--26 grid points (including $m_C\in[0.95,1.65]$ days), reoptimizing eight remaining parameters. Nominal 95\% multinomial and quasi-likelihood thresholds are $\Delta\mathrm{NLL}\le1.9207$ and $\Delta\mathrm{NLL}\le1.9207\hat\phi\approx13.01$, respectively. The intervals condition on the model and reference bounds.

\paragraph{Parameter robustness and temporal dependence.}
We refit without regularization at widened bounds $\beta\le18$, $K=20$ (KL 0.00502, $\Delta\mathrm{NLL}=10.66$). Transmission and infectious shape reach the expanded ceilings ($\beta=18$, $k_I=20$), with $m_E=3.09$ days, $k_E=2.78$ and $R_0=37.58$. In contrast, the infectious and convalescent durations remain $m_I=2.09$ and $m_C=1.27$ days, with $k_C=1$. The reference quasi-profile interval for infectious mean is 1.87--2.32 days, while infectious shape 11.84 has interval $[4.74,12]$ at the active ceiling. Transmission and exposure parameters are weakly constrained along the unobserved-exposed-state ridge.

To retain temporal dependence, we simulate and refit 100 continuous-time Gillespie SEICR waves ($N=763$, no early extinctions) using the reference estimator. Penalized $\beta=4.656$ and $k_I=11.842$ lie within 0.004 of their bootstrap 97.5th percentiles (4.655 and 11.839); quasi-profile intervals bracket the estimates. Neither procedure guarantees exact finite-sample coverage (Supplementary Fig.~\ref{fig:supp_epidemic}c--f; Table~\ref{tab:app_bio_uq}).

\begin{table}[!htbp]
\centering
\caption{\textbf{Helpdesk service queues and full-wave influenza fits.} A: five-fold joint and zero-shot aged KL ($\ge7$ days; mean $\pm$ SD), chronological 70/30 aged KL and entry-anchored coarsening at 7/14 days (parentheses). Neural-CR and one-jump Hawkes give fresh-cohort coarsening scores. Neural comparators use three starts and age-zero evaluation for zero-shot forecasts. Chronological fresh KL is 0.107--0.129 for neural ODEs/Mamba and 0.117 for EdgeMemoryHyperDRN. B: full-wave influenza KL, using default regularization (decline forecasts in Table~\ref{tab:supp_influenza_validation}).}
\label{tab:app_systems_mf}
\textbf{A}\quad Helpdesk (4,576 tickets, five nodes)\par\smallskip
\drntable{\begin{tabular}{@{}lcccc@{}}\hline
Architecture & States (params) & Joint aged KL & Zero-shot aged KL & Chrono. (7d/14d)\\\hline
Edge-Memory DRN & 151 (174) & $0.0227\pm.001$ & $0.0397\pm.004$ & 0.134 (.039/.069)\\
Hyper-Pos-Sens & 37 (25) & $0.0328\pm.002$ & $0.0468\pm.003$ & 0.190 (.035/.043)\\
Renewal DRN & 50 (63) & $0.0333\pm.002$ & $0.0694\pm.005$ & 0.237 (.041/.070)\\
Universal Pos-Sens & 33 (17) & $0.0561\pm.004$ & $0.1050\pm.006$ & 0.291 (--)\\
CTMC & 5 (9) & $0.1556\pm.009$ & $0.1556\pm.009$ & 0.338 (.160/.190)\\
Neural-CR & -- (384) & -- & -- & -- (1.853/3.332)\\
One-jump Hawkes & -- (177) & -- & -- & -- (1.610/1.396)\\
Mamba SSM & 15 (444) & $0.0056\pm.001$ & $0.2490\pm.011$ & 0.615 (.166/.478)\\
LTC ODE & 11 (450) & $0.0123\pm.001$ & $0.2428\pm.023$ & 0.588 (.157/.251)\\
S4D ODE & 15 (454) & $0.0061\pm.001$ & $0.2525\pm.023$ & 0.587 (.190/.347)\\
Neural-CME & 5 (289) & $0.0117\pm.001$ & $0.2764\pm.015$ & 0.612 (.232/.292)\\
Latent ODE & 11 (489) & $0.0098\pm.002$ & $0.2500\pm.008$ & 0.581 (.196/.419)\\\hline
\end{tabular}}\par\medskip
\textbf{B}\quad Influenza ($N=763$), full-wave fits\par\smallskip
\drntable{\begin{tabular}{@{}lcc@{}}\hline
Architecture & States (params) & Full-wave KL\\\hline
MeanFieldDRN & 38 (9) & 0.0060\\
Markov SEICR & 5 (6) & 0.0170\\
Mamba SSM & 9 (144) & 0.0045\\
LTC ODE & 7 (166) & 0.0024\\
S4D ODE & 9 (148) & 0.0014\\
Neural-CME & 3 (168) & 0.0002\\
Latent ODE & 7 (232) & 0.0008\\\hline
\end{tabular}}
\end{table}

\FloatBarrier

\subsection{Temporal interaction and service networks}
\label{sec:supp_temporal}

\paragraph{Graph construction and observation protocols.}
MOOC\cite{kumar2019jodie} contains 411,749 interactions from 7,047 students in 97 activities. Adding dropout gives 98 nodes and 1,355 edges retained at ten training observations or more. Its waiting-time CV is 5.54; user splits are 80/20, aged cohorts use at least 6 h of residence and coarsening uses $\Delta t\in\{1,6,12,24\}$ h.

StackOverflow\cite{mei2017} has 142,777 awards, 2,203 users and 22 states (CV 1.22, 31\% self-loops). Edges require five observations; official training/development/test splits are retained.

For Helpdesk\cite{polato2017}, we retain Assign, Active, Wait, Resolved and Closed (over 98.4\% of events). Collapsing consecutive reassignments while preserving their durations and excluding four single-event tickets yields 4,576 trajectories and nine edges. We use five folds, aged cohorts at least seven days, a chronological 3,203/1,373-ticket split and $\Delta t\in\{0.5,2,7,14\}$ days.

\paragraph{Alternative mechanisms of temporal memory.}
Multiscale clocks, frailty clocks and positive reductions distinguish within-visit burstiness from persistent variation. The high-capacity neural comparator is a validation-tuned residual two-layer Mamba (pre-layer normalization; 134,091 parameters, 226 states), trained with AdamW; fresh and joint runs converge at steps 210 and 120.

On MOOC, pure frailty ($G=3$) uses 1,165 states and 1,847 parameters, hybrid frailty ($G=2$) 1,944 parameters and Hyper-Pos-Sens ($K_r=8$) 874 states. StackOverflow uses 264 states/388 parameters for pure frailty, 88/320 for mixed-Erlang ($G=1$), 409 parameters for hybrid frailty and 198 states for Hyper-Pos-Sens.

Fresh-trained renewal clocks improve aged predictions on MOOC and Helpdesk; Mamba leads joint prediction on Helpdesk and fresh prediction on MOOC. In the less bursty StackOverflow network, Mamba leads both zero-shot and jointly supervised aged forecasts. Results by supervision protocol are in Tables~\ref{tab:app_r7_real}, \ref{tab:app_systems_mf} and~\ref{tab:real_world}.

\paragraph{Coarsening with known and unknown entry times.}
Entry-anchored MOOC observations use $\Delta t,2\Delta t,\ldots,48\,\mathrm h$ on identical test grids. Calendar subsampling instead leaves entry age unknown: treating these already age-selected visits as fresh and conditioning again can double-count aging.

Under unanchored sampling, KL ranges from 0.398 to 0.555 for Mamba/CTMC and 0.507 to 0.650 for one-jump Hawkes, versus 0.568--1.713 for renewal clocks subjected to the inconsistent age initialization (Supplementary Fig.~\ref{fig:supp_temporal}c). Thus accurate aging requires an appropriate model of the preparation age.

\begin{table}[!htbp]
\centering
\caption{\textbf{Large-scale temporal interaction networks (MOOC $V{=}98$, StackOverflow $V{=}22$) and multi-chain DeFi liquidity panels ($183{,}881$ opportunities).} Top/Middle: fresh KL, zero-shot aged KL ($\ge 6\,\mathrm{h}$ MOOC; $\ge 2.0$ StackOverflow; clean $\mathrm{age}{=}0$ for neural baselines) and joint aged KL with entry-anchored coarsened aged KL ($\Delta t{=}24\,\mathrm{h}$ MOOC; $\Delta t{=}0.5$ StackOverflow) in parentheses; see Sections~\ref{sec:supp_stiffness} and~\ref{sec:supp_temporal} for solver runtimes and model sizes. Bottom: held-out NLL (nats) on $164{,}376$ unseen Mar--Jul DeFi opportunities for 5-month drift ($>60\,\mathrm{min}$ stratum in parentheses), cross-chain transfer and unclipped multi-horizon transfer ($\Delta t{=}10 / 120\,\mathrm{min}$).}
\label{tab:app_r7_real}
\drntable{\input{tables/tab_a11_temporal_networks_and_defi.tex}}
\end{table}

\begin{table}[!htbp]
\centering
\caption{\textbf{Clamped-stay hidden-state warm-start controls, paired user-level cluster bootstraps, and backbone-controlled DeFi hybrid ablation.} Top: zero-shot aged KL on five-fold IT Helpdesk ($a{=}7\,\mathrm{d}$) and MOOC ($V{=}98, a{=}6\,\mathrm{h}$) comparing clean $\mathrm{age}{=}0$ against clamped-stay hidden-state warm starts (or clock-shifted \textsc{Neural-CME}). Middle: $1{,}000$-resample paired user-level cluster bootstraps ($95\%$ CIs, two-sided $p$-values) on MOOC ($1{,}082$ aged test users) and StackOverflow ($401$ fresh / $392$ aged users). Bottom: DeFi matched-encoder ablation on the same Pre-LN two-layer \textsc{Mamba} backbone ($H{=}32$, $17$ covariates without log-transformed age) comparing the $M{=}4$ renewal head ($9{,}132$p) against the sigmoid head ($9{,}107$p) and tabular $M{=}4$ ($490$p).}
\label{tab:app_r10_controls}
\drntable{\input{tables/tab_a13_r10_warmstart_bootstraps_and_hybrid.tex}}
\end{table}

\begin{table}[!htbp]
\centering
\caption{\textbf{Cross-domain evaluation of renewal and neural dynamical models.} KL or negative log-likelihood (nats); ratio denotes the comparator error divided by full DRN error. Abbreviations: 1LM/2LM/2M, one- or two-layer Mamba; 1H, one-jump Hawkes; LT, liquid time-constant; LO, latent ODE; CME, neural master equation. The zero-shot neural scores use age-zero inputs; elapsed-age warm-start controls are reported separately in Supplementary Fig.~\ref{fig:supp_temporal}a,b and Table~\ref{tab:app_r10_controls}. The influenza entry uses chronological validation, and the hematopoietic entry uses the compiled composition-only evaluation. Joint supervision includes both fresh and aged observations. See Tables~\ref{tab:app_bio_arch}, \ref{tab:app_r7_real}, \ref{tab:app_systems_mf} and~\ref{tab:supp_influenza_validation}.}
\label{tab:real_world}
\drntable{\begin{tabular}{@{}lccccc@{}}\hline
Domain (task) & Full DRN & Univ. clock & CTMC & Best neural & vs. neural\\\hline
MOOC $V=98$ (zero-shot) & 0.2024 & 0.2690 & 1.8756 & 1.3743 (2LM) & $6.8\times$\\
MOOC (joint / 24h) & 0.149 (.390) & 0.152 (.467) & 0.647 (1.09) & 0.152 (.466 2M/1H) & $1.02\times/1.20\times$\\
DeFi (BSC$\to$B / 10m) & 0.313 (.433) & -- & 0.359 (.451) & 0.319 (.434 2LM) & $1.02\times/1.00\times$\\
Helpdesk (zero-shot) & $0.0397\pm.004$ & $0.0468\pm.003$ & 0.1556 & 0.2428 (LTC) & $6.1\times$\\
Helpdesk (chrono. / 14d) & 0.134 (.069) & 0.190 (.043) & 0.338 (.190) & 0.581 (.251 LO/LT) & $4.3\times/3.6\times$\\
Influenza (days 9--14) & 0.0168 & -- & 0.0573 & 0.0440 (CME) & $2.6\times$\\
Hematopoiesis (pool / donor D7) & 0.0082 (.148) & 0.0102 (.151) & 0.0413 (.192) & 0.036 (.143 LT/LO) & $4.4\times/0.97\times$\\
Sleep-EDF (zero-shot) & $0.0622\pm.013$ & $0.0875\pm.017$ & 0.1111 & 0.0844 (CME) & $1.36\times$\\
\emph{E. coli} (zero-shot) & $0.0569\pm.003$ & -- & 0.3247 & 0.4106 (S4D) & $7.2\times$\\
StackOverflow (zero-shot / joint) & 0.132 (.067) & 0.153 (.069) & 0.080 (.071) & 0.066 (.053 1LM) & $0.50\times/0.79\times$\\\hline
\end{tabular}}
\end{table}

\subsection{Financial dynamics and hybrid neural models}
\label{sec:supp_finance}

\paragraph{Panels and chronological transfer.}
The financial dataset contains 16 quiet-pool panels across 35 pools and five token pairs on BSC and Base: 19,505 January--February development and 164,376 March--July test opportunities. Sale probability decreases from 26.2\% (age $\le15$ min) to 7.9\% (15--60 min) and 2.1\% (over 60 min).

\paragraph{Clock parameterization and comparisons.}
The proportional-scale four-component clock has 490 parameters, weights-only $L_2$ selected on February validation and $10^{-4}$ anchor shrinkage. The two-component uniform-$L_2$ comparator has 532 parameters (drift NLL 0.3190, Base-to-BSC NLL 0.6811). On the 164,376 five-minute tests, AUROC/Brier are 0.8595/0.0984 (four-component), 0.8620/0.0968 (age-aware MLP) and 0.8631/0.0966 (two-layer Mamba).

\begin{figure}[!htbp]
\centering
\includegraphics[width=\textwidth,height=0.75\textheight,keepaspectratio]{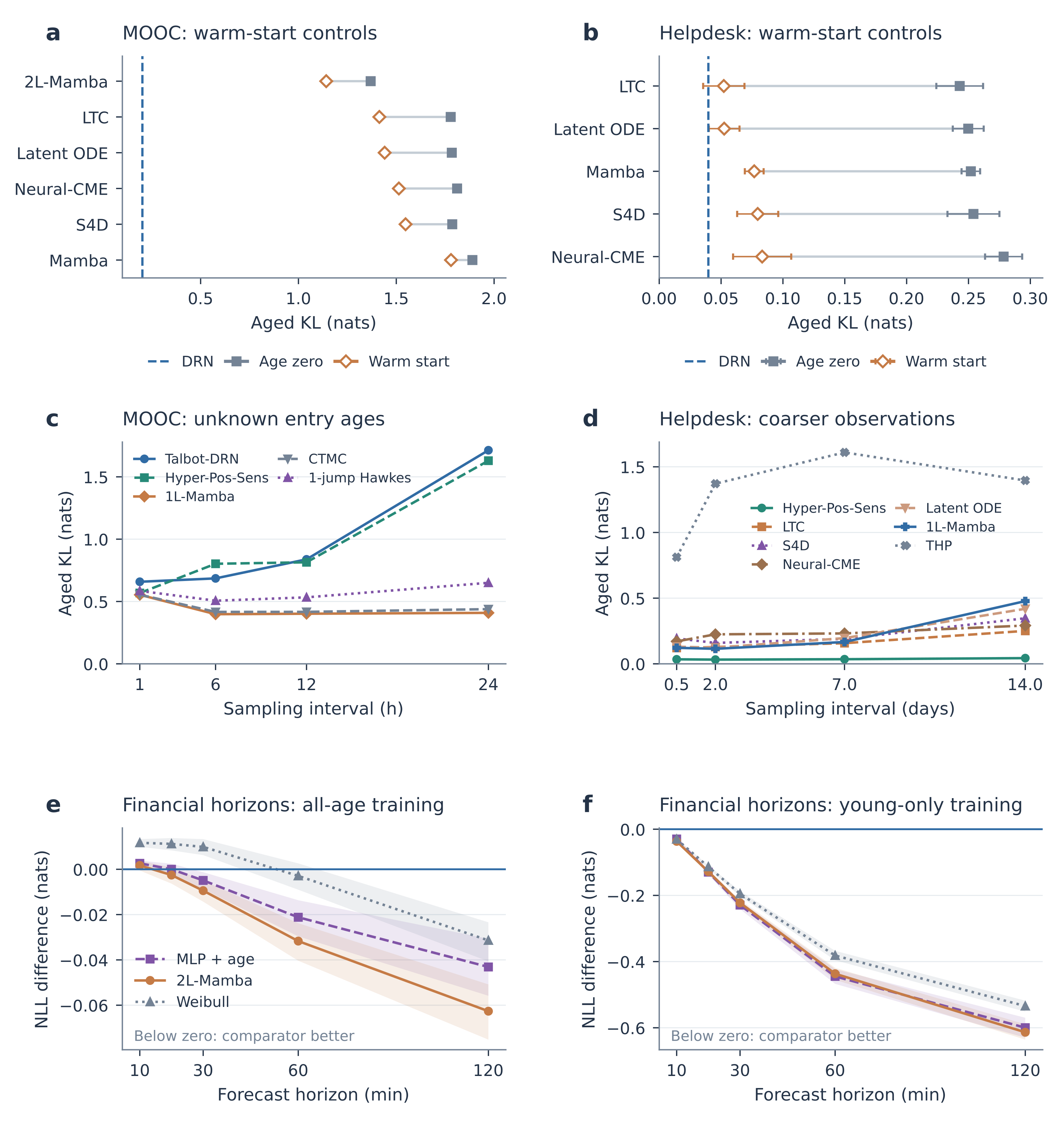}
\caption{\textbf{Temporal generalization depends on initialization, observation schedules and forecast horizon.}
\textbf{a,b}, Clean age-zero and model-specific warm-start controls for MOOC (\textbf{a}; six-hour residence) and Helpdesk (\textbf{b}; seven-day residence). Connected symbols compare initialization protocols for the same neural model. Dashed vertical lines give the structurally age-conditioned Talbot-DRN and edge-memory DRN references, respectively. Helpdesk error bars denote standard deviations across five folds; no interval is added for the single MOOC split.
\textbf{c}, Calendar-subsampled MOOC observations, for which unknown entry ages differ from the entry-anchored protocol. Increasing the sampling interval exposes a generalization limit of the reported renewal models.
\textbf{d}, Helpdesk observation-panel coarsening. The curve labelled THP denotes the compact THP-inspired one-jump Hawkes control described in Section~\ref{sec:supp_protocol}; its KL is evaluated on fresh cohorts, unlike the aged KL of the other displayed models. It is a separate reference, not an information-matched aged-cohort comparison.
\textbf{e,f}, Financial event-prediction transfer from a ten-minute training horizon to 10, 20, 30, 60 and 120 minutes, after training on all residence ages (\textbf{e}) or ages at most 15 minutes (\textbf{f}). Curves show comparator minus four-component renewal-clock NLL, with paired 95\% day-cluster bootstrap intervals. Negative values favor the comparator; the curves show the decline in renewal-clock performance at longer horizons. These horizon tests use the tabular renewal clock, while the separate matched-encoder cross-chain comparison is reported in Supplementary Table~\ref{tab:supp_finance_heads}.}
\label{fig:supp_temporal}
\end{figure}

Unclipped horizon evaluations contain 118,941--122,743 observations with ages up to 2,792 min (Supplementary Fig.~\ref{fig:supp_temporal}e,f). The matched-encoder renewal head improves long-idle cross-chain transfer in both directions (BSC-to-Base five-minute NLL: 0.0652 to 0.0570 for ages over 60 min; Table~\ref{tab:supp_finance_heads}). The modest five-minute discrimination and calibration differences, together with the stronger neural predictions at longer horizons, indicate that the benefit of renewal structure depends on the prediction regime.

\begin{table}[!htbp]
\centering
\caption{\textbf{Matched-encoder financial transfer in the deep-age stratum.} Five-minute predictions at residence ages above 60 min, comparing the four-component renewal head (9,132 total parameters) and sigmoid head (9,107 parameters) on the same two-layer Mamba encoder. All four reported metrics are retained: negative log-likelihood (NLL, nats), Brier score, expected calibration error (ECE) and area under the ROC curve (AUROC). Lower is preferable for NLL, Brier and ECE; higher is preferable for AUROC. No confidence intervals are inferred from these point estimates.}
\label{tab:supp_finance_heads}
\drntable{\input{tables/tab_supp_financial_head_metrics.tex}}
\end{table}

\subsection{Scope and limitations of the framework}
\label{sec:supp_scope}

\begingroup
\small
\setlength{\tabcolsep}{4pt}
\renewcommand{\arraystretch}{1.12}
\begin{tabularx}{\linewidth}{@{}p{0.30\linewidth}X@{}}
\hline
\textbf{Capability} & \textbf{Scope and limitations} \\
\hline
Distributional learning & Weak density with increasing capacity does not imply exact finite-capacity recovery. Known graph structure, model class and observation information restrict inference. \\
Predictive compression & Exact sensitivity lower bounds apply to the specified smooth linear realizations and perturbations. Approximate recovery also depends on forward error, conditioning and finite-sample noise. \\
Positive reduction & Moment concentration imposes a stage floor; calibration fidelity is evaluated within specified parameter and time domains. \\
Exact compilation and propagation & Marked-race identities assume independent fresh clocks; Laplace reduction assumes time-independent dynamics and duration-independent routing. Numerical inversion has separate contour and conditioning requirements. \\
Age conditioning and interventions & Known or modelled entry age is needed. The intervention benchmarks test proportional rescaling, not arbitrary non-proportional changes or causal identification from observations. \\
Persistent memory & Marginal waiting-time laws do not alone identify cross-visit dependence; repeated observations reveal additional information but need not identify its unique source. \\
Population dynamics & Mean-field guarantees concern large-population behavior under regularity assumptions; growth models depend on the assumed compartment-specific rates. \\
\hline
\end{tabularx}
\endgroup

\FloatBarrier

\end{document}

%% file: structure.tex
\usepackage[english]{babel} 

\usepackage{microtype} 

\usepackage{amsmath,amsfonts,amsthm} 

\usepackage[svgnames]{xcolor} 
\definecolor{DrnBlue}{HTML}{1B365D}   
\definecolor{DrnAccent}{HTML}{2B6CB0} 

\usepackage[small, labelfont=bf, up]{caption} 

\usepackage{booktabs} 

\usepackage{lastpage} 

\usepackage{graphicx} 

\usepackage{enumitem} 
\setlist{noitemsep} 

\usepackage{sectsty} 
\allsectionsfont{\usefont{OT1}{phv}{b}{n}\color{DrnBlue}\raggedright} 

\usepackage{geometry} 


\usepackage[T1]{fontenc} 
\usepackage[utf8]{inputenc} 

\IfFileExists{XCharter.sty}{\usepackage{XCharter}}{\usepackage{charter}} 

\usepackage{fancyhdr} 
\fancypagestyle{firstpage}{ 
	\fancyhf{}
}

\newcommand{\authorstyle}[1]{{\large\usefont{OT1}{phv}{b}{n}\color{DrnBlue}#1}} 

\newcommand{\institution}[1]{{\footnotesize\usefont{OT1}{phv}{m}{sl}\color{Black}#1}} 

\usepackage{titling} 

\newcommand{\HorRule}{\color{DrnAccent}\rule{\linewidth}{1pt}} 

\pretitle{
	\vspace{-30pt} 
	\HorRule\vspace{10pt} 
	\raggedright
	\fontsize{19}{22}\usefont{OT1}{phv}{b}{n}\selectfont 
	\color{DrnBlue} 
}

\posttitle{\par\vskip 15pt} 

\preauthor{} 

\postauthor{ 
	\vspace{10pt} 
	\par\HorRule 
	\vspace{20pt} 
}

\usepackage{lettrine} 
\usepackage{fix-cm}	

\usepackage{xstring} 

\usepackage[autostyle=true]{csquotes}

%% file: tables/tab_a1_proof_audit.tex
\begin{tabular}{lr}
\toprule
Exact Rational Realization / Assumption Check & Block-Hankel Order \\
\midrule
Two alternating Erlang-2 clocks ($V{=}2, n{=}2$, 1 shared zero) & 3 \\
Three Erlang-3 clocks on a directed cycle ($V{=}3, n{=}3$, 2 shared zeros) & 7 \\
Distinct 2-stage clocks sharing survival zero $s{=}-3$ & 3 \\
Distinct 2-stage clocks with shared zero perturbed away & 4 \\
Three order-3 clocks sharing a double survival zero ($m{=}2$) & 7 \\
Two order-2 clocks on a DAG feeding an absorbing sink & 5 \\
Counterexample: reducible routing $R{=}I$ on two Erlang-2 clocks & 2 \\
Counterexample: stationary mixture preparation only on 3-node Erlang-3 cycle & 1 \\
\bottomrule
\end{tabular}

%% file: tables/tab_a7_graph_scaling.tex
\begin{tabular}{lrrrrrr}
\toprule
Graph $(d, V)$ & Params & Tensor & Race & Comp. / Op. (RSS) & Grad (ms) & Gain \\
\midrule
$d{=}2,\,V{=}4$ & 16 & 1,024 & 124 & 8.3$\times$ & 10.5 & \textbf{2.65$\times$} \\
$d{=}2,\,V{=}8$ & 32 & 2,048 & 248 & 8.3$\times$ & 12.6 & \textbf{3.40$\times$} \\
$d{=}2,\,V{=}16$ & 64 & 4,096 & 496 & 8.3$\times$ & 17.5 & \textbf{4.11$\times$} \\
$d{=}2,\,V{=}48$ & 192 & 12,288 & 1,488 & 8.3$\times$ & 40.5 & OOM / $>35$k \\
$d{=}3,\,V{=}4$ & 24 & 16,384 & 184 & 89.0$\times$ & 15.0 & \textbf{14.20$\times$} \\
$d{=}3,\,V{=}8$ & 48 & 32,768 & 368 & 89.0$\times$ & 21.5 & \textbf{20.21$\times$} \\
$d{=}3,\,V{=}16$ & 96 & 65,536 & 736 & 89.0$\times$ & 41.0 & OOM / $>35$k \\
$d{=}3,\,V{=}48$ & 288 & 196,608 & 2,208 & 89.0$\times$ & 79.9 & OOM / $>35$k \\
$d{=}4,\,V{=}4$ & 32 & 262,144 & 244 & 1074.4$\times$ & 19.3 & OOM / $>35$k \\
$d{=}4,\,V{=}8$ & 64 & 524,288 & 488 & 1074.4$\times$ & 32.9 & OOM / $>35$k \\
$d{=}4,\,V{=}16$ & 128 & 1,048,576 & 976 & 1074.4$\times$ & 55.2 & OOM / $>35$k \\
$d{=}4,\,V{=}48$ & 384 & 3,145,728 & 2,928 & 1074.4$\times$ & 151.6 & OOM / $>35$k \\
\midrule
Sparse $V{=}16$ & 64 & 4,096 & 496 & 0.02 / 554\,MB & 36.1 & 124$\times$ op \\
Sparse $V{=}64$ & 256 & 16,384 & 1,984 & 0.06 / 556\,MB & 25.0 & 496$\times$ op \\
Sparse $V{=}256$ & 1,024 & 65,536 & 7,936 & 0.24 / 584\,MB & 78.8 & 1,984$\times$ op \\
Sparse $V{=}512$ & 2,048 & 131,072 & 15,872 & 0.48 / 597\,MB & 202.7 & 3,968$\times$ op \\
Sparse $V{=}1024$ & 4,096 & 262,144 & 31,744 & 0.97 / 644\,MB & 451.9 & 7,936$\times$ op \\
\bottomrule
\end{tabular}

%% file: tables/tab_a12_talbot_prop5_and_ssm_pruning.tex
\begin{tabular}{llrrr}
\toprule
Suite & Regime / Model & Col.~A & Col.~B & Col.~C / Summary \\
\midrule
Prop.~\ref{prop:talbot} Stiff. & $\lambda_f/\lambda_s = 10\times$ & $N_{12}$: 9.92e-05 & $N_{24}$: 4.74e-10 & Grad $N_{24}$: 1.21e-09 \\
($V{=}16, K_s{=}4$) & $\lambda_f/\lambda_s = 10^3\times$ & 8.68e-05 & 4.05e-10 & 9.48e-10 \\
 & $\lambda_f/\lambda_s = 10^5\times$ & \textbf{8.67e-05} & \textbf{4.06e-10} & \textbf{9.45e-10} \\
Prop.~\ref{prop:talbot} Sector & Erlang $K{=}2 / 4$ & $\theta$: 60$^\circ$/75$^\circ$ & $N_{12}$: 4.2e-03/.076 & $N_{32}$: 6.1e-08/2.4e-04 \\
(3-node cycle) & Erlang $K{=}8 / 16$ & 82.5$^\circ$/86.25$^\circ$ & .248 / .443 & 1.4e-02/7.3e-02 \\
\midrule
Scaling ($V$) & $V{=}32$ (5$\times$/$10^4\times$) & Tlb: 2.9/3.4 & spLU: 14.7/13.2 & Tsit: 49/94.7k (\textbf{28k$\times$}) \\
(grad ms; & $V{=}64$ (5$\times$/$10^4\times$) & 9.8/8.3 & 18.9/18.6 & 138/246k (\textbf{29.5k$\times$}) \\
spLU fwd ms) & $V{=}256 / 512$ (5$\times$) & 152/520 & 44.1/84.2 & 569/1072 (2.1--3.8$\times$) \\
\midrule
Live BT Opt. & Full 12 / Reb-BT 9 & Sh.: 0.0/0.00004 & Rt.: 0.0/0.019\% & Reb: $O(D^3)$+neg. \\
($K{=}4, \delta{=}10^{-3}$) & Frozen-BT 9 & \textbf{0.0990} (22\%) & 0.583\% & 13.9\% stp-0 grad \\
Cor.~\ref{cor:ssm_pruning} S4D & $\delta{=}10^{-5}$ scaling & Fwd: 1.26e-05 & Sens: 0.7974 & 63.2k$\times$ ($\pm 1.00$) \\
(Live Adam) & Unpr. / Pruned & Stp-0 $\Delta$: 6.6e-10 & \textbf{6.1e-14} / 0.0210 & $\hat c_2$: 0.650 vs $10^{-4}$ \\
\bottomrule
\end{tabular}

%% file: tables/tab1_compression_summary.tex
\begin{tabular}{lcrrrrr}
\toprule
Realization & States & Sym. $\downarrow$ & $\epsilon{=}0.15$ (PH / $\Gamma$) $\downarrow$ & Primary $\uparrow$ & Neg. Early $\downarrow$ & Speedup $\uparrow$ \\
\midrule
\textbf{Full 48} & 48 & 5.39\% & 6.89\% / 6.33\% & 238/280 & \textbf{0/400} & 1.00$\times$ \\
\textbf{Pos-Sens 33 (ours)} & 33 & 5.10\% & 7.29\% / 6.24\% & 228/280 & \textbf{0/400} & 1.47$\times$ \\
\textbf{Interp. 33 (2-sided)} & 33 & 5.45\% & \textbf{6.50\%} / \textbf{5.78\%} & \textbf{239/280} & 400/400 & 1.90$\times$ \\
Symmetry closure & 33 & \textbf{1.97\%} & 14.52\% / 14.67\% & 161/280 & 400/400 & 2.31$\times$ \\
Interp. 18 (1-anchor) & 18 & 5.27\% & 12.89\% / 13.37\% & 164/280 & 400/400 & \textbf{2.34$\times$} \\
\bottomrule
\end{tabular}

%% file: tables/tab_a2_primary_regimes.tex
\begin{tabular}{llrrrrrl}
\toprule
Law & Regime & Full 48 & Pos. 33 & Int. 33 & Sym. 33 & Int. 18 & $\Delta$ Pos.$-$Full [CI] \\
\midrule
PH & Sym. ($\epsilon{=}0$) & 5.39 & 5.10 & 5.45 & 1.97 & 5.27 & $+0.02\;[-0.11, +0.26]$ \\
Gamma & Sym. ($\epsilon{=}0$) & 5.97 & 6.11 & 5.86 & 1.65 & 5.04 & $+0.13\;[+0.09, +0.29]$ \\
PH & Mixed $0.025$ & 5.20 & 5.67 & 5.37 & 3.03 & 5.24 & $+0.31\;[+0.01, +0.42]$ \\
Gamma & Mixed $0.025$ & 6.13 & 6.16 & 6.34 & 3.18 & 5.95 & $+0.27\;[+0.04, +0.36]$ \\
PH & Mixed $0.075$ & 5.98 & 6.44 & 5.84 & 7.29 & 7.38 & $+0.23\;[+0.01, +0.42]$ \\
Gamma & Mixed $0.075$ & 6.36 & 6.79 & 6.34 & 6.93 & 7.13 & $+0.35\;[+0.20, +0.48]$ \\
PH & Mixed $0.150$ & 6.89 & 7.29 & 6.50 & 14.52 & 12.89 & $+0.14\;[-0.24, +0.58]$ \\
Gamma & Mixed $0.150$ & 6.33 & 6.24 & 5.78 & 14.67 & 13.37 & $+0.11\;[-0.21, +0.27]$ \\
PH & Mixed $0.250$ & 5.69 & 8.06 & 7.04 & 22.02 & 18.08 & $+1.48\;[-0.16, +2.40]$ \\
Gamma & Mixed $0.250$ & 8.97 & 9.01 & 7.41 & 21.89 & 17.88 & $+1.43\;[+0.89, +2.64]$ \\
PH & Mean $0.150$ & 6.27 & 6.39 & 6.23 & 4.21 & 11.18 & $+0.19\;[-0.09, +0.32]$ \\
Gamma & Mean $0.150$ & 6.16 & 6.41 & 5.86 & 4.69 & 7.32 & $+0.26\;[-0.02, +0.59]$ \\
PH & Shape $0.150$ & 6.17 & 6.19 & 5.87 & 12.01 & 9.64 & $+0.42\;[+0.10, +0.84]$ \\
Gamma & Shape $0.150$ & 7.22 & 8.40 & 6.92 & 11.84 & 9.90 & $+0.17\;[-0.13, +0.91]$ \\
\bottomrule
\end{tabular}

%% file: tables/tab_a3_late_regimes.tex
\begin{tabular}{llrrrrrl}
\toprule
Law & Regime & Full 48 & Pos. 33 & Int. 33 & Sym. 33 & Int. 18 & $\Delta$ Pos.$-$Full [CI] \\
\midrule
PH & Sym. ($\epsilon{=}0$) & 5.33 & 5.52 & 5.13 & 2.84 & 5.31 & $+0.28\;[+0.11, +0.34]$ \\
Gamma & Sym. ($\epsilon{=}0$) & 6.07 & 6.22 & 6.03 & 2.28 & 5.44 & $+0.33\;[-0.01, +0.37]$ \\
PH & Mixed $0.075$ & 8.71 & 9.11 & 8.69 & 7.15 & 7.28 & $+0.61\;[+0.04, +0.76]$ \\
Gamma & Mixed $0.075$ & 6.31 & 7.05 & 6.52 & 6.91 & 7.49 & $+0.47\;[+0.35, +0.65]$ \\
PH & Mixed $0.150$ & 6.98 & 7.07 & 6.36 & 13.80 & 11.76 & $-0.06\;[-0.23, +0.61]$ \\
Gamma & Mixed $0.150$ & 7.30 & 8.45 & 7.31 & 13.49 & 11.14 & $+0.57\;[+0.22, +0.92]$ \\
\bottomrule
\end{tabular}

%% file: tables/tab_a10_bt_near_cancellation.tex
\begin{tabular}{lcrrrr}
\toprule
Network ($D_{\mathrm{st}} \to d_{\mathrm{red}}$) & $\delta$ / Pos. & $\sigma_{r+1}$ & Fwd Err. $\downarrow$ & Sens. $L_2$ (reb / fz) & Distortion / Cost \\
\midrule
Sym. $K{=}4$ ($12 \to 9$) & $10^{-5}$ & 1.76e-07 & 2.66e-07 & 1.07e-02 / 1.12e-01 & 40,080$\times$ / 419,251$\times$ \\
 & $10^{-4}$ & 1.76e-06 & 2.66e-06 & 1.07e-02 / 1.12e-01 & 4,008$\times$ / 41,926$\times$ \\
 & $10^{-3}$ & 1.75e-05 & 2.66e-05 & 1.07e-02 / 1.12e-01 & 400$\times$ / 4,194$\times$ \\
 & $10^{-2}$ & 1.75e-04 & 2.66e-04 & 1.06e-02 / 1.11e-01 & 40$\times$ / 418$\times$ \\
\midrule
Sym. $K{=}6$ ($18 \to 13$) & $10^{-5}$ & 1.81e-07 & 3.53e-07 & 1.66e-02 / 1.68e-01 & 47,031$\times$ / 477,131$\times$ \\
 & $10^{-4}$ & 1.77e-06 & 3.45e-06 & 1.54e-02 / 1.66e-01 & 4,453$\times$ / 48,044$\times$ \\
 & $10^{-3}$ & 1.11e-05 & 2.21e-05 & 3.62e-03 / 4.77e-02 & 164$\times$ / 2,157$\times$ \\
 & $10^{-2}$ & 1.11e-05 & 2.22e-05 & 2.89e-04 / 1.81e-02 & 13$\times$ / 815$\times$ \\
\midrule
Het. $[4,3,3]$ ($10 \to 9$) & $10^{-5}$ & 1.39e-10 & 2.10e-10 & 6.59e-06 / 8.60e-04 & 31,418$\times$ / 4,098,691$\times$ \\
 & $10^{-4}$ & 1.05e-09 & 2.10e-09 & 6.64e-06 / 8.64e-04 & 3,158$\times$ / 410,777$\times$ \\
 & $10^{-3}$ & 1.09e-08 & 2.17e-08 & 7.22e-06 / 9.12e-04 & 333$\times$ / 42,028$\times$ \\
 & $10^{-2}$ & 1.51e-07 & 3.01e-07 & 1.60e-05 / 1.67e-03 & 53$\times$ / 5,533$\times$ \\
\midrule
Real Hematop. ($97 \to 13$ BT) & neg. & 1.50e-02 & 7.66e-04 & 6.87e-03 / 2.99e-03 & 9.0$\times$ / 3.9$\times$ \\
Real Hematop. ($97 \to 25$ BT) & $\ge 0$ & 5.28e-08 & 2.95e-12 & 3.72e-12 / 3.86e-06 & 1.3$\times$ / 1,307,324$\times$ \\
Real Hematop. ($97 \to 49$ BT) & $\ge 0$ & 2.19e-16 & 8.75e-15 & ill-cond. / 1.18e-06 & ill-cond. (26.8\,ms Lyap.) \\
\textbf{Real Hematop. (Pos-Sens 49)} & $\ge 0$ & --- & 2.37e-03 & 8.20e-04 & 0.35$\times$ (0\,ms Lyap.) \\
\midrule
Real Helpdesk ($69 \to 13$ BT) & neg. & 5.66e-02 & 4.47e-02 & 2.20e-02 / 3.08e-02 & 0.49$\times$ / 0.69$\times$ \\
Real Helpdesk ($69 \to 17$ BT) & $\ge 0$ & 4.89e-04 & 9.21e-05 & 1.97e-04 / 5.03e-03 & 2.1$\times$ / 54.6$\times$ \\
Real Helpdesk ($69 \to 21$ BT) & $\ge 0$ & 9.27e-06 & 1.58e-06 & 1.76e-06 / 1.41e-04 & 1.1$\times$ / 89.0$\times$ \\
\textbf{Real Helpdesk (Hyp-Pos 37)} & $\ge 0$ & --- & 5.42e-03 & 2.78e-03 & 0.51$\times$ (0\,ms Lyap.) \\
\bottomrule
\end{tabular}

%% file: tables/tab2_fisher_and_traits.tex
\begin{tabular}{llrrrr}
\toprule
Benchmark & Method \& Design & Rate / Mean $\downarrow$ & Shape RMS $\downarrow$ & Joint Hits $\uparrow$ & Gain / Scaling $\uparrow$ \\
\midrule
6-regime Gamma & PH (Uniform) & 1.50\% & 7.70\% & 42/60 & --- \\
($n=60$, 10k cells) & \textbf{PH (Fisher)} & \textbf{1.42\%} & \textbf{4.52\%} & \textbf{59/60} & \textbf{19.32$\times$ cold} \\
 & NoMaSS (Fisher) & 2.22\% & 7.69\% & 46/60 & 1.00$\times$ ref. \\
\midrule
Persistent trait & PH (Uniform) & 2.89\% & 10.40\% & 3/10 & --- \\
($n=10$, 41 levels) & \textbf{PH (Fisher)} & \textbf{1.60\%} & \textbf{5.90\%} & \textbf{9/10} & \textbf{38.12$\times$ CPU} \\
 & NoMaSS (Fisher) & 1.73\% & 8.84\% & \textbf{9/10} & 1.00$\times$ ref. \\
\midrule
High-dim Gamma & \textbf{Compiled PH} & \textbf{1.04\%} & \textbf{4.85\%} & \textbf{15/15} & \textbf{8.3$\times$ states} \\
($V{=}12$, 48p; all $V$) & MC search (DE+Powell) & 18.85\% & 35.48\% & 0/15 & fails ($>26\%$) \\
\bottomrule
\end{tabular}

%% file: tables/tab_a4_nomass_regimes.tex
\begin{tabular}{lrrrr}
\toprule
Regime ($n{=}10$) & PH Shape $\downarrow$ & NoMaSS $\downarrow$ & Joint Hits & Cold Ratio \\
\midrule
Cycle broad & \textbf{4.96\%} & 7.99\% & \textbf{10/10} vs.\ 6/10 & 29.35$\times$ (6) \\
Diamond broad & \textbf{5.40\%} & 7.42\% & \textbf{10/10} vs.\ 8/10 & 13.24$\times$ (8) \\
Cycle mixed & \textbf{4.41\%} & 7.35\% & \textbf{10/10} vs.\ 8/10 & 27.62$\times$ (8) \\
Diamond mixed & \textbf{4.41\%} & 8.91\% & \textbf{10/10} vs.\ 7/10 & 15.96$\times$ (7) \\
Cycle narrow & \textbf{3.87\%} & 6.10\% & \textbf{10/10} vs.\ 9/10 & 36.05$\times$ (9) \\
Diamond narrow & \textbf{5.15\%} & 7.35\% & \textbf{9/10} vs.\ 8/10 & 7.63$\times$ (8) \\
\bottomrule
\end{tabular}

%% file: tables/tab_a19_nonlinear_context.tex
\begin{tabular}{@{}lrcccccccc@{}}
\toprule
\textbf{Model} & \textbf{Params} & \textbf{Occ.\ KL} & \textbf{$E_{\mathrm{dist}}$} & \textbf{Mean (\%)} & \textbf{Shape (\%)} & \textbf{KS} & \textbf{Haz.\ RMSE} & \textbf{$D_{uv}L$ MAE (sgn)} & \textbf{$D_{uv}F$ MAE (sgn)} \\
\midrule
\multicolumn{10}{@{}l}{\emph{Panel A: In-family Mixed Erlang truth (10 paired seeds, 25 unseen test contexts, 75 timing laws; medians)}} \\
Affine Mean--Shape DRN & 24 & 0.02854 & 0.2976 & 24.68 & 36.87 & 0.1531 & 0.471 & 0.911 (0/10) & 0.244 (0/10) \\
Affine Mixture DRN & 204 & 0.01894 & 0.3311 & 29.52 & 36.10 & 0.1437 & 0.559 & 0.911 (0/10) & 0.089 (10/10) \\
Additive Spline Mixture DRN & 663 & 0.01740 & 0.3369 & 28.89 & 32.36 & 0.1282 & 0.506 & 0.911 (0/10) & 0.241 (7/10) \\
Neural Mean--Shape DRN & 290 & 0.00221 & 0.1031 & 6.58 & 19.45 & 0.0617 & 0.322 & 0.057 (10/10) & 0.063 (10/10) \\
\textbf{Neural Mixture DRN} & 785 & \textbf{0.00085} & \textbf{0.0538} & \textbf{3.20} & \textbf{9.22} & \textbf{0.0403} & \textbf{0.180} & \textbf{0.030 (10/10)} & \textbf{0.043 (10/10)} \\
Context \texttt{Neural-SMM} ($\Delta t{=}0.05$) & 781 & 0.00172 & 0.0827 & 4.63 & 14.98 & 0.0585 & 0.249 & 0.071 (10/10) & 0.052 (10/10) \\
Context Latent ODE & 795 & 0.00242 & -- & -- & -- & -- & -- & -- & -- \\
\midrule
\multicolumn{10}{@{}l}{\emph{Panel B: Out-of-family Lognormal-mixture truth (10 paired seeds, 25 unseen test contexts, 75 timing laws; medians)}} \\
Affine Mean--Shape DRN & 24 & 0.02998 & 0.2929 & 23.55 & 38.56 & 0.1598 & 0.489 & 0.911 (0/10) & 0.257 (0/10) \\
Affine Mixture DRN & 204 & 0.01954 & 0.3247 & 28.89 & 34.29 & 0.1471 & 0.536 & 0.911 (0/10) & 0.084 (10/10) \\
Additive Spline Mixture DRN & 663 & 0.01980 & 0.2793 & 23.01 & 30.96 & 0.1308 & 0.554 & 0.911 (0/10) & 0.186 (7/10) \\
Neural Mean--Shape DRN & 290 & 0.00310 & 0.1078 & 6.17 & 20.30 & 0.0712 & 0.343 & 0.071 (10/10) & 0.087 (10/10) \\
\textbf{Neural Mixture DRN} & 785 & \textbf{0.00120} & \textbf{0.0639} & \textbf{3.79} & \textbf{10.14} & \textbf{0.0501} & \textbf{0.219} & \textbf{0.051 (10/10)} & \textbf{0.057 (10/10)} \\
Context \texttt{Neural-SMM} ($\Delta t{=}0.05$) & 781 & 0.00226 & 0.0904 & 5.38 & 15.30 & 0.0680 & 0.264 & 0.114 (10/10) & 0.094 (10/10) \\
Context Latent ODE & 795 & 0.00280 & -- & -- & -- & -- & -- & -- & -- \\
\midrule
\multicolumn{10}{@{}l}{\emph{Panel C: Off-grid interaction contrasts ($u_\pm{=}v_\pm{=}\pm 0.75, z{=}0$; States A, B, C medians) and Volterra grid-refinement control}} \\
\multicolumn{3}{@{}l}{\textbf{Regime / Model}} & \multicolumn{3}{c}{\textbf{$D_{uv}\log m_i$ (A, B, C)}} & \multicolumn{3}{c}{\textbf{$D_{uv}F_i(0.5)$ (A, B, C)}} & \textbf{SMM check} \\
\multicolumn{3}{@{}l}{Ground truth (ME / LN)} & \multicolumn{3}{c}{$(+1.013, -1.013, +0.709)$} & \multicolumn{3}{c}{$(-0.445, +0.204, -0.349)$ / $(-0.441, +0.210, -0.387)$} & Oracle $\Delta t{=}0.05$: \\
\multicolumn{3}{@{}l}{\textbf{Neural Mixture DRN (ME)}} & \multicolumn{3}{c}{\textbf{$(+1.029, -1.048, +0.725)$}} & \multicolumn{3}{c}{\textbf{$(-0.489, +0.201, -0.303)$}} & ME $2.66\times 10^{-5}$ \\
\multicolumn{3}{@{}l}{\textbf{Neural Mixture DRN (LN)}} & \multicolumn{3}{c}{\textbf{$(+1.078, -1.041, +0.745)$}} & \multicolumn{3}{c}{\textbf{$(-0.517, +0.176, -0.316)$}} & LN $2.74\times 10^{-5}$ \\
\multicolumn{3}{@{}l}{Context \texttt{Neural-SMM} (ME)} & \multicolumn{3}{c}{$(+0.997, -1.169, +0.699)$} & \multicolumn{3}{c}{$(-0.506, +0.239, -0.255)$} & Fit $\Delta t{=}0.025$: \\
\multicolumn{3}{@{}l}{Context \texttt{Neural-SMM} (LN)} & \multicolumn{3}{c}{$(+0.960, -1.191, +0.630)$} & \multicolumn{3}{c}{$(-0.512, +0.255, -0.221)$} & ME $E_{\mathrm{dist}}{=}0.0801$ \\
\multicolumn{3}{@{}l}{Additive Spline DRN (ME / LN)} & \multicolumn{3}{c}{$(0.000, 0.000, 0.000)$} & \multicolumn{3}{c}{$(-0.170, +0.147, -0.101)$ / $(-0.194, +0.114, -0.145)$} & LN $E_{\mathrm{dist}}{=}0.0855$ \\
\bottomrule
\end{tabular}

%% file: tables/tab_a15_neural_smm.tex
\begin{tabular}{@{}lcccccc@{}}
\toprule
\textbf{Model} & \textbf{Params} & \textbf{PH Bal.\ KL} & \textbf{PH Pulse (pp)} & \textbf{PH $\Delta F(0.5)$} & \textbf{LN Bal.\ KL} & \textbf{LN Pulse (pp)} \\
\midrule
\textbf{Conditional DRN} & 185 & \textbf{0.00197} & \textbf{1.54} & \textbf{6.91} & \textbf{0.00514} & \textbf{2.34} \\
Neural-SMM (Volterra) & 181 & 0.00373 & 3.65 & 6.19 & 0.00607 & 4.30 \\
Moment-PH DRN & 18 & 0.01095 & 2.53 & 1.19 & 0.01800 & 3.63 \\
LogNormal-SMM (Volterra) & 24 & 0.02406 & 4.32 & 1.10 & 0.02824 & 4.91 \\
Weibull-SMM (Volterra) & 24 & 0.06025 & 8.51 & 1.26 & 0.20058 & 11.44 \\
Mamba (selective SSM) & 414 & 0.05232 & 7.45 & -- & 0.08871 & 11.10 \\
LTC ODE (3-start) & 378 & 0.05644 & 7.90 & -- & 0.07000 & 7.84 \\
\midrule
\multicolumn{7}{@{}l}{\emph{Reverse-mode gradient latency \& state footprint: Talbot-DRN ($1000\times$ stiff, $N_{\mathrm{q}}{=}12$) vs.\ Volterra ($\Delta t{=}0.05$)}} \\
\textbf{States $V$} & \textbf{Talbot (ms)} & \textbf{Volterra (ms)} & \textbf{Speedup} & \textbf{DRN entries} & \textbf{Volt.\ mild} & \textbf{Volt.\ $1000\times$} \\
$V=8$ & 0.39 & 2.72 & \textbf{6.9$\times$} & 40 & 728 & 18,008 \\
$V=32$ & 3.54 & 75.25 & \textbf{21.2$\times$} & 160 & 2,912 & 72,032 \\
$V=64$ & 10.40 & 218.26 & \textbf{21.0$\times$} & 320 & 5,824 & 144,064 \\
$V=128$ & 34.62 & 845.55 & \textbf{24.4$\times$} & 640 & 11,648 & 288,128 \\
\midrule
\multicolumn{7}{@{}l}{\emph{Discrete-age Volterra (\texttt{Neural-SMM}, 181p) resolution convergence vs.\ continuous-time DRN (185p), 10 seeds}} \\
\textbf{Step $\Delta t$ (bins, steps)} & \textbf{Oracle KL} & \textbf{Fit Bal.\ KL} & \textbf{Fresh / Aged KL} & \textbf{Pulse (pp)} & \textbf{Grad (ms)} & \textbf{Fit time (s)} \\
$\Delta t=0.125$ (49, 36) & 3.22e-03 & 0.00421 & 0.0029 / 0.0022 & 3.61 & 1.13 & 1.39 \\
$\Delta t=0.05$ (121, 90) & 1.89e-03 & 0.00371 & 0.0027 / 0.0023 & 3.67 & 6.02 & 5.33 \\
$\Delta t=0.025$ (241, 180) & 1.64e-03 & 0.00345 & 0.0026 / 0.0022 & 3.56 & 22.42 & 18.86 \\
$\Delta t=0.0125$ (481, 360) & 1.55e-03 & 0.00345 & 0.0026 / 0.0023 & 3.55 & 125.64 & 110.18 \\
\textbf{Cond.\ DRN (cont., PH)} & 0 (exact) & \textbf{0.00197} & -- & \textbf{1.54} & -- & -- \\
Lognormal $\Delta t{=}0.025$ vs.\ DRN & -- & 0.00634 vs.\ \textbf{0.00514} & -- & 4.58 vs.\ \textbf{2.34} & -- & 18.42 \\
\midrule
\multicolumn{7}{@{}l}{\emph{Intervention-aware effective-age Volterra controls: $a_{\mathrm{eff}}(t)=a_{\mathrm{eff}}(0)+\int_0^t r(u(s))\,\dd s$ (10 seeds, 3 starts)}} \\
\textbf{Model (params, $\Delta t$)} & \textbf{Oracle KL} & \textbf{PH Bal.\ KL} & \textbf{PH Pulse / $\Delta F$} & \textbf{LN Bal.\ KL} & \textbf{LN Pulse (pp)} & \textbf{Grad / Fit (PH)} \\
\texttt{EffAge-SMM} (180p, 0.05) & 8.60e-04 & \textbf{0.00162} & \textbf{1.19} / 4.27 & \textbf{0.00368} & \textbf{1.70} & 76.8\,ms / 66.0\,s \\
\texttt{EffAge-SMM} (180p, 0.025) & 7.57e-04 & \textbf{0.00160} & \textbf{1.19} / 4.48 & -- & -- & 364.3\,ms / 216.9\,s \\
\texttt{EffAge-EntryCtx} (185p, 0.05) & 1.64e-04 & 0.00197 & 1.70 / 3.63 & 0.00389 & 2.08 & 152.5\,ms / 124.6\,s \\
Cond.\ DRN (185p, cont.) & 0 (PH) & 0.00197 & 1.54 / \textbf{6.91} & 0.00514 & 2.34 & (grid-free) \\
\bottomrule
\end{tabular}

%% file: tables/tab3_neural_and_transfer.tex
\begin{tabular}{lrrrrrr}
\toprule
Architecture & Params & PH KL $\downarrow$ & Lognorm. KL $\downarrow$ & Pulse Err. $\downarrow$ & 400-Cell KL $\downarrow$ & 8k Adapt KL $\downarrow$ \\
\midrule
\textbf{Neural clock} & 185 & \textbf{0.00197} & \textbf{0.00514} & \textbf{1.54\,\text{pp}} & \textbf{0.00844} & \textbf{0.00166} \\
Moment PH & 18 & 0.01095 & 0.01800 & 2.53\,\text{pp} & --- & --- \\
Mamba SSM (3-start) & 414 & 0.05232 & 0.08871 & 7.45\,\text{pp} & --- & --- \\
LTC ODE (3-start) & 378 & 0.05644 & 0.07000 & 7.90\,\text{pp} & --- & --- \\
S4D ODE (3-start) & 435 & 0.06793 & 0.08120 & 8.51\,\text{pp} & --- & --- \\
Latent ODE (3-start) & 387 & 0.07982 & 0.07540 & 9.75\,\text{pp} & 0.01087 & 0.00447 \\
Neural-CME (3-start) & 342 & 0.12854 & 0.14146 & 7.78\,\text{pp} & --- & --- \\
\bottomrule
\end{tabular}

%% file: tables/tab_a14_ecoli_mechanism.tex
\begin{tabular}{@{}lccccccc@{}}
\toprule
\textbf{Setting / Model} & \textbf{Mean (min)} & \textbf{Shape $k$} & \textbf{KS} & \textbf{$W_1$ (min)} & \textbf{Haz.\ rel.} & \textbf{Cell NLL} & \textbf{Ref.\ $(m,k)$} \\
\midrule
\multicolumn{8}{@{}l}{\emph{Panel A: 5-fold field-cluster CV retrospective cumulative-progress protocol on Tanouchi et al.\ E.\ coli (18,972 cycles)}} \\
25\,$^\circ$C: \textbf{Frailty-DRN ($M{=}3$)} & 67.16 [66.6,67.7] & 12.85 [12.2,13.7] & \textbf{0.0448} & \textbf{1.15} & \textbf{0.13} & \textbf{4.301} & (67.68, 12.84) \\
\quad Renewal-DRN & 67.16 & 13.33 & 0.0461 & 1.46 & 0.19 & 4.307 &  \\
\quad Neural-Volterra & 67.93 & 12.29 & 0.0569 & 1.88 & 0.20 & 4.314 &  \\
\quad Weibull-Volterra & 67.53 & 15.35 & 0.0558 & 2.12 & 0.43 & 4.337 &  \\
\quad CTMC ($k{=}1$) & 78.83 & 3.00 & 0.2338 & 15.09 & 0.66 & 4.728 &  \\
\addlinespace[2pt]
27\,$^\circ$C: \textbf{Frailty-DRN ($M{=}3$)} & 52.91 [52.6,53.1] & 27.46 [25.2,28.7] & \textbf{0.0542} & \textbf{0.89} & \textbf{0.11} & \textbf{3.674} & (53.41, 28.24) \\
\quad Renewal-DRN & 53.01 & 28.00 & 0.0657 & 1.14 & 0.16 & 3.695 &  \\
\quad Neural-Volterra & 54.14 & 21.19 & 0.0939 & 2.26 & 0.28 & 3.724 &  \\
\quad Weibull-Volterra & 53.68 & 28.02 & 0.0732 & 1.53 & 0.24 & 3.727 &  \\
\quad CTMC ($k{=}1$) & 59.02 & 2.99 & 0.2811 & 17.32 & 0.78 & 4.425 &  \\
\addlinespace[2pt]
37\,$^\circ$C: \textbf{Frailty-DRN ($M{=}3$)} & 32.11 [32.0,32.2] & 26.59 [25.1,28.6] & \textbf{0.0649} & \textbf{0.63} & \textbf{0.13} & \textbf{3.171} & (32.60, 28.19) \\
\quad Renewal-DRN & 32.15 & 26.34 & 0.0778 & 0.92 & 0.21 & 3.200 &  \\
\quad Neural-Volterra & 33.10 & 13.69 & 0.1326 & 2.70 & 0.50 & 3.318 &  \\
\quad Weibull-Volterra & 32.73 & 25.25 & 0.0750 & 1.09 & 0.24 & 3.219 &  \\
\quad CTMC ($k{=}1$) & 33.74 & 2.99 & 0.3135 & 10.58 & 0.78 & 3.918 &  \\
\midrule
\multicolumn{8}{@{}l}{\emph{Panel B: Zero-shot leave-one-temperature-out (LOTO) transfer (Arrhenius feature $1/T_{\mathrm{K}}$)}} \\
25,37$\to$27\,$^\circ$C (interp.): Frailty-DRN & 59.61 & 15.42 & 0.2579 & 6.41 & 0.53 & 3.842 & (53.41, 28.24) \\
\quad Renewal-DRN & 59.46 & 15.59 & 0.2620 & 6.44 & 0.55 & 3.858 &  \\
\quad CTMC & 68.11 & 3.00 & 0.3598 & 20.46 & 0.83 & 4.491 &  \\
27,37$\to$25\,$^\circ$C (extrap.): Frailty-DRN & 58.41 & 26.42 & 0.2645 & 9.58 & 0.85 & 4.623 & (67.68, 12.84) \\
\quad Renewal-DRN & 58.43 & 27.40 & 0.2456 & 9.45 & 1.77 & 4.776 &  \\
\quad CTMC & 66.31 & 2.99 & 0.2540 & 13.60 & 0.55 & 4.698 &  \\
25,27$\to$37\,$^\circ$C (extrap.): Frailty-DRN & 17.88 & 23.23 & 0.8885 & 14.72 & 1.43 & 7.009 & (32.60, 28.19) \\
\quad Renewal-DRN & 16.70 & 28.15 & 0.9321 & 15.89 & 7.12 & 10.388 &  \\
\quad CTMC & 15.27 & 2.76 & 0.7944 & 17.32 & 0.49 & 5.010 &  \\
\midrule
\multicolumn{8}{@{}l}{\emph{Panel C: Sleep-EDF 5-fold participant-grouped longitudinal bout survival (75 adults, 19,295 bouts)}} \\
\textbf{Stage} & \textbf{DRN $m$ (min)} & \textbf{DRN $k$} & \textbf{DRN KS} & \textbf{CTMC KS} & \textbf{DRN $W_1$} & \textbf{CTMC $W_1$} & \textbf{Emp.\ $(m,k)$} \\
W ($n=3,335$) & 3.77 & 0.14 & \textbf{0.2193} & 0.3098 & \textbf{0.71} & 2.51 & (7.15, 0.04) \\
N1 ($n=5,751$) & 1.53 & 0.47 & 0.2196 & \textbf{0.1545} & \textbf{0.28} & 0.41 & (1.80, 0.65) \\
N2 ($n=6,165$) & 5.08 & 0.46 & \textbf{0.1312} & 0.1677 & \textbf{0.49} & 1.62 & (5.35, 0.50) \\
N3 ($n=2,600$) & 2.07 & 0.18 & 0.3241 & \textbf{0.3091} & \textbf{0.55} & 1.43 & (2.43, 0.22) \\
REM ($n=1,444$) & 8.15 & 0.78 & \textbf{0.0728} & 0.0772 & \textbf{0.80} & 1.16 & (8.44, 0.86) \\
\bottomrule
\end{tabular}

%% file: tables/tab_a18_protocol_audit_and_convergence.tex
\begin{tabular}{@{}lcccccc@{}}
\toprule
\multicolumn{7}{@{}l}{\emph{Panel A: E.\ coli 5-fold cluster CV across phase-labeling protocols ($T{=}17$; refs: $25\,^\circ$C $k{=}12.8$, $27\,^\circ$C $28.2$, $37\,^\circ$C $28.2$)}} \\
\textbf{Protocol / Estimator} & \textbf{Uses $L_{\mathrm{div}}$?} & \textbf{25\,$^\circ$C $(k,\mathrm{KS})$} & \textbf{27\,$^\circ$C $(k,\mathrm{KS})$} & \textbf{37\,$^\circ$C $(k,\mathrm{KS})$} & \textbf{Haz.\ rel.} & \textbf{Sub-phase MAE} \\
\midrule
Strict snap.\ (\texttt{instant\_tertiles}) & No & (11.0, 0.0855) & (20.4, 0.1068) & (22.7, 0.0807) & 0.24 & -- \\
\textbf{Strict snap.\ + obs.\ matrix} & No & (14.9, 0.0498) & (28.2, 0.0566) & (29.4, 0.0477) & 0.16 & -- \\
Causal doubling (inst.) & No & (12.8, 0.0589) & (27.8, 0.0641) & (26.4, 0.0836) & 0.18 & -- \\
Causal doubling (running max) & No & (12.8, 0.0581) & (27.7, 0.0643) & (26.4, 0.0837) & 0.18 & 0.31\,min \\
Retrospective cum.\ progress & Yes & (12.9, 0.0446) & (27.4, 0.0544) & (26.6, 0.0646) & 0.12 & 0.24\,min \\
Binary $p_3$-only Frailty-DRN & No & (12.8, 0.0445) & (27.0, 0.0553) & (25.5, 0.0735) & 0.15 & n/a \\
Nonparam.\ PAVA+PCHIP ($p_3$) & No & (12.8, 0.0390) & (27.4, 0.0447) & (26.8, 0.0478) & 0.14 & n/a \\
Live-only, no $p_3$ (causal sym.) & No & (70.1, 0.2125) & (36.4, 0.0956) & (67.2, 0.1096) & 1.34 & mean $\le 4.6\%$ \\
\midrule
\multicolumn{7}{@{}l}{\emph{Panel B: Information-matched 3-way sparse comparison (15 runs/cell): PAVA+PCHIP ($p_3$) / Binary DRN ($p_3$) / Full DRN (bins+$p_3$)}} \\
\textbf{Grid / Budget} & \textbf{KS (NP / Bin / Full)} & \textbf{Haz.\ (NP / Bin / Full)} & \textbf{NLL (NP / Bin / Full)} & \textbf{Bin$>$NP (KS)} & \textbf{Bin$>$NP (Haz)} & \textbf{Full$>$Bin (KS)} \\
T5, $N=250$ & 0.1212 / 0.1588 / \textbf{0.0812} & 0.51 / 0.71 / \textbf{0.47} & 3.825 / 3.872 / \textbf{3.725} & 5/15 & 2/15 & 14/15 \\
T5, $N=1,000$ & 0.1087 / 0.1232 / \textbf{0.0606} & 0.46 / 0.67 / \textbf{0.34} & 3.827 / 3.785 / \textbf{3.721} & 7/15 & 5/15 & 12/15 \\
T5, $N=4,000$ & 0.1252 / 0.1049 / \textbf{0.0760} & 0.43 / 0.35 / \textbf{0.18} & 3.809 / 3.781 / \textbf{3.705} & 10/15 & 6/15 & 11/15 \\
T9, $N=250$ & 0.1487 / 0.1531 / \textbf{0.1001} & 0.35 / 0.46 / \textbf{0.27} & 4.529 / 3.839 / \textbf{3.743} & 6/15 & 5/15 & 11/15 \\
T9, $N=1,000$ & 0.0859 / 0.0820 / \textbf{0.0674} & 0.37 / 0.29 / \textbf{0.22} & 3.768 / 3.752 / \textbf{3.719} & 10/15 & 11/15 & 10/15 \\
T9, $N=4,000$ & 0.0768 / 0.0637 / \textbf{0.0581} & 0.31 / \textbf{0.19} / 0.23 & 3.713 / \textbf{3.709} / 3.726 & 9/15 & 14/15 & 11/15 \\
T17, $N=250$ & 0.1527 / \textbf{0.0810} / 0.0882 & 1.44 / 0.48 / \textbf{0.30} & 6.116 / 3.815 / \textbf{3.742} & 13/15 & 14/15 & 8/15 \\
T17, $N=1,000$ & 0.0940 / 0.0732 / \textbf{0.0656} & 0.60 / 0.29 / \textbf{0.23} & 4.700 / 3.725 / \textbf{3.718} & 11/15 & 14/15 & 10/15 \\
T17, $N=4,000$ & 0.0520 / 0.0566 / \textbf{0.0454} & 0.22 / 0.16 / \textbf{0.14} & 3.854 / 3.689 / \textbf{3.688} & 8/15 & 11/15 & 10/15 \\
\midrule
\multicolumn{7}{@{}l}{\emph{Panel C: Strict snapshot-only 5-fold distribution curves (zero $L_{\mathrm{div}}$, $L_{\mathrm{birth}}$, history; curves archived in JSON for S6)}} \\
\textbf{Temp.\ / Model} & \textbf{PDF $L^1$} & \textbf{KS} & \textbf{$W_1$ (min)} & \textbf{Haz.\ rel.} & \textbf{$q_{10}/q_{50}/q_{90}$ (min)} & \textbf{Emp.\ $q_{10}/q_{50}/q_{90}$} \\
25\,$^\circ$C: \textbf{Strict Full DRN} & 0.112 & 0.0498 & 1.65 & 0.27 & 45.9 / 66.1 / 90.1 & 46.5 / 64.9 / 91.7 \\
\quad Binary $p_3$ DRN & 0.092 & 0.0451 & 1.14 & 0.13 & 45.7 / 64.7 / 92.0 &  \\
\quad PAVA+PCHIP ($p_3$) & 0.097 & 0.0390 & 1.00 & 0.14 & 46.1 / 64.6 / 91.6 &  \\
\quad Strict CTMC & 0.682 & 0.2047 & 14.49 & 0.63 & 27.5 / 67.0 / 134.1 &  \\
27\,$^\circ$C: \textbf{Strict Full DRN} & 0.109 & 0.0567 & 0.91 & 0.11 & 40.8 / 52.6 / 65.4 & 42.5 / 52.5 / 64.9 \\
\quad Binary $p_3$ DRN & 0.099 & 0.0546 & 0.91 & 0.13 & 41.1 / 52.1 / 65.4 &  \\
\quad PAVA+PCHIP ($p_3$) & 0.119 & 0.0447 & 0.76 & 0.13 & 42.1 / 52.0 / 64.8 &  \\
\quad Strict CTMC & 1.027 & 0.2946 & 17.01 & 0.78 & 21.1 / 51.3 / 102.7 &  \\
37\,$^\circ$C: \textbf{Strict Full DRN} & 0.095 & 0.0461 & 0.56 & 0.09 & 25.2 / 31.8 / 39.2 & 25.8 / 31.8 / 39.0 \\
\quad Binary $p_3$ DRN & 0.134 & 0.0643 & 0.67 & 0.15 & 24.9 / 31.6 / 39.5 &  \\
\quad PAVA+PCHIP ($p_3$) & 0.125 & 0.0478 & 0.52 & 0.14 & 25.6 / 31.8 / 39.1 &  \\
\quad Strict CTMC & 1.059 & 0.3276 & 10.47 & 0.78 & 12.1 / 29.4 / 58.9 &  \\
\bottomrule
\end{tabular}

%% file: tables/tab_supp_cfse_divisions.tex
\begin{tabular}{lrrrrrrr}
\toprule
\multicolumn{8}{l}{\textbf{A. Bead-calibrated absolute abundance}} \\
\multicolumn{2}{l}{Culture day} & \multicolumn{2}{c}{Samples} & \multicolumn{2}{c}{Mean fold vs.\ input} & \multicolumn{2}{c}{Sample SD} \\
\midrule
\multicolumn{2}{l}{1} & \multicolumn{2}{c}{12} & \multicolumn{2}{c}{0.512} & \multicolumn{2}{c}{0.156} \\
\multicolumn{2}{l}{2} & \multicolumn{2}{c}{9} & \multicolumn{2}{c}{0.557} & \multicolumn{2}{c}{0.139} \\
\multicolumn{2}{l}{3} & \multicolumn{2}{c}{12} & \multicolumn{2}{c}{0.817} & \multicolumn{2}{c}{0.383} \\
\multicolumn{2}{l}{4} & \multicolumn{2}{c}{10} & \multicolumn{2}{c}{1.304} & \multicolumn{2}{c}{1.137} \\
\multicolumn{2}{l}{5} & \multicolumn{2}{c}{12} & \multicolumn{2}{c}{2.719} & \multicolumn{2}{c}{2.287} \\
\multicolumn{2}{l}{6} & \multicolumn{2}{c}{10} & \multicolumn{2}{c}{5.767} & \multicolumn{2}{c}{5.683} \\
\multicolumn{2}{l}{7} & \multicolumn{2}{c}{13} & \multicolumn{2}{c}{8.265} & \multicolumn{2}{c}{12.333} \\
\midrule
\multicolumn{8}{l}{\textbf{B. Mean CFSE divisions by population}} \\
Population & Day 1 & Day 2 & Day 3 & Day 4 & Day 5 & Day 6 & Day 7 \\
\midrule
HSC & 0.089 & 0.324 & 1.100 & 1.803 & 2.382 & 2.909 & 3.205 \\
MPP & 0.092 & 0.447 & 1.872 & 2.789 & 3.790 & 4.579 & 4.662 \\
MLP & 0.053 & 0.533 & 1.566 & 2.097 & 3.177 & 3.897 & 4.331 \\
CMP & 0.036 & 0.667 & 1.780 & 2.656 & 3.529 & 4.721 & 4.539 \\
GMP & -- & 0.778 & 2.641 & 3.327 & 3.419 & 4.184 & 4.574 \\
MEP & -- & 0.000 & 1.837 & 2.216 & 3.573 & 4.375 & 4.929 \\
Mature & 0.737 & 1.198 & 2.116 & 3.264 & 3.737 & 4.050 & 4.553 \\
\bottomrule
\end{tabular}

%% file: tables/tab_a5_stem_cells.tex
\begin{tabular}{lrrrr}
\toprule
Method (R1 ESC $\to$ EPI $\to$ NPC) & RMSE $\downarrow$ & Rate 1 & Rate 2 & Runtime $\downarrow$ \\
\midrule
\textbf{Smooth mixed-Erlang PH} & 0.01545 & 0.03222 & 0.01655 & 0.52\,s (+3.15\,s JIT) \\
Continuous $\Gamma$ quadrature & 0.01545 & 0.03222 & 0.01655 & \textbf{0.40\,s} \\
NoMaSS $\Gamma$ (3-seed median) & 0.01787 & 0.03264 & 0.01658 & 68.37\,s \\
\bottomrule
\end{tabular}

%% file: tables/tab_a8_hematopoiesis_and_sleep.tex
\begin{tabular}{llrrrr}
\toprule
Dataset & Architecture & States (Params) & Primary KL $\downarrow$ & Extrap. / 0-Shot $\downarrow$ & RMSE / Fresh $\downarrow$ \\
\midrule
Hematopoiesis & \textbf{Compiled DRN} & 127 (16) & 0.1176 & \textbf{0.0082} ($0.148\pm.13$) & 0.0844 \\
(7-node tree, & \textbf{Univ. Pos-Sens} & 49 (14) & 0.1203 & 0.0102 ($0.151\pm.12$) & 0.0851 \\
10 donors) & Memoryless CTMC & 7 (8) & 0.1314 & 0.0413 ($0.192\pm.10$) & 0.0936 \\
 & LTC ODE & 12 (344) & \textbf{0.1113} & 0.0362 ($0.205\pm.18$) & 0.0838 \\
 & S4D ODE & 15 (324) & 0.1115 & 0.0730 ($0.205\pm.25$) & 0.0837 \\
 & Neural-CME$(t)$ & 7 (128) & 0.1150 & 0.1140 ($0.220\pm.26$) & 0.0846 \\
 & Latent ODE & 12 (273) & 0.1122 & 0.0476 (\textbf{0.143}$\,\pm\,.22$) & \textbf{0.0837} \\
\midrule
Sleep-EDF & \textbf{Edge-Mem DRN} & 246 (254) & $0.0221\pm.002$ & \textbf{0.0622}$\,\pm\,.013$ & 0.0124 \\
(5-node net, & Renewal DRN & 117 (144) & $0.0414\pm.008$ & $0.0703\pm.011$ & 0.0418 \\
75 adults) & Hyper-Pos-Sens & 45 (36) & $0.0356\pm.004$ & $0.0875\pm.017$ & 0.0337 \\
 & Univ. Pos-Sens & 40 (26) & $0.1236\pm.012$ & $0.1969\pm.014$ & 0.1009 \\
 & Memoryless CTMC & 5 (16) & $0.0641\pm.009$ & $0.1111\pm.013$ & 0.0669 \\
 & Mamba SSM & 15 (556) & \textbf{0.0205}$\,\pm\,.001$ & $0.0878\pm.012$ & 0.0123 \\
 & LTC ODE & 11 (534) & $0.0210\pm.001$ & $0.0893\pm.014$ & 0.0128 \\
 & S4D ODE & 15 (545) & $0.0208\pm.001$ & $0.0878\pm.014$ & \textbf{0.0122} \\
 & Neural-CME$(t)$ & 5 (394) & $0.0246\pm.004$ & $0.0844\pm.013$ & 0.0162 \\
 & Latent ODE & 11 (540) & $0.0207\pm.002$ & $0.0878\pm.014$ & 0.0123 \\
\midrule
\emph{E.\ coli} ring & \textbf{Renewal DRN} & 48 (153) & $0.0400\pm.002$ & \textbf{0.0569}$\,\pm\,.003$ & 0.0469 \\
(18,972 cyc.) & Memoryless CTMC & 3 (6) & $0.3247\pm.003$ & $0.3247\pm.003$ & 0.1615 \\
 & LTC ODE & 9 (311) & $0.0378\pm.004$ & $0.4448\pm.005$ & 0.0226 \\
 & S4D ODE & 11 (263) & $0.0414\pm.014$ & $0.4106\pm.022$ & 0.0234 \\
 & Neural-CME$(t)$ & 3 (183) & $0.2454\pm.006$ & $0.4139\pm.003$ & 0.1181 \\
 & Latent ODE & 9 (285) & \textbf{0.0329}$\,\pm\,.001$ & $0.4214\pm.008$ & \textbf{0.0201} \\
\bottomrule
\end{tabular}

%% file: tables/tab_a17_bio_uq_proliferation.tex
\begin{tabular}{@{}lcccc@{}}
\toprule
\textbf{System / Parameter} & \textbf{Point est.} & \textbf{Bootstrap med.} & \textbf{95\% CI} & \textbf{Resampling unit ($B$)} \\
\midrule
\multicolumn{5}{@{}l}{\emph{Human hematopoiesis (Bast et al.\ 2021; 78 FACS samples, 10 donors; bead fold $0.51\times \to 8.27\times$)}} \\
Norm.\ DRN: MPP$\to$MLP (\%) & 84.0 & 83.9 & [82.7, 86.6] & Donor (100) \\
Norm.\ DRN: CMP$\to$GMP (\%) & 53.6 & 53.3 & [40.4, 63.1] & Donor (100) \\
Growth-aware DRN: MPP$\to$MLP (\%) & 78.1 & 77.6 & [70.5, 83.7] & Donor (100) \\
Growth-aware DRN: CMP$\to$GMP (\%) & 47.0 & 47.2 & [18.6, 68.2] & Donor (100) \\
\quad Net growth $g_{\mathrm{HSC}}$ (day$^{-1}$) & 0.43 & 0.43 & $[0.29,\, 0.49]$ & Donor (100) \\
\quad Net growth $g_{\mathrm{MPP}}$ (day$^{-1}$) & 0.84 & 0.86 & $[0.45,\, 1.25]$ & Donor (100) \\
\quad Net growth $g_{\mathrm{MLP}}$ (day$^{-1}$) & 0.51 & 0.52 & $[0.27,\, 0.85]$ & Donor (100) \\
\quad Net growth $g_{\mathrm{CMP}}$ (day$^{-1}$) & 0.46 & 0.47 & $[0.28,\, 0.67]$ & Donor (100) \\
\quad Net growth $g_{\mathrm{GMP}}$ (day$^{-1}$) & 0.47 & 0.49 & $[0.28,\, 0.62]$ & Donor (100) \\
\quad Net growth $g_{\mathrm{MEP}}$ (day$^{-1}$) & 0.45 & 0.46 & $[0.26,\, 0.61]$ & Donor (100) \\
\quad Net growth $g_{\mathrm{Mature}}$ (day$^{-1}$) & 0.07 & 0.09 & $[-0.20,\, 0.30]$ & Donor (100) \\
\midrule
\multicolumn{5}{@{}l}{\emph{1978 influenza (BMJ 1978; $N{=}763$; $\hat{\phi}{=}6.77$): Gillespie wave boot.\ vs.\ quasi-profile 95\% CI}} \\
\textbf{Parameter} & \textbf{Point est.} & \textbf{Gillespie 95\% CI} & \textbf{Quasi-profile 95\% CI} & \textbf{Wide ($K{=}20$) MLE} \\
Transmission rate $\beta$ (day$^{-1}$) & 4.66 & [3.44, 4.66] & [2.42, 4.70*] & 18.00* \\
Exposed mean $m_E$ (days) & 1.97 & [1.58, 2.14] & [1.72, 2.28] & 3.09 \\
Exposed shape $k_E$ & 1.51 & [1.11, 1.79] & [1.00\textdagger, 2.56] & 2.78 \\
Infectious mean $m_I$ (days) & 2.09 & [2.04, 2.15] & [1.87, 2.32] & 2.09 \\
Infectious shape $k_I$ & 11.84 & [5.48, 11.84] & [4.74, 12.00*] & 20.00* \\
Convalescent mean $m_C$ (days) & 1.27 & [1.19, 1.36] & [1.08, 1.49] & 1.27 \\
Convalescent shape $k_C$ & 1.06 & [1.06, 1.72] & [1.00\textdagger, 2.31] & 1.00 \\
Implied $R_0 = \beta m_I$ & 9.73 & [7.17, 9.92] & -- & 37.58 \\
\midrule
\multicolumn{5}{@{}l}{\emph{Sleep-EDF Expanded bout statistics (75 adults, paired nights)}} \\
\textbf{Stage / Metric} & \textbf{Point est.} & \textbf{Bootstrap med.} & \textbf{95\% CI} & \textbf{Resampling unit ($B$)} \\
Stage W mean (min) / shape $k$ & 7.13 / 0.04 & 6.99 / 0.04 & [5.70,8.56] / [0.04,0.05] & Participant (200) \\
Stage N1 mean (min) / shape $k$ & 1.81 / 0.63 & 1.81 / 0.63 & [1.66,1.96] / [0.57,0.71] & Participant (200) \\
Stage N2 mean (min) / shape $k$ & 5.34 / 0.49 & 5.35 / 0.49 & [4.91,5.76] / [0.45,0.54] & Participant (200) \\
Stage N3 mean (min) / shape $k$ & 2.38 / 0.22 & 2.35 / 0.22 & [2.01,2.69] / [0.19,0.25] & Participant (200) \\
Stage REM mean (min) / shape $k$ & 8.40 / 0.85 & 8.51 / 0.86 & [7.63,9.34] / [0.77,0.95] & Participant (200) \\
\bottomrule
\end{tabular}

%% file: tables/tab_supp_persistence.tex
\begin{tabular}{lrrrr}
\toprule
Test / stage & Test visits & Clusters & Gain (millinats/visit) & 95\% interval \\
\midrule
Sleep, pooled & 9,263 & 75 & 11.358 & [8.963, 13.819] \\
Sleep W & 1,602 & 74 & 9.801 & [3.757, 15.655] \\
Sleep N1 & 2,853 & 75 & 10.182 & [5.514, 15.233] \\
Sleep N2 & 2,957 & 75 & 12.005 & [6.817, 17.014] \\
Sleep N3 & 1,162 & 63 & 15.759 & [9.643, 22.430] \\
Sleep REM & 689 & 74 & 9.646 & [1.799, 16.808] \\
\midrule
Sleep N2, remote lag & 3,089 & 75 & 0.954 & [0.074, 1.826] \\
\emph{E. coli}, Si et al. & 7,389 & 114 & 12.927 & [8.744, 17.115] \\
\emph{E. coli}, Tanouchi et al. & 18,693 & 49 & -0.421 & [-1.016, 0.227] \\
\bottomrule
\end{tabular}

%% file: tables/tab_a6_sleep_calibration.tex
\begin{tabular}{lrrr}
\toprule
Selection Policy (Partial Pool) & Mean Target $\downarrow$ & 95\% Band $\downarrow$ & 4-Night NLL $\downarrow$ \\
\midrule
Longest-first control & \textbf{3} & \textbf{10} & \textbf{1.31986} \\
Random panels (48 draws) & 4 & 11 & 1.32231 \\
Fixed prior Fisher & 9 & 15 & 1.32315 \\
Adaptive sequential Fisher & 11 & 24 & 1.32351 \\
\bottomrule
\end{tabular}

%% file: tables/tab_a11_temporal_networks_and_defi.tex
\begin{tabular}{llrrrr}
\toprule
Benchmark & Architecture & St. (P) & Fresh/Drift $\downarrow$ & 0-Sh./X-Ch. $\downarrow$ & Joint/MH $\downarrow$ \\
\midrule
MOOC $V{=}98$ & \textbf{Talbot-DRN} & 486 (1,747) & 0.1864 & \textbf{0.2024} & \textbf{0.149} (\textbf{0.390}) \\
(411k, 1.36k e., & \textbf{Univ. Hyper-Pos} & 874 (1,747) & 0.1872 & 0.2690 & 0.152 (0.467) \\
$\mathrm{CV}{=}5.54$) & Pure Frailty G3 & 1165 (1,847) & 0.2969 & 0.7081 & 0.278 \\
 & CTMC / 1J-Hwk & 98 (1.4/3.3k) & 0.4675 & 1.8756 & 0.647 (.466 1H) \\
 & 1L / 2L-Mamba & 110/226 (12/134k) & 0.272 / \textbf{0.154} & 1.89 / 1.37 & 1.078 / 0.152 \\
 & S4D/LTC/LO/CME & 110 (9.7--13.4k) & 0.215--0.234 & 1.78--1.86 & 0.639--0.754 \\
\midrule
StackOv. $V{=}22$ & \textbf{Pure Frailty G3} & 264 (388) & 0.0219 & 0.1319 & 0.067 \\
(143k events, & Pure ME G1 ctrl & 88 (320) & 0.0373 & 0.0815 & 0.071 \\
$\mathrm{CV}{=}1.22$) & Talbot / Univ.-H & 110/198 (364) & 0.026 / 0.026 & 0.149 / 0.153 & 0.068 (.144) \\
 & CTMC / 1L-Mamba & 22/34 (.3/3.0k) & 0.037 / 0.018 & 0.080 / \textbf{0.066} & 0.071 / \textbf{0.053} \\
 & S4D/LTC/LO/CME & 34 (2.1--3.1k) & \textbf{0.0175}--0.0188 & 0.0663--0.0680 & 0.054--0.056 \\
\midrule
DeFi 183k & \textbf{M4 Neural Clock} & 5 (490) & 0.314 (.089) & \textbf{0.313} / .368 & \textbf{0.433} / .444 \\
(BSC \& Base, & MLP+$\log(1{+}a)$ & --- (481) & 0.311 (.091) & 0.323 / .341 & 0.435 / .400 \\
Jan--Jul 2025) & Weibull / Markov & --- (482/457) & 0.322 / .319 & 0.332 / \textbf{.338} & 0.444 / .412 \\
 & Deep 2L-Mamba & 64 (9,107) & \textbf{0.310} (\textbf{.089}) & 0.319 / .363 & 0.434 / \textbf{.381} \\
\bottomrule
\end{tabular}

%% file: tables/tab_a13_r10_warmstart_bootstraps_and_hybrid.tex
\begin{tabular}{llrrr}
\toprule
Control / Suite & Model / Pair & Col.~A & Col.~B & Summary / $p$ \\
\midrule
Helpdesk 5-f. & \textbf{EdgeMem} / \textbf{Hyp-Pos} & Age-0: --- & \textbf{0.0397} / .0468 & Exact analytic \\
(Warm-start & LTC / Latent ODE & 0.243/0.250 & WS: 0.0522/0.0525 & 1.31--1.32$\times$ worse \\
$a{=}7\mathrm{d}$) & Mmb/S4D/CME$(t{+}a)$ & 0.252/0.254/0.278 & 0.077/0.080/0.083 & 1.93--2.09$\times$ worse \\
MOOC $V{=}98$ & \textbf{Talbot} / 2L-Mmb & --- / 1.369 & \textbf{0.2024} / 1.142 & 5.64$\times$ worse (134k) \\
($a{=}6\mathrm{h}$) & 1L Mmb..CME (5) & 1.778--1.889 & WS: 1.413--1.780 & 7.0--8.8$\times$ worse \\
\midrule
MOOC Boot & 2L-Mmb $-$ Talbot & 0-sh: $+1.167$ & Jt: $+0.0017$ & $p<10^{-3}$ / $p{=}0.424$ \\
(1,082 aged u.) & CTMC/S4D $-$ Tlb & $+1.673$/$+1.584$ & Jt: $+0.494$/$+0.625$ & $p<10^{{-3}}$ (all) \\
SO Boot & Fr: Tlb/G1 $-$ G3 & $+0.0042$/$+0.0154$ & 0-sh Tlb$-$G1: $+0.067$ & $p<10^{{-3}}$ (401/392 u.) \\
(401 test u.) & Jt: CT$-$G3/G3$-$1LM & $+0.0042$ & $+0.0139$ & $p{=}0.064$ / $<10^{-3}$ \\
\midrule
DeFi Hybrid & 2L-Mmb+M4 (9.1k) & Drf: 0.3262 & $>60$: \textbf{0.0570}/\textbf{0.1317} & ECE .006 / .019 \\
(Matched 2L & 2L-Mmb Sig (9.1k) & Drf: \textbf{0.3098} & $>60$: 0.0652/0.1421 & ECE .025 / .043 \\
backbone) & Tab. M4 / 120m & Drf: 0.3142 & ex/cp: 0.576/0.444 & Sig cp: 0.379 \\
\bottomrule
\end{tabular}

%% file: tables/tab_supp_financial_head_metrics.tex
\begin{tabular}{llrrrrr}
\toprule
Transfer & Output head & Test rows & NLL & Brier & ECE & AUROC \\
\midrule
BSC $\to$ Base & Renewal & 15,347 & 0.05702 & 0.01118 & 0.00578 & 0.81273 \\
BSC $\to$ Base & Sigmoid & 15,347 & 0.06518 & 0.01211 & 0.02472 & 0.84367 \\
Base $\to$ BSC & Renewal & 23,847 & 0.13166 & 0.02676 & 0.01943 & 0.72109 \\
Base $\to$ BSC & Sigmoid & 23,847 & 0.14208 & 0.02995 & 0.04272 & 0.63742 \\
\bottomrule
\end{tabular}